\pdfoutput=1
\documentclass{article}
\usepackage{microtype,graphicx,booktabs,placeins}
\usepackage{hyperref}

\usepackage[preprint]{icml2027}
\usepackage{bookmark}
\bookmarksetup{numbered,open}
\hypersetup{pdfauthor={Mojtaba Soltanalian},pdfsubject={Research preprint},pdftitle={Beyond Fisher Information: The Geometry of Computational Recoverability}}
\renewcommand{\today}{December 1, 2026}
\makeatletter
\newenvironment{anchoredtable}{\par\smallskip\noindent\begin{minipage}{\linewidth}\def\@captype{table}}{\end{minipage}\par\smallskip}
\makeatother
\usepackage{amsmath,amssymb,amsthm,mathtools}
\usepackage{alphalph}
\newtheorem{theorem}{Theorem}
\newtheorem{lemma}[theorem]{Lemma}
\newtheorem{proposition}[theorem]{Proposition}
\newtheorem{corollary}[theorem]{Corollary}
\newtheorem{principle}[theorem]{Theorem}

\newtheorem{deadline}[theorem]{Theorem}
\newtheorem{passage}[theorem]{Theorem}

\newcommand{\R}{\mathbb R}
\newcommand{\Sph}{\mathbb S}
\newcommand{\tr}{\operatorname{tr}}

\newcommand{\T}{\mathcal T}

\newcommand{\norm}[1]{\left\lVert#1\right\rVert}
\newcommand{\ip}[2]{\left\langle#1,#2\right\rangle}
\icmltitlerunning{Beyond Fisher Information}
\begin{document}
\twocolumn[
\icmltitle{Beyond Fisher Information: The Geometry of Computational Recoverability}
\begin{icmlauthorlist}
\icmlauthor{Mojtaba Soltanalian}{uic}
\end{icmlauthorlist}
\icmlaffiliation{uic}{Department of Electrical and Computer Engineering, University of Illinois Chicago, Chicago, IL, USA}
\icmlcorrespondingauthor{Mojtaba Soltanalian}{msol@uic.edu}
\icmlkeywords{Fisher information, polynomial models, gradient flow, experimental design}
\vskip 0.3in
]
\printAffiliationsAndNotice{}
\begin{abstract}
Can experiments with identical Fisher information differ in how reliably a learning algorithm recovers a signal? Yes: Fisher information measures the response to small parameter changes, while training compares predictions that may be far apart. For Gaussian measurements of polynomial coefficients, we construct globally identifying experiments with equal total sensor precision and identical Fisher fields everywhere, yet different gradient attraction basins, and show that derivative order $\lfloor d/2\rfloor$ determines all measured distances for homogeneous degree-$d$ features. At fixed even $d\ge4$, we derive an exact basin probability and matching worst-case bounds for noiseless gradient recovery: under uniform targets and starts, the failure floor scales as $\alpha^{1/(d-2)}$ with Gram distortion $\alpha$, while the undistorted training time for fixed reliability scales as $n^{(d-2)/2}$ in dimension $n$. Comparing two trajectories explains these laws and shows why measurement-normalized correlation restores the same recovery order for near-identity designs without Fisher matching, in flow and small fixed steps. The required accuracy of the identifying derivative field can be a factor of order $n^{d/2}$ less stringent for reliable gradient recovery than for full Gram reconstruction.
\end{abstract}
\pdfbookmark[0]{Learning from experiments with equal information}{outline-main-1}
\section{Learning from experiments with equal information}
Suppose two laboratories can identify the same unknown signal. They use equal acquisition precision and have the same first-order sensitivity at every signal. Yet gradient descent can recover the signal with different probabilities, even when both admit exact linear inversion in lifted coordinates.

Consider a polynomial neuron with unit weight vector $e$ and predictor $u\mapsto(u^\top e)^d$. Its coefficients form the symmetric tensor $T_e=e^{\otimes d}$. A measurement may read any linear combination of these coefficients. Near a candidate weight vector $x$, the Fisher matrix describes the response to an infinitesimal change in $x$. Yet the least-squares algorithm compares the predictions at $x$ with those at $e$, which can be far apart. The loss depends on the distance between their measured tensors. The Fisher field gives path speed; endpoint distance also depends on the relative directions of displacements.

This question of local and global geometry has a long history. Curvature measures in nonlinear regression describe departures from the linear approximation \citep{bateswatts1980}; model-manifold geometry relates those departures to difficulties in fitting \citep{transtrum2011,transtrum2023}. Fisher information also defines the metric used by natural gradient \citep{amari1998}. Our question is more specific: after fixing the entire Fisher field, how much can the outcome of the \emph{same} gradient rule change? We quantify the change for polynomial and Fourier measurements, explain how normalization reduces sensitivity to measurement geometry, and show how accurately information must be acquired for the recovery task. Appendix~\ref{app:practitioner} gives a guide to applying these results.

\paragraph{Observation model.} For a feature map $\phi:\R^n\to V$ into a real Euclidean space, let
\[
 Y=L\phi(x)+\xi,\qquad \xi\sim\mathcal N(0,I),
 \qquad G=L^\top L.
\]
If unit sensor $a_i$ is read at precision $w_i>0$, its contribution is $w_i a_i a_i^\top$ to $G$. The total precision is $\tr G=\sum_iw_i$. Arbitrary positive semidefinite Grams can be realized by these general linear sensors. With $J_x=D\phi(x)$ and $P_x$ the law of $Y$,
\begin{align}
 I_G(x)&=J_x^\top GJ_x,\nonumber\\
 2D_{\rm KL}(P_x\|P_y)&=\|L(\phi(x)-\phi(y))\|^2.\label{eq:KL}
\end{align}
To see what is missing, consider a smooth parameter path $x(t)$, $0\le t\le1$, and write $\mu(t)=L\phi(x(t))$. The Fisher field gives its squared speed $\|\dot\mu(t)\|^2=\dot x(t)^\top I_G(x(t))\dot x(t)$. The squared distance between the endpoints, however, is
\begin{equation}\label{eq:crossvelocity}
 \|\mu(1)-\mu(0)\|^2=\int_0^1\!\int_0^1
 \langle\dot\mu(s),\dot\mu(t)\rangle\,\mathrm ds\,\mathrm dt.
\end{equation}
The off-diagonal inner products determine whether displacements reinforce or cancel one another. Equal Fisher fields fix the length of every parameter path, while leaving room for different distances between its endpoints. For least squares, the endpoint distance itself is the loss (up to a factor of two). We match the entire ambient field, including radial derivatives, even though the gradient algorithms below operate on the sphere. The homogeneous tensor dynamics in the main paper use noiseless observations $LT_e$ and known $L$. For even degree, $T_e=T_{-e}$, so either sign recovers the predictor.

\paragraph{Measurement and algorithm scope.} A general linear measurement may combine polynomial coefficients. If each sensor instead evaluates the neuron at one input (a pure power $h^{\otimes d}$), the entire ambient Fisher field determines the Gram. For $n\ge3$, even the tangent field on the sphere suffices (Appendix~\ref{app:linearreadings}). The freedom to alter distances therefore depends on the allowed measurement family. We study recovery by specified gradient rules; a unique solution may still be easy to obtain by direct inversion.

\pdfbookmark[0]{From local derivatives to global distances}{outline-main-2}
\section{From local derivatives to global distances}
For integer $d\ge1$, take $\phi(x)=T_x=x^{\otimes d}$ in the symmetric tensor space with its Frobenius inner product. Let
\[
 E_{G,j}(x,v)=\|L D^j\phi(x)[v,\ldots,v]\|^2
\]
be the energy of the $j$th directional derivative, and let $E_{G,0}(x)=\|L\phi(x)\|^2$. For $j=1$, this is $v^\top I_G(x)v$. Higher derivatives measure how a feature changes along an affine line, in the declared parameterization. In the quartic case, a difference of Grams can vanish on values and velocities yet change acceleration energies. The next theorem determines exactly when this can happen.
\begin{theorem}[Derivative order and secant energy]\label{thm:mainjet}
For the homogeneous lift and $n\ge2$, knowledge of $E_{G,j}$ for all $x,v$ at the single order $j=\lfloor d/2\rfloor$ determines $G$. For $n\ge3$ every smaller order admits distinct equal-trace positive definite Grams agreeing at that order and all lower orders.

For $d=2r$, suppose two designs agree at order $r-1$. Put $\Delta E_r=E_{A,r}-E_{B,r}$ and let $\Delta D(x,y)$ be the difference, A minus B, of their squared mean distances. Then
\begin{align}
 \Delta D(x,y)&=\frac{2(-1)^{r+1}}{d!}\Delta E_r(x,y),\label{eq:maindistance}\\
 \sup_{\substack{\|x\|=\|y\|=1\\T_x\ne T_y}}
 \frac{|\Delta D(x,y)|}{\|T_x-T_y\|_F^2}
 &=\frac{\max_{u\perp v}|\Delta E_r(u,v)|}{d!},\label{eq:mainratio}
\end{align}
where the maximum runs over orthonormal pairs.
\end{theorem}

For quadratic and cubic features, the first-order field already determines the Gram. Quartic features are the first homogeneous case in which it does not. In that case the maximum normalized change of squared mean distance is the maximum change in acceleration energy on orthonormal pairs divided by $24$. Second-derivative energies thus quantify precisely the information about distances missing from the first derivative. Recovering the Gram recovers every noiseless least-squares objective. Equal chord distances also imply Gaussian experiment equivalence up to parameter-independent randomizations, by an isometry between centered mean spans.

\paragraph{Why half the degree appears.} Let $P(x,y)=\langle T_x,(G_A-G_B)T_y\rangle$. In two-dimensional plane coordinates $a,b$, the restriction of $P$ is a symmetric polynomial, homogeneous of degree $d$ in each argument. Matching successive directional energies forces it to vanish to successively higher even orders on the diagonal. This is equivalent to divisibility by $\det(a,b)^{2j+2}$ after agreement at order $j$. Once $2j+2>d$, it vanishes. Every pair of arguments lies in a plane and pure powers span the lift, so the Gram difference must be zero.

For $d=2r$ and agreement through $r-1$, the residual on each plane is a multiple of $\det(a,b)^d$. In particular
\[
 P(x+ty,x+sy)=(s-t)^d P(x,y).
\]
The mixed derivative of order $(r,r)$ equals $(-1)^r d!P(x,y)$. Because the value energies agree, the squared chord discrepancy is $-2P(x,y)$. For unit vectors at angle $\theta$, the factor $\sin^d\theta/(1-\cos^d\theta)$ is at most one, attaining one at $\pi/2$. This proves the constant in~\eqref{eq:mainratio}. The proof and equal-trace construction are in Appendix~\ref{app:jethierarchy}.

The homogeneous threshold is closely related to the quadrics of the bipartite Brill--Gordan locus \citep{ac2006,ac2007} and tangential and osculating Veronese varieties \citep{oedingraicu2014,bernardi2007}. These are algebraic identification precedents; our use of the hierarchy is to obtain exact observation-distance discrepancies, equal-precision experiment pairs and quantitative recovery laws. For arbitrary polynomial maps of degree at most $d$, orders $1$ through $\lceil d/2\rceil$ determine the bilinear form on the span of feature differences; this order is sharp uniformly over such maps (Appendix~\ref{app:jethierarchy}).

\pdfbookmark[0]{Identical Fisher fields, different basins}{outline-main-3}
\section{Identical Fisher fields, different basins}
Fix even degree $d=2r\ge4$ and a unit target $e$. With noiseless data $y=LT_e$, minimize
\[
 \ell_G(x)=\tfrac12\|LT_x-y\|^2,\qquad \|x\|=1.
\]
We study Riemannian gradient flow for the round metric and the normalized step
\begin{equation}\label{eq:step}
 x^+=\frac{x-\eta\operatorname{grad}\ell_G(x)}{\|x-\eta\operatorname{grad}\ell_G(x)\|},\qquad \eta=1/(8r).
\end{equation}
This is a standard sphere retraction \citep{absil2008}. We count convergence to $T_e$ as success and draw the start uniformly, independently of the target.
\begin{figure*}[t]
\centering\includegraphics[width=.98\textwidth]{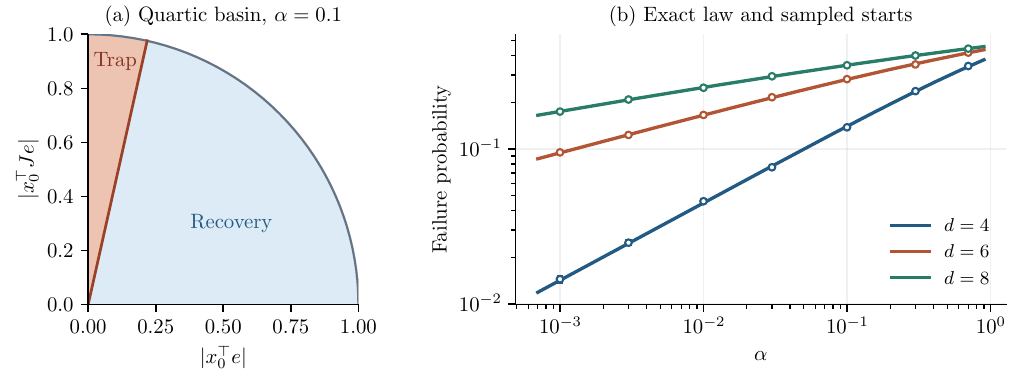}
\caption{A small change in the measurement Gram creates an attraction basin while leaving the entire Fisher field unchanged. (a) The orange wedge contains starts converging to $Je$ up to sign; the quarter disk shows the support of the absolute overlaps, and its area is not probability. (b) Lines are the exact formula~\eqref{eq:exactprob}. Markers and 95\% normal-approximation error bars are from $10^5$ independent Gaussian overlap pairs per point (synthetic sampling of the proven basin criterion, rather than finite-time optimization). The identity design recovers almost surely.}\label{fig:basins}
\end{figure*}

\begin{theorem}[Fixed designs]\label{thm:designshort}
Suppose $4\mid n$ and $0<\alpha<1$. There is a single pair of designs with $G_A=I$, $\|G_B-I\|_{\rm op}\le\alpha$, equal trace, and equal fields $E_{G,j}$ for every $0\le j<r$. For \emph{each} unit target, A recovers almost surely. Under either flow or~\eqref{eq:step}, B converges to an orthogonal tensor with probability
\begin{equation}\label{eq:exactprob}
 p_d(\alpha)=\frac{2}{\pi}\arctan\bigl[(\alpha/2)^{1/(d-2)}\bigr].
\end{equation}
B recovers with the complementary probability.
\end{theorem}

Both Grams are positive definite, so linear least squares on the tensor coordinates recovers the target exactly. The competing basin appears when one trains the weight vector. It also appears under intrinsic natural gradient: $J_x^\top J_x=dI+d(d-1)xx^\top$ on the sphere, and hence the common tangent Fisher metric is $d$ times the round metric. Natural gradient only rescales time or the step size in this comparison.

\paragraph{A worked quartic example.} Take $n=4$, $d=4$, and write the coordinates of $e$ as a quaternion. Left multiplication by the units $i,j$ gives two real orthogonal skew-symmetric maps $J,K$ with $J^2=K^2=-I$ and $JK=-KJ$. For any unit $e$, the three vectors $e,Je,Ke$ are mutually orthogonal. For $4\mid n$, use the same maps blockwise. Define
\[
 D=\tfrac12(\operatorname{Sym}^d(J)-\operatorname{Sym}^d(K)),\qquad G_B=I+\alpha D,
\]
where $\operatorname{Sym}^d(J)$ denotes the restriction of $J^{\otimes d}$ to the symmetric lift. The norm of $D$ is at most one, and its trace is zero by orthogonal conjugacy. Its biform is $[(x^\top Jy)^d-(x^\top Ky)^d]/2$. Since $J,K$ are skew-symmetric, substituting $x+sv,x+tv$ gives a factor $(t-s)^d$. Thus all directional energies below order $r$ agree exactly.

Let $q=(x^\top e)^2$, $v=(x^\top Je)^2$, $w=(x^\top Ke)^2$, and $\beta=\alpha/2$. The two least-squares losses on the sphere are
\[
 \ell_A=1-q^r,\qquad \ell_B=1-q^r-\beta v^r+\beta w^r.
\]
In degree four, the favorable term in the negative loss is $q^2$ and the competing term is $\beta v^2$. A start with $q<\beta v$ converges to $Je$ up to sign, an incorrect predictor orthogonal to $T_e$. With $q>\beta v$ it converges to $e$ up to sign. The same argument for degree $2r$ compares $q^{r-1}$ with $\beta v^{r-1}$. The leading score drives its own mass upward relative to the other groups; this reinforces its initial advantage under both updates. Appendix~\ref{app:fixeddesignlandscape} gives the exact group-mass equations and proves convergence, including the role of the step size.

The initial absolute overlaps have a ratio distributed as $|\operatorname{Cauchy}(0,1)|$: a uniform spherical start is a normalized Gaussian vector, and the common normalizing radius cancels. The probability of the failure wedge is therefore~\eqref{eq:exactprob}. Figure~\ref{fig:basins} displays the quartic example and the effect of increasing degree. The formula also shows how sensitive the basin is to degree. For $\alpha=0.01$, the quartic design has failure probability about $4.5\%$; at degree eight it is about $25\%$. Both comparisons have exact Fisher equality, and the eigenvalues of the perturbed Gram lie in $[0.99,1.01]$. The competing basin survives even in this well-conditioned, noiseless experiment. Its size reflects the competition between directions during training.

The effect can be stronger for targets in a prescribed growing subspace: failure can tend to one as distortion vanishes, even with $O_d(n)$ scalar readings and global identification (Theorem~\ref{thm:linearreadings}). The next question concerns targets drawn from the entire sphere. Does a design fixed before both random draws still have the freedom to cause a large failure probability?

\pdfbookmark[0]{A quantitative law for gradient recovery}{outline-main-4}
\section{A quantitative law for gradient recovery}
For the identity Gram the negative loss, up to a constant, is $(x^\top e)^d$. Its gradient vanishes to high order along the equator $x\perp e$, where high-dimensional random starts concentrate. The reference needs time to amplify a small nonzero overlap; a perturbation can turn some of these slow passages into permanent traps. The first bound averages over independent uniform targets and starts for every fixed admissible design; it is not a bound for each target.
\begin{theorem}[Average-target stability]\label{thm:sharp}
Let $n\ge2$ and fix even $d\ge4$. Let $G=I+D$ with $D=D^\top$, $\|D\|_{\rm op}\le\alpha<1$, and $I_G(x)=I_I(x)$ for all $x\in\R^n$. Draw $e$ and $x_0$ independently and uniformly on the sphere. Under noiseless Riemannian gradient flow or the normalized step~\eqref{eq:step} with any fixed $0<\eta\le1/(4d)$,
\begin{equation}\label{eq:upper}
 \Pr\{\text{failure to recover }T_e\}
 \le \min\{1,C_d\alpha^{1/(d-2)}\}.
\end{equation}
The constant depends only on $d$; the discrete upper bound holds uniformly for any fixed $0<\eta\le1/(4d)$. For every $n\ge4$ and $0<\alpha<1$, an equal-trace design with $\|D\|_{\rm op}=\alpha$ attains failure at least $c_d\alpha^{1/(d-2)}$, with $c_d>0$ independent of $n$.
\end{theorem}

\begin{figure*}[t]
\centering\includegraphics[width=.98\textwidth]{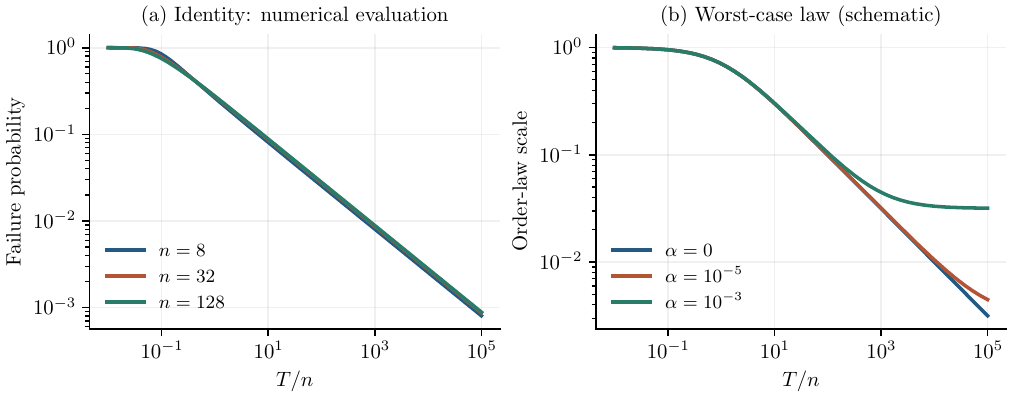}
\caption{Weak initial alignment sets a natural training clock. (a) For the identity Gram at $d=4$ and tensor tolerance $\varepsilon=0.5$, the reference time integral and the beta law give the probability of not reaching the required overlap by the deadline. The curves are numerical evaluations of those exact formulas. (b) The order law in Theorem~\ref{thm:deadline}, at $d=4$, illustrates the transition from slow escape to a distortion-dependent floor. Multiplicative constants are omitted in (b); these curves are not measured probabilities.}\label{fig:deadline}
\end{figure*}

A training budget calls for a finer guarantee. Fix tensor accuracy $0<\varepsilon<\sqrt2$. For a given design $D$, let $R_T(D)$ be the probability that the tensor error exceeds $\varepsilon$ at time $T$, and $R_T^+(D)$ the probability of exceeding it at any later time (including $T$). The second risk captures lasting recovery. A missed deadline can result either from slow alignment or from convergence to a competing predictor. In both risks, the design is chosen before the target and start are drawn. A design adapted to either draw would define a different recovery problem.

\begin{samepage}
\begin{deadline}[Order-optimal recovery deadline]\label{thm:deadline}
Under the assumptions of Theorem~\ref{thm:sharp}, let $n\ge4$, $0\le\alpha<1$, and $p=d-2$. Then for every $T\ge0$,
\begin{equation}\label{eq:main-deadline}
 \begin{aligned}
 \sup_D R_T(D)&\asymp_{d,\varepsilon}\sup_D R_T^+(D)\\
 &\asymp_{d,\varepsilon}\min\{1,(\alpha+(1+T/n^{p/2})^{-1})^{1/p}\}.
 \end{aligned}
\end{equation}
Here $a\asymp_{d,\varepsilon} b$ means two-sided bounds by positive constants depending only on the subscripts. Time in normalized descent is $T=k\eta$ with fixed $0<\eta\le1/(4d)$, and the supremum in time is on that grid. Constants are uniform in $n,T,\alpha,\eta$ for fixed $d,\varepsilon$. Lower bounds hold with equal trace.
\end{deadline}
\end{samepage}

\paragraph{Interpretation.} Put $p=d-2$. At fixed tensor accuracy $\varepsilon$, the theorem separates two costs. If a worst-case failure tolerance $\delta$ is small, distortion must be of order at most $\delta^p$, and a training time of order at least $n^{p/2}\delta^{-p}$ is necessary. Conversely, a sufficiently small constant times that distortion and a sufficiently large constant times that time suffice. When the normalized time $T/n^{p/2}$ is small, most starts have not left the equatorial region. Once it is large compared with $1/\alpha$, increasing the deadline cannot reduce the worst-case failure below order $\alpha^{1/p}$. The constants depend on the fixed degree and accuracy. At degree four, the distortion tolerance scales quadratically in the desired failure probability and the deadline scales inversely quadratically; at degree six these powers become four. These are optimization time requirements for fixed observations.

\paragraph{A training clock from the reference dynamics.} The scale $n^{p/2}$ can be understood without the perturbation argument. Along the identity-reference flow, the target overlap satisfies
\[
 \dot t=d(1-t^2)t^{d-1}.
\]
By antipodal symmetry it suffices to consider positive $t$. To reach tensor error $\varepsilon$, the overlap must reach $t_\varepsilon=(1-\varepsilon^2/2)^{1/d}$. For $0<t_0<t_\varepsilon$, the exact time is
\[
 \mathcal T(t_0)=\int_{t_0}^{t_\varepsilon}\frac{\mathrm du}{d(1-u^2)u^{d-1}}.
\]
As $t_0$ tends to zero, its leading term is $t_0^{-p}/(dp)$. Uniform initialization has $|t_0|$ typically of order $n^{-1/2}$, and $t_0^2$ has the beta law with parameters $1/2,(n-1)/2$. This explains why physical time of order $n^{p/2}$ is required just to establish alignment. The rare starts closer to the equator require still longer. Figure~\ref{fig:deadline} compares the actual reference time law for quartics with the schematic dependence on distortion. The perturbation theorem shows that the same low-overlap passage that limits the speed of the reference also limits the reliability of the perturbed computation.

\paragraph{Why the estimate is uniform in dimension.} Write $x=te+\sqrt{1-t^2}\,v$, where $t=x^\top e$ and $v\perp e$ is unit. If $G=I+D$ matches the Fisher field of identity, the biform $P(x,e)=\langle T_x,DT_e\rangle$ begins at meridional degree four:
\[
 H(t,v)=t^d+\sum_{j=4}^d t^{d-j}(1-t^2)^{j/2}h_j(v).
\]
The first term is the negative reference loss up to a constant; each $h_j$ is homogeneous of degree $j$. At a uniform random perpendicular direction $v_0$, define
\[
 B=\max_{4\le j\le d,\,0\le l\le j}
 n^{(j-l)/2}\|\nabla^l h_j(v_0)\|_F.
\]
The spherical moment estimate in Appendix~\ref{app:flagupper} shows $\mathbb E B^2\le C_d\alpha^2$ over uniform targets and, conditional on each target, uniform perpendicular directions. It is obtained by bounding the squared biform using the tensor covariance, extracting polynomial coefficients with a Gaussian moment matrix, and differentiating the Hermite expansion. This bound controls derivatives in a neighborhood of the random start, rather than the maximum over all directions.

Rescale the initial overlap to $s=\sqrt n\,t$ and physical time by $n^{p/2}$. The signed reference drift then separates two overlaps $s_1<s_2$ by at least $a_d(s_2-s_1)^{p+1}$ per unit of scaled time on $[-1,1]$. Its perturbed scalar and perpendicular dynamics have Lipschitz errors of order $B$ on a neighborhood of $v_0$. A comparison of two trajectories bounds the width of the set of starts that remain near the equator. This matters because a perturbation can reverse the sign of an overlap; a start that crosses zero can still reach the opposite pole and recover the same tensor.
\pdfbookmark[0]{The passage mechanism}{outline-main-5}
\section{The passage mechanism}
The argument applies whenever progress along an alignment coordinate is initially slow and its interaction with the other coordinates can be controlled locally. It needs neither a list of critical points nor a connected failure basin. The following theorem quantifies this principle.

Compare starts $(s_1,0)$ and $(s_2,0)$, with signed separation $\Delta=s_2-s_1>0$ and transverse separation $z=\|w_2-w_1\|$. For suitable $a,b,p>0$, the drift on $z\le\Delta$ obeys
\[
 \Delta'\ge a\Delta^{p+1}-2b\Delta,\qquad D^+z\le2b\Delta.
\]
For sufficiently large initial separation, of order $(b/a)^{1/p}$, the reference term wins: the cone $z\le\Delta$ is invariant, and integrating $\Delta^{-p}$ bounds the time until at least one trajectory exits. Two starts that fail to exit by a deadline must therefore be close, even if the nonexit set is disconnected. The discrete proof uses the same separation inequality and controls the exit step. Appendix~\ref{app:generalpassage} proves the claim and provides a scalar example attaining the order.

\begin{passage}[Passage stability]\label{thm:passage}
On $[-1,1]\times\{w:\|w\|\le1\}$ with $w$ in a finite-dimensional Euclidean space, let a locally Lipschitz flow have the form $s'=f(s)+g(s,w)$, $w'=k(s,w)$. Suppose
\[
 f(v)-f(u)\ge a(v-u)^{p+1}\quad (u<v),
\]
with $a,p>0$. Call this the reference passage bound. Assume $g,k$ are $b$-Lipschitz in $|\Delta s|+\|\Delta w\|$ and $\|k\|\le b$. For starts $(s_0,0)$, the set that has not made an admissible exit by time $S>0$ (first departure through a scalar face with $\|w\|<1/2$, including a crossing in discrete time; starts on a scalar face count as exited at time zero) has diameter at most
\[
 \min\{2,C_p((b+S^{-1})/a)^{1/p}\}.
\]
The same bound holds for the discrete update $(F(s)+hg(s,w),w+hk(s,w))$ if $F(v)-F(u)\ge v-u+ha(v-u)^{p+1}$, $0<h a2^p\le1$ and $S$ is a positive grid time; an exit may cross $|s|=1$.
If for $K,\beta>0$ the conditional law of $s_0$ assigns every interval of length $t$ mass at most $Kt^\beta$, the nonexit probability is bounded by $\min\{1,C_{p,\beta}K((b+S^{-1})/a)^{\beta/p}\}$.
\end{passage}

An admissible exit must still lead to recovery. In the tensor application, a local Taylor estimate and the reference drift guarantee this: outside the central strip, the overlap grows monotonically in absolute value before the perpendicular coordinate can leave its controlled neighborhood, then converges to a pole. The fixed-accuracy restart takes order $n^{p/2}$ physical time. The central density of $s_0$ is bounded uniformly in $n$; conditioning on $e,v_0$ leaves its law unchanged. Combining the passage diameter with the second-moment bound on $B$ gives the upper law. Identity supplies the time lower bound; the fixed designs supply the perturbation lower bound. The proof for normalized steps derives the exact update, including its denominator and any overshoot (Appendices~\ref{app:flagupper} and~\ref{app:tensortime}).

\paragraph{What governs the exponent?} The degree controls the identity reference, but the local growth of the reference drift is the more general quantity. For a sextic lift, adding a quartic term to its sphere score with coefficient $\lambda/n$ changes the permanent failure order from $\alpha^{1/4}$ to $\min\{\alpha^{1/4},(\alpha/\lambda)^{1/2}\}$, with crossover $\lambda=\sqrt\alpha$ (Theorem~\ref{thm:radialmixture}). More generally, a quadratic contribution can suppress failure at a stretched-exponential rate, with a polynomial prefactor (Theorem~\ref{thm:jointcrossover}). The lower-order term strengthens early alignment. The extended statements specify the dimension, coefficient and step-size conditions.

\pdfbookmark[0]{A more stable training objective}{outline-main-6}
\section{A more stable training objective}
The identity-reference law uses the fact that the self-energy $\|LT_x\|^2$ is constant on the sphere when the entire Fisher field matches identity. Merely requiring $G$ to be near identity does not ensure this. The number-operator reference $G_A$ (Proposition~\ref{prop:commongeometry}) has $\|G_A-I\|_{\rm op}\le\rho$, the trace of identity, and vanishing uniform Fisher discrepancy on the unit sphere as $\rho\to0$. Its self-energy contains a term proportional to $-\rho(a^\top x)^2$ for a fixed direction $a$. In the negative least-squares loss this term attracts the iterate toward $a$ before the much smaller initial target overlap can grow. For $\rho=n^{-\kappa}$, $0<\kappa<(d-2)/2$, the failure probability tends to one although identity recovers almost surely. This concerns absolute failure; an exactly matched pair of nonidentity references can both fail.

Changing the objective removes this particular instability. Instead of subtracting the measured self-energy, maximize the signed measurement-normalized correlation
\begin{equation}\label{eq:maincorr}
 H_G(x;e)=\frac{\langle LT_x,y\rangle}{\|LT_x\|\|y\|},\qquad y=LT_e.
\end{equation}
It uses the same observations and known design. Geometrically, the objective compares the directions of the two measured feature vectors. If $a=\|LT_x\|$ and $b=\|y\|$, the original loss satisfies the exact identity
\[
 \ell_G(x)=\tfrac12(a-b)^2+ab(1-H_G(x;e)).
\]
Even at the same angle, least squares can favor a candidate with a different measurement norm. Maximizing $H_G$ removes this preference and the dependence of the angular penalty on $a$. Eliminating a scalar amplitude in least squares gives squared correlation by classical variable projection \citep{golub1973variable}; here we analyze the gradient of signed correlation. The objective is stationary at the target poles by Cauchy--Schwarz.

\begin{figure*}[t]
\centering\includegraphics[width=.98\textwidth]{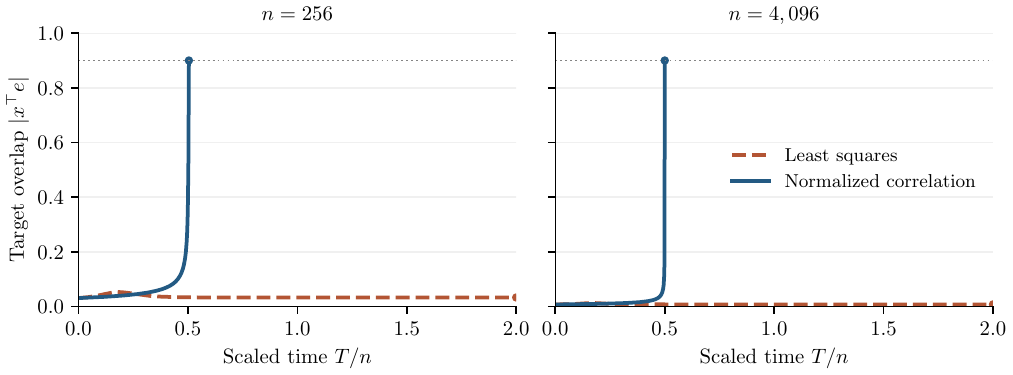}
\caption{Normalization prevents self-energy from dominating early alignment in the number-operator example. Both objectives use the same design and start: $d=4$, $\rho=3\log(n)/n$, $a^\top e=e^\top x_0=0.5/\sqrt n$ and $a^\top x_0=1/\sqrt n$. Synthetic two-coordinate flows stop at $|x^\top e|=0.9$ or $T/n=2$; see Appendix~\ref{app:correlationflow} for tolerances. These selected trajectories illustrate the mechanism outside the fixed-$\kappa$ regime of Proposition~\ref{prop:commongeometry}; they do not estimate failure probabilities.}\label{fig:normalization}
\end{figure*}

\begin{theorem}[Normalized-correlation recovery]\label{thm:correlationflow}
Fix even $d\ge4$, $p=d-2$, $n\ge4$, $0<\varepsilon<\sqrt2$, and $0\le\alpha<1$. Draw $e,x_0$ independently and uniformly on the sphere. For every fixed self-adjoint $D$ with $\|D\|_{\rm op}\le\alpha$, put $G=I+D$ and use round-metric gradient ascent of~\eqref{eq:maincorr}, either in flow or via~\eqref{eq:step} with $\ell_G$ replaced by $-H_G$ and fixed $0<\eta\le\eta_d$ for some degree-only $\eta_d>0$. Define deadline failure $R_T(D)$ and any-later-time failure $R_T^+(D)$ as in Theorem~\ref{thm:deadline}. Then for all $T\ge0$ (on the update grid for steps),
\begin{align}\label{eq:correlationlaw}
 \sup_D R_T(D)&\asymp_{d,\varepsilon}\sup_D R_T^+(D)\nonumber\\
 &\asymp_{d,\varepsilon}\min\{1,(\alpha+(1+T/n^{p/2})^{-1})^{1/p}\}.
\end{align}
The constants are uniform in $n,\alpha,T,\eta$. No Fisher-matching constraint is imposed on the upper bound. The lower bound holds with exact Fisher matching and equal trace.
\end{theorem}

The theorem gives the same failure and deadline law averaged over uniform targets and starts, without requiring Fisher equality. For large distortion the upper bound may be trivial. The competing basins of Theorem~\ref{thm:designshort} persist: their measured norm is constant, so normalization leaves the ascent directions unchanged.

\paragraph{Why normalization works.} Write $Q(x)=\langle T_x,GT_x\rangle$. On the unit sphere the normalized score is $(t^d+P(x,e))/\sqrt{Q(x)Q(e)}$. Without Fisher equality, $P$ may include all meridional degrees from zero to $d$. The same Gaussian coefficient and derivative estimates control these terms at random starts. The proof extends the perpendicular neighborhood as the target overlap grows; this allows the low-order terms to remain small relative to the reference drift along the escape trajectory. Near either pole, stationarity of the normalized score and uniform second-derivative bounds give inward drift. The central passage comparison still applies. For fixed steps, the exact retraction preserves the expanding angular neighborhood and the polar cap, with a degree-dependent step limit independent of dimension. Appendix~\ref{app:correlationflow} proves both statements.

Figure~\ref{fig:normalization} compares the objectives using the same observations and starting weights. At $n=4096$, normalized correlation reaches overlap $0.9$ at scaled time $0.500$; least squares reaches only $0.00817$ at scaled time $2$. Only the objective changes. Paired random-start trials (Appendix~\ref{app:population}) test the same mechanism across fixed random spectra.

\pdfbookmark[0]{Beyond the tensor example}{outline-main-7}
\section{Beyond the tensor example}
The same slow-passage mechanism arises near antipodal phases, even when neighboring coordinates interact.

\paragraph{Periodic measurements.} Consider an unknown phase $e_i$ in each of $n$ coordinates, measured through the sine and cosine of $j x_i$, $1\le j\le K$, with $K\ge3$. For positive diagonal precision weights $b_j$ on each sine--cosine pair, the Fisher matrix is $M_K I_n$, where $M_K=\sum_j j^2b_j$. The loss in one coordinate with angle error $t=x_i-e_i$ is
\[
 A(t)=\sum_{j=1}^K b_j(1-\cos jt).
\]
The weights $b_j=\binom{2K}{K-j}$ give
\[
 A'(t)=K2^{K-1}\sin t(1+\cos t)^{K-1}.
\]
This derivative has the correct sign throughout the open semicircle, but it vanishes to order $2K-1$ at the antipode. Thus a phase initialized close to the antipode passes through a region of exceptionally weak drift. Keeping the first $K-1$ even frequency moments fixed allows a change in this drift without changing the Fisher field or the total precision. A small signed perturbation produces an attracting antipode and a basin of width of order $\alpha^{1/(2K-2)}$.

Theorems~\ref{thm:periodic} and~\ref{thm:periodicrigidity} give the matching upper and lower bounds. The diagonal construction has per-coordinate failure probability $q$ of that order, and exact vector failure probability $1-(1-q)^n$ under independent uniform phases, at every target. The finite-time law (Theorem~\ref{thm:periodictime}) replaces $\alpha$ by $\alpha+(1+T)^{-1}$. Even when $q\to0$, vector failure tends to one if $nq\to\infty$, while the expected error fraction remains $q$. First-harmonic readings permit direct inversion in both experiments.

With static Gaussian observation noise, a competing antipodal basin must have both the appropriate curvature and a sufficiently small random tilt (Theorem~\ref{thm:periodicnoise}). With $\nu=1/(2K-2)$ and $\gamma=\alpha+\sigma$, the per-coordinate order is $\gamma^\nu\min\{1,\gamma^{1+\nu}/\sigma\}$ for small positive $\sigma$ and $\alpha$, with the zero-noise convention in the theorem. Noise changes both the likelihood and width of the trap; the noise is held fixed during training.

\paragraph{Coupled measurements.} Consider a graph of maximum degree $\Delta\ge1$ and add sine--cosine pairs that measure sums and differences of neighboring phases. The diagonal reference in Appendix~\ref{app:sparsefisher} has constant Fisher matrix $M_K I_n$ and loss
\[
 L_0(t)=\sum_i A(t_i)-c_g\sum_{\{i,h\}} A(t_i)A(t_h),
\]
where $c_g=(4\Delta\sum_j b_j)^{-1}$. Its coordinate velocity is $-m_i A'(t_i)$ with $1/2\le m_i\le1$. Coupling preserves the slow antipodal passage. Fisher equality forces Gram blocks between frequency supports more than two graph steps apart to vanish, which controls neighboring trajectories.

\begin{table}[t]
\centering\caption{Core failure-probability laws (periodic: vector failure; sextic: eventual failure). All orders have model-dependent constants; omit $\alpha/\lambda$ when $\lambda=0$. $p=d-2$, $S=T/n^{p/2}$ and $b=\alpha+(1+S)^{-1}$. For the periodic model put $b_K=\alpha+(1+T)^{-1}$; its time scale is unrescaled.}\label{tab:laws}
\small
\begin{tabular}{@{}p{.45\columnwidth}p{.46\columnwidth}@{}}
\toprule
Model / reference & Failure probability order \\
\midrule
\raggedright Tensor, Fisher-matched least squares & $\min(1,b^{1/p})$ \\
\raggedright Tensor, near identity, correlation & $\min(1,b^{1/p})$ \\
\raggedright Sextic, quartic contribution (flow) & $\min(\alpha^{1/4},\sqrt{\alpha/\lambda})$ \\
\raggedright Periodic, matched least squares & $\min(1,nb_K^{1/(2K-2)})$ \\
\bottomrule
\end{tabular}
\end{table}

For this fixed reference, Theorem~\ref{thm:sparsefisher} proves that the worst expected average squared angular error at and after a deadline is of order
\[
 \left(\alpha+(1+T)^{-1}\right)^{1/(2K-2)}
\]
over Fisher-preserving Gram perturbations of norm at most $\alpha$, for sufficiently small $\alpha$ and independent uniform starts at any target. Constants depend only on $K,\Delta$.

For sufficiently small fixed steps, time lies on the update grid. Vector failure at fixed angular tolerance has an extra factor $n$, capped at one.

A coupled cycle with degenerating interior drift has limiting mean squared angular error $4\pi^2/27$ even at vanishing distortion (Theorem~\ref{thm:coupledphases}). At fixed dimension and a fixed successful positive definite reference, success persists in probability as distortion vanishes (Proposition~\ref{prop:fixedreference}).

Table~\ref{tab:laws} collects the core laws.

\paragraph{Information at the accuracy needed for recovery.} Theorem~\ref{thm:mainjet} identifies the Gram from exact derivative information. How accurately must that field be measured? Let $\zeta$ be the maximum discrepancy in the identifying directional energy over unit $x,v$ between $G$ and identity. Theorem~\ref{thm:terminalconditioning} gives a worst-case inverse bound $\|G-I\|_{\rm op}\le C_dn^{d-1}\zeta$, with a sharp power of $n$. For fixed positive semidefinite Grams and independent uniform targets and starts, Theorem~\ref{thm:terminaldeadline} gives the worst-case deadline failure order
\[
 \min\left\{1,\left(n^{p/2}\zeta+\frac{1}{1+T/n^{p/2}}\right)^{1/p}\right\},\quad p=d-2.
\]
The sharpness constructions have different information constraints. The reconstruction obstruction persists under exact agreement of all lower-order fields. The recovery lower bound permits changes to the Fisher field and leaves the sharp tolerance within the exactly matched subclass open. With sufficiently long training, the relevant accuracy for a fixed small failure tolerance is of order $n^{-p/2}$, whereas operator-norm reconstruction can require $n^{-(d-1)}$. For quartics, the two scales are $n^{-1}$ and $n^{-3}$, respectively. The ratio of these accuracy scales grows as $n^{d/2}$. An experiment can therefore be specified accurately enough to certify gradient recovery while its lifted Gram remains poorly determined. These are field-error scales, not sample counts.

\pdfbookmark[0]{Discussion}{outline-main-8}
\section{Discussion}
A guarantee based only on Fisher information and precision must allow the competing-basin failure probability of Theorem~\ref{thm:designshort}, even for the identity design that recovers almost surely.

\paragraph{Consequences for design.} For near-identity Grams, maximizing correlation restores the dimension-uniform stability law even when measured feature norms vary. Its matching lower bound identifies the remaining obstruction: a competing basin that exists even at constant measured norm. Eliminating that basin requires a different experiment or learning rule.

In the exact basin example, natural gradient merely rescales flow. Normalization changes the objective itself.

In paired quartic trials with randomized structured Grams, at $n=64$ and $T/n=4$, least squares met the overlap threshold $0.9$ in $1353$ of $2048$ cases and normalized correlation in $1741$. At $n=16$ the counts were $1810$ and $1784$. Appendix~\ref{app:population} reports both number-operator families and all deadlines.

The accuracy law suggests calibrating information to the recovery task, rather than to every lifted coefficient.

Sharp restricted-isometry bounds exclude spurious minima in rank-one matrix factorization \citep{zhang2019sharp}; in higher even degrees, arbitrarily small perturbations can create a competing basin while preserving the entire Fisher field. The information exponent governs the initial search in online stochastic learning \citep{online2021}. Here the observations are fixed: the growth of the reference drift, initialization mass near its degenerate region, and freedom in global distances jointly govern deterministic recovery time.

\paragraph{Limitations.} We consider fixed degree and bandwidth, specified target and initialization distributions, and general polynomial measurement sketches. The tensor deadline and normalization theorems concern noiseless flow and the stated fixed normalized steps. The periodic noise theorem uses one Gaussian draw held fixed throughout training. Mini-batch noise, deep architectures, arbitrary graph coupling and sharper results under restricted sensor families require separate analysis. Full lifted operator-norm control is stronger than restricted conditioning on the model. The negative examples concern particular algorithms and do not establish computational hardness.

Distances between measured predictions and the growth of weak alignment govern recovery reliability. A useful information guarantee therefore specifies the experiment, the initialization law, the optimizer, the required recovery accuracy and the training deadline.

\label{main-end}
\clearpage
\pdfbookmark[0]{Impact Statement}{outline-main-9}
\section*{Impact Statement}
The results concern experiment design for inverse problems and the interpretation of local sensitivity measures in learning. The quantitative guarantees apply to the stated Gaussian measurement models and training rules. No human data or device measurements were used.
\pdfbookmark[0]{AI Disclosure Statement}{outline-main-10}
\section*{AI Disclosure Statement}
Generic large language models helped with theorem formulations, proof exploration, coding, adversarial audits, and drafting of the manuscript. Mathematical
arguments were additionally checked against the analytical derivations, with exact algebraic checks and synthetic numerical regression tests for selected proof ingredients. The supplementary code contains these tests and the scripts that
produce the numerical illustrations. No generative AI is part
of the measurement or recovery algorithms studied here.
\bibliographystyle{icml2027}
\bibliography{references}

\begin{thebibliography}{34}
\providecommand{\natexlab}[1]{#1}
\providecommand{\url}[1]{\texttt{#1}}
\expandafter\ifx\csname urlstyle\endcsname\relax
  \providecommand{\doi}[1]{doi: #1}\else
  \providecommand{\doi}{doi: \begingroup \urlstyle{rm}\Url}\fi

\bibitem[Abdesselam \& Chipalkatti(2006)Abdesselam and Chipalkatti]{ac2006}
Abdesselam, A. and Chipalkatti, J.
\newblock The bipartite {Brill--Gordan} locus and angular momentum.
\newblock \emph{Transformation Groups}, 11\penalty0 (3):\penalty0 341--370,
  2006.
\newblock \doi{10.1007/s00031-005-1111-8}.

\bibitem[Abdesselam \& Chipalkatti(2007)Abdesselam and Chipalkatti]{ac2007}
Abdesselam, A. and Chipalkatti, J.
\newblock {Brill--Gordan} loci, transvectants and an analogue of the {Foulkes}
  conjecture.
\newblock \emph{Advances in Mathematics}, 208\penalty0 (2):\penalty0 491--520,
  2007.
\newblock \doi{10.1016/j.aim.2006.03.003}.

\bibitem[Absil et~al.(2008)Absil, Mahony, and Sepulchre]{absil2008}
Absil, P.-A., Mahony, R., and Sepulchre, R.
\newblock \emph{Optimization Algorithms on Matrix Manifolds}.
\newblock Princeton University Press, 2008.
\newblock ISBN 9780691132983.

\bibitem[Alon et~al.(2004)Alon, Beigel, Kasif, Rudich, and
  Sudakov]{alon2004hidden}
Alon, N., Beigel, R., Kasif, S., Rudich, S., and Sudakov, B.
\newblock Learning a hidden matching.
\newblock \emph{SIAM Journal on Computing}, 33\penalty0 (2):\penalty0 487--501,
  2004.
\newblock \doi{10.1137/S0097539702420139}.

\bibitem[Amari(1998)]{amari1998}
Amari, S.-i.
\newblock Natural gradient works efficiently in learning.
\newblock \emph{Neural Computation}, 10\penalty0 (2):\penalty0 251--276, 1998.
\newblock \doi{10.1162/089976698300017746}.

\bibitem[Balan et~al.(2006)Balan, Casazza, and Edidin]{balan2006}
Balan, R., Casazza, P., and Edidin, D.
\newblock On signal reconstruction without phase.
\newblock \emph{Applied and Computational Harmonic Analysis}, 20\penalty0
  (3):\penalty0 345--356, 2006.
\newblock \doi{10.1016/j.acha.2005.07.001}.

\bibitem[Basu \& Bresler(2000)Basu and Bresler]{basubresler2000periodic}
Basu, S. and Bresler, Y.
\newblock A global lower bound on parameter estimation error with periodic
  distortion functions.
\newblock \emph{IEEE Transactions on Information Theory}, 46\penalty0
  (3):\penalty0 1145--1150, 2000.
\newblock \doi{10.1109/18.841198}.

\bibitem[Bates \& Watts(1980)Bates and Watts]{bateswatts1980}
Bates, D.~M. and Watts, D.~G.
\newblock Relative curvature measures of nonlinearity.
\newblock \emph{Journal of the Royal Statistical Society: Series B
  (Methodological)}, 42\penalty0 (1):\penalty0 1--16, 1980.
\newblock \doi{10.1111/j.2517-6161.1980.tb01094.x}.

\bibitem[Ben~Arous et~al.(2020)Ben~Arous, Gheissari, and
  Jagannath]{benarous2018tensor}
Ben~Arous, G., Gheissari, R., and Jagannath, A.
\newblock Algorithmic thresholds for tensor {PCA}.
\newblock \emph{The Annals of Probability}, 48\penalty0 (4):\penalty0
  2052--2087, 2020.
\newblock \doi{10.1214/19-AOP1415}.

\bibitem[Ben~Arous et~al.(2021)Ben~Arous, Gheissari, and Jagannath]{online2021}
Ben~Arous, G., Gheissari, R., and Jagannath, A.
\newblock Online stochastic gradient descent on non-convex losses from
  high-dimensional inference.
\newblock \emph{Journal of Machine Learning Research}, 22\penalty0
  (106):\penalty0 1--51, 2021.
\newblock URL \url{https://jmlr.org/papers/v22/20-1288.html}.

\bibitem[Berglund \& Gentz(2002)Berglund and Gentz]{berglundgentz2002pitchfork}
Berglund, N. and Gentz, B.
\newblock Pathwise description of dynamic pitchfork bifurcations with additive
  noise.
\newblock \emph{Probability Theory and Related Fields}, 122\penalty0
  (3):\penalty0 341--388, 2002.
\newblock \doi{10.1007/s004400100174}.

\bibitem[Bernardi et~al.(2007)Bernardi, Catalisano, Gimigliano, and
  Id{\`a}]{bernardi2007}
Bernardi, A., Catalisano, M.~V., Gimigliano, A., and Id{\`a}, M.
\newblock Osculating varieties of {Veronese} varieties and their higher secant
  varieties.
\newblock \emph{Canadian Journal of Mathematics}, 59\penalty0 (3):\penalty0
  488--502, 2007.
\newblock \doi{10.4153/CJM-2007-021-6}.

\bibitem[Breiding et~al.(2023)Breiding, Gesmundo, Micha{\l}ek, and
  Vannieuwenhoven]{breiding2023}
Breiding, P., Gesmundo, F., Micha{\l}ek, M., and Vannieuwenhoven, N.
\newblock Algebraic compressed sensing.
\newblock \emph{Applied and Computational Harmonic Analysis}, 65:\penalty0
  374--406, 2023.
\newblock \doi{10.1016/j.acha.2023.03.006}.

\bibitem[Cui et~al.(2024)Cui, Jiang, and Sontag]{cui2024iss}
Cui, L., Jiang, Z.-P., and Sontag, E.~D.
\newblock Small-disturbance input-to-state stability of perturbed gradient
  flows: Applications to lqr problem.
\newblock \emph{Systems \& Control Letters}, 188:\penalty0 105804, 2024.
\newblock \doi{10.1016/j.sysconle.2024.105804}.

\bibitem[Ding et~al.(2025)Ding, Gu, Liu, and Fang]{ding2025nsga}
Ding, S., Gu, Y., Liu, Y., and Fang, C.
\newblock Near-optimal tensor {PCA} via normalized stochastic gradient ascent
  with overparameterization.
\newblock \emph{arXiv preprint arXiv:2510.14329}, 2025.
\newblock URL \url{https://arxiv.org/abs/2510.14329}.

\bibitem[Friedland \& Lim(2018)Friedland and Lim]{friedland2018nuclear}
Friedland, S. and Lim, L.-H.
\newblock Nuclear norm of higher-order tensors.
\newblock \emph{Mathematics of Computation}, 87:\penalty0 1255--1281, 2018.
\newblock \doi{10.1090/mcom/3239}.

\bibitem[Gauchman \& Toth(1996)Gauchman and Toth]{gauchman1996}
Gauchman, H. and Toth, G.
\newblock Normed bilinear pairings for semi-euclidean spaces near the
  hurwitz--radon range.
\newblock \emph{Results in Mathematics}, 30:\penalty0 276--301, 1996.
\newblock \doi{10.1007/BF03322196}.

\bibitem[Golub \& Pereyra(1973)Golub and Pereyra]{golub1973variable}
Golub, G.~H. and Pereyra, V.
\newblock The differentiation of pseudo-inverses and nonlinear least squares
  problems whose variables separate.
\newblock \emph{SIAM Journal on Numerical Analysis}, 10\penalty0 (2):\penalty0
  413--432, 1973.
\newblock \doi{10.1137/0710036}.

\bibitem[Han et~al.(2018)Han, Jiao, and Weissman]{han2018moment}
Han, Y., Jiao, J., and Weissman, T.
\newblock Local moment matching: A unified methodology for symmetric functional
  estimation and distribution estimation under {Wasserstein} distance.
\newblock In \emph{Proceedings of the 31st Conference on Learning Theory},
  volume~75 of \emph{Proceedings of Machine Learning Research}, pp.\
  3189--3221. PMLR, 2018.
\newblock URL \url{https://proceedings.mlr.press/v75/han18b.html}.

\bibitem[Hedayat et~al.(1999)Hedayat, Sloane, and
  Stufken]{hedayat1999orthogonal}
Hedayat, A.~S., Sloane, N. J.~A., and Stufken, J.
\newblock \emph{Orthogonal Arrays: Theory and Applications}.
\newblock Springer, New York, 1999.
\newblock \doi{10.1007/978-1-4612-1478-6}.

\bibitem[Heimendahl et~al.(2026)Heimendahl, L{\"u}cke, Vallentin, and
  Zimmermann]{heimendahl2026torus}
Heimendahl, A., L{\"u}cke, M., Vallentin, F., and Zimmermann, M.~C.
\newblock A semidefinite program for least distortion embeddings of flat tori
  into hilbert spaces.
\newblock \emph{Mathematical Programming}, 218:\penalty0 477--504, 2026.
\newblock \doi{10.1007/s10107-026-02369-7}.

\bibitem[Kozhasov \& Tonelli-Cueto(2024)Kozhasov and
  Tonelli-Cueto]{kozhasov2024rankone}
Kozhasov, K. and Tonelli-Cueto, J.
\newblock Probabilistic bounds on best rank-1 approximation ratio.
\newblock \emph{Linear and Multilinear Algebra}, 72\penalty0 (17):\penalty0
  3000--3028, 2024.
\newblock \doi{10.1080/03081087.2024.2304146}.

\bibitem[Kuehn(2009)]{kuehn2009scaling}
Kuehn, C.
\newblock Scaling of saddle-node bifurcations: Degeneracies and rapid
  quantitative changes.
\newblock \emph{Journal of Physics A: Mathematical and Theoretical},
  42\penalty0 (4):\penalty0 045101, 2009.
\newblock \doi{10.1088/1751-8113/42/4/045101}.

\bibitem[Oeding \& Raicu(2014)Oeding and Raicu]{oedingraicu2014}
Oeding, L. and Raicu, C.
\newblock Tangential varieties of {Segre--Veronese} varieties.
\newblock \emph{Collectanea Mathematica}, 65\penalty0 (3):\penalty0 303--330,
  2014.
\newblock \doi{10.1007/s13348-014-0111-1}.

\bibitem[Plonka \& Tasche(2026)Plonka and Tasche]{plonka2026}
Plonka, G. and Tasche, M.
\newblock Fast computation of best approximation polynomials for the reciprocal
  function.
\newblock \emph{Numerical Algorithms}, 2026.
\newblock \doi{10.1007/s11075-026-02364-1}.
\newblock Published online 20 April 2026.

\bibitem[Quinn et~al.(2023)Quinn, Abbott, Transtrum, Machta, and
  Sethna]{transtrum2023}
Quinn, K.~N., Abbott, M.~C., Transtrum, M.~K., Machta, B.~B., and Sethna, J.~P.
\newblock Information geometry for multiparameter models: new perspectives on
  the origin of simplicity.
\newblock \emph{Reports on Progress in Physics}, 86\penalty0 (3):\penalty0
  035901, 2023.
\newblock \doi{10.1088/1361-6633/aca6f8}.

\bibitem[Sauer(2004)]{sauer2004grid}
Sauer, T.
\newblock Lagrange interpolation on subgrids of tensor product grids.
\newblock \emph{Mathematics of Computation}, 73\penalty0 (245):\penalty0
  181--190, 2004.
\newblock \doi{10.1090/S0025-5718-03-01557-6}.

\bibitem[Shapiro(2001)]{shapiro2001}
Shapiro, A.
\newblock On duality theory of conic linear problems.
\newblock In Goberna, M.~{\'A}. and L{\'o}pez, M.~A. (eds.),
  \emph{Semi-Infinite Programming}, volume~57 of \emph{Nonconvex Optimization
  and Its Applications}, pp.\  135--165. Springer, 2001.
\newblock \doi{10.1007/978-1-4757-3403-4_7}.

\bibitem[Sion(1958)]{sion1958}
Sion, M.
\newblock On general minimax theorems.
\newblock \emph{Pacific Journal of Mathematics}, 8\penalty0 (1):\penalty0
  171--176, 1958.
\newblock \doi{10.2140/pjm.1958.8.171}.

\bibitem[Transtrum et~al.(2011)Transtrum, Machta, and Sethna]{transtrum2011}
Transtrum, M.~K., Machta, B.~B., and Sethna, J.~P.
\newblock Geometry of nonlinear least squares with applications to sloppy
  models and optimization.
\newblock \emph{Physical Review E}, 83:\penalty0 036701, 2011.
\newblock \doi{10.1103/PhysRevE.83.036701}.

\bibitem[Tropp(2012)]{tropp2012user}
Tropp, J.~A.
\newblock User-friendly tail bounds for sums of random matrices.
\newblock \emph{Foundations of Computational Mathematics}, 12\penalty0
  (4):\penalty0 389--434, 2012.
\newblock \doi{10.1007/s10208-011-9099-z}.

\bibitem[Wei et~al.(2017)Wei, Qi, Xu, and Xu]{weiqi2017}
Wei, L., Qi, W., Xu, Y., and Xu, B.
\newblock Closed-form, robust and accurate multi-frequency phase unwrapping:
  Frequency design and algorithm.
\newblock \emph{Signal Processing}, 138:\penalty0 159--166, 2017.
\newblock \doi{10.1016/j.sigpro.2017.03.018}.

\bibitem[Zhang et~al.(2019)Zhang, Sojoudi, and Lavaei]{zhang2019sharp}
Zhang, R.~Y., Sojoudi, S., and Lavaei, J.
\newblock Sharp restricted isometry bounds for the inexistence of spurious
  local minima in nonconvex matrix recovery.
\newblock \emph{Journal of Machine Learning Research}, 20\penalty0
  (114):\penalty0 1--34, 2019.
\newblock URL \url{https://jmlr.org/papers/v20/19-020.html}.

\bibitem[Ziv \& Zakai(1969)Ziv and Zakai]{zivzakai1969}
Ziv, J. and Zakai, M.
\newblock Some lower bounds on signal parameter estimation.
\newblock \emph{IEEE Transactions on Information Theory}, 15\penalty0
  (3):\penalty0 386--391, 1969.
\newblock \doi{10.1109/TIT.1969.1054301}.

\end{thebibliography}
\clearpage
\appendix
\onecolumn
\pdfbookmark[0]{Guide to the proofs}{outline-main-11}
\section*{Guide to the proofs}
\textbf{Identification:} Appendix~\ref{app:jethierarchy} (p.~\pageref{app:jethierarchy}) proves the derivative threshold and chord identity. Appendices~\ref{app:directional} and~\ref{app:prescribed} (p.~\pageref{app:directional}) derive the information and recovery-margin intervals; Appendices~\ref{app:quad} and~\ref{app:polynomialdecoder} give the trace and polynomial inverse comparisons. \textbf{Dynamics:} Appendix~\ref{app:fixeddesignlandscape} constructs the basins, Appendix~\ref{app:flagupper} proves the uniform converse (including normalized steps), Appendix~\ref{app:tensortime} gives the sharp deadline, and Appendix~\ref{app:generalpassage} states the reusable comparison and its sharp scalar example. Appendix~\ref{app:commongeometry} treats reference dependence and radial mixtures, with the quadratic endpoint and joint law in Appendices~\ref{app:discreteendpoint} and~\ref{app:jointcrossover}. Appendix~\ref{app:linearreadings} gives the linear-reading construction, and Appendix~\ref{app:correlationflow} proves the order-optimal normalized-correlation law for flow and fixed steps. \textbf{Noise and coupling:} Appendices~\ref{app:periodic}, \ref{app:periodictime}, \ref{app:periodicnoise}, \ref{app:coupledphases} and~\ref{app:sparsefisher} contain the periodic, time, noise and graph laws. \textbf{Acquisition:} Appendix~\ref{app:terminalstability} proves sharp conditioning and recovery from approximate terminal polynomial information. Appendix~\ref{app:fourierhierarchy} (p.~\pageref{app:fourierhierarchy}) proves exact and stable derivative identification and the finite, randomized and adaptive Fisher acquisition results.
\begin{figure}[h]
\centering\includegraphics[width=.48\textwidth]{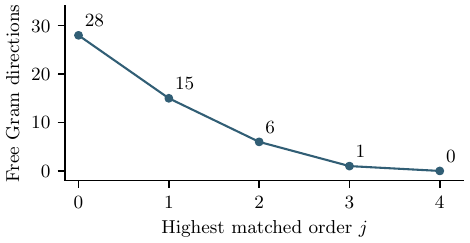}
\caption{The dimension of the undetermined Gram space for binary degree-eight forms, before imposing trace. Matching order $j$ leaves a symmetric biform of bidegree $6-2j$ after division by the diagonal determinant factor; there are $(m+1)(m+2)/2$ coefficients for nonnegative $m=6-2j$. Order four identifies all entries.}\label{fig:info}
\end{figure}
\pdfbookmark[0]{Appendix A. How much local information determines an experiment?}{outline-jet_hierarchy-1}
\section{How much local information determines an experiment?}\label{app:jethierarchy}
The Fisher field uses only first derivatives of the observation mean. We now determine how far one must go in derivative order to recover the measurement geometry of a polynomial model. For a polynomial feature map $\phi:\R^n\to\R^N$ and a Gram form $G=L^\top L$, define the directional derivative energy
\[
 E_{G,j}(x,v)=\left\langle D^j\phi(x)[v,\ldots,v],\,G D^j\phi(x)[v,\ldots,v]\right\rangle.
\]
The homogeneous criterion concerns the quadrics of a bipartite Brill--Gordan locus \citep{ac2006,ac2007}; its first-order case also follows from the tangential Veronese ideal \citep{oedingraicu2014}. Here $E_{G,0}(x,v)=\langle\phi(x),G\phi(x)\rangle$; $E_{G,1}(x,v)=v^\top I_G(x)v$ for unit Gaussian noise covariance. These energies use the given affine parameterization, including radial directions. They are not intrinsic curvature tensors of the Fisher metric.

\begin{theorem}[Sharp derivative order for experiment identification]\label{thm:jethierarchy}
\textnormal{(i)} For the homogeneous lift $T_x=\phi(x)=x^{\otimes d}$, take integers $d\ge1$, $n\ge2$ and $0\le r\le\lfloor d/2\rfloor$. Let $D=G_A-G_B$ and $P(x,y)=\langle x^{\otimes d},D y^{\otimes d}\rangle$. Equality of the single field $E_{G,r}$ for all $x,v$ is equivalent to
\begin{equation}\label{eq:jetvanish}
 P(x,x+h)=O(\|h\|^{2r+2})\qquad(h\to0,\ x\text{ fixed}).
\end{equation}
It implies equality of all lower-order energies. At $r=\lfloor d/2\rfloor$ it determines $G$ exactly. For $n\ge3$ and $r<\lfloor d/2\rfloor$, distinct positive definite Grams of equal trace can have equal $E_{G,r}$. Thus for $d\ge2$ and $n\ge3$ the order $\lfloor d/2\rfloor$ is sharp among the fields with orders at most $\lfloor d/2\rfloor$.

\textnormal{(ii)} Let $d=2r\ge2$ and suppose the homogeneous designs agree at order $r-1$. Write $\Delta E_r=E_{G_A,r}-E_{G_B,r}$. Then for every $x,y$,
\begin{equation}\label{eq:jetexact}
 \|L_A(T_x-T_y)\|^2-\|L_B(T_x-T_y)\|^2
 =\frac{2(-1)^{r+1}}{d!}\Delta E_r(x,y).
\end{equation}
In particular the largest absolute discrepancy of normalized squared secant gains on the unit model is exactly
\begin{equation}\label{eq:jetsharp}
 \sup_{T_x\ne T_y,\ \|x\|=\|y\|=1}
 \frac{|\|L_A(T_x-T_y)\|^2-\|L_B(T_x-T_y)\|^2|}{\|T_x-T_y\|_F^2}
 =\frac1{d!}\max_{\substack{\|u\|=\|v\|=1\\u\perp v}}|\Delta E_r(u,v)|.
\end{equation}
For quartics the missing field is the squared directional acceleration energy, with factor $1/24$ in~\eqref{eq:jetsharp}.

\textnormal{(iii)} For an arbitrary polynomial feature map of degree at most $d\ge1$, equality of the fields $E_{G,j}$ for $1\le j\le\lceil d/2\rceil$ determines $G$ restricted as a bilinear form to $\operatorname{span}\{\phi(x)-\phi(y):x,y\in\R^n\}$. It therefore determines the Gaussian experiment up to parameter-independent randomizations in both directions. The order $\lceil d/2\rceil$ is sharp uniformly over polynomial feature maps, even for globally identifying equal-trace positive definite designs on $\R^2$. For $d=1,2$ the smaller hierarchy is empty; for $d\ge3$ counterexamples exist with identical nonempty lower-order fields.
\end{theorem}

\begin{proof}
\textbf{Homogeneous lifts.} Restrict the biform $P$ to any two-dimensional linear plane, using binary coordinates $a,b\in\R^2$. Denote this restriction by $F(a,b)$. If nonzero, it factors as
\[
 F(a,b)=\det(a,b)^{2j} R(a,b),\qquad R(a,a)\not\equiv0,
\]
for some $0\le 2j\le d$, where $R$ is symmetric and homogeneous of degree $m=d-2j$ in each variable. To see this, work on the dense chart $a_1b_1\ne0$ and dehomogenize the first coordinates: $F(a,b)=(a_1b_1)^d f(a_2/a_1,b_2/b_1)$. Divide the symmetric polynomial $f$ by the highest power of the difference of its two arguments. The remaining polynomial has nonzero diagonal, and symmetry forces the power to be even. Division reduces the degree in each argument by exactly that power; rehomogenization gives the stated polynomial factorization, which holds on the entire plane by polynomial identity.

Assume that the order-$r$ energy difference vanishes and suppose $j\le r$. Choose $u$ with $R(u,u)\ne0$ and $w$ independent of $u$. Along the two formal variables $t,s$, substitute $a=u+t(u+\lambda w)$ and $b=u+s(u+\lambda w)$. The coefficient of $\lambda^{2j}t^rs^r$ in $F$ is
\[
 \det(u,w)^{2j}R(u,u)\,c_{d,r,j},\qquad
 c_{d,r,j}=[t^rs^r](s-t)^{2j}(1+t)^m(1+s)^m.
\]
It is nonzero. Indeed substitute $t=z e^{\mathrm i\theta}$, $s=z e^{-\mathrm i\theta}$ and average over $\theta\in[0,2\pi]$. The diagonal coefficient is $(-1)^j2^{2j}$ times the average of
\[
 \sin^{2j}\theta\,[z^{2(r-j)}](1+2z\cos\theta+z^2)^m.
\]
The coefficient inside the average is a sum of nonnegative terms: the power of $\cos\theta$ is even. It contains the strictly positive term $\binom{m}{r-j}$ because $r+j\le2r\le d$. Hence $(-1)^j c_{d,r,j}>0$. Multiplication by $(r!)^2$ gives the coefficient of $\lambda^{2j}$ in the order-$r$ energy difference at $(u,u+\lambda w)$, contradicting its vanishing. Thus every nonzero binary restriction contains the factor $\det(a,b)^{2r+2}$.

In particular for every $x,h$ the polynomial in $\tau$, $P(x,x+\tau h)$, has zero coefficients through degree $2r+1$. This is equivalent to~\eqref{eq:jetvanish} by homogeneity of the Taylor coefficients in $h$. Conversely,~\eqref{eq:jetvanish} implies the same determinant divisibility on every binary restriction by the dehomogenization argument. Substituting $(x+tv,x+sv)$ then gives a factor $(s-t)^{2r+2}$; mixed derivatives of total order at most $2r$ vanish at zero. This proves equality of the order-$r$ and all lower fields. Collinear arguments follow by continuity. If $2r+2>d$, each binary restriction is zero, so $P=0$ and the span of pure powers gives $D=0$.

For sharpness choose the nonzero symmetric biform
\[
 \big[(x_1y_2-x_2y_1)^{2r+2}-(x_1y_3-x_3y_1)^{2r+2}\big](x^\top y)^{d-2r-2}.
\]
It defines a self-adjoint operator $D_0$ on the lift. Interchanging coordinates 2 and 3 negates it by an orthogonal conjugation, so $\tr D_0=0$. The Grams $I$ and $I+\alpha D_0$ are distinct positive definite and equal-trace for sufficiently small nonzero $\alpha$. They satisfy~\eqref{eq:jetvanish}. This construction uses arbitrary unit tensor sensors, realized by spectral decomposition, and does not assert sharpness for a restricted sensor family.

\textbf{Exact discrepancy at the terminal even order.} Under agreement at order $r-1$, the binary restriction has either zero value or the form $F(a,b)=c\det(a,b)^d$, with constant $c$. Thus for any independent $x,y$,
\[
 P(x+ty,x+sy)=(s-t)^dP(x,y),\qquad
 \Delta E_r(x,y)=(-1)^r d!P(x,y).
\]
Both identities extend to dependent arguments. Also $P(x,x)=0$. The squared secant difference is $-2P(x,y)$, giving~\eqref{eq:jetexact}. Write $x=u$, $y=\cos\theta\,u+\sin\theta\,v$ for unit vectors $u\perp v$ and $0<\theta<\pi$. The determinant factor gives $P(x,y)=\sin^d\theta P(u,v)$, whereas $\|T_x-T_y\|_F^2=2(1-\cos^d\theta)$. Since $(1-z)^r\le1-z^r$ for $0\le z\le1$, their ratio is at most its value for an orthogonal pair, where equality holds. Compactness of orthonormal frames gives the maximum in~\eqref{eq:jetsharp}.

\textbf{General polynomial maps.} For each affine line $x+tv$, put $p(t)=\phi(x+tv)$ and
\[
 Q(t,s)=\langle p'(t),D p'(s)\rangle.
\]
This symmetric polynomial has degree at most $d-1$ in each argument. Equality of fields through order $r$ says that $\partial_t^k\partial_s^k Q(t,s)|_{s=t}=0$ for $0\le k<r$. In coordinates $z=(t+s)/2$, $w=(t-s)/2$, symmetry makes $Q$ even in $w$. If its terms through order $2k-2$ in $w$ vanish, the mixed derivative of order $(k,k)$ at $w=0$ equals $(-1)^k2^{-2k}\partial_w^{2k}Q|_{w=0}$: every other term has fewer than $2k$ derivatives in $w$ and hence vanishes. Induction from $Q(t,t)=0$ gives divisibility by $(t-s)^{2r}$. For $2r>d-1$ the degree bound forces $Q=0$. Integrating $Q$ over $[0,1]^2$ then proves equality of squared chord lengths on every line. With a fixed base point $x_0$, polarization recovers the inner products of all $\phi(x)-\phi(x_0)$ and hence the restricted Gram. Subtract the corresponding known mean at $x_0$ in each experiment. Equality of Grams defines a linear isometry between the spans of these centered means in their respective observation spaces. Orthogonal projection onto the mean span discards independent standard Gaussian noise; applying the isometry and adding independent Gaussian noise on the orthogonal complement simulates either centered experiment from the other. Restoring the offsets finishes the equivalence argument.

For sharpness let $r<\lceil d/2\rceil$, $r\ge0$, and $p(t)=(t,t^2/2,\ldots,t^{2r+1}/(2r+1))$. Then $p'(t)=(1,t,\ldots,t^{2r})$. Let $D_0$ be the symmetric matrix whose biform on these derivatives is $(t-s)^{2r}$. Use $\phi(x_1,x_2)=(p(x_1),p(x_2))$, and Grams $G_A=I+\alpha\operatorname{diag}(D_0,-D_0)$ and $G_B=I$ for small positive $\alpha$. They are positive definite, have equal trace, and identify $x$ because the feature map contains both coordinates. For a line with direction $v$, the derivative biform difference is, up to the factor $\alpha$,
\[
 Q(t,s)=(v_1^{2r+2}-v_2^{2r+2})(t-s)^{2r}.
\]
All mixed derivatives of orders $(k,k)$ with $k<r$ vanish on the diagonal, but the squared chord difference between $(0,0)$ and $(1,0)$ has absolute value $2\alpha/((2r+1)(2r+2))>0$. The feature degree is $2r+1\le d$. This includes $r=0$, for which there are no prescribed derivative fields. The experiments cannot be statistically equivalent because their optimal equal-prior binary Gaussian errors at this pair differ. This proves the stated sharpness.
\end{proof}

\pdfbookmark[0]{Appendix B. Fixed designs and their basins}{outline-fixed_design_landscape-1}
\section{Fixed designs and their basins}\label{app:fixeddesignlandscape}
\begin{theorem}[Fixed-design separations]\label{thm:fixeddesignlandscape}
Let $d=2r$, $r\ge2$, $0<\alpha<1$, and $N=\binom{n+d-1}{d}$. There exist finite unit-tensor designs chosen before the target, with $G_A=I$, $(1-\alpha)I\preceq G_B\preceq(1+\alpha)I$ and $\tr G_B=N$. Their entire ambient directional derivative energies agree at all orders $0\le j<r$. Both identify every lifted tensor. For noiseless least-squares loss on the unit sphere, consider Riemannian gradient flow and the normalized gradient step in~\eqref{eq:step} with step size $1/(8r)$. A converges to the target tensor almost surely under uniform initialization. The following are two choices of B.
\begin{enumerate}
\item If $4$ divides $n$, one fixed design works for every unit target $e$. Its probability of converging to a tensor orthogonal to $T_e$ is exactly
\[
 p_{\rm fail}=\frac{2}{\pi}\arctan\left[(\alpha/2)^{1/(2r-2)}\right].
\]
Outside this basin and a null set, the iteration recovers $T_e$. In particular the separation holds under any independent target distribution, including uniform targets on the full sphere.
\item Suppose $\R^n=U\oplus V\oplus W$, with $\dim U=p\ge1$, $\dim V=\dim W=m\ge1$. Put
\[
 c_l=\frac{(2r-1)!!}{l(l+2)\cdots(l+2r-2)},\qquad \gamma=\frac{\alpha\sqrt{c_p c_m}}2.
\]
One fixed design works for every unit target $e\in U$. Its failure probability is
\[
 \Pr\{X<\gamma^{1/(r-1)}Y\},\qquad X\sim\chi^2_1,\quad Y\sim\chi^2_m,
\]
with $X,Y$ independent. Failure means convergence to a unit vector in $V$, hence squared tensor error $2$. Outside the failure basin and a null set, recovery succeeds. For fixed $r\ge3$, $m\asymp n$, $p\asymp n^a$ and $\alpha=n^{-b}$ with
\[
 a>0,\quad b>0,\quad ar+2b<r-2,
\]
B's failure probability tends to one while $\|G_B-I\|_{\rm op}\to0$. The target can be drawn independently and uniformly on the growing subspace $U$; the design knows $U$, not the selected $e$.
\end{enumerate}
Both statements concern the specified algorithms, not arbitrary inversion. The vanishing-distortion conclusion in part 2 is not a full-sphere target guarantee.
\end{theorem}

\begin{proof}
For a skew-symmetric map $J$, denote its symmetric $d$th power by $S(J)$. Its biform is $(x^\top Jy)^d$; it is self-adjoint since $d$ is even. Its diagonal and its mixed derivatives of equal order $j<r$ vanish on the diagonal: for a common direction $v$, $(x+tv)^\top J(x+sv)=(s-t)x^\top Jv$. These identities persist under linear combinations and averages. Thus for any such combination $D$ with trace zero and norm at most one, $I+\alpha D$ has the required Gram and energy properties. Its spectral decomposition realizes the claimed finite measurements and total precision.

For part 1, choose two orthogonal skew maps $J,K$ with $J^2=K^2=-I$ and $JK=-KJ$. They exist on each four-dimensional block by left multiplication by the quaternion units $i,j$. They are orthogonally conjugate (both consist of planar quarter-turns), so $S(J)$ and $S(K)$ have the same trace. Set $D=(S(J)-S(K))/2$. The triangle inequality gives $\|D\|_{\rm op}\le1$. For every unit $e$, the three vectors $e,Je,Ke$ are orthonormal: the last inner product vanishes because $JK$ is skew. Define $q=|e^\top x|^2$, $v=|(Je)^\top x|^2$, and $w=|(Ke)^\top x|^2$. The B loss is exactly $1-H$, where
\[
 H=q^r+\beta v^r-\beta w^r,\qquad \beta=\alpha/2.
\]

For part 2, let $A_{UV}=\mathbb E_{u,v} S(uv^\top-vu^\top)$ for independent uniform unit $u\in U,v\in V$. Define $A_{UW}$ analogously. Each rank-two skew power has trace $(-1)^r$, because the action on the orthonormal binary monomials reverses their order with signs, and only the middle monomial contributes to the trace. To bound its average, decompose the lift into mutually orthogonal blocks indexed by the numbers of factors from $U,V,W$. Blocks with a $W$ factor are killed by $A_{UV}$. The block with $k$ factors from $U$ and $d-k$ from $V$ is mapped to the reversed block. In the isometric symmetric-power coordinates the map for fixed $u,v$ is the signed outer product of $u^{\otimes(d-k)}\otimes v^{\otimes k}$ and $u^{\otimes k}\otimes v^{\otimes(d-k)}$. The signs are fixed within the block and the vectors are unit. The squared Hilbert--Schmidt norm of the averaged block is therefore
\[
 \mathbb E_{u,u',v,v'}(u^\top u')^d(v^\top v')^d=c_pc_m.
\]
Distinct input blocks have distinct orthogonal output blocks. It follows that $\|A_{UV}\|_{\rm op}\le\sqrt{c_pc_m}$, and the same holds for $A_{UW}$. Set $D=(A_{UV}-A_{UW})/(2\sqrt{c_pc_m})$. This has trace zero and norm at most one. For $e\in U$ the biform of $A_{UV}$ at $(e,x)$ is $c_pc_m\|P_Vx\|^{2r}$, by independence and the spherical moment formula (also valid at dimension one). The $UW$ term is analogous. Thus the loss is again $1-H$ with $\beta=\gamma$, now $q=|e^\top x|^2$, $v=\|P_Vx\|^2$, $w=\|P_Wx\|^2$.

It remains to analyze the common dynamics. Let $z=1-q-v-w$ denote squared norm in the remaining orthogonal subspace (possibly zero). Write $a_q=rq^{r-1}$, $a_v=r\beta v^{r-1}$, $a_w=-r\beta w^{r-1}$, $a_z=0$, and $\bar a=qa_q+va_v+wa_w+za_z$. Under gradient flow each group mass $s_i\in\{q,v,w,z\}$ satisfies $\dot s_i=4s_i(a_i-\bar a)$. Under the discrete normalized step each mass is multiplied by $[1+2\eta(a_i-\bar a)]^2$ and divided by the common sum. All factors before squaring are in $[1/2,3/2]$ because $|a_i|,|\bar a|\le r$ and $\eta=1/(8r)$. The ordering of multipliers agrees with that of the scores $a_i$.

If $q,v>0$ and $q^{r-1}<\beta v^{r-1}$, then $a_v$ strictly dominates all other scores. The ratio $q/v$ decreases, preserving the strict inequality, and $v$ is nondecreasing because it is the mass with greatest multiplier (or greatest score in flow). The score gap $a_v-a_q$ is at least $r v(0)^{r-1}[\beta-(q(0)/v(0))^{r-1}]>0$. The gaps to $w,z$ are at least $r\beta v(0)^{r-1}>0$. In flow the logarithms of all nonzero competing ratios to $v$ decrease at a rate bounded away from zero. In the discrete case their multiplier ratios are uniformly less than one, since the unsquared factors have difference $2\eta$ times the score gap and are at most $3/2$. Hence $v\to1$. The same argument with $q,v$ exchanged proves $q\to1$ when $q^{r-1}>\beta v^{r-1}$. In both cases each group vector stays on its initial ray, so the limiting vector exists. Under A the target group strictly dominates whenever $q>0$, and the same argument yields convergence. Uniform initialization has $q,v>0$ almost surely; equality of the two positive scores has probability zero by the continuous Gaussian representation of uniform sphere points. Zero-dimensional remainder groups require no ratio.

The normalized Gaussian representation gives $q/v=X/Y$ with independent chi-square variables of dimensions one and $\dim V$ (one in part 1). In part 1 the square-root ratio is the absolute value of a standard Cauchy variable, which gives the stated arctangent. In part 2, $Y/m\to1$ in probability. At fixed $r$, $c_l\asymp_r l^{-r}$ as $l\to\infty$, so
\[
 (m\gamma^{1/(r-1)})^{r-1}=m^{r-1}\gamma
 \asymp_r n^{(r-2-ar-2b)/2}\longrightarrow\infty.
\]
It follows that $\Pr(X<\gamma^{1/(r-1)}Y)\to1$. The bounds on $D$ imply the asserted vanishing distortion. Both Grams are positive definite, so the competing basins cannot be attributed to nonidentification; $\langle T_x,T_e\rangle=(x^\top e)^d$ gives squared Frobenius error $2$ on every failure limit.
\end{proof}

\begin{corollary}[Support size at fixed distortion and precision]\label{cor:quatsupport}
For $4\le k\le n$ with $4\mid k$, fix a $k$-dimensional subspace $U\subseteq\mathbb R^n$. There is a Gram $G_B$ satisfying all matching and precision conditions of Theorem~\ref{thm:fixeddesignlandscape}, with $\|G_B-I\|_{\rm op}=\alpha$. Conditional on each unit target $e$, the probability of convergence to an orthogonal tensor under either update is
\begin{equation}\label{eq:quatsupport}
 \frac{2}{\pi}\arctan\!\left[(\alpha/2)^{1/(d-2)}
      \|P_Ue\|^{d/(d-2)}\right].
\end{equation}
For a uniform target, choosing $k=4\lfloor n/4\rfloor$ gives failure probability at least $c_d\alpha^{1/(d-2)}$ for all $n\ge4$. Choosing $k=4$ gives probability at most
$(2/\pi)(\alpha/2)^{1/(d-2)}(4/n)^{d/(2(d-2))}$.
\end{corollary}
\begin{proof}
Extend the quaternion generators $J,K$ on $U$ by zero on $U^\perp$. Use $G_B=I+\alpha(S(J)-S(K))/2$. The extended maps remain orthogonally conjugate, and the diagonal derivative identities in Theorem~\ref{thm:fixeddesignlandscape} apply. On $\operatorname{Sym}^d U$, $S(J)$ and $S(K)$ are commuting self-adjoint involutions because $d$ is even. Their product $S(JK)$ sends $u^{\otimes d}$ to an orthogonal tensor for any unit $u\in U$, since $JK$ is skew on $U$. Thus the product has a $-1$ eigenspace. There $S(J)-S(K)=2S(J)$, giving the claimed norm by the triangle inequality in the opposite direction.

Write $h=\|P_Ue\|$. When $h>0$, the three vectors $e,Je/h,Ke/h$ are orthonormal. The loss in their squared coordinates again has the form $1-q^r-\beta v^r+\beta w^r$, now with $\beta=(\alpha/2)h^d$. The preceding ratio calculation for both algorithms gives~\eqref{eq:quatsupport} and recovery off the failing basin up to a null set. When $h=0$ both skew terms vanish for this target, and the identity objective recovers almost surely.

For uniform $e$, $\mathbb E h^2=k/n$. With $k=4\lfloor n/4\rfloor$, this expectation is at least $4/7$. Since $0\le h^2\le1$, it follows that $\Pr(h^2\ge1/7)\ge1/2$. On this event use $\arctan z\ge z/2$ for $0\le z\le1$ in~\eqref{eq:quatsupport} to obtain the uniform lower bound. With $k=4$, use $\arctan z\le z$ and concavity of $y\mapsto y^{d/(2(d-2))}$ on $[0,1]$ to obtain the upper bound.
\end{proof}

The basin calculation concerns a deterministic sphere-constrained rule. The spiked-tensor analysis of \citet{benarous2018tensor} instead treats a planted signal in a random Gaussian landscape and studies recovery times. In that setting, overparameterized stochastic gradient ascent can improve recovery thresholds \citep{ding2025nsga}. Neither setting matches two complete derivative fields, and the present result does not extend to those algorithms.

\pdfbookmark[1]{When the target lies in a known subspace}{suboutline-subspace_exposition-1}
\subsection{When the target lies in a known subspace}
\begin{figure}[!ht]
\centering\includegraphics[width=.48\textwidth]{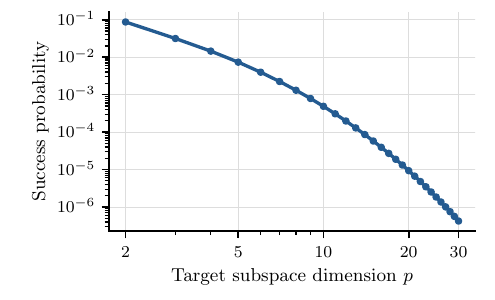}
\caption{Success becomes rare for every target in the prescribed $p$-dimensional subspace at $d=8$, $m=p^5$ and $\alpha=m^{-1/4}$, for integers $p=2,\ldots,30$. Each point evaluates the complementary chi-square probability in the text, on logarithmic axes. This is a subspace-target result; uniform full-sphere targets obey Theorem~\ref{thm:sharp}.}\label{fig:subspace}
\end{figure}

One can increase the dimension of the competing subspace while keeping the target unknown. Fix $\R^n=U\oplus V\oplus W$ before choosing $e$, where $\dim U=p$ and $\dim V=\dim W=m$. The construction averages symmetric powers of a skew map from pairs of directions in $U,V$ and subtracts the corresponding average for $U,W$. For any unit target $e\in U$, the same score comparison applies with $v=\|P_Vx\|^2$, $w=\|P_Wx\|^2$ and
\[
 \beta=\alpha\sqrt{c_p c_m}/2,\qquad
 c_l=\frac{(2r-1)!!}{l(l+2)\cdots(l+2r-2)}.
\]
The failure probability is $\Pr\{X<\beta^{1/(r-1)}Y\}$ for independent $X\sim\chi^2_1$, $Y\sim\chi^2_m$. Since $Y/m\to1$ and $c_l\asymp_r l^{-r}$, this probability tends to one if $p\asymp n^a$, $m\asymp n$, $\alpha=n^{-b}$ and $ar+2b<r-2$ with $a,b>0$. Degrees $d\ge6$ allow these choices. Figure~\ref{fig:subspace} evaluates the complementary success probability for one such sequence. The target may be drawn uniformly in $U$, or chosen arbitrarily there after the design is fixed. Nothing in this calculation assigns comparable failure probability to targets outside $U$.

\FloatBarrier

\pdfbookmark[0]{Appendix C. Proof of the uniform upper bound}{outline-proof_part-1}
\section{Proof of the uniform upper bound}\label{app:flagupper}

The relevant width is the diameter of a set of \emph{signed} initial overlaps. Its location can depend on the target and on the perpendicular initialization. The following comparison establishes the width without identifying the center or assuming that the set is an interval.

\begin{lemma}[Two-trajectory comparison]\label{lem:flagcone}
Let $E$ be a finite-dimensional Euclidean space and
$Q=[-1,1]\times\{w\in E:\|w\|\le1\}$. Consider a locally Lipschitz vector field on a neighborhood of $Q$,
\[
 s'=f(s)+g(s,w),\qquad w'=k(s,w).
\]
Suppose that for $-1\le u<v\le1$,
\[
 f(v)-f(u)\ge a(v-u)^{p+1},\qquad a,p>0.
\]
On $Q$ suppose $\|k\|\le b$ and both $g$ and $k$ have Lipschitz constant at most $b$ for the distance $|s-\tilde s|+\|w-\tilde w\|$.
Consider trajectories from $(s_1,0),(s_2,0)$, where $-1<s_1<s_2<1$ and $\delta=s_2-s_1$. If $\delta>0$ and
\[
 a\delta^p\ge 8b,\qquad \frac{2b}{ap\delta^p}<\frac12,
\]
at least one trajectory reaches $|s|=1$ with $\|w\|<1/2$, by time $2/(ap\delta^p)$. In particular the set of $s$ whose trajectories do not reach such a face has diameter at most $(C_p b/a)^{1/p}$, with $C_p=8+8/p$.
\end{lemma}

\begin{proof}
Write $\Delta=s_2-s_1$ and $z=\|w_2-w_1\|$ along the two trajectories. Until the first exit, whenever $z\le\Delta$ and $\Delta\ge\delta$,
\[
 \Delta'\ge a\Delta^{p+1}-2b\Delta\ge\tfrac12 a\Delta^{p+1},
 \qquad D^+z\le 2b\Delta .
\]
The upper right derivative $D^+$ handles coincident transverse coordinates. The first inequality is strict at $\Delta=\delta$ in the sense that $\Delta'>0$. At $z=\Delta>0$ one has $\Delta'>D^+z$, including $b=0$. These two inward inequalities preserve the cone and the separation by first exit. For as long as both trajectories remain in $Q$, integrating yields
\[
 \Delta(\tau)^{-p}\le\delta^{-p}-\tfrac12 ap\tau .
\]
Since $\Delta\le2$, one trajectory must reach the boundary before $2/(ap\delta^p)$. Each transverse displacement by then is at most $2b/(ap\delta^p)<1/2$. The diameter conclusion follows by applying the pairwise statement to any two points further apart than the claimed bound.
\end{proof}

\pdfbookmark[1]{Fisher matching and the directional coefficients}{suboutline-proof_part-1}
\subsection{Fisher matching and the directional coefficients}

Fix $n\ge2$, even $d\ge4$, and a self-adjoint perturbation $D$ on $\operatorname{Sym}^d(\mathbb R^n)$ with $\|D\|_{\rm op}\le\alpha<1$. Write $T_x=x^{\otimes d}$ and $P(x,y)=\langle T_x,DT_y\rangle$. Entire ambient Fisher matching means $\langle (\mathrm dT)_x u,D(\mathrm dT)_x u\rangle=0$ for every $x,u$. Taking $u=x$ gives $P(x,x)=0$. For any $e,v$, $R(s,u)=P(e+sv,e+uv)$ is symmetric and vanishes on $s=u$. In variables $s+u,s-u$ symmetry makes it even in $s-u$, so $R=(s-u)^2Q$ with $Q$ symmetric. Fisher matching gives $0=\partial_s\partial_uR(s,s)=-2Q(s,s)$, hence $(s-u)^4$ divides $R$. Reading its coefficients at $u=0$ gives
\[
 P(te+v,e)=\sum_{j=4}^d t^{d-j} h_j(v),\quad
 h_j(v)=\binom dj\langle\operatorname{sym}(e^{\otimes(d-j)}\otimes v^{\otimes j}),DT_e\rangle .
\]
Hereafter $e$ is unit, $v\in e^\perp$, and we suppress $e$ in $h_j$. Each $h_j$ is homogeneous of degree $j$ and satisfies $|h_j(v)|\le\binom dj\alpha$ for $\|v\|=1$ by orthogonal symmetrization. Since $P(x,x)=0$, the loss on the sphere is $1-H$, where
\begin{align}
 x&=t e+(1-t^2)^{1/2}v,\qquad \|v\|=1,\quad v\perp e,\nonumber\\
 H(t,v)&=t^d+\sum_{j=4}^d t^{d-j}(1-t^2)^{j/2}h_j(v).\label{eq:flagmeridian}
\end{align}
The sphere metric in these coordinates is $\mathrm dt^2/(1-t^2)+(1-t^2)\mathrm ds_v^2$. Thus its ascent flow satisfies, away from the poles,
\begin{equation}
 \dot t=(1-t^2)\partial_tH,\qquad
 \dot v=(1-t^2)^{-1}\nabla_{\mathbb S}H .
 \label{eq:flagcoordinates}
\end{equation}
When $n=2$ the perpendicular sphere has two points and its tangent gradient is zero. The smooth original sphere flow exists for all time. Both poles recover the same tensor.

\pdfbookmark[1]{A dimension-free bound on the local polynomial derivatives}{suboutline-proof_part-2}
\subsection{A dimension-free bound on the local polynomial derivatives}

Let $e,x$ be independent uniform unit vectors and $M=\mathbb E[T_xT_x^\top]$. In an orthonormal eigenbasis of $M$ with eigenvalues $\lambda_i$,
\begin{align*}
 \mathbb E P(x,e)^2
 &=\sum_{i,j}\lambda_i\lambda_jD_{ij}^2
 \le\sum_i\lambda_i^2\sum_jD_{ij}^2
 \le\alpha^2\operatorname{tr}(M^2).
\end{align*}
The middle step uses symmetry and $2\lambda_i\lambda_j\le\lambda_i^2+\lambda_j^2$. Let $X$ be a standard Gaussian independent of $e$. Independence of its radius and its direction, and $X^\top e\sim N(0,1)$, give
\[
 \mathbb E\|X\|^{2d}\operatorname{tr}(M^2)
 =\mathbb E\|X\|^{2d}\mathbb E(x^\top e)^{2d}
 =(2d-1)!! .
\]
Consequently $\mathbb E P(X,e)^2\le(2d-1)!!\alpha^2$. Conditional on $e$ write $X=Ze+g$, with independent standard Gaussians $Z$ on $\mathbb R$ and $g$ on $e^\perp$. The Gaussian moment matrix of the monomials $1,Z,\ldots,Z^d$ has a smallest eigenvalue $\mu_d>0$, since a nonzero polynomial has positive squared integral. Apply this to the coefficients of $P(Ze+g,e)$ conditional on $(e,g)$ to obtain
\[
 \sum_{j=4}^d\mathbb E h_j(g)^2\le \mu_d^{-1}(2d-1)!!\alpha^2 .
\]

For a polynomial $h$ of degree at most $j$ and a standard Gaussian $g$, the orthonormal Hermite expansion gives
$\mathbb E\|\nabla^l h(g)\|_F^2\le (j)_l\mathbb E h(g)^2$, where $(j)_l=j!/(j-l)!$.
Indeed, a normalized Hermite polynomial of multi-index $\nu$ differentiates in coordinate $i$ to $\sqrt{\nu_i}$ times the one of multi-index $\nu-e_i$. For each ordered sequence of $l$ derivatives the surviving basis elements remain orthogonal. Summing over these sequences multiplies each squared coefficient by $(|\nu|)_l$, interpreted as zero for $|\nu|<l$.
Write $g=Rv_0$ with independent radius and uniform perpendicular direction. Homogeneity and
$\mathbb E R^{2k}=\prod_{i=0}^{k-1}(n-1+2i)\ge (n/2)^k$ give, with constants $K_d$ depending only on $d$,
\begin{equation}
 B(v_0)=\max_{4\le j\le d,\ 0\le l\le j} n^{(j-l)/2}\|\nabla^l h_j(v_0)\|_F,
 \qquad \mathbb E_{e,v_0}B(v_0)^2\le K_d\alpha^2.
 \label{eq:flagjet}
\end{equation}
All derivatives here act in the Euclidean space $e^\perp$. For $\|v-v_0\|\le n^{-1/2}$, Taylor's finite formula for each derivative and $\sum_{m\ge0}1/m!<3$ imply
\begin{equation}
 \|\nabla^l h_j(v)\|_F\le 3B(v_0)n^{-(j-l)/2}.
 \label{eq:flagtaylor}
\end{equation}
In particular the same quantity $B$ at a unit restart direction in this ball is at most $3B(v_0)$.

\pdfbookmark[1]{Recovery upon leaving the central strip}{suboutline-proof_part-3}
\subsection{Recovery upon leaving the central strip}

Assume $\alpha\le 2^{-d-1}$. Larger $\alpha$ are covered by enlarging the final constant. For $1/\sqrt2\le t<1$, write $z=(1-t^2)/t^2\le1$. Differentiating \eqref{eq:flagmeridian} and using the global bounds on $h_j$ yields
\[
 \frac{|\partial_t(H-t^d)|}{t^{d-1}}
 \le \alpha\sum_{j=4}^d\binom dj\big[(d-j)z^{j/2}+jz^{j/2-1}\big]
 \le \alpha d2^d\le d/2 .
\]
Equation~\eqref{eq:flagcoordinates} then gives $t\uparrow1$ by scalar comparison. Antipodal symmetry $(t,v)\mapsto(-t,-v)$ gives convergence to the other pole for $t\le-1/\sqrt2$.

Suppose now $1\le s_0=\sqrt n\,t_0$, $t_0<1/\sqrt2$ and $B=B(v_0)\le c_d$, where $c_d=1/(100d^2)$. For $t_0\le t\le1/\sqrt2$ and $\|v-v_0\|\le n^{-1/2}$ set $s=\sqrt n\,t$. By \eqref{eq:flagtaylor},
\[
 \frac{|\partial_t(H-t^d)|}{t^{d-1}}
 \le 3B\sum_{j=4}^d[(d-j)s^{-j}+jt^2s^{-j}]\le 3d^2 B.
\]
The coefficients $h_j$ already include $\binom dj$; $B$ bounds their derivatives, not derivatives of the unweighted contractions. Thus there is no additional binomial factor in the local sum. In deriving this inequality the factors $(1-t^2)^{j/2}$ and $(1-t^2)^{j/2-1}$ are bounded by one. Hence $\dot t\ge (d/4)t^{d-1}$ and $\|\dot v\|\le 6B\sqrt n\sum_{j=4}^d t^d s^{-j}$. Dividing the speed bound by $\dot t$ and integrating up to any time before a first exit yields
\[
 \|v-v_0\|\le\frac{24B}{d\sqrt n}\sum_{j=4}^d\int_{s_0}^\infty u^{1-j}\,\mathrm du
 \le\frac{24B}{\sqrt n}<n^{-1/2}.
\]
Thus the first exit is through $t=1/\sqrt2$, reached in finite time since $t_0>0$ and $\dot t\ge(d/4)t^{d-1}$. This proves recovery from every start with $|\sqrt n\,t_0|\ge1$ and $B(v_0)\le c_d$, including negative starts by symmetry and $B(-v_0)=B(v_0)$.

\pdfbookmark[1]{Applying the comparison and integrating over the sphere}{suboutline-proof_part-4}
\subsection{Applying the comparison and integrating over the sphere}

Fix $(e,v_0)$ with $0<B=B(v_0)\le c_d/3$. Scale the coordinates by $s=\sqrt n\,t$, $w=\sqrt n(v-v_0)$ and write physical time as $n^{(d-2)/2}\tau$. For $|s|\le1$ and $\|w\|\le1$ let
\[
 A=1-s^2/n,\qquad a_j(w)=n^{j/2}h_j(v_0+w/\sqrt n),\qquad
 U(s,w)=\sum_{j=4}^d s^{d-j} A^{j/2} a_j(w).
\]
Then $n^{d/2}H=s^d+U$. With primes denoting differentiation in $\tau$, the sphere equations are
\begin{align*}
 s'&= f(s)+g(s,w),& f(s)&=dAs^{d-1},&g&=A\partial_s U,\\
 w'&=k(s,w),&&&k&=A^{-1}(I-vv^\top)\nabla_w U .
\end{align*}
We extend these formulas throughout the convex strip times ball in $e^\perp$ to bound differences between actual trajectories. By \eqref{eq:flagtaylor}, the values and first two derivatives of each $a_j$ have norm at most $3B$. The scalar coefficients $s^{d-j}A^{j/2}$ and their first two derivatives are bounded in terms of $d$ since $1/2\le A\le1$. Also $\|v\|\le 1+1/\sqrt2$, so $I-vv^\top$ and its first derivative in $w$ have dimension-free bounds. It follows by the product rule and the mean-value inequality that $\|k\|\le L_d B$, and both $k,g$ are $L_d B$-Lipschitz for the distance in Lemma~\ref{lem:flagcone}.

For $|s|\le1$ one has
\[
 f'(s)=d s^{d-2}\big[(d-1)-(d+1)s^2/n\big]\ge \tfrac{d(d-3)}2 |s|^{d-2}.
\]
The integral of $|s|^{d-2}$ over an interval of fixed length is minimized by centering that interval at zero. Hence the comparison lemma applies with $p=d-2$ and $a=d(d-3)/(2^{d-1}(d-1))$. Any exit it certifies has $|s|=1$ and transverse displacement less than $1/(2\sqrt n)$ in the original coordinates. By \eqref{eq:flagtaylor} its restarted derivative bound is at most $3B\le c_d$, so the preceding escape argument gives tensor recovery. For these fixed $(e,v_0)$, all failing signed starts therefore lie in $[-1,1]$, in a set of diameter at most $K_d B^{1/(d-2)}$. If $B=0$, Taylor's formula makes every $h_j$ vanish identically on $e^\perp$. Only $s=0$ then fails.

For independent uniform $e,x_0$, the signed overlap $s_0=\sqrt n\,x_0^\top e$ is independent of $(e,v_0)$. This follows by normalizing a standard Gaussian and decomposing it parallel and perpendicular to $e$. Its density on $|s|<\sqrt n$ is
\[
 \rho_n(s)=\frac{\Gamma(n/2)}{\sqrt{\pi n}\,\Gamma((n-1)/2)}
 (1-s^2/n)^{(n-3)/2}.
\]
On $[-1,1]$ it is bounded by a numerical constant for all $n\ge2$. Indeed $\Gamma(y+1/2)/\Gamma(y)\le\sqrt y$ by Cauchy--Schwarz in the gamma integral, and the last factor is at most $\sqrt2$ even when $n=2$. The failure set is measurable since convergence of the continuous flow to the target tensor can be tested with countably many eventual bounds at rational times. Enclosing each conditional failure set by its extreme points, using Markov's inequality on $B>c_d/3$, and then using \eqref{eq:flagjet}, gives
\[
 \Pr\{T_{x(t)}\not\longrightarrow T_e\}
 \le \Pr\{B>c_d/3\}+K_d\mathbb E B^{1/(d-2)}
 \le C_d\big(\alpha^2+\alpha^{1/(d-2)}\big).
\]
Absorbing constants and using the trivial upper bound one proves the asserted $\min\{1,C_d\alpha^{1/(d-2)}\}$. All constants above depend at most on $d$. The result is an upper bound for each fixed design and an expectation over both independent sphere draws.

\pdfbookmark[1]{The same upper bound for normalized gradient descent}{suboutline-proof_part-5}
\subsection{The same upper bound for normalized gradient descent}\label{app:discreteupper}
We distinguish physical step size $\eta$ (physical time $k\eta$) from the central scaled step $h=\eta n^{-(d-2)/2}$ (scaled time $kh$); the signed overlaps are $t=x^\top e$ and $s=\sqrt n\,t$. We retain the moment estimates \eqref{eq:flagjet}--\eqref{eq:flagtaylor} and the meridian objective \eqref{eq:flagmeridian}. We prove the bound for every fixed step $0<\eta\le1/(4d)$, with constants independent of the step. The normalized step is defined everywhere because the Euclidean sphere gradient is perpendicular to $x$. Write $A=1-t^2$, $V=\nabla_{\mathbb S}H$, and $M=A H_t^2+A^{-1}\|V\|^2$. Away from the poles its exact coordinate update is
\begin{equation}\label{eq:discretemeridian}
 t^+=\frac{t+\eta A H_t}{\sqrt{1+\eta^2 M}},\qquad
 v^+=\frac{v+u}{\sqrt{1+\|u\|^2}},\quad
 u=\frac{\eta V}{A(1-\eta t H_t)},
\end{equation}
where the second formula applies when $1-\eta t H_t>0$. These identities follow by splitting the tangent gradient into its component along $e$ and its perpendicular component: the latter is $-\sqrt A\,t H_t v+V/\sqrt A$. The normalized update fixes both poles.

\paragraph{Escape outside the central strip.} By decreasing a degree-dependent positive constant $b_d$, suppose $\alpha,B(v_0)\le b_d$. For $1\le\sqrt n\,t$ and $t\le1/\sqrt2$ within the Taylor ball, \eqref{eq:flagtaylor} and the bounds in the preceding flow proof yield
\[
 |H_t-dt^{d-1}|\le 3d^2 B t^{d-1},\qquad
 \|V\|\le 3B\sqrt n\,t^d\sum_{j=4}^d(\sqrt n\,t)^{-j}.
\]
Here again $B$ includes the binomial factors in $h_j$. In particular $\|V\|\le 3dB t^{d-1}$. For $t\ge1/\sqrt2$ use the global bound $|h_j|\le\binom dj\alpha$ and $\|\nabla h_j\|\le j\binom dj\alpha$ on the unit sphere; the latter follows by differentiating the tensor expression for $h_j$. Then $|H_t-dt^{d-1}|\le d2^d\alpha t^{d-1}$ and $\|V\|\le C_d\alpha A^2\le C'_d\alpha A t^{d-1}$. Thus in both regions, for sufficiently small $b_d$, one has
\[
 \tfrac34 dt^{d-1}\le H_t\le\tfrac54 dt^{d-1},\qquad M\le 2d^2 A t^{2d-2}.
\]
The second inequality uses the displayed bound on $V$ and $A\ge1/2$ in the middle region, or the global bound near the pole. In particular $1-\eta tH_t\ge 11/16$ and $N=\sqrt{1+\eta^2 M}\le2$. Since $N-1\le\eta^2 M/2$, the first update in \eqref{eq:discretemeridian} gives
\begin{equation}\label{eq:discretetinc}
 \frac{\eta d A t^{d-1}}4\le t^+-t\le\frac{5\eta d A t^{d-1}}4,
 \qquad t^+\le 2t.
\end{equation}
Indeed the numerator of $t^+-t$ is at least $\eta A (3d/4)t^{d-1}-\eta^2 t d^2 A t^{2d-2}\ge\eta d A t^{d-1}/2$. If a step reaches a pole, recovery is immediate. Otherwise $\|v^+-v\|\le\|u\|$, because $u\perp v$ and $2(1-(1+\|u\|^2)^{-1/2})\le\|u\|^2$. In the middle region,
\[
 \|v^+-v\|\le\frac{96B}{d\sqrt n}\sum_{j=4}^d s^{1-j}(s^+-s),\qquad s=\sqrt n\,t.
\]
This follows by dividing the bound $\|u\|\le 2\eta\|V\|/A$ by the lower increment in \eqref{eq:discretetinc}. Since $s^+\le2s$, each summand satisfies $s^{1-j}(s^+-s)\le 2^{j-1}\int_s^{s^+} z^{1-j}\,\mathrm dz$. Summing over all steps up to and including the first exit gives displacement at most $C_d B/\sqrt n$, where $C_d=(96/d)\sum_{j=4}^d 2^{j-1}/(j-2)$. Choose $b_d$ also so that $C_d b_d<1/2$. No exit through the transverse ball can occur, including by overshoot on the last step. The increasing overlap must reach $1/\sqrt2$ in finitely many steps: otherwise \eqref{eq:discretetinc} bounds its increment below by a positive constant depending on $t_0,\eta,d$. Above that threshold the global increment bound implies $t\to1$. Negative starts follow by antipodal symmetry. This proves recovery from all $|s_0|\ge1$ with $B(v_0)\le b_d$.

\paragraph{The reference map in the central strip.} In the notation of the flow proof, let $h=\eta n^{-(d-2)/2}$ and put $f(s)=dAs^{d-1}$, $Z=h^2 A d^2s^{2d-2}/n$. At $U=0$ the scalar update is
\[
 F(s)=\frac{s+h f(s)}{\sqrt{1+Z}}.
\]
For $|s|\le1$, $hd\le1/8$, $\sqrt{1+Z}\le9/8$, and $f'(s)\ge d(d-3)|s|^{d-2}/2$. Differentiating, and using $|Z'|\le h^2d^2(2d-1)|s|^{2d-3}/n$, gives
\begin{align*}
 F'(s)-1
 &\ge \frac{8h}{9}f'(s)-\frac Z2-\frac{|s+h f(s)|\,|Z'|}{2}\\
 &\ge hd\left[\frac49(d-3)-\frac{9d}{128}\right]|s|^{d-2}
 \ge \frac{hd(d-3)}8|s|^{d-2}.
\end{align*}
For the middle inequality, $Z\le h^2d^2|s|^{d-2}/n$ and $|Z'|\,|s+h f(s)|\le(9/8)h^2d^2(2d-1)|s|^{d-2}/n$; the derivative bound follows by subtracting the smaller term of the same sign in $Z'$. Use $|s+h f(s)|\le(9/8)|s|$, $hd/(2n)\le1/32$ and $1+(9/8)(2d-1)\le9d/4$; the last scalar inequality holds for all $d\ge4$. Integrating over any interval in $[-1,1]$ yields
\begin{equation}\label{eq:discreteexpansion}
 F(s_2)-F(s_1)\ge(s_2-s_1)+ha(s_2-s_1)^{d-1},
 \qquad a=\frac{d(d-3)}{8\,2^{d-2}(d-1)}.
\end{equation}

\paragraph{Uniform perturbation of the discrete map.} On the convex strip times ball, use $v=v_0+w/\sqrt n$, $P_v=I-vv^\top$, and $U(s,w)$ as in the flow proof. Let $L=d s^{d-1}+U_s$, $M_*=A L^2+A^{-1}\|P_v\nabla_w U\|^2$, $M_0=A d^2s^{2d-2}$, $N=\sqrt{1+h^2 M_*/n}$, and $N_0=\sqrt{1+h^2 M_0/n}$. The actual scalar map equals $F(s)+h g(s,w)$ with
\[
 g=\frac{A U_s}{N}-\frac{(s+hf)(h/n)(M_*-M_0)}{NN_0(N+N_0)}.
\]
For the transverse update define
\[
 R=\frac{P_v\nabla_w U}{A(1-(h/n)sL)},\quad N_v=\sqrt{1+(h^2/n)\|R\|^2},\quad
 k=\frac R{N_v}-\frac{(h/\sqrt n)\|R\|^2 v}{N_v(1+N_v)}.
\]
On the actual sphere $w^+=w+hk$ by \eqref{eq:discretemeridian}. The displayed expressions extend $g,k$ to the entire convex strip times ball; the extension need not preserve the sphere. In this region $A\ge1/2$, $\|v\|\le2$, $h/n\le1/(16d)$ and the values and first two derivatives of $U$ have norm at most $K_d B$. For small enough $B$, $1-(h/n)sL\ge1/2$. The values and first derivatives of $M_*-M_0$ and $R$ are $O_d(B)$: expand the difference of squares as $2d s^{d-1}U_s+U_s^2$ and use the product rule, with the bounded first derivative of $P_v$. All other denominators are at least a positive numerical constant, and their first derivatives are bounded in terms of $d$. The formulas therefore imply $\|k\|\le b$ and Lipschitz constants for $g,k$ at most $b=K'_d B$ in the same distance as Lemma~\ref{lem:flagcone}, uniformly in $n$ and $\eta$. In particular dividing a map difference by $h$ has introduced no inverse-step constant.

\paragraph{Discrete comparison and finite escape.} Write $p=d-2$. Take two central starts separated by $\delta>0$ with the same $w_0=0$. Until the first exit, let $\Delta=s_2-s_1$, $z=\|w_2-w_1\|$. If $z\le\Delta$, $\Delta\ge\delta$ and $a\delta^p\ge8b$, then
\[
 \Delta^+\ge\Delta+(ha/2)\Delta^{p+1},\qquad z^+\le z+2hb\Delta\le\Delta^+.
\]
Thus separation and the cone persist by induction, including the exit step. Set $u=ha\Delta^p/2$. Before exit $\Delta\le2$, and $ha2^p/2\le1$ from the value of $a$ and $hd\le1/8$. The identity $1-(1+u)^{-p}=\int_0^u p(1+z)^{-p-1}\,\mathrm dz\ge p2^{-p-1}u$ gives
\[
 \Delta^{-p}-(\Delta^+)^{-p}\ge c_p ha,\qquad c_p=p2^{-p-2}.
\]
The first exit occurs by step $\lfloor\delta^{-p}/(c_p ha)\rfloor+1$; otherwise the accumulated bound contradicts positivity. Transverse displacement at that step is at most $b\delta^{-p}/(c_p a)+hb$. Choose a degree-dependent $C$ large enough that $a\delta^p>Cb$ makes this first term less than $1/4$, and restrict $B$ so that $hb<1/4$. Therefore the first exit is through $|s|\ge1$, with $\|w\|<1/2$; the overlap may overshoot the face. The bound at a restart direction is at most $3B$ by \eqref{eq:flagtaylor}, so taking $B\le b_d/3$ as well gives recovery by the escape argument. If the exit is at a pole, no restart direction is needed. Hence the conditional failure set has diameter at most $C_d B^{1/p}$, and is contained in $[-1,1]$. If $B=0$, the unperturbed update increases every nonzero absolute overlap toward one by \eqref{eq:discretetinc} (or its direct identity with $U=0$). Only the zero start fails.

The same conditional density and moment calculation as for flow gives $\Pr\{T_{x_k}\not\to T_e\}\le\min\{1,C_d\alpha^{1/(d-2)}\}$; the failure event is measurable by countably many eventual bounds on the iterates. Large $\alpha$ are covered by increasing the constant. The fixed design in Theorem~\ref{thm:designshort} and its supported version in Corollary~\ref{cor:quatsupport} give the matching lower exponent for the step \eqref{eq:step}. The proof requires a fixed positive step; it does not assert convergence for arbitrary decreasing step schedules or noisy gradients.

\pdfbookmark[0]{Appendix D. Why the identity reference matters}{outline-common_geometry-1}
\section{Why the identity reference matters}\label{app:commongeometry}
\begin{proposition}[Common anisotropy can defeat almost every start]\label{prop:commongeometry}
Fix even $d\ge4$ and $0<\kappa<(d-2)/2$. For all sufficiently large $n$, there exist distinct positive definite Grams $G_A,G_B$ on $\operatorname{Sym}^d(\mathbb R^n)$, fixed before the target and start, with
\[
 I_{G_A}(x)=I_{G_B}(x)\quad(x\in\mathbb R^n),\qquad
 \tr G_A=\tr G_B=\dim\operatorname{Sym}^d(\mathbb R^n).
\]
Writing $\rho=n^{-\kappa}$, both satisfy $\|G_i-I\|_{\rm op}\le2\rho$ and $\|G_A-G_B\|_{\rm op}=\rho$. For independent uniform target $e$ and start $x_0$, noiseless sphere gradient flow for both losses satisfies, with probability tending to one,
\[
 \sup_{\tau\ge0}|x_i(\tau)^\top e|=o(1),\qquad i=A,B.
\]
In particular, their squared tensor errors stay at least $2-o(1)$ throughout training. This concerns absolute failure of both experiments; it does not assert a difference in their failure probabilities.
\end{proposition}
\begin{proof}
Fix a unit vector $a$ and a four-dimensional space $U\perp a$. On the symmetric lift define the number operator
\[
 N_a=\frac1d\sum_{j=1}^d I^{\otimes(j-1)}\otimes aa^\top\otimes I^{\otimes(d-j)}\bigg|_{\operatorname{Sym}^d}.
\]
The sum preserves the symmetric lift and $0\preceq N_a\preceq I$. By rotational invariance of its trace and $\sum_i N_{a_i}=I$ for any orthonormal basis $(a_i)$, its trace is $\dim(\operatorname{Sym}^d)/n$. Put $G_A=(1+\rho/n)I-\rho N_a$. Extend the quaternion maps $J,K$ of Theorem~\ref{thm:fixeddesignlandscape} on $U$ by zero outside $U$, and set $D_0=(S(J)-S(K))/2$, $G_B=G_A+\rho D_0$. Corollary~\ref{cor:quatsupport} proves $\|D_0\|_{\rm op}=1$ and $\tr D_0=0$. The diagonal and first mixed derivative energies of $D_0$ vanish by the same determinant identity used there. Thus the Grams have equal Fisher fields, equal trace and the stated norm bounds; $1-2\rho>0$ ensures positivity. In particular, both experiments identify the target globally and permit linear inversion.

For unit $x,e$, write $u=a^\top x$, $b=a^\top e$, $t=x^\top e$. The number operator gives $\langle T_x,N_aT_e\rangle=ubt^{d-1}$. The negative loss for A, up to a constant independent of $x$, is
\begin{equation}\label{eq:commonH}
 H_A=(1+\rho/n)t^d+\tfrac\rho2 u^2-\rho b u t^{d-1}.
\end{equation}
For B add $R(x)=\rho\langle T_x,D_0T_e\rangle$, since the self-energy of $D_0$ vanishes. The support of $D_0$ in $\operatorname{Sym}^d U$ implies $\|\operatorname{grad} R(x)\|\le d\rho\|P_Ue\|^d$ for every unit $x$.

Choose $\epsilon>0$ sufficiently small that
\[
 \kappa+(d-2)(-1/2+\epsilon)<0,\qquad
 \kappa-(d-1)/2+(d+1)\epsilon<0.
\]
Set $\delta=n^{-1/2+\epsilon}$ and $u_*=n^{-1/2-\epsilon}$. On the event $|b|\le\delta$, define $v=(e-ba)/\sqrt{1-b^2}$ and $z=v^\top x$, so $t=bu+\sqrt{1-b^2}z$. Require also $\|P_Ue\|\le\delta$, $|z(0)|\le\delta$ and $|u(0)|\ge u_*$. This event has probability $1-O(n^{-\epsilon})$: the first three upper bounds follow by Markov's inequality from second moments $1/n,4/n,1/n$, the last from the bounded density of $\sqrt n\,a^\top x_0$ for $n\ge3$. Conditional on $e$, $v$ is a fixed unit vector, so its overlap has the same marginal law. Evenness permits replacing $x_0$ by $-x_0$ and assuming $u(0)\ge u_*$. These choices give
\[
 \delta^{d-2}\log n=o(\rho),\qquad \delta^d=o(\rho u_*).
\]
On $|z|\le2\delta$, $|t|\le3\delta$. Regard~\eqref{eq:commonH} as a function of the independent Euclidean coordinates $u,z$ and denote its partial derivatives by $P,Q$, respectively. Direct differentiation gives, uniformly on this region,
\[
 P=\rho u+O_d(\delta^d),\qquad Q=O_d(\delta^{d-1}).
\]
Projecting onto the sphere yields for either flow
\begin{align*}
 \dot u&=(1-u^2)P-uzQ+r_u,\\
 \dot z&=(1-z^2)Q-uzP+r_z,
\end{align*}
where $r_u=r_z=0$ for A and $|r_u|,|r_z|\le d\rho\delta^d$ for B. While $u_*\le u\le1/2$ and $|z|\le2\delta$, the bounds imply $P\ge0$ and, for sufficiently large $n$,
\[
 \dot u\ge\rho u/2,\qquad D^+|z|\le C_d\delta^{d-1}.
\]
Here $D^+$ denotes the upper right derivative, including at $z=0$. Consequently the first exit cannot be through $u=u_*$ or $|z|=2\delta$ before time $2\rho^{-1}\log(1/(2u_*))$: the integrated increase in $|z|$ is $o(\delta)$. The trajectory reaches $u=1/2$ by that time, unless it starts above it. The region $u\ge1/2, |z|\le2\delta$ on the sphere is positively invariant. At $u=1/2$ the first derivative points inward by the preceding estimate. At $|z|=2\delta$, $uP\ge\rho/8$ for large $n$, so
\[
 \operatorname{sign}(z)\dot z\le C_d\delta^{d-1}-\rho\delta/4+d\rho\delta^d<0.
\]
The smooth sphere vector fields are globally defined, and the strict inward inequalities give invariance at the two boundaries, including their intersection. Hence $|t|\le3\delta$ at all times for both flows on the same event. Since $\|T_x-T_e\|^2=2(1-t^d)$, the asserted uniform error follows.
\end{proof}

The perturbation shared by these two experiments changes the self-energy on the model sphere. Its gradient creates attraction toward a fixed direction before the degree-$d$ target term can grow. In Theorem~\ref{thm:sharp} the identity reference and ambient Fisher equality fix the self-energy to be constant. Near-isometry of a general reference alone cannot replace that hypothesis, even when two experiments have exactly equal precision and the same entire Fisher field. The proposition does not resolve a comparison of failure \emph{differences} conditional on a successful nonidentity reference.

\pdfbookmark[1]{A successful reference can also be unstable}{suboutline-common_geometry-1}
\subsection{A successful reference can also be unstable}\label{app:conditionalgeometry}
The preceding example leaves open whether success of the reference is sufficient for a uniform comparison. Even with constant self-energy and a successful rotationally invariant reference, it is insufficient.
\begin{proposition}[A slow passage can become a trapping boundary]\label{prop:conditionalgeometry}
There is a numerical constant $c>0$ with the following property. For every $n\ge64$ divisible by four, $0<a\le1/24$, and $0<\alpha\le a$, there are fixed positive definite Grams on $\operatorname{Sym}^6(\R^n)$ with identical ambient Fisher fields, equal trace, and
\[
 \|G_A-I\|_{\rm op}\le4a,\quad
 \|G_B-I\|_{\rm op}\le5a,\quad
 \|G_B-G_A\|_{\rm op}\le\alpha.
\]
Both self-energies are constant on the unit sphere. For every unit target $e$, A recovers $T_e$ almost surely from uniform initialization, whereas B satisfies
\[
 \Pr\left\{\inf_{\tau\ge0}\|T_{x(\tau)}-T_e\|^2
 \ge 2\big[1-(a/n)^3\big]\right\}\ge c\sqrt a.
\]
This holds for noiseless sphere gradient flow and also for normalized gradient descent with any fixed step $0<\eta\le\eta_0=1/1000$ (replace $\tau$ by integer iteration). In particular, at fixed $a$ the failure difference does not vanish uniformly as $\alpha\downarrow0$. Even as both Grams approach identity by letting $a\downarrow0$, no power of their mutual distance bounds that difference uniformly.
\end{proposition}
\begin{proof}
Let $R_4$ contract the last two indices of a symmetric order-six tensor, and $R_2$ contract two successive pairs. Cauchy--Schwarz in each contraction gives $\|R_4\|\le\sqrt n$ and $\|R_2\|\le n$. On pure powers these maps give $\|x\|^2x^{\otimes4}$ and $\|x\|^4x^{\otimes2}$. Set $q_*=a/n$, $\varepsilon=\alpha/(100n)$ and
\[
 G_A=I-\frac{3a}{n}R_4^*R_4
       +\frac{3(a^2+\varepsilon)}{n^2}R_2^*R_2.
\]
The norm bound follows from $3a+3a^2+3\varepsilon\le4a$. Let $J,K$ be the orthogonal quaternion maps of Theorem~\ref{thm:fixeddesignlandscape}, and put $G_B=G_A+\alpha(S(J)-S(K))/2$. The skew-power identities there prove Fisher equality, equal trace and the difference bound. Both are positive definite since $5a<1$. The self-energy of A on the unit sphere is $1-3q_*+3(a^2+\varepsilon)/n^2$, independent of $x$; the added skew powers have zero self-energy. Both experiments identify the lift globally.

For a unit target, define $q=|x^\top e|^2$, $v=|x^\top Je|^2$, $w=|x^\top Ke|^2$. The negative losses, up to constants, are $F(q)$ and $F(q)+\beta(v^3-w^3)$, respectively, where $\beta=\alpha/2$ and
\[
 F(q)=q^3-3q_*q^2+3(q_*^2+\varepsilon/n^2)q,
 \qquad F'(q)=3[(q-q_*)^2+\varepsilon/n^2].
\]
For A, $\dot q=4q(1-q)F'(q)$ is positive on $(0,1)$. Hence every start with $q>0$ converges to $q=1$. For B, write $y=v/(1-q)$, $z=w/(1-q)$ when $q<1$. The masses $q,v,w,1-q-v-w$ follow the score dynamics of Appendix~\ref{app:fixeddesignlandscape}, now with scores $F'(q),3\beta v^2,-3\beta w^2,0$. The transverse fractions obey
\begin{align*}
 \dot y&=12\beta(1-q)^2 y(y^2-y^3+z^3)\ge0,\\
 \dot z&=12\beta(1-q)^2 z(-z^2-y^3+z^3)\le0.
\end{align*}
At the boundary $q=q_*$, if $y\ge1/n$ and $z\le y/2$, then $v\ge (1-q_*)/n\ge 3/(4n)$ and $w\le v/2$. Thus
\[
 \dot q=12q\left[(1-q)\frac{\varepsilon}{n^2}
                      -\beta(v^3-w^3)\right]<0,
\]
where the negative term is at least $\alpha(7/8)(3/4)^3/(2n^3)$ in magnitude, greater than $\alpha/(100n^3)$. The region $q\le q_*$, $y\ge1/n$, $z\le y/2$ is therefore positively invariant. The strict boundary inequality prevents crossing $q_*$, while the two fraction inequalities preserve the other conditions. In particular, $q$ stays below $a/n$ at every time.

For the discrete step the mass multipliers are $m_i^2$ with $m_i=1+2\eta(a_i-\bar a)$, where $a_i$ are the four scores and $\bar a$ their mass-weighted mean. For $0<\eta\le\eta_0=1/1000$ all $m_i$ are positive uniformly, as verified below. The order $a_v\ge a_{\rm rest}\ge a_w$ makes $y^+\ge y$ and $z^+\le z$, because the conditional transverse masses are reweighted by these positive squared multipliers. At $q=q_*$ the strict inward inequality just proved is equivalent to $a_q<ya_v+za_w$. It implies $m_q<ym_v+zm_w+(1-y-z)m_{\rm rest}$; Jensen's inequality for the square then gives $q^+<q_*$. For fixed $y,z$, the scalar map $q\mapsto q^+$ is increasing on $[0,q_*]$. To see this, differentiate with respect to $q$, holding the fractions fixed. The four masses have derivatives whose absolute values sum to two. The scores satisfy $|a_i|\le4$, $|a_i'|\le6$ on $[0,1]$, so $|\bar a'|\le14$. Consequently $0.98\le m_i\le1.02$ and $|m_i'|\le0.04$. Write $q^+=N/S$ with $N=q m_q^2$ and $S=\sum_i s_i m_i^2$. Then $S\ge0.96$, $N\le1.05$, $N'\ge0.878$, and $|S'|\le2(0.041)+2(1.02)(0.04)<0.164$ (use $\sum_i s_i'=0$). These bounds imply $N'S-NS'>0$. Comparing to the boundary at the same fractions proves $q^+\le q_*$. For A the positive multiplier of $q$ exceeds all other multipliers on $(0,1)$ because $F'>0$. Thus its increasing mass converges to one, since continuity excludes a fixed point in $(0,1)$.

Finally, use independent standard Gaussian coordinates $Z_1,Z_2,Z_3$ along $e,Je,Ke$ and let $W$ be the independent sum of squares of the remaining $n-3$ coordinates. The event
\[
 Z_1^2<a/2,\quad 2<Z_2^2<3,\quad Z_3^2<1/2,
 \qquad n/2<W<3n/2
\]
has probability at least $c\sqrt a$ for $n\ge64$. The first three events follow from the positive Gaussian density on their bounded intervals. For the fourth, Chebyshev gives a probability at least $1-2(n-3)/(n/2-3)^2>1/2$. Independence gives the product bound. On this event the full sum of squares lies between $n/2$ and $2n$, so $q<q_*$, $v>1/n$, $w<v/2$. This implies the invariant conditions. The squared tensor error is $2(1-q^3)$. For the last assertion take $a\downarrow0$ and $\alpha=\exp(-1/a)$; $c\sqrt a$ dominates every positive power of $\alpha$. All constructions precede the choice of $e$.
\end{proof}

The reference in Proposition~\ref{prop:conditionalgeometry} varies with $\alpha$: its outward drift at $q_*$ tends to zero. The result excludes a uniform bound based only on successful recovery of the reference and a small difference between Grams. The pointwise stability of a fixed successful reference is addressed in Proposition~\ref{prop:fixedreference}. A quantitative lower bound on the drift through intermediate overlaps is a natural additional hypothesis. For comparison, \citet[Assumption A and Remark 1.7]{online2021} require a strictly monotone population loss and uniform control in their dimension-dependent extension for stochastic training. Here strict monotonicity holds for each reference, but its margin is not uniform in the perturbation parameter.

\pdfbookmark[1]{A sharp crossover law for positive radial mixtures}{suboutline-common_geometry-2}
\subsection{A sharp crossover law for positive radial mixtures}\label{app:radialmixture}
The escape rate can change while the degree of the feature map remains fixed. For a homogeneous lift of degree $d=2r$, let $R_{2j}$ be the contraction of $r-j$ pairs of tensor indices, with $R_{2r}=I$. Consider the rotationally invariant reference
\[
 G_\lambda=\sum_{j=2}^{r}\lambda_j n^{j-r}R_{2j}^*R_{2j},\qquad
 0\le\lambda_j\le1,\quad\lambda_r=1.
\]
In particular $I\preceq G_\lambda\preceq r I$ by the contraction bound. The coefficients may depend on $n$ and the perturbation size. Its self-energy is constant, and its negative loss, up to an additive constant, is $F(q)=\sum_{j=2}^r\lambda_j n^{j-r}q^j$ for $q=|x^\top e|^2$.

\begin{theorem}[Sharp radial-mixture stability]\label{thm:radialmixture}
Fix $r\ge2$, $n\ge4$, and $0<\alpha<1$. For any fixed $D=D^\top$ with $\|D\|_{\rm op}\le\alpha$ and $I_{G_\lambda+D}=I_{G_\lambda}$ on $\R^n$, the failure probability of noiseless sphere gradient flow, with independent uniform targets and starts, is at most
\begin{equation}\label{eq:radialwidth}
 \min\{1,C_r\,\delta\},\qquad
 \delta=\min_{j:\lambda_j>0}\left(\frac{\alpha}{\lambda_j}\right)^{1/(2j-2)}.
\end{equation}
There is a fixed perturbation of norm $\alpha$, trace zero, matching all derivative energies of orders below $r$, for which this probability is at least $c_r\delta$. Here $c_r,C_r>0$ depend only on $r$. Both Grams are positive definite. The unperturbed flow recovers almost surely at every target.
\end{theorem}

\begin{proof}
For unit $x,e$, $R_{2j}T_x=x^{\otimes 2j}$, and the norm of each pair contraction is at most $\sqrt n$. These give the claimed Gram bounds and reference loss. Since $F'(q)>0$ on $(0,1)$, its scalar flow $\dot q=4q(1-q)F'(q)$ recovers whenever $q>0$. For the perturbation, Fisher equality gives the same meridional expansion and the same local random bound $B$ as in~\eqref{eq:flagjet}, including $\mathbb E B^2\le K_d\alpha^2$. The perturbation of the negative loss is exactly $P(x,e)$ because its value energy vanishes. No new averaging over the reference is required.

For $|t|\ge 1/\sqrt2$, the reference derivative in the direction of increasing $|t|$ is at least $d|t|^{d-1}$. The same holds on the intermediate strip $1\le\sqrt n |t|<\sqrt{n/2}$. The global and local bounds on $\partial_tP$ in the recovery argument following~\eqref{eq:flagtaylor} are unchanged. The reference has zero transverse derivative, so the bound on $\|\dot v\|$ is unchanged too. Consequently, for small enough $\alpha$ and $B$, the same first-exit proof yields recovery for all $|s|\ge1$ and local angular bound $B\le c_d$. The constants depend only on $d$.

In the central strip use the same scaled coordinates and time as in the proof of Theorem~\ref{thm:sharp}. The scalar reference drift becomes
\[
 f_\lambda(s)=(1-s^2/n)\sum_{j=2}^r 2j\lambda_j s^{2j-1}.
\]
For $|s|\le1$ and $n\ge4$, its derivative is
\[
 \sum_{j=2}^r2j\lambda_j |s|^{2j-2}
 \left[2j-1-(2j+1)s^2/n\right].
\]
Each bracket is at least $2j-1-(2j+1)/4>0$. Integrating on $[u,v]\subseteq[-1,1]$, and minimizing the integral of $|s|^{2j-2}$ over intervals of fixed length, gives for each positive $\lambda_j$
\[
 f_\lambda(v)-f_\lambda(u)\ge a_j\lambda_j(v-u)^{2j-1},\qquad
 a_j=\frac{2j[2j-1-(2j+1)/4]}{2^{2j-2}(2j-1)}.
\]
The perturbation functions $g,k$ are unchanged from the flow proof, so their Lipschitz constants and $\|k\|$ are bounded by $L_d B$ on the central strip times ball. Lemma~\ref{lem:flagcone}, followed by the restart argument, bounds the diameter of the failing signed overlaps by $K_d(B/\lambda_j)^{1/(2j-2)}$ on $B\le c_d/3$. This holds for each positive coefficient. If $B=0$, the perturbation vanishes for that target and only a zero overlap fails. The conditional density of $s$ is bounded uniformly in $n\ge4$ and independent of $(e,v_0)$. The exceptional event $B>c_d/3$ costs at most $O_d(\alpha^2)$ by Markov's inequality. For any one $j$ with positive coefficient, H\"older's inequality bounds the good-slice contribution by $O_d((\alpha/\lambda_j)^{1/(2j-2)})$. Choose the minimizing $j$ in~\eqref{eq:radialwidth}. Since $\lambda_j\le1$, $j\ge2$ and $0<\alpha<1$, one has $\sqrt\alpha\le\delta\le1$; thus the exceptional term is absorbed in the claimed bound. Values of $\alpha$ above the small fixed cutoff are covered by increasing $C_r$.

For the lower bound, fix a subspace $U$ of dimension $4\lfloor n/4\rfloor$ and use the quaternion perturbation $D=\alpha(S(J)-S(K))/2$ supported there, as in Corollary~\ref{cor:quatsupport}. Its exact norm, trace and matching properties are independent of the reference. Put $h=\|P_Ue\|$. For $h>0$, use the orthonormal axes $e,Je/h,Ke/h$ and squared coordinates $q,v,w$, respectively. With $\beta=\alpha h^{2r}/2$, the perturbed negative loss is
\[
 H=F(q)+\beta(v^r-w^r).
\]
The mass scores are $a_q=F'(q)$, $a_v=r\beta v^{r-1}$, $a_w=-r\beta w^{r-1}$, and $a_z=0$ for the remainder. The target event $h^2\ge1/7$ has probability at least $1/2$ by the argument of Corollary~\ref{cor:quatsupport}. On it, $\beta\ge b_r\alpha$ with $b_r=7^{-r}/2$.

Choose $\gamma_r=b_r/(4r)$, so $0<\gamma_r<1$ and $\sum_{j=2}^r j\gamma_r^{j-1}\le r^2\gamma_r\le rb_r/2$. For $q/v\le\gamma_r\delta^2$ and $v\ge1/n$ we have
\[
 \frac{F'(q)}{v^{r-1}}
 =\sum_{j=2}^r j\lambda_j(nv)^{j-r}(q/v)^{j-1}
 \le \alpha\sum_{j=2}^r j\gamma_r^{j-1}\le r\beta/2.
\]
The inequality uses $\lambda_j\delta^{2j-2}\le\alpha$ for every $j$, and $j-r\le0$. Hence $a_v$ strictly exceeds every competing score. The score flow gives $\dot v\ge0$ and $(q/v)^{\cdot}\le0$, with strict decrease of the latter when $q>0$. These two boundary inequalities preserve the defining region. The score gaps to all competitors are at least $r\beta v(0)^{r-1}/2>0$; the logarithms of every positive competing ratio to $v$ therefore decrease at a rate bounded away from zero. Thus $v\to1$, $q\to0$, and the limit tensor is orthogonal to the target. Zero masses remain zero and cause no exception.

Conditional on any such $e$, let $Z_1,Z_2,Z_3$ be independent standard normal coordinates on the three axes, and let $W\sim\chi^2_{n-3}$ be the independent remainder. The event
\[
 Z_1^2\le\gamma_r\delta^2,\quad 2\le Z_2^2\le3,\quad
 Z_3^2\le1/2,\quad W\le 2n-5
\]
has probability at least $c'_r\delta$ because $\delta\le1$, the Gaussian density is bounded below on the first bounded interval, the next two probabilities are positive constants, and Markov's inequality gives $\Pr(W\le2n-5)\ge1-(n-3)/(2n-5)>1/2$. On this event $q/v\le\gamma_r\delta^2$, and the total Gaussian squared norm is at most $2n$ so $v\ge1/n$. Averaging over the target event proves the lower bound. The inequality $G_\lambda\succeq I$ ensures positivity after any perturbation of norm less than one.
\end{proof}

For $d=6$, let $\lambda_2=\lambda$ and $\lambda_3=1$. The worst-case failure rate is $\Theta(\min\{\sqrt{\alpha/\lambda},\alpha^{1/4}\})$, with the first term omitted at $\lambda=0$. The crossover lies at $\lambda=\sqrt\alpha$. At fixed positive $\lambda$, a sextic feature map has the quartic stability exponent. This conclusion depends on the coefficients of the reference loss in the overlap scaling of random initialization. The nonnegative-coefficient hypothesis excludes the cancellation in Proposition~\ref{prop:conditionalgeometry}. The minimum over degrees is reminiscent of the min-stability of information exponents in spiked tensor mixtures \citep[Section 2.5.2]{online2021}; here it gives a coefficient-dependent basin probability under an information-matching constraint, rather than a sample threshold. The theorem concerns continuous flow. Appendix~\ref{app:jointcrossover} gives a discrete extension of the upper bound and treats a quadratic term jointly with the other coefficients.

\pdfbookmark[1]{Pointwise stability of a fixed reference}{suboutline-common_geometry-3}
\subsection{Pointwise stability of a fixed reference}
\begin{proposition}[Persistence of successful starts]\label{prop:fixedreference}
Fix $n\ge2$ and even $d\ge2$, and a positive definite reference Gram $G_0$. For any fixed probability law of unit targets and starts and any sequence of positive definite Grams $G_m\to G_0$ in operator norm, the failure probabilities for noiseless sphere gradient flow satisfy
\[
 \limsup_{m\to\infty}P_{\rm fail}(G_m)\le P_{\rm fail}(G_0).
\]
Fisher matching is not required.
\end{proposition}
\begin{proof}
For each fixed target $e$, the only tensors equal to $T_e$ on the unit sphere are $T_e$ itself, represented by the two poles $\pm e$. At either pole the residual is zero, and the Riemannian Hessian of the loss is the pullback of $G_0$ by the derivative of the lift restricted to the tangent plane. This derivative is injective: for $u\perp e$ its squared norm is $d\|u\|^2$. The Hessian is positive definite. In a sufficiently small closed geodesic ball around either pole the Hessian stays uniformly positive for all sufficiently close Grams. Along radial geodesics from the pole, integrating this Hessian shows that the outward radial derivative is at least a positive constant times the radius, since the pole remains stationary for every Gram. The negative gradient therefore points strictly inward at the ball boundary, and contracts the squared geodesic distance exponentially in the ball. For any successful reference start there is a finite time when the reference trajectory enters the interior of one of these balls. Smooth dependence of the vector field on the Gram and continuous dependence of its flow on a compact time interval put the perturbed trajectory in the same ball at that time for all sufficiently close Grams. Thus every successful reference pair is eventually successful along the sequence. The success event is measurable, and Fatou's lemma for its indicators gives the claim.
\end{proof}
The proposition is a finite-dimensional continuity fact for a hyperbolic minimum. It explains why the slow-passage example must vary the reference or the dimension to avoid pointwise continuity. It gives no dimension-uniform modulus or rate.

\pdfbookmark[1]{A quadratic term changes the type of stability bound}{suboutline-quadratic_endpoint-1}
\subsection{A quadratic term changes the type of stability bound}\label{app:quadraticendpoint}
A positive quadratic term yields exponential separation of nearby signed overlaps, in place of the polynomial expansion in Lemma~\ref{lem:flagcone}. Extend the reference in Appendix~\ref{app:radialmixture} to
\[
 G_\lambda=\sum_{j=1}^r\lambda_j n^{j-r}R_{2j}^*R_{2j},\qquad
 0<\lambda_1\le1,\quad 0\le\lambda_j\le1,\quad\lambda_r=1.
\]
Here $R_2$ contracts $r-1$ pairs. The same contraction estimates give $I\preceq G_\lambda\preceq rI$ and the radial score $F(q)=\sum_j\lambda_j n^{j-r}q^j$.

\begin{theorem}[Sharp exponential power with a quadratic term]\label{thm:quadraticendpoint}
Let $d=2r\ge4$, $n\ge4$, and $0<\alpha<1$. For every fixed self-adjoint $D$ with $\|D\|_{\rm op}\le\alpha$ and the same entire ambient Fisher field for $G_\lambda$ and $G_\lambda+D$, noiseless sphere gradient flow or the normalized gradient step with any fixed $0<\eta\le\eta_d$ (for a degree-only $\eta_d>0$), from independent uniform targets and starts, has failure probability at most
\begin{equation}\label{eq:quadraticendpoint}
 \min\{1,C_d\exp[-c_d(\lambda_1/\alpha)^{2/d}]\}.
\end{equation}
The positive constants depend only on $d$. For the special reference $F(q)=q^r+n^{1-r}q$, if $4\mid n$ and $n\ge32\alpha^{-1/(r-1)}$, a fixed equal-trace perturbation of norm $\alpha$ matching all derivative energies below order $r$ gives failure probability $p$ satisfying
\[
 c'_d\exp[-C'_d\alpha^{-1/r}]\le p\le C'_d\exp[-c'_d\alpha^{-1/r}].
\]
The two-sided estimate is for this particular perturbation, at every unit target. Thus the quadratic term suppresses failure faster than any power of $\alpha$ at a fixed positive coefficient, uniformly in dimension, but does not eliminate failure uniformly over dimension. At $\lambda_1=1$ for this reference and the stated dimensions, the exponential power $2/d$ is therefore sharp over all fixed Fisher-preserving perturbations (for independent uniform targets and starts).
\end{theorem}

\begin{proof}
We use a moment comparison that keeps the operator norm of the perturbation through tensor powers. Write $P(z,e)=\langle T_z,DT_e\rangle$ as in Appendix~\ref{app:flagupper}. For every even integer $p=2k\ge2$ and standard Gaussian $X$ independent of the uniform unit vector $e$,
\begin{equation}\label{eq:poweredmoment}
 \|P(X,e)\|_{L^p}\le \alpha\bigl(\mathbb E|Z|^{dp}\bigr)^{1/p}\le C_d\alpha p^{d/2},\qquad Z\sim N(0,1).
\end{equation}
Indeed $P(x,e)^k=\langle x^{\otimes dk},D^{\otimes k}e^{\otimes dk}\rangle$ on unit vectors, grouping the tensor indices into $k$ blocks of size $d$. Compress $D^{\otimes k}$ to the symmetric degree-$dk$ space. This is self-adjoint with norm at most $\alpha^k$. Apply the second-moment argument preceding~\eqref{eq:flagjet} to this compression: the bound on $\mathbb E P(x,e)^{2k}$ is $\alpha^{2k}\mathbb E(x^\top e)^{2dk}$. Multiply by the independent Gaussian radius moment to obtain~\eqref{eq:poweredmoment}. The last bound follows from the Gaussian even-moment product. No Fisher assumption is used in this comparison.

\paragraph{Control on a growing neighborhood.} For each fixed $A_0>0$ and $p\ge2$ even, we claim
\begin{equation}\label{eq:growball}
 \left\|\sup_{\|u\|\le A_0\sqrt p}|P(X+u,e)|\right\|_{L^p}\le C_{d,A_0}\alpha p^{d/2}.
\end{equation}
For fixed $X,e,u$, the function $c\mapsto\mathbb E_{Y}P(X+u+cY,e)$, with $Y$ an independent standard Gaussian, is a polynomial of degree at most $d$. Evaluate it at zero by Lagrange interpolation at $c=1,\ldots,d+1$, with coefficients depending only on $d$. For each such $c$, the density ratio of $N(u,c^2 I)$ to $N(0,c^2 I)$ has $L^{p/(p-1)}$ norm $\exp(\|u\|^2/[2c^2(p-1)])$. H\"older's inequality thus bounds the shifted expectation in absolute value by $\exp(A_0^2)(\mathbb E_Y|P(X+cY,e)|^p)^{1/p}$. This bound is independent of $u$, including shifts chosen after observing $X,e$. Take the supremum, use the triangle inequality in $L^p$, and note $X+cY$ has covariance $(1+c^2)I$ independently of $e$. Homogeneity and~\eqref{eq:poweredmoment} prove~\eqref{eq:growball}.

Let $v_0$ be uniform on the unit sphere in $e^\perp$. Write $X=Ze+Rv_0$, where $R^2\sim\chi^2_{n-1}$ and $Z\sim N(0,1)$ are independent of $(e,v_0)$. The event $\sqrt n/2\le R\le2\sqrt n$, $|Z|\le1$ has probability at least a numerical constant for $n\ge4$ (by chi-square concentration for large $n$, and positivity for the finitely many smaller $n$). On that event homogeneity gives
\[
 \sup_{\|u\|\le4\sqrt p}|P(\sqrt n v_0+u,e)|
 \le2^d\sup_{\|u\|\le9\sqrt p}|P(X+u,e)|.
\]
To see this, multiply $\sqrt n v_0+u$ by $R/\sqrt n$; the resulting displacement from $X$ has norm at most $8\sqrt p+1$. Independence of the radius event and $(e,v_0)$, followed by~\eqref{eq:growball}, gives an $L^p$ bound $C_d\alpha p^{d/2}$ for the left side. Markov's inequality shows that it is at most $C'_d\alpha p^{d/2}$ except on a set of probability at most $e^{-p}$.

Put $L=\min(\sqrt p,\sqrt n/2)$ and $a_j(w)=n^{j/2}h_j(v_0+w/\sqrt n)$ for $w\in e^\perp$. On the good event when $n\ge4p$, interpolate the polynomial $P(se+\sqrt n v_0+w,e)$ in $s/L\in[-1,1]$ to extract the coefficient $L^{d-j}a_j(w)$. For $\|w\|\le2L$, the arguments lie in the ball of radius $4\sqrt p$ above. Therefore $|a_j(w)|\le C_d\alpha L^j$. When $n<4p$, the same estimate holds deterministically on $\|w\|\le2L$: use $|h_j(v)|\le\binom dj\alpha\|v\|^j$ and $\sqrt n=2L$. For either case, univariate polynomial interpolation along $w+tu$ with $|t|\le L$ and $\|u\|=1$ bounds the first and second directional derivatives on $\|w\|\le L$. For the second derivative use the equality between the operator norm of a symmetric Hessian and the supremum of its absolute quadratic form. We obtain
\begin{equation}\label{eq:growjets}
 |a_j|\le C_d\alpha L^j,\quad
 \|\nabla a_j\|\le C_d\alpha L^{j-1},\quad
 \|\nabla^2 a_j\|_{\rm op}\le C_d\alpha L^{j-2}.
\end{equation}
All constants are independent of dimension and $p$. The exceptional set depends on $(e,v_0)$ alone, not on the signed initial overlap.

\paragraph{Escape and comparison at this scale.} Use $s=\sqrt n\,t$, $w=\sqrt n(v-v_0)$ and scaled time as in Appendix~\ref{app:flagupper}. On $|s|\le L$, $\|w\|\le L$, write $A=1-s^2/n$ and $U=\sum_{j=4}^d s^{d-j}A^{j/2}a_j(w)$. The equations are $s'=f(s)+g(s,w)$, $w'=k(s,w)$, with $f=A\sum_j 2j\lambda_j s^{2j-1}$, $g=A\partial_sU$, $k=A^{-1}(I-vv^\top)\nabla_w U$. Since $L\ge1$, $L^2/n\le1/4$ and~\eqref{eq:growjets} holds, the product rule bounds the first two derivatives of $U$ by $C_d\alpha L^{d-1}$ and $C_d\alpha L^{d-2}$, respectively (in operator norm for the second derivative). Here derivatives of $A$ of orders one and two are $O(1/L)$ and $O(1/L^2)$, and the derivative of $v$ in $w$ is $1/\sqrt n$. Consequently both $g,k$ are $b$-Lipschitz for the sum distance, and $\|k\|\le bL$, with $b=C_d\alpha L^{d-2}$. Also $f'\ge a=\lambda_1/2$ by the derivative formula in the proof of Theorem~\ref{thm:radialmixture}.

For $b\le a/8$, two starts with the same $w=0$ and signed separation $\delta>0$ obey $\Delta'\ge(a-2b)\Delta$, $D^+z\le2b\Delta$ while $z=\|w_2-w_1\|\le\Delta=s_2-s_1$ and both remain in the strip times ball. The cone is invariant by its strict inward inequality. Until scaled time $1/(4b)$ both transverse displacements are at most $L/4$. If $\delta>2L\exp(-a/(8b))$, the separation exceeds $2L$ by that time unless a trajectory exits through $|s|=L$ first.

Every start with $|s|\ge L$ and $\|w\|\le L/4$ recovers under~\eqref{eq:growjets} for sufficiently small $\alpha$ depending only on $d$. Indeed on $L\le |s|$ and $|t|\le1/\sqrt2$, the bound on $h_j=n^{-j/2}a_j$ gives $|\partial_t P(x,e)|/|t|^{d-1}\le C_d\alpha\sum_{j=4}^d(L/|s|)^j\le C'_d\alpha$ just as in the escape argument of Appendix~\ref{app:flagupper}. Hence $|t|$ increases at speed at least $(d/4)|t|^{d-1}$ in physical time, using the nonnegative reference coefficients. Dividing the transverse speed by this bound yields $\|dw/d|s|\|\le C_d\alpha\sum_{j=4}^d L^{j-1}|s|^{1-j}$. Integrating from $L$ to infinity bounds the additional travel by $C'_d\alpha L<L/2$. A first-exit argument keeps $w$ within its ball until $|t|=1/\sqrt2$, reached in finite time. Beyond that point the global bound using $|h_j(v)|\le\binom dj\alpha$ for unit $v$ gives convergence to a pole as before. This also treats starts beyond the outer boundary initially. For negative overlap apply the derivative bounds in the direction of increasing $|t|$; the powers of $s$ enter only in absolute value.

The conditional failure set is thus contained in $[-L,L]$ and has diameter at most $2L\exp(-a/(8b))$. The signed overlap density is bounded uniformly for $n\ge4$ on the whole support, and independent of $(e,v_0)$. Take $R_*=(\lambda_1/\alpha)^{1/r}$ and, for sufficiently large $R_*$, choose an even $p$ in $[R_*/2,R_*]$. Then $b/a\le C_d\alpha p^{r-1}/\lambda_1\le C_d/R_*$, and the required smallness of $\alpha$ follows from $\lambda_1\le1$. The exceptional set costs at most $e^{-p}$ and the conditional failure mass at most $C_d\sqrt p\exp(-c_d R_*)$. Absorb the polynomial prefactor into the exponential. For bounded $R_*$ enlarge the constant to cover probability one. This proves~\eqref{eq:quadraticendpoint}.

For the lower bound use the full-dimensional quaternion perturbation from Appendix~\ref{app:fixeddesignlandscape}, which has the claimed exact Fisher, derivative, trace and norm properties. In the orthonormal axes $e,Je,Ke$ let $q,v,w$ be squared coordinates. The ascent objective is $q^r+n^{1-r}q+\beta(v^r-w^r)$, $\beta=\alpha/2$. Put $K=\alpha^{-1/(r-1)}\ge1$. In the region
\[
 v\ge\frac{16K}{3n},\qquad q/v\le\frac{1}{16K},
\]
the competing score $a_v=r\beta v^{r-1}$ is positive and the target score $a_q=n^{1-r}+r q^{r-1}$ satisfies
\[
 \frac{a_q}{a_v}\le\frac2r(3/16)^{r-1}+2(1/16)^{r-1}<\frac12.
\]
The other scores are nonpositive. The squared-coordinate flow has $\dot v\ge0$ and $(q/v)^{\cdot}\le0$, so the region is invariant. Every positive competing mass ratio to $v$ decreases exponentially because its score gap is bounded below by $a_v(0)/2>0$. Thus $v\to1$ and $q\to0$.

The final basin can be reached from a much smaller competing overlap. Let $z=1-q-v-w$ and set
\[
 S=nq/z,\quad V=nv/z,\quad W_0=w/z,\quad
 R=\alpha^{-1/r},\quad \tau=n^{1-r}t.
\]
Here $t$ is physical time. Almost surely $z>0$ initially and at every finite time, since $n\ge32K>3$ and the mass equations preserve positivity. With primes denoting derivatives in $\tau$, those equations yield
\begin{align}
 S'&=4S[1+r(Sz)^{r-1}],\label{eq:rareS}\\
 V'&=2r\alpha z^{r-1}V^r,\label{eq:rareV}\\
 W_0'&=-2r\alpha(nW_0z)^{r-1}W_0,
\end{align}
where $z=(1+(S+V)/n+W_0)^{-1}$. In particular $W_0$ is nonincreasing. Let $L=16K$, $a_r=2r\,2^{1-r}$ and $A_r=1/[a_r(r-1)]$. Suppose
\[
 R\le V(0)\le6R,\quad W_0(0)\le1/n,\quad
 0<S(0)\le\tfrac12 e^{-4(1+r)A_rR}.
\]
Since $K\ge R$, initially $V<L$. As long as $S\le1$ and $V\le L$, we have $z\ge1/2$ by $n\ge32K$. Thus $S'/S\le4(1+r)$ and $V'\ge a_r\alpha V^r$. Integration, using $\alpha R^{r-1}=1/R$, shows that $V$ reaches $L$ within scaled time $A_r R$, unless $S$ reaches one first. The bound on $S(0)$ rules out this earlier exit and ensures $S\le1/2$ at the hitting time. There $v=Vz/n\ge8K/n$ and $q/v=S/V\le1/(16K)$, so the invariant region established above gives failure.

For a uniform start, let $Z_1,Z_2,Z_3$ be independent standard normals along the three axes and $Y\sim\chi^2_{n-3}$ be independent. Then $S(0)=nZ_1^2/Y$, $V(0)=nZ_2^2/Y$, and $W_0(0)=Z_3^2/Y$. Impose
\[
 n/2\le Y\le2n,\quad 2R\le Z_2^2\le3R,\quad
 Z_3^2\le1/2,\quad 0<Z_1^2\le\tfrac14 e^{-4(1+r)A_rR}.
\]
These conditions imply the required initial inequalities. The first event has probability bounded below by a positive numerical constant: leaving the interval implies $|Y-(n-3)|\ge2n/5$ for $n\ge32$, so Chebyshev bounds its complement by $25/(2n)$. The $Z_3$ event has fixed positive probability. Integrating the normal density over $[\sqrt{2R},\sqrt{3R}]$ gives a lower bound $c e^{-3R/2}$ for $R\ge1$. The small interval for $Z_1$ has mass at least $c e^{-2(1+r)A_rR}$. Independence yields $c'_d e^{-C'_dR}$ at every target. Positivity and matching properties of the Grams are unchanged.

For the matching upper bound within this construction, define
\[
 D_r=\frac{1-2^{1-r}}{2r(r-1)}>0.
\]
If $V(0)\le R$, the inequality $V'\le2r\alpha V^r$ implies that reaching $2R$ takes at least $D_rR$ in scaled time. Zero initial $V$ stays zero. If also $S(0)\ge e^{-2D_rR}$, equation~\eqref{eq:rareS} ensures $S$ reaches one by time $D_rR/2$ unless already above one. At that time $q/v=S/V\ge1/(2R)$ if $v>0$. For $R\ge2^{r-1}$ this implies $rq^{r-1}\ge2r\beta v^{r-1}$, since $1/[\beta(2R)^{r-1}]=2^{2-r}R$. The target score exceeds all competing scores by at least $n^{1-r}$. The mass equations preserve the ratio inequality and make $q$ nondecreasing. Each positive competing ratio to $q$ therefore decreases exponentially and $q\to1$. The same conclusion holds directly when $v=0$. Consequently failure implies $V(0)>R$ or $S(0)<e^{-2D_rR}$. On $n/2\le Y\le2n$ these events imply $Z_2^2>R/2$ or $Z_1^2<2e^{-2D_rR}$, respectively. The Gaussian tail and bounded density give probabilities at most $C e^{-cR}$ and $C e^{-D_rR}$. The complement of the event for $Y$ has probability at most $Ce^{-cn}$ by the chi-square moment generating function (use exponents $-1/2$ and $1/4$ for the lower and upper tails). Since $n\ge32K\ge32R$, this proves the upper bound for the chosen perturbation. For $R<2^{r-1}$ enlarge $C'_d$ to cover probability one. All estimates hold conditional on every fixed target.
\end{proof}

The growing-neighborhood estimate explains the exponential power: a radius of order $\sqrt p$ costs probability $e^{-p}$ and permits scaled escape time of order $1/(\alpha p^{r-1})$. Balancing the two costs yields $p\asymp(\lambda_1/\alpha)^{1/r}$. The quaternion construction realizes the same competition by delayed target escape. The upper bound is uniform in dimension; the matching lower bound at $\lambda_1=1$ requires sufficiently large dimension. The exact discrete extension is proved in Appendix~\ref{app:discreteendpoint}.

\pdfbookmark[1]{The sharp quadratic-term law for normalized gradient descent}{suboutline-discrete_endpoint-1}
\subsection{The sharp quadratic-term law for normalized gradient descent}\label{app:discreteendpoint}
The bound in Theorem~\ref{thm:quadraticendpoint} also holds for the normalized update~\eqref{eq:step} with a potentially smaller step size. There is an $\eta_d>0$, depending only on $d$, such that the upper bound and the two-sided estimate for the specified quaternion design hold for every fixed $0<\eta\le\eta_d$, with constants independent of $\eta$. We prove this by analyzing the exact step, including steps that cross the boundary of the local region.

\begin{proof}
Use the good event, $p$, $L$ and coefficient estimates~\eqref{eq:growjets} in the proof of Theorem~\ref{thm:quadraticendpoint}. The good event has probability at least $1-e^{-p}$ and is independent of the initial signed overlap. Introduce coordinates $y=s/L$, $z=w/L$, $\varepsilon=L^2/n\le1/4$, and $\delta=\eta n^{1-r}L^{d-2}\le\eta$. In the central region $|y|\le1$, $\|z\|\le1$, put
\[
 A=1-\varepsilon y^2,\quad v=v_0+\sqrt\varepsilon z,\quad
 Q(y)=\sum_{j=1}^r\mu_j y^{2j},\quad \mu_j=\lambda_j L^{2j-d},\qquad E(y,z)=L^{-d}U(Ly,Lz).
\]
Here $0\le\mu_j\le1$, $\mu_1>0$. By~\eqref{eq:growjets} and the product rule, $E$ and its first two derivatives are bounded in absolute or operator norm by $C_d\alpha$ on this convex region. The physical ascent score equals $n^{-r}L^d(Q+E)$ up to a constant. This scaling applies even when $n<4p$, where the inherited coefficient estimates are deterministic.

\paragraph{Reference expansion.} The exact unperturbed scalar map is
\[
 F(y)=\frac{y+\delta f(y)}{\sqrt{1+Z(y)}},\qquad f=AQ',\quad Z=\delta^2\varepsilon A(Q')^2.
\]
Write $T(y)=\sum_j2j\mu_j y^{2j-2}$, so $Q'=yT$, $0\le T\le dr$, and $|Q''|\le(d-1)T$. Termwise differentiation gives
\[
 f'(y)=\sum_j2j\mu_j y^{2j-2}[(2j-1)-(2j+1)\varepsilon y^2]\ge T/4.
\]
In particular $T\ge2\mu_1$ even at $y=0$. On the strip $0\le Z\le C_d\delta^2 y^2T^2$, $|Z'|\le C_d\delta^2 |y|T^2$ and $|y+\delta f|\le (1+dr\delta)|y|$. Differentiating the normalized map gives
\[
 F'-1\ge \frac{\delta f'}{\sqrt{1+Z}}-\frac Z2-\frac{|y+\delta f|\,|Z'|}{2}.
\]
For sufficiently small $\eta_d$, $\sqrt{1+Z}\le2$ and the last two terms together cost at most $C_d\delta^2 T\le\delta T/16$. Thus $F'\ge1+\delta a$ with $a=\mu_1/8$.

\paragraph{Perturbation of the exact map.} Set $P_v=I-vv^\top$, $J=Q'+E_y$, $M=A J^2+A^{-1}\|P_v\nabla_z E\|^2$, $M_0=A(Q')^2$, $N=\sqrt{1+\delta^2\varepsilon M}$ and $N_0=\sqrt{1+\delta^2\varepsilon M_0}$. The exact update has the form $y^+=F(y)+\delta g(y,z)$ and $z^+=z+\delta k(y,z)$, with
\begin{align*}
 g&=\frac{A E_y}{N}-\frac{(y+\delta f)\delta\varepsilon(M-M_0)}{NN_0(N+N_0)},\\
 R&=\frac{P_v\nabla_z E}{A(1-\delta\varepsilon yJ)},\qquad N_v=\sqrt{1+\delta^2\varepsilon\|R\|^2},\\
 k&=\frac R{N_v}-\frac{\delta\sqrt\varepsilon\|R\|^2v}{N_v(1+N_v)}.
\end{align*}
These follow by substituting the scaled coordinates into~\eqref{eq:discretemeridian}. On actual iterates $\|v\|=1$, but the displayed formulas extend to the convex strip times ball for comparison purposes. There $\|v\|\le3/2$, $A\ge3/4$, and $1-\delta\varepsilon yJ\ge1/2$ by decreasing $\eta_d$; all square-root denominators are at least one. The values and first derivatives of $M-M_0$ are $O_d(\alpha)$, by expanding $J^2-(Q')^2=2Q'E_y+E_y^2$. The numerator of $R$ and its first derivatives have the same bound. All other factors and their first derivatives are bounded by degree-only constants, since $Q'$ and $Q''$ are bounded and the derivative of $P_v$ has norm at most $2\|v\|\sqrt\varepsilon$. Hence $g,k$ are $b$-Lipschitz for the sum distance and $\|k\|\le b$, where $b=C_d\alpha>0$. There is no inverse step-size factor in these bounds.

\paragraph{Central comparison.} Choose $p$ as in the flow proof, of order $(\lambda_1/\alpha)^{1/r}$. Then $b/a\le C_d\alpha L^{d-2}/\lambda_1=O_d(1/p)$. For sufficiently large ratio $\lambda_1/\alpha$ we have $b\le a/8$ and $\delta b\le1/8$. Two starts with the same $z=0$ and signed separation $\Delta_0>0$ satisfy, whenever $\|z_2-z_1\|\le\Delta=y_2-y_1$ and both are in the central region,
\[
 \Delta^+\ge(1+\delta a/2)\Delta,\qquad
 \|z_2^+-z_1^+\|\le(1+2\delta b)\Delta\le\Delta^+.
\]
This cone is invariant through the first exit step. During the first $m=\lceil1/(8\delta b)\rceil$ steps (or until exit), each transverse displacement is at most $m\delta b\le1/4$. Since $\delta a/2\le1$ and $\log(1+\delta a/2)\ge\delta a/4$, separation after $m$ steps is at least $\Delta_0\exp(a/(32b))$ unless an exit occurs earlier. If $\Delta_0>2\exp(-a/(32b))$, both trajectories cannot remain in the strip. The first exit must be through $|y|\ge1$, possibly with overshoot, and $\|z\|\le1/4$.

\paragraph{Recovery after the exit.} Let $t=x^\top e>0$ and $s=\sqrt n t\ge L$; the negative side is handled by antipodal symmetry, which preserves the good coefficient bounds after changing $v_0$ to $-v_0$. Denote the physical radial derivative by $B(t)=\sum_j 2j\lambda_j n^{j-r}t^{2j-1}$. Then $dt^{d-1}\le B(t)\le drt$. For $t\le1/\sqrt2$ and $\|w\|\le L$, the same product-rule estimates as in the flow proof give
\[
 |H_t-B(t)|\le C_d\alpha t^{d-1},\quad
 \|\nabla_{\mathbb S}H\|\le C_d\alpha\sqrt n\sum_{j=4}^d n^{-j/2}L^{j-1}t^{d-j}.
\]
For $t\ge1/\sqrt2$, the global coefficient estimates give the same first bound and $\|\nabla_{\mathbb S}H\|\le C_d\alpha A^2$. In both regions, for sufficiently small $\alpha$, $3B/4\le H_t\le5B/4$, $M_{\rm phys}=A H_t^2+A^{-1}\|\nabla_{\mathbb S}H\|^2\le C_d A B^2$. In the middle region this uses $s\ge L$ to bound the transverse derivative by $C_d\alpha t^{d-1}$; near the pole it uses $t\ge1/\sqrt2$. The denominator in~\eqref{eq:discretemeridian} is at most two and $1-\eta tH_t\ge1/2$ for small $\eta_d$. From $\sqrt{1+\eta^2 M_{\rm phys}}-1\le\eta^2 M_{\rm phys}/2$ it follows that
\[
 c\eta A B(t)\le t^+-t\le(5/4)\eta A B(t),\qquad t^+\le2t.
\]
The lower bound follows by choosing $\eta_d$ so that $t\eta C_d B(t)/2\le1/4$. The middle-region transverse increment satisfies
\[
 \|w^+-w\|\le C_d\alpha\sum_{j=4}^d L^{j-1}s^{1-j}(s^+-s).
\]
Indeed $\|v^+-v\|\le\|u\|$ in~\eqref{eq:discretemeridian}, and division by the overlap increment uses $A\ge1/2$ and $B\ge dt^{d-1}$. Since $s^+\le2s$, sum these estimates using $s^{1-j}(s^+-s)\le2^{j-1}\int_s^{s^+}u^{1-j}\,du$. Total displacement, including the first crossing step, is at most $C_d\alpha L$ because $j\ge4$. For small $\alpha$ this is less than $L/2$, so a first-exit argument keeps $w$ inside the ball starting from $\|w\|\le L/4$. The positive lower increment implies that the iterate reaches $t\ge1/\sqrt2$ in finitely many steps (otherwise it is bounded below by a positive constant). The global estimate there gives $t\to1$ by monotonicity and continuity of the lower increment. A pole is already recovered. This argument also covers starts outside the strip with $w=0$.

Consequently the conditional failure set in $s$ has diameter at most $2L\exp(-a/(32b))$. The signed initial overlap has uniformly bounded density. Adding the bad-event probability gives $e^{-p}+C_dL\exp(-c_dp)$, hence the bound~\eqref{eq:quadraticendpoint}. Bounded ratios $\lambda_1/\alpha$ are handled by enlarging $C_d$. All constants are independent of the fixed positive step.

\paragraph{Matching lower bound for the discrete algorithm.} For the same quaternion construction, the ascent scores for masses $(q,v,w,z)$ (here $z$ is the remaining mass) are $a_q=n^{1-r}+rq^{r-1}$, $a_v=r\beta v^{r-1}$, $a_w=-r\beta w^{r-1}$, $a_z=0$. The exact normalized mass update multiplies each mass by $m_i^2$ and divides by the sum of the new masses, with $m_i=1+2\eta(a_i-\bar a)$ and $\bar a=\sum_i s_i a_i$. Decrease $\eta_d$ so all multipliers lie in $[3/4,5/4]$, $m_v^2/m_z^2\le2$, and $(r-1)\log(m_v^2/m_z^2)\le1$. For $a_i\ge0$ the log ratio increment $2\log(m_i/m_z)=2\log(1+2\eta a_i/m_z)$ lies between $\eta a_i$ and $8\eta a_i$ (use $u/2\le\log(1+u)\le u$ for $0\le u\le1$). The final basin in the flow proof, $v\ge16K/(3n)$, $q/v\le1/(16K)$, is also invariant: $a_v>2a_q$ and the other scores are nonpositive, so $v$ cannot decrease and all competing mass ratios to $v$ decrease by a uniform factor strictly smaller than one along the trajectory. Thus $v\to1$.

Use $S,V,W_0,K,R,L_0=16K$ as in the flow lower bound (here $L_0$ denotes its basin threshold, not the upper-bound neighborhood radius). Put $h=\eta n^{1-r}$. While $S\le1,V\le L_0,W_0\le1/n$, one has $z\ge1/2$ and
\[
 \log(S^+/S)\le8(1+r)h,\qquad \log(V^+/V)\ge c_r h\alpha V^{r-1}.
\]
The inequality $1-e^{-u}\ge u/2$ for $0\le u\le1$ then gives $V^{-(r-1)}-(V^+)^{-(r-1)}\ge c'_r h\alpha$. Starting with $R\le V(0)\le6R$, at most $m_0=\lceil R/(c'_r h)\rceil+1$ steps can elapse before an exit, since $V(0)^{-(r-1)}/\alpha\le R$. If $S(0)\le\tfrac12\exp(-C_rR)$ with $C_r$ sufficiently large, the upper log increment ensures $S\le1/2$ even at that exit: $hm_0\le R/c'_r+2\eta_d$. Also $W_0$ never increases, since $a_w\le0$. Thus the exit is through $V\ge L_0$, with $V\le2L_0$ by the multiplier bound. As $n\ge32K=2L_0$, the remaining mass at exit is $z=(1+(S+V)/n+W_0)^{-1}\ge1/3$. We have $v\ge16K/(3n)$ and $q/v=S/V\le1/(16K)$. The invariant basin applies. The same independent Gaussian events as in the flow proof, with the adjusted constant $C_r$ in the bound on $Z_1^2$, have probability at least $c_r\exp(-C'_rR)$. This holds at every target and uniformly in the step.

For completeness, the upper bound for this specific design holds at each target as well. When $V\le2R$, the upper log ratio estimate gives $\log(V^+/V)\le C_r h/R$, because $\alpha R^{r-1}=1/R$. If $V(0)\le R$, then $V$ cannot exceed $2R$ during $m=\lfloor c_r R/h\rfloor$ steps for sufficiently small $c_r>0$ (apply the bound before the first crossing). On the other hand $\log(S^+/S)\ge h$ at every step, since $a_q\ge n^{1-r}$. If $S(0)\ge\exp(-c_rR/2)$ and $R$ is sufficiently large, $S$ reaches one by step $m$ because $hm\ge c_rR-h\ge c_r R/2$. Zero competing mass stays zero and needs no ratio estimate. At that time $q/v\ge1/(2R)$, which for $R\ge2^{r-1}$ ensures $rq^{r-1}\ge2r\beta v^{r-1}$, as in the flow proof. The target score exceeds every competitor by at least $n^{1-r}$; the same positive multiplier comparison keeps the target mass increasing and drives all competing ratios to zero. Hence failure implies $V(0)>R$ or $S(0)<\exp(-c_rR/2)$. The Gaussian tail and small-interval estimates in the flow proof give probability at most $C_r\exp(-c'_rR)$. Adjust constants for bounded $R$. The equal-trace and Fisher properties concern the measurement Grams and remain unchanged. This completes the discrete extension.
\end{proof}

\pdfbookmark[1]{A joint stability law across the quadratic crossover}{suboutline-joint_crossover-1}
\subsection{A joint stability law across the quadratic crossover}\label{app:jointcrossover}
The polynomial and stretched-exponential bounds can be combined multiplicatively. The quadratic term controls the time available for a competing direction to grow; the other terms control the width of the initial target overlap that can remain in that region.

\begin{theorem}[Joint coefficient and distortion law]\label{thm:jointcrossover}
Let $d=2r\ge4$, $n\ge4$, $0<\alpha<1$, $0\le\lambda_j\le1$, and $\lambda_r=1$. Use the reference $G_\lambda$ of Appendix~\ref{app:quadraticendpoint}, now allowing $\lambda_1=0$. Define
\[
 \omega=\min_{2\le j\le r:\lambda_j>0}(\alpha/\lambda_j)^{1/(2j-2)},\qquad
 R=\max\{1,(\lambda_1/\alpha)^{1/r}\}.
\]
For every fixed Fisher-preserving self-adjoint perturbation of norm at most $\alpha$, independent uniform unit targets and starts give
\begin{equation}\label{eq:jointupper}
 p_{\rm fail}\le C_r\omega e^{-c_r R}.
\end{equation}
This holds for noiseless sphere gradient flow and for every fixed normalized gradient step $0<\eta\le\eta_d$ with a degree-only step threshold. If $4\mid n$ and $n\ge32 R^{r/(r-1)}$, the fixed quaternion perturbation of norm $\alpha$ gives, at every unit target,
\begin{equation}\label{eq:jointlower}
 p_{\rm fail}\ge c'_r\omega e^{-C''_r R}
\end{equation}
for both algorithms. Its trace and all directional energies below order $r$ agree with those of the reference. All constants are independent of dimension, coefficients, distortion, and the fixed positive step. The coefficients may vary with $n$ and $\alpha$.
\end{theorem}

\begin{proof}
We use the local coefficient bounds and escape estimates already proved in Appendices~\ref{app:flagupper}, \ref{app:quadraticendpoint} and \ref{app:discreteendpoint}. The following details explain how the two probability factors are retained simultaneously.

\paragraph{A polynomial bound on every conditional slice.}
Condition on the target $e$ and the initial perpendicular direction $v_0$, and let $B$ be the variable in~\eqref{eq:flagjet}. For small $\alpha$ and $B$, the escape proof of Appendix~\ref{app:discreteendpoint} applies at $L=1$, using~\eqref{eq:flagtaylor} in place of~\eqref{eq:growjets}: the intermediate-region derivative error and transverse travel are now bounded by $C_d B$ in the corresponding scaled units, and the global near-pole estimate still uses $\alpha$. Indeed the radial derivative is at least $dt^{d-1}$ for every nonnegative mixture, and at most $drt$; the normalization and integral estimates use only these bounds and the coefficient estimates. The same substitution applies to the flow escape argument. Thus exit through $|s|\ge1$ with transverse displacement at most $1/4$ implies recovery if $B$ is sufficiently small. Starts outside the strip with zero displacement recover as well.

For any $j\ge2$ with $\lambda_j>0$ the scaled reference drift in the strip has difference at least $c_d\lambda_j\Delta^{2j-1}$ for ordered overlaps at distance $\Delta$. This follows by integrating its derivative as in Theorem~\ref{thm:radialmixture}; the quadratic term contributes a nonnegative derivative. For normalized steps with effective step $h=\eta n^{1-r}$, the exact reference map has derivative at least $1+hT(s)/16$, where $T(s)=\sum_i 2i\lambda_i s^{2i-2}$. This is the relative normalization estimate in Appendix~\ref{app:discreteendpoint} before replacing $T$ by $2\mu_1$. Its derivation does not require a positive quadratic coefficient. Integration gives a map difference at least $\Delta+h c_d\lambda_j\Delta^{2j-1}$. The formulas for the perturbation maps there, with $L=1$, give Lipschitz and transverse increment bounds $b=C_d B$ (the derivative bounds are linear in the perturbation, and denominators stay bounded below for small $B$). For flow the analogous bounds hold for the vector field.

If two central starts have distance $\Delta_0$ with $c_d\lambda_j\Delta_0^{2j-2}>C_d' b$, their signed separation grows at least at rate $c_d\lambda_j\Delta^{2j-1}/2$ in flow or by at least $h c_d\lambda_j\Delta^{2j-1}/2$ per step. The cone of transverse separation at most $\Delta$ is invariant, since the perturbation costs at most $2b\Delta$ in the drift and $2hb\Delta$ in the step. The flow inverse-power argument of Lemma~\ref{lem:flagcone}, or the discrete inverse-power argument following~\eqref{eq:discreteexpansion} with power $2j-2$, forces exit in scaled time at most $C_d/(\lambda_j\Delta_0^{2j-2})$ (plus one step of size $h$ in the discrete case). The bound on transverse travel is therefore at most $C_d b/(\lambda_j\Delta_0^{2j-2})+hb$, less than $1/4$ by increasing $C'_d$ and decreasing the cutoff on $B$. These estimates include the exit step. At least one start recovers. Since the conditional density of $s$ is bounded, the conditional failure mass $m(e,v_0)$ satisfies
\begin{equation}\label{eq:slicepoly}
 m(e,v_0)\le C_d(B/\lambda_j)^{1/(2j-2)}.
\end{equation}
This also holds for $B$ above the fixed smallness cutoff by enlarging $C_d$, because $\lambda_j\le1$ and $m\le1$. If $B=0$, the slice has no perturbation along its unperturbed trajectory and every nonzero overlap recovers. In fact the Taylor coefficients in~\eqref{eq:flagjet} then imply $h_i\equiv0$ for this target. For $\alpha$ above a fixed degree-only cutoff the theorem follows directly from $\omega\ge\sqrt\alpha$ and $R\le\alpha^{-1/r}$; hence we may use the small-$\alpha$ estimate throughout. Taking expectations in~\eqref{eq:slicepoly} with a minimizing index $j$ proves~\eqref{eq:jointupper} when $R$ is bounded, and also extends the polynomial upper bound to normalized descent.

\paragraph{Keep both factors on a growing neighborhood.}
For large $R$, choose an even $p\in[R/2,R]$ and $L=\min(\sqrt p,\sqrt n/2)$. The event $\mathcal G$ in~\eqref{eq:growjets} has complement of probability at most $e^{-p}$ under $(e,v_0)$ alone. In the coordinates $y=s/L$, $z=w/L$ of Appendix~\ref{app:discreteendpoint}, the reference coefficients are $\mu_i=\lambda_i L^{2i-d}$. The perturbation functions have Lipschitz constants at most $b=C_d\alpha$ and transverse speed (or increment divided by the effective step $h=\eta n^{1-r}L^{d-2}$) at most $b$. This holds for flow after the same time rescaling by $L^{d-2}$. The reference drift difference, or reference map increment difference divided by $h$, is at least
\[
 a\Delta+A_j\Delta^{2j-1},\qquad
 a=c_d\mu_1,\quad A_j=c_d\mu_j,
\]
where $c_d>0$ is sufficiently small. For flow this follows by integrating $( (1-L^2y^2/n)Q'(y))'\ge T(y)/4$; for the step use $F'\ge1+hT(y)/16$. Integrating the quadratic and $j$th contributions separately yields the sum. Since $a/b\ge c_d\lambda_1/(\alpha p^{r-1})\ge c_d R$, we have $a\ge8b$ for large $R$.

Consider two failing central starts. They must both stay in the strip through time $1/(4b)$ in scaled flow time: their transverse displacement is at most $1/4$ until exit, and the outer recovery result applies at such exits. Their cone is invariant, and
\[
 \Delta'\ge(a/2)\Delta+A_j\Delta^{2j-1}.
\]
Over the first half of the time interval, the separation increases by at least $e^{a/(16b)}$. Over the second half, integrating the inverse power $\Delta^{-(2j-2)}$ bounds the separation at the midpoint by $C_d(b/A_j)^{1/(2j-2)}$. For steps, the two trajectories remain in the strip for the first $2M$ steps, with $M=\lfloor1/(16hb)\rfloor$; for sufficiently small $\eta_d$, $M h\ge1/(32b)$ and their transverse displacement is at most $1/8$. The discrete cone gives
\[
 \Delta^+\ge (1+ha/2)\Delta+hA_j\Delta^{2j-1}.
\]
The first $M$ steps expand separation by at least $e^{a/(128b)}$ using $\log(1+ha/2)\ge ha/4$. In the last $M$ steps the inequality $1-(1+u)^{-k}\ge k2^{-k-1}u$ for $0\le u\le1$, $k=2j-2$, applies to $u=h A_j\Delta^k$ (decrease $\eta_d$ so this is at most one when $\Delta\le2$). Thus $\Delta^{-k}-(\Delta^+)^{-k}\ge c_d h A_j$. Summation gives the same midpoint bound. The cone and displacement argument uses the exact step even at a crossing. Both calculations show that the initial separation in $y$ is at most $C_d(b/A_j)^{1/(2j-2)}e^{-c_d a/b}$. No connectedness of the failure set is needed.

Returning to $s$ multiplies this width by $L$. With $j$ chosen to minimize $\omega$, and $\nu=1/(2j-2)$, the good-slice mass is consequently at most
\[
 C_d\omega L^{(d-2)\nu}e^{-c_d R}\le C'_d\omega e^{-c'_d R},
\]
since $L\le\sqrt R$ and a fixed polynomial is absorbed into the exponential. On $\mathcal G^c$, use~\eqref{eq:slicepoly} rather than the trivial bound one. Cauchy--Schwarz and~\eqref{eq:flagjet} give
\[
 \mathbb E[m\,\mathbf1_{\mathcal G^c}]
 \le C_d\lambda_j^{-\nu}(\mathbb E B^{2\nu})^{1/2}e^{-p/2}
 \le C'_d\omega e^{-p/2},
\]
where $2\nu\le2$. This proves~\eqref{eq:jointupper} without discarding the polynomial factor on the exceptional slices.

\paragraph{A fixed design with both probability costs.}
For $4\mid n$ use the full-support quaternion perturbation of Corollary~\ref{cor:quatsupport}. With the squared coordinate masses $q,v,w,z$ along $e,Je,Ke$ and the remaining subspace, the ascent score is $F(q)+(\alpha/2)(v^r-w^r)$. Write $a_i$ for its partial derivatives with respect to the masses; thus $a_q=\sum_j j\lambda_j n^{j-r}q^{j-1}$, $a_v=r\alpha v^{r-1}/2$, $a_w=-r\alpha w^{r-1}/2$ and $a_z=0$. On positive remaining mass set
\[
 S=nq/z,\qquad V=nv/z,\qquad W=w/z,\qquad K=R^{r/(r-1)}.
\]
Take $A=16$ and $\gamma=1/(16r)$. Then $\sum_{j=2}^r j\gamma^{j-1}\le r/8$ and $(3/A)^{r-1}\le r/8$. The region
\[
 v\ge AK/(3n),\qquad q/v\le\gamma\omega^2
\]
is invariant and converges to the rival pole. Indeed $nv\ge AK/3\ge1$, and
\[
 \frac{a_q}{v^{r-1}}
 =\lambda_1(nv)^{1-r}+
 \sum_{j=2}^r j\lambda_j(nv)^{j-r}(q/v)^{j-1}
 \le \alpha(3/A)^{r-1}+\alpha\sum_{j=2}^r j\gamma^{j-1}
 \le r\alpha/4 .
\]
Here $\lambda_1\le\alpha R^r=\alpha K^{r-1}$ and $\lambda_j\omega^{2j-2}\le\alpha$. Thus $a_q\le a_v/2$, and the gap between $a_v$ and all other scores is bounded below by a positive constant on the region (at fixed $n,\alpha$). The flow has nondecreasing $v$ and nonincreasing competing ratios to $v$. For the normalized update each mass is multiplied by $m_i^2$ and renormalized, where $m_i=1+2\eta(a_i-\bar a)$ and $\bar a$ is the mass-weighted score. For small enough degree-only $\eta_d$ the multipliers are positive, uniformly bounded, and ordered by score. This preserves the same region and contracts competing ratios by a factor strictly less than one. Both arguments imply $v\to1$.

Suppose $n\ge2AK$ and initialize with $R\le V\le6R$, $W\le1/n$, and $0<S\le\gamma\omega^2 e^{-C_rR}/2$ with $C_r$ sufficiently large. While $S\le\gamma\omega^2$, $V\le AK$ and $W\le1/n$, one has $z=(1+(S+V)/n+W)^{-1}\ge1/2$. In scaled flow time $\tau=n^{1-r}t$ the logarithmic ratio derivatives are $4n^{r-1}a_q$ and $4n^{r-1}a_v$. In particular
\[
 \frac{d}{d\tau}\log S\le C_r\alpha R^r,
 \qquad \frac{d}{d\tau}\log V\ge c_r\alpha V^{r-1}.
\]
The first uses $nq=Sz\le S$, $\lambda_j\omega^{2j-2}\le\alpha$ and $R\ge1$. Also $W$ never increases. For normalized steps, writing $h=\eta n^{1-r}$, the exact log multipliers give the same bounds multiplied by $h$ for log increments, by the ratio estimates in Appendix~\ref{app:discreteendpoint}. Decrease the common step threshold to ensure the ratio $V^+/V\le2$ and $(r-1)\log(V^+/V)\le1$. In flow the reciprocal $V^{-(r-1)}$ decreases at rate at least $c_r\alpha$; for steps it decreases by at least $c_r h\alpha$ using $1-e^{-u}\ge u/2$. Hence the first exit is within scaled time $C_r/(\alpha R^{r-1})$ or within $\lceil C_r/(h\alpha R^{r-1})\rceil+1$ steps. Up to and including this time, the upper bound on $\log S$ permits growth by at most a factor $\exp(C'_rR)$ (the extra discrete steps cost at most $2 C_r h\alpha R^r\le2C_r\eta_d$). Our initial exponential factor can be chosen to prevent $S$ from reaching $\gamma\omega^2$, even on the exit step. The exit is therefore at $V\ge AK$ with $V\le2AK$. Then $z\ge1/3$ and $q/v=S/V\le\gamma\omega^2$, so the invariant region applies.

Finally, represent the uniform start by independent normal coordinates $Z_1,Z_2,Z_3$ on the three axes and an independent remaining squared norm $U\sim\chi^2_{n-3}$. Take $n/2\le U\le2n$, $2R\le Z_2^2\le3R$, $Z_3^2\le1/2$, and $Z_1^2\le (\gamma/4)\omega^2 e^{-C_rR}$. These events imply the required ratio conditions ($S=nZ_1^2/U$ and $V=nZ_2^2/U$). The radius event has a numerical positive probability for all $n\ge2AK$, by chi-square concentration and positivity at the finitely many smaller dimensions. The second event has probability at least $c e^{-C R}$ for $R\ge1$ by integrating the Gaussian density on its indicated interval. The third has constant probability, and the last has probability at least $c_r\omega e^{-C_rR/2}$, since $\omega\le1$. Independence proves~\eqref{eq:jointlower} for every target. The construction's Fisher and precision properties are unchanged, and $G_\lambda\succeq I$ ensures positive definiteness of both Grams.
\end{proof}

For instance, in degree six with coefficients $\lambda_1,\lambda_2,1$, the polynomial factor is $\min\{(\alpha/\lambda_2)^{1/2},\alpha^{1/4}\}$ (omit the first term if $\lambda_2=0$) and the exponential factor is governed by $(\lambda_1/\alpha)^{1/3}$. The exponential constants are not identified. The joint theorem gives a sharp polynomial factor for bounded $\lambda_1/\alpha$ and matching logarithmic rates relative to that factor when $\lambda_1/\alpha$ grows, in the stated dimension regime.

In particular, if $\lambda_1=\alpha(\log(1/\alpha))^{r/2}$ for sufficiently small $\alpha$, the two-sided rate is $\omega\exp[-\Theta_r(\sqrt{\log(1/\alpha)})]$ up to constant prefactors in the stated dimension regime. The minimum of the two earlier separate bounds gives only $O_r(\omega)$ in this regime, since $\omega\le\alpha^{1/(2r-2)}$. Retaining the polynomial factor on the exceptional slices is essential to the improvement.

\pdfbookmark[0]{Appendix E. Separation with linearly many readings}{outline-linear_readings-1}
\section{Separation with linearly many readings}\label{app:linearreadings}
The earlier examples use a full-rank Gram on the lifted space. This is unnecessary if identification is required only on the rank-one model. The following construction preserves the basin comparison on a known growing subspace while making both experiments identifying on the entire real model.

\begin{theorem}[Linear acquisition and fixed-information separation]\label{thm:linearreadings}
Fix $d=2r\ge4$, $0<\alpha<1$, and an orthogonal splitting $\R^n=E\oplus W$ with $k=\dim E\ge4$, $l=\dim W\ge1$. Set $M=2^{k-1}\lceil l/2^{k-1}\rceil$. There are two Gaussian experiments linear in $T_x=x^{\otimes d}$, each with at most
\begin{equation}\label{eq:linearrowcount}
 N_k+r(M+1)+2l-1,\qquad N_k=\binom{k+d-1}{d},
\end{equation}
scalar readings, with equal trace and all ambient directional energies at orders $0\le j<r$. Both identify every real $x$ up to sign and have positive definite Fisher matrices at every $x\ne0$. Their Grams satisfy
\[
 (1-\alpha)G_A\preceq G_B\preceq(1+\alpha)G_A,
 \qquad \|G_B-G_A\|_{\rm op}\le\alpha.
\]
For $4\mid k$, one pair gives the exact failure probability~\eqref{eq:exactprob} for every unit target in $E$ under an independent uniform start on the entire sphere. A succeeds almost surely. For $E=U\oplus V\oplus Z$ with dimensions $p,m,m$, a second pair gives the probability in part 2 of Theorem~\ref{thm:fixeddesignlandscape} for each unit target in $U$, again from full ambient uniform starts. Failure in B means convergence to a tensor orthogonal to the target. These conclusions hold for gradient flow and for every fixed normalized step $0<\eta\le1/(8d)$.

In particular, for fixed $d\ge6$, there are sequences with $k=\lfloor\log_2 n\rfloor$, $p\asymp k^a$, $\alpha=k^{-b}$, $a,b>0$ and $ar+2b<r-2$, with $O_d(n)$ readings and failure tending to one in B for every unit target in $U$. Both the dimension of the unknown target subspace and the ambient dimension tend to infinity, while the relative and absolute Gram differences tend to zero. The two experiments need not identify arbitrary lifted tensors, and neither the common precision nor noise conditioning is claimed optimal.
\end{theorem}

\begin{proof}
Write $x=u+w$ with $u\in E,w\in W$ and let $a_0=\|u\|^2,b_0=\|w\|^2$. On $\operatorname{Sym}^d E$ take the two Grams $A_E=I$ and $B_E=I+\alpha D_E$ from Theorem~\ref{thm:fixeddesignlandscape}. In either construction $D_E$ is trace zero, self-adjoint, has norm at most one, and is invisible at orders below $r$. The measured coordinates in this block are $A_E^{1/2}T_u$ or $B_E^{1/2}T_u$. They have the same squared norm $a_0^d$. All remaining readings are common.

\paragraph{Completing the norm with few readings.} On the exterior algebra $\bigwedge\R^{k-1}$ with its orthonormal monomial basis, let $C_i$ be exterior multiplication by basis vector $i$ minus its adjoint, for $i=1,\ldots,k-1$. The exterior multiplication and contraction identities give $C_i^\top=-C_i$, $C_i^2=-I$ and $C_iC_j+C_jC_i=0$ for $i\ne j$. Repeat these matrices on $M/2^{k-1}$ orthogonal copies. For an isometric inclusion $P:W\to\R^M$, define the bilinear map
\[
 B(u,w)=(u_1 I+\textstyle\sum_{i=1}^{k-1}u_{i+1}C_i)Pw.
\]
The transpose product of the parenthesized matrix with itself is $a_0 I$, hence $\|B(u,w)\|^2=a_0 b_0$. For fixed nonzero $u$ this map is injective in $w$. This is the classical Clifford construction of a normed bilinear multiplication (see, e.g., \citealt{gauchman1996}).

For even $j=0,2,\ldots,d-2$ append the single reading $\sqrt{\binom dj}a_0^{j/2}b_0^{(d-j)/2}$. For odd $j=1,3,\ldots,d-1$ append the $M$ coordinates of
\[
 \sqrt{\binom dj}a_0^{(j-1)/2}b_0^{(d-j-1)/2}B(u,w).
\]
All are homogeneous polynomials of degree $d$ and vanish at $w=0$. Their total squared norm, together with the first block, is $(a_0+b_0)^d$ by the binomial theorem. Each polynomial is a linear functional of $T_x$. These common rows have zero restriction to $\operatorname{Sym}^d E$.

\paragraph{Identification on the complement.} Let $h_1,\ldots,h_{2l-1}$ be a full-spark family of unit vectors in $W$, for example normalized Vandermonde rows at distinct real nodes. Append the common feature
\[
 \psi(w)=\frac{b_0^{r-1}}{\sqrt{2l-1}}\big((h_i^\top w)^2\big)_{i=1}^{2l-1},\qquad Q(w)=\|\psi(w)\|^2.
\]
The usual complement-property argument \citep{balan2006} gives injectivity of these squared readings at fixed positive $b_0$ up to sign: each equality splits the rows into those annihilating $w-w'$ and those annihilating $w+w'$, and at least $l$ rows lie in one group. The first block identifies $u$ up to sign since its Gram is positive definite. The $j=0$ reading gives $b_0^r$, hence $b_0$. If $u,w$ are nonzero, the $j=1$ block determines $w$ once the sign of $u$ is chosen, by injectivity of $B(u,\cdot)$. If $u=0$, use the complement feature; if $w=0$, only the first block is needed. The case $x=0$ follows from the same norms. This proves ambient model identification, not linear inversion on the full lift. The Fisher matrix is positive definite away from zero as well. To see this, suppose the observation Jacobian annihilates an increment $(\dot u,\dot w)$. If $u\ne0$, the first block implies $\dot u=0$ because the derivative of $u^{\otimes d}$ is injective there. When $w\ne0$, the $j=0$ row implies $\dot b_0=0$; if $u\ne0$, the $j=1$ block then implies $\dot w=0$. When $w=0$ and $u\ne0$, use the derivative of the $j=d-1$ block instead. Finally, at $u=0,w\ne0$, the $j=1$ derivative implies $\dot u=0$ by the norm identity for $B$. The $j=0$ derivative gives $\dot b_0=0$, and the complement block gives $(h_i^\top w)(h_i^\top\dot w)=0$ for every $i$. At most $l-1$ full-spark rows are orthogonal to $w$, so the remaining rows span $W$ and $\dot w=0$. In all cases the Jacobian has trivial kernel.

Counting rows gives~\eqref{eq:linearrowcount}; zero rows can be omitted. Since every common row annihilates the active lifted block, the Gram difference is exactly the zero extension of $\alpha D_E$. Its trace and its ambient directional energies below $r$ vanish by applying the active identities to $P_E x,P_E v$. The Gram sandwich follows on the active block from $\|D_E\|\le1$, and on its orthogonal complement from equality of the Grams there. A nonzero row can be realized as a unit sensor at precision equal to the row's squared norm.

\paragraph{The basin comparison survives the complement penalty.} For every target $e$ in the indicated subspace of $E$, the common additional features vanish at $e$. On the full unit sphere the loss is exactly
\[
 \ell(x)=1-H_0(x)+Q(w)/2,
 \qquad H_0=q^r+\beta v^r-\beta z^r,
\]
where $q$ is the squared target overlap and $v,z$ are the competing and suppressing squared group masses from Theorem~\ref{thm:fixeddesignlandscape}. In A put $\beta=0$. This uses the binomial completion for the self-energy and the active biform for the cross term. The remainder of $E$ has score zero. Let $s_i$ denote the active squared masses and $a_i=\partial H_0/\partial s_i$; these are $rq^{r-1},r\beta v^{r-1},-r\beta z^{r-1},0$. For the ascent score $H=H_0-Q/2$, put $A=\langle x,\nabla H\rangle$. Its absolute value is at most $2d$, since $|H_0|\le1$, $Q\le1$ on the sphere and the respective degrees are $d,2d$. The active gradient flow mass derivatives are $\dot s_i=2s_i(2a_i-A)$; the complement mass has derivative $-2A b_0-2dQ$ by Euler's identity. Thus its ratio to a winning active mass cannot grow. The active ratio comparison is exactly the one in Theorem~\ref{thm:fixeddesignlandscape}.

For the normalized discrete step, before normalization each active group is multiplied by $c+2\eta a_i$, where $c=1-\eta A$, while the complement becomes $c w-\eta\nabla Q(w)/2$. For $\|w\|\le1$, differentiating the feature gives $\|J\psi(w)\|\le d$: for each unit direction the radial factor has derivative at most $(d-2)\|w\|^{d-3}$ and the squared linear form derivative at most $2\|w\|$, and the normalized sum of the row bounds is at most $d\|w\|^{d-1}$. Consequently $\|\nabla Q\|^2\le4d^2Q$. For $\eta\le1/(8d)$ we have $c\ge3/4$, all active multipliers are positive, and
\begin{align*}
 \|c w-\eta\nabla Q/2\|^2
 &\le c^2 b_0-2dc\eta Q+d^2\eta^2 Q\\
 &\le c^2 b_0.
\end{align*}
The complement therefore has a mass multiplier no greater than $c^2$, including when its vector rotates. If $q^{r-1}>\beta v^{r-1}$, the target group's multiplier strictly dominates all others; if the inequality is reversed, the competing group dominates. The winning mass is nondecreasing, the losing ratio decreases, and the strict score gap is bounded below by its initial positive gap as in the proof of Theorem~\ref{thm:fixeddesignlandscape}. The active multipliers are bounded above by a degree-only constant. All competing ratios, including the complement ratio, tend to zero (exponentially in elapsed flow time or in steps with fixed positive $\eta$). The winning active vector stays on its initial ray. This proves recovery at the target or convergence to an orthogonal tensor, exactly according to the initial score ordering. Uniform starts have positive target and competitor masses and zero probability of a tie. Their ratio is the ratio of independent chi-square variables of dimensions one and the competitor dimension, independently of the complement dimension. This establishes the two probability claims.

Finally choose $k=\lfloor\log_2 n\rfloor$ for large $n$ and choose $p$ of the same parity as $k$, with $p\asymp k^a$ and $m=(k-p)/2$. Then $M\le l+2^{k-1}\le2n$, $N_k=O_d((\log n)^d)=o(n)$, so the row bound is $O_d(n)$. The failure asymptotics follow from the chi-square comparison in Theorem~\ref{thm:fixeddesignlandscape} with $k$ replacing its ambient dimension, since the added coordinates do not change the ratio. The design uses the subspaces, not the target within $U$. The Loewner bounds remain valid even when both Grams are singular on the full lift.
\end{proof}

\paragraph{A restriction on the sensor family.} If every sensor is a pure power $h^{\otimes d}$, equality of the entire ambient Fisher field already determines the Gram for any $d\ge1$. Indeed contracting the field twice with the parameter $x$ gives $d^2\langle T_x,GT_x\rangle$ by homogeneity. For pure-power sensors $\langle T_x,GT_x\rangle=\sum_i w_i(h_i^\top x)^{2d}$ determines the fully symmetric moment tensor $\sum_i w_i h_i^{\otimes 2d}$ by polynomial polarization, and this tensor determines the Gram by grouping its indices. Thus an entire-field separation requires more general rows than pure powers in this Gaussian model. The construction above uses homogeneous polynomial rows, including mixed products and linear combinations, and does not assert a separation for pure-power sensing.

\paragraph{Tangent-only matching for pure-power sensors.}
The preceding rigidity also holds when only the sphere tangent Fisher fields are matched, provided $n\ge3$. To see this, combine the two finite sensor lists with signed precision differences $w_i$ and set
\[
 Q(x)=\sum_i w_i(h_i^\top x)^{2d},\qquad F=Q|_{\Sph^{n-1}}.
\]
For tangent vectors $u,v\perp x$, the Fisher difference is $d^2\sum_iw_i(h_i^\top x)^{2d-2}(h_i^\top u)(h_i^\top v)$. The ambient Hessian of $Q$ is $2d(2d-1)$ times the same sum without $d^2$. Tangent matching therefore gives $\operatorname{Hess}_{\Sph} F=-2dF g$, where $g$ is the round metric; the curvature term is $-\langle\nabla Q,x\rangle g=-2dFg$ by homogeneity. If $\lambda=2d$, then $\nabla_U\nabla F=-\lambda F U$ for tangent vector fields $U$. Commuting derivatives gives $R(U,V)\nabla F=\lambda[(VF)U-(UF)V]$. The unit-sphere curvature tensor instead gives $R(U,V)\nabla F=(VF)U-(UF)V$. Since $\lambda\ne1$ and the sphere has dimension at least two, choose at each point $U$ along a nonzero gradient and $V$ perpendicular to it to get a contradiction. Thus $F$ is constant, and its Hessian equation forces $F=0$. Homogeneity gives $Q=0$ everywhere; polynomial polarization gives equality of the pure-power Grams.

For $n=2$ the curvature argument is unavailable. In angle coordinates, the condition becomes $F''+2dF=0$. The restriction of an even homogeneous polynomial of degree $2d$ has even frequencies at most $2d$. A nonzero solution is possible precisely for $d=2j^2$ with integer $j\ge1$. Indeed the restriction of $(x_1^2+x_2^2)^{d-j}\operatorname{Re}(x_1+\mathrm i x_2)^{2j}$ gives $\cos(2j\theta)$. By polarization the pure powers of degree $2d$ span the binary forms, so this polynomial can be expressed as a finite signed combination of unit pure powers. Split the coefficients into positive and negative parts and add a common positive-definite pure-power Gram to both. The spherical average of $F$ is zero and each unit sensor has the same positive spherical mean value energy, so the resulting designs have equal trace. They are distinct, positive definite and tangent-Fisher matched. This exceptional binary case does not establish a dynamical separation.

\pdfbookmark[0]{Appendix F. Full-parameter separation in a periodic model}{outline-periodic_geometry-1}
\section{Full-parameter separation in a periodic model}\label{app:periodic}
The polynomial hierarchy of Theorem~\ref{thm:jethierarchy} relies on bounded polynomial degree. A periodic phase model supplies a different setting: any prescribed finite number of derivative energies can agree while a vanishing precision change creates attraction to incorrect phases. Here the unknown phase vector ranges over the entire parameter torus; no target subspace is selected by the design.

\begin{theorem}[A sharp periodic stability law]\label{thm:periodic}
Fix an integer $K\ge3$. On the flat torus $(\R/2\pi\mathbb Z)^n$ consider the $2Kn$ real features $(\cos(jx_i),\sin(jx_i))_{i=1,\ldots,n;\,j=1,\ldots,K}$. There are positive diagonal Grams $G_0,G_\alpha$ with equal trace and $\|G_\alpha-G_0\|_{\rm op}=\alpha$, $(1-\alpha)G_0\preceq G_\alpha\preceq(1+\alpha)G_0$, for all sufficiently small $\alpha>0$ depending only on $K$. Both experiments identify all phases, have the same constant positive definite Fisher matrix, and match all directional energies of orders $0,\ldots,K-2$ everywhere.

For every target, independently uniform initial phases give almost-sure recovery under $G_0$, and failure probability under $G_\alpha$ exactly
\begin{equation}\label{eq:periodicfail}
 1-(1-p_K(\alpha))^n,\qquad
 p_K(\alpha)\sim c_K\alpha^{1/(2K-2)},\quad c_K>0.
\end{equation}
These statements hold for noiseless flat-torus gradient flow and for every fixed step $0<\eta<1/M_K$, where $M_K$ depends only on $K$. Failed coordinates converge to the antipodal phase. Among perturbations of the same repeated diagonal harmonic-weight form and norm at most $\alpha$ that satisfy the stated energy equalities, the worst-case failure probability is $\Theta_K(\min\{1,n\alpha^{1/(2K-2)}\})$.
\end{theorem}

\begin{proof}
Write $b_j=\binom{2K}{K-j}$ for $1\le j\le K$. Use the weight $b_j$ twice, on the sine and cosine of frequency $j$ in every coordinate. Let
\[
 v_j=\frac{(-1)^K}{C\prod_{i\ne j}(j^2-i^2)},\qquad
 C=\max_{1\le j\le K}\left|\prod_{i\ne j}(j^2-i^2)^{-1}\right|.
\]
The perturbed weight is $b_j+\alpha v_j$. Lagrange interpolation of the monomial $z^\ell$ at the $K$ nodes $j^2$, followed by comparison of the coefficient of $z^{K-1}$, gives $\sum_j v_j j^{2\ell}=0$ for $0\le\ell\le K-2$. The sign of $v_j$ is $(-1)^j$, and $\max_j|v_j|=1$. Since $b_j\ge1$, the claimed norm and Loewner bounds and positivity follow for $0<\alpha<1$. The trace is $2n\sum_j b_j$ in both experiments by the moment identity for $\ell=0$.

The first harmonic of each phase has positive precision, so both means identify the full torus. In affine angle coordinates, the directional energy of order $\ell\ge1$ at $x$ in direction $a$ is $\sum_i a_i^{2\ell}\sum_j j^{2\ell}b_j$ for the reference and the analogous expression with the perturbed weights for the second experiment. This follows by differentiating each sine-cosine pair, whose derivative vector of order $\ell$ has length $j^\ell |a_i|^\ell$. At order zero the energy is $n\sum_j b_j$. Thus the energy equalities are exact and the common Fisher matrix is $M_K I_n$ with $M_K=\sum_j j^2 b_j>0$. In this diagonal harmonic family the next energy determines the weights: the $K$ moments through order $K-1$ constitute an invertible Vandermonde system.

For a single coordinate, write $t=x_i-e_i$ modulo $2\pi$. Its loss with harmonic weights $w_j$ is $\ell_w(t)=\sum_j w_j(1-\cos jt)$, whose derivative is $h_w(t)=\sum_j j w_j\sin jt$. Using the binomial expansion of $(2+2\cos t)^K$, the reference derivative is
\[
 h_b(t)=K2^{K-1}\sin t(1+\cos t)^{K-1}.
\]
It is strictly positive on $(0,\pi)$, negative on $(-\pi,0)$, and vanishes at the target and antipode. The perturbed derivative is $\sin t\,P_\alpha(\cos t)$, with
\[
 P_\alpha(u)=K2^{K-1}(1+u)^{K-1}+\alpha Q(u),\quad
 Q(u)=\sum_{j=1}^K jv_j U_{j-1}(u),
\]
where $U_m$ denotes the Chebyshev polynomial of the second kind, $U_{j-1}(\cos t)=\sin(jt)/\sin t$. Since $U_{j-1}(-1)=(-1)^{j-1}j$, we have $Q(-1)=-\sum_j j^2|v_j|<0$.

Put $A_K=K2^{K-1}$ and $s=1+u$. There exists $\delta\in(0,1)$ depending only on $K$ such that $q(s)=-Q(-1+s)>0$ for $0\le s\le\delta$ and $(K-1)q(s)-sq'(s)>0$ there, by continuity at zero. Hence $A_Ks^{K-1}/q(s)$ increases strictly from zero. For sufficiently small $\alpha>0$ it equals $\alpha$ at a unique $s_\alpha\in(0,\delta)$. Outside this interval, $A_Ks^{K-1}\ge A_K\delta^{K-1}$ and $Q$ is bounded on $[-1,1]$, so $P_\alpha$ is strictly positive there for sufficiently small $\alpha$. Consequently $P_\alpha(-1+s)$ is negative below $s_\alpha$ and positive above. Its root satisfies
\[
 s_\alpha\sim (q(0)/A_K)^{1/(K-1)}\alpha^{1/(K-1)}.
\]
The positive threshold $t_\alpha=\arccos(-1+s_\alpha)$ separates convergence to zero for $|t|<t_\alpha$ from convergence to the antipode for $t_\alpha<|t|\le\pi$. This follows from the derivative signs and uniqueness for the smooth scalar differential equation $\dot t=-h_w(t)$. More explicitly a bounded monotone solution converges, and a limit away from a zero of $h_w$ is impossible. The boundary fixed points have measure zero. The reference succeeds except at its antipode. For the discrete update $t^+=t-\eta h_w(t)$ on the circle, the lift to $\R$ is strictly increasing if $0<\eta<1/M_K$: positivity of the weights gives $|h'_w(t)|\le\sum_j j^2w_j=M_K$ for both designs. Every interval bounded by fixed points is invariant, and the sign of the step gives the same monotone convergence as in flow. Thus the one-coordinate failure probability is
\[
 p_K(\alpha)=\frac{\arccos(1-s_\alpha)}{\pi}
 \sim \frac{\sqrt{2}}{\pi}(q(0)/A_K)^{1/(2K-2)}\alpha^{1/(2K-2)}.
\]
Translation of each angle by its target preserves the uniform measure. The dynamics are coordinatewise independent, so the number of failed coordinates is binomial with parameters $n,p_K(\alpha)$ and the probability of any failure is~\eqref{eq:periodicfail}.

For the worst-case converse, take any repeated harmonic weight perturbation $\tilde w_j-b_j$ bounded by $\alpha$ in absolute value and satisfying the moment equalities. The elementary bound $|U_{j-1}(u)|\le j$ on $[-1,1]$ yields $|\tilde P(u)-A_K(1+u)^{K-1}|\le\alpha\sum_j j^2$. Choose $s_*= (2\alpha\sum_j j^2/A_K)^{1/(K-1)}<1$. The derivative has the reference sign on $|t|\le\arccos(-1+s_*)$ except at the target. This closed interval is forward invariant under flow, and under the discrete map whenever it is increasing: its endpoints map inward, with zero fixed. For moment-matched positive weights the same step bound $1/M_K$ applies. All these starts converge to zero, so the failing one-coordinate mass is at most $\arccos(1-s_*)/\pi=O_K(\alpha^{1/(2K-2)})$. The union bound gives the upper bound $\min\{1,O_K(n\alpha^{1/(2K-2)})\}$. The explicit construction gives the matching lower bound because $1-(1-p)^n\ge1-\exp(-np)\ge(1-e^{-1})\min\{1,np\}$. This proves the sharp rate within the stated diagonal family.
\end{proof}

For fixed $K$, if $n\alpha^{1/(2K-2)}\to\tau\in[0,\infty)$ as $\alpha\to0$, then the failure probability tends to $1-\exp(-c_K\tau)$; if the product tends to infinity it tends to one. The expected fraction of erroneous phases remains $p_K(\alpha)\to0$. Thus the result concerns exact vector recovery rather than a nonvanishing normalized average error. For either design, noiseless inversion using the first sine-cosine pair in each coordinate recovers every target in linear time. The separation concerns gradient training, not hardness of arbitrary inversion algorithms.

Phase ambiguity and global estimation error have long motivated bounds beyond the Cram\'er--Rao bound \citep{zivzakai1969}. Frequency design and alternative recovery algorithms are central in multi-frequency phase unwrapping \citep{weiqi2017}. The result here concerns fully identifying periodic means with equal local directional energies and a sharp perturbation law for optimization, rather than ambiguity of noisily observed unwrapped distances.

\pdfbookmark[1]{All Fisher-preserving perturbations of the periodic model}{suboutline-periodic_geometry-1}
\subsection{All Fisher-preserving perturbations of the periodic model}
The diagonal assumption in the construction can be removed from the converse. In fact, equality of the entire Fisher field prevents the measurement Gram from coupling independent phase coordinates.

\begin{theorem}[Periodic rigidity and uniform recovery bound]\label{thm:periodicrigidity}
Let $G_0$ be the periodic reference in Theorem~\ref{thm:periodic}, and let $G=G_0+D$, where $D$ is any real symmetric matrix of operator norm at most $\alpha$, with the same Fisher field everywhere. For sufficiently small $\alpha>0$ depending only on $K$, for every target and independent uniform starts,
\[
 \sup_D\Pr\{\text{failure}\}=\Theta_K\bigl(\min\{1,n\alpha^{1/(2K-2)}\}\bigr).
\]
The supremum has the same order even if equal trace and all directional energies through order $K-2$ are required. For each admissible $D$, the iterates have a limit $x_\infty$ and
\[
 \mathbb E\,\frac1n\sum_{i=1}^n \operatorname{dist}_{\mathbb T}(x_{\infty,i},e_i)^2
 \le C_K\alpha^{1/(2K-2)}.
\]
Both conclusions hold for flow and fixed positive steps $\eta<\eta_K$, for a degree-dependent $\eta_K$. Here $\operatorname{dist}_{\mathbb T}$ is the shorter angular distance.

More generally, the linear space of real symmetric Gram differences matching directional energies of orders $0,\ldots,L$, for $1\le L\le K$, has dimension
\begin{equation}\label{eq:periodicdim}
 n(K-L)-\mathbf1_{L<K}+2n\sum_{s=1}^{2K}(m_s-L-1)_+,
\end{equation}
where $m_s$ counts unordered pairs (allowing repetition) $j,k\in\{-K,\ldots,-1,1,\ldots,K\}$ with $j+k=s$. At $L=K-2$ all differences consist of diagonal sine-cosine blocks with weights satisfying the per-coordinate moments of orders $1,\ldots,K-2$ and a single aggregate moment of order zero. The identifying order is $K$ for $n\ge2$ and $K-1$ for $n=1$.
\end{theorem}

\begin{proof}
Write $\gamma(t)=(\cos jt,\sin jt)_{j=1}^K$ and split $D$ into $2K$-square blocks $D_{ij}$. For $i\ne j$ the Fisher equality gives $\gamma'(u)^\top D_{ij}\gamma'(v)=0$ for every $u,v$, since the coordinates are independent parameters. The vectors $\gamma'(t)$ span $\R^{2K}$: a vector orthogonal to them yields a zero trigonometric polynomial with all its nonconstant Fourier coefficients zero. Hence $D_{ij}=0$ whenever $i\ne j$. This argument applies to any product feature map whose derivative ranges span each feature block, and fixes the mixed Gram blocks even for a nonseparable reference. Here $G_0$ is block diagonal, so every admissible objective is separable. Positivity follows from $G_0\succeq I$ and $\alpha<1$.

\paragraph{Uniform basin bound for arbitrary diagonal blocks.} In one coordinate set $t=x_i-e_i$ and let $g(t)$ be the derivative of its loss. Then $g=h_b+\delta$ with
\[
 \delta(t)=\gamma'(e_i+t)^\top D_{ii}(\gamma(e_i+t)-\gamma(e_i)).
\]
Consequently $\delta(0)=0$ and $|\delta|+|\delta'|\le C_K\alpha$, uniformly in the target and block. Put $m=2K-1$. The reference formula in Theorem~\ref{thm:periodic} gives $h_b'(0)>0$, and, for sufficiently small fixed $\epsilon>0$,
\[
 h_b(\pi+u)=-\operatorname{sgn}(u)\Theta_K(|u|^m),\quad
 h_b'(\pi+u)\le-c_K|u|^{m-1},\quad 0<|u|\le\epsilon.
\]
These follow by expansion of sine and cosine at $\pi$. On the complement of the $\epsilon$-neighborhoods of zero and $\pi$, $|h_b|$ is bounded below. For small enough $\alpha$, the only root outside the antipodal arc is the target: the derivative stays positive near zero, and the sign stays unchanged on the remaining compact set. At the two ends of the antipodal arc $g$ has opposite signs, positive on the left.

Let $w=A_K\alpha^{1/(m-1)}$ with $A_K$ large enough that $g'$ is strictly negative for $w\le|u|\le\epsilon$. If there is no root in $|u|\le w$, continuity gives one strict sign throughout that central interval. Strict decrease on each outer interval then implies exactly one antipodal-arc root, an unstable maximum of the loss. All starts except that point recover. Otherwise take a root at $u_0$ with $|u_0|\le w$. The reference expansion and the derivative bound on $\delta$ give
\[
 |\delta(\pi)|\le C_Kw^m+C_K\alpha w\le C'_Kw^m.
\]
For $Bw\le|u|\le\epsilon$ one has $|\delta(\pi+u)|\le C'_Kw^m+C_K\alpha |u|$. With fixed sufficiently large $B$ this is strictly smaller than $|h_b(\pi+u)|$, using $w^{m-1}=A_K^{m-1}\alpha$. Thus every nontarget root lies in an arc of length $2Bw$; all starts outside it recover. Take $\alpha$ small enough that $Bw<\epsilon$.

For flow, fixed points bound invariant intervals. The scalar vector field has finitely many zeros, since it is a nonzero trigonometric polynomial. The trajectory in each interval is monotone and bounded and converges to a zero. For descent, $t\mapsto t-\eta g(t)$ is a strictly increasing lift of a circle map for $0<\eta<\eta_K=(M_K+C_K+1)^{-1}$, by the global derivative bound and $\alpha<1$; it fixes all lifted stationary points. The same invariant intervals and convergence follow. In the second case above the arcs outside $|u|\le Bw$ have drift directed toward the target and cannot leave across the antipodal boundary or overshoot the target. Thus the probability of a wrong limit in each coordinate is at most $C_K\alpha^{1/(m-1)}$. The union bound gives the asserted upper bound, and angular error squared is at most $\pi^2$ times the indicator of a wrong limit. The construction of Theorem~\ref{thm:periodic} gives the lower bound and satisfies the stronger information constraints. No joint independence is needed for the upper bounds.

\paragraph{Exact dimension of the information fiber.} Work over the complex numbers temporarily, using the invertible change of basis from sine-cosine pairs to $e^{ijt}$, $j\in J=\{-K,\ldots,-1,1,\ldots,K\}$. In each block, represent the symmetric bilinear form by coefficients $c_{jk}=c_{kj}$, absorbing a factor of two for off-diagonal unordered pairs when summing. Its $\ell$th derivative energy has Fourier coefficient at frequency $s$ proportional to
\[
 \sum_{j+k=s,\ j\le k}c_{jk}(jk)^\ell.
\]
The omitted factor is $(-1)^\ell$ and does not affect the constraints. For $\ell\ge1$, directions supported on coordinate $i$ impose every coefficient equation separately on block $i$. At $\ell=0$, the sum of the block functions is zero; independence of the phases imposes each nonzero Fourier coefficient separately and imposes only one constraint on the sum of their constant coefficients. For fixed $s$ the products $jk$ are distinct over unordered pairs, since sum and product determine the pair. None is zero. Therefore at every nonzero frequency the $L+1$ equations have Vandermonde rank $\min(m_s,L+1)$. At frequency zero there are $K$ pairs $(-j,j)$; the equations of orders $1,\ldots,L$ have rank $L$ by the same argument after factoring out the nonzero products. The aggregate order-zero constraint removes one further dimension if $L<K$, by independence of the first $L+1$ moments, and removes none otherwise. The reality condition pairs frequencies $s,-s$ by complex conjugation, while the zero-frequency coefficients are real. This gives~\eqref{eq:periodicdim}.

For $1\le s\le K$, $m_s=K-s+\lfloor s/2\rfloor=K-\lceil s/2\rceil$; for $K<s\le2K$, $m_s=K-\lceil s/2\rceil+1$. In both cases $m_s\le K-1$ when $K\ge3$. Hence at $L=K-2$ only opposite-frequency pairs survive, which in the real basis are exactly scalar weights on each sine-cosine pair. Their zero-frequency constraints are the stated even moments, with dimension $2n-1$. At $L=K-1$ the dimension is $n-1$, and at $L=K$ it is zero. For $n=1$ the dimension at $K-2$ is one. These linear differences can be scaled arbitrarily small about $G_0\succ0$, so the dimension also describes locally feasible positive definite Grams. Equality of all chords would force $D=0$: by polarization of chord lengths with a fixed base point, $D$ vanishes on the span of all feature differences. That span is the whole feature space, since a linear form constant on the feature image must have every nonzero Fourier coefficient zero. Thus the identifying orders claimed are exact.
\end{proof}

The macroscopic-error obstruction is specific to the product architecture and the flat training metric. It does not rule out propagation of errors in models with genuinely mixed features or in a different optimization metric.

\pdfbookmark[1]{The time required for recovery}{suboutline-periodic_time-1}
\subsection{The time required for recovery}\label{app:periodictime}
Almost-sure convergence does not control how long the optimizer spends near the antipode. The order of its degeneracy determines both the infinite-time sensitivity and the time needed to recover all coordinates.

\begin{theorem}[Sharp finite-time periodic recovery]\label{thm:periodictime}
Use the reference and the entire Fisher-matched class of Theorem~\ref{thm:periodicrigidity}. Fix an angular accuracy $0<\varepsilon<\pi/2$. Let $\mathcal T_\varepsilon$ be the time at which all coordinates first lie within angular distance $\varepsilon$ of the target, with value $+\infty$ if this never happens. In discrete time use physical time $T=k\eta$ for $k$ gradient steps, $0<\eta<\eta_K$. Put $p=2K-2$ and $\nu=1/p$. For sufficiently small $\alpha\ge0$, every target and independent uniform starts,
\begin{equation}\label{eq:periodictime}
 \sup_{\substack{\|D\|_{\rm op}\le\alpha\\J_x^\top DJ_x=0\ \forall x}}\Pr(\mathcal T_\varepsilon>T)
 =\Theta_{K,\varepsilon}\!\left(\min\{1,n(\alpha+(1+T)^{-1})^\nu\}\right).
\end{equation}
The constants are uniform in $n,T,\alpha$ and the admissible step sizes. The same order holds if equal trace and matching energies through order $K-2$ are imposed. The supremum includes the unperturbed reference.

For the specific repeated diagonal design $G_\alpha$ of Theorem~\ref{thm:periodic}, set $B=\sum_{j=1}^K j^2|v_j|$. Let $P_1(T;\alpha)$ denote its one-coordinate probability of not reaching accuracy $\varepsilon$ by time $T$. For each $\tau>0$, as $\alpha\downarrow0$ and $\alpha T\to\tau$,
\begin{equation}\label{eq:periodicexacttime}
 \alpha^{-\nu}P_1(T;\alpha)\ \longrightarrow\
 \frac1\pi\left(\frac{B}{K(1-e^{-pB\tau})}\right)^\nu .
\end{equation}
For $G_0$, as $T\to\infty$, $T^\nu P_1(T;0)\to (pK)^{-\nu}/\pi$. Both limits also hold along discrete time grids with any admissible step sizes. Thus if $n\alpha^\nu\to z\in[0,\infty)$, the vector failure-by-time probability in $G_\alpha$ converges to one minus the exponential of $-z$ times the constant in~\eqref{eq:periodicexacttime}.
\end{theorem}

\begin{proof}
By the mixed-block argument in Theorem~\ref{thm:periodicrigidity}, all matched Grams are block diagonal. For each target, their scalar scores $g=h_b+\delta$ satisfy $\delta(0)=0$ and $\|\delta\|_{C^1}\le C_K\alpha$. We use a fixed sufficiently small antipodal arc $|u|\le\rho$ with $t=\pi+u$. Its two boundary scores point outward under negative gradient. The target interval $|t|\le\varepsilon$ is invariant: for small enough $\alpha$ its boundary scores point inward and the discrete lift is increasing and fixes zero. The complement of the antipodal arc is forward invariant as well (for the discrete lift use its monotonicity and the outward steps at the endpoints). On the remaining compact arcs outside the target and antipodal intervals, the score points toward the target and is uniformly bounded away from zero. Thus after leaving the antipodal arc a trajectory reaches accuracy in time at most $T_0=T_0(K,\varepsilon)$, including a possible extra step in discrete time. Starts outside the antipodal arc satisfy the same bound. For $T>T_0$, every late start therefore remains in the antipodal arc up to $T-T_0$ (or the largest grid time not exceeding it).

\paragraph{Uniform upper bound.} In this arc $h_b'(\pi+u)\le-c_K|u|^p$. For $v>u$ in the arc, integration yields
\[
 g(\pi+u)-g(\pi+v)\ge a_K(v-u)^{p+1}-C_K\alpha(v-u),
\]
because $\int_u^v|s|^p\,ds\ge (v-u)^{p+1}/(2^p(p+1))$. Take two late starts in this arc, ordered in its real coordinate. Their trajectories cannot cross, by uniqueness or by monotonicity of the discrete lift. Until either leaves the arc, their separation $\Delta$ satisfies $\dot\Delta\ge a_K\Delta^{p+1}-C_K\alpha\Delta$ in flow and $\Delta^+\ge\Delta+\eta(a_K\Delta^{p+1}-C_K\alpha\Delta)$ in descent. If $\Delta(0)\ge (2C_K\alpha/a_K)^\nu$ and $\Delta(0)>0$, the separation increases and these inequalities hold with the right-hand drift reduced to $a_K\Delta^{p+1}/2$. In flow, $\Delta^{-p}$ decreases at rate at least $pa_K/2$. In descent it decreases per step by at least $c_K\eta$: indeed $1-(1+s)^{-p}\ge p(1+S)^{-p-1}s$ for $0\le s\le S$, applied with $s=\eta a_K\Delta^p/2$, bounded by $S=\eta_K a_K(2\rho)^p/2$ while both trajectories remain in the arc. Since $\Delta^{-p}$ is positive, two such trajectories cannot stay in the arc for more than $C_K\Delta(0)^{-p}$ units of time. Thus for $T$ larger than $2(T_0+\eta_K+1)$ the diameter of the late-start set is bounded by $C_{K,\varepsilon}(\alpha+(1+T)^{-1})^\nu$. For smaller $T$ increase the constant and use the trivial probability bound. This argument requires no symmetry of the scalar perturbations or information about the location of their critical points. Dividing by $2\pi$ and taking a union bound gives the upper half of~\eqref{eq:periodictime}. Uniform marginals suffice here.

\paragraph{Matching lower bound.} For the reference, write $u=\pi-|t|$ near the antipode. For $u\in[0,\rho]$, the outward speed satisfies $0\le h_b(\pi-u)\le C_Ku^{p+1}$. Hence $u^{-p}$ decreases by at most $p C_K$ per unit time; for a discrete step this follows from $(1+s)^{-p}\ge1-ps$ with $s=\eta C_Ku^p$. Starting with $0<u\le c_{K,\varepsilon}(1+T)^{-\nu}$, choose $c_{K,\varepsilon}$ small enough that $u(0)^{-p}-pC_K T>\rho^{-p}$. The trajectory cannot cross $\rho$ by time $T$, including the first crossing step, and is late. The reference one-coordinate late mass is at least $c(1+T)^{-\nu}$. The specific perturbation of Theorem~\ref{thm:periodic} has permanent failure mass at least $c_K\alpha^\nu$, so the late probability is at least this mass for every $T$, by invariance of the target interval. Each experiment has independent coordinates under independent starts. Applying $1-(1-q)^n\ge(1-e^{-1})\min(1,nq)$ to both experiments and taking the larger lower bound proves~\eqref{eq:periodictime}. They both meet the stronger energy and trace constraints.

\paragraph{Exact transition for the explicit perturbation.} With $u=\pi-|t|$ the scalar outward drift of $G_\alpha$ satisfies, as $u\to0$,
\begin{equation}\label{eq:periodicnormalform}
 h_{b+\alpha v}(\pi-u)=Ku^{p+1}-\alpha Bu+O_K(u^{p+3}+\alpha u^3).
\end{equation}
This follows from the reference formula and the value $Q(-1)=-B$ in Theorem~\ref{thm:periodic}. Set $w=\alpha^\nu$, $u=wy$ and rescale time by $\alpha$. The rescaled drift converges uniformly with its first derivative on bounded $y$ intervals to $f(y)=Ky^{p+1}-By$. The unstable threshold tends to $y_*=(B/K)^\nu$ by the root estimate of Theorem~\ref{thm:periodic}. For each fixed $y>y_*$ the limiting trajectory increases to infinity in time
\[
 H(y)=\int_y^\infty\frac{dz}{Kz^{p+1}-Bz}
     =\frac1{pB}\log\!\left(\frac{Ky^p}{Ky^p-B}\right).
\]
We justify use of this improper integral for the original finite-domain problem. For fixed $M>y$, the rescaled time to $M$ converges to $\int_y^M dz/f(z)$, since the drift on $[y,M]$ is strictly positive and converges uniformly. For descent the rescaled step is $\eta\alpha\to0$ and the map is exact forward Euler in this rescaling, so uniform convergence on compact time intervals up to and slightly beyond the transverse crossing at $M$ gives the same limit. This follows from the discrete Gronwall inequality using the uniform local Lipschitz bound and local consistency error $O((\eta\alpha)^2)$ for the limiting ODE plus the uniformly vanishing drift discrepancy. The hitting overshoot tends to zero. For all sufficiently large fixed $M$ and small $\alpha$,~\eqref{eq:periodicnormalform} gives outward speed at least $c_Ku^{p+1}$ for $Mw\le u\le\rho$ (choose $\rho$ small and $M^p\gg B$). The reciprocal estimate used in the upper bound shows that the remaining time to $\rho$, multiplied by $\alpha$, is at most $C_K M^{-p}+O_K(\alpha\eta_K)$ for both algorithms. The additional time to accuracy is at most $T_0$. Letting $M\to\infty$ proves convergence of the scaled hitting time to $H(y)$.

The solution of $H(y)=\tau$ is $y_\tau=(B/[K(1-e^{-pB\tau})])^\nu>y_*$. The scalar dynamics are ordered in $u\in[0,\pi]$ (zero and $\pi$ are fixed). For arbitrary fixed $y_-\in(y_*,y_\tau)$ and $y_+>y_\tau$, starts at $wy_-$ are late and those at $wy_+$ are timely for sufficiently small $\alpha$. The whole late-start mass is consequently between $wy_-/\pi$ and $wy_+/\pi$, because $u$ is uniform on $[0,\pi]$. Letting $y_\pm\to y_\tau$ proves~\eqref{eq:periodicexacttime}. For $\alpha=0$ use $w=T^{-\nu}$ and rescale time by $1/T$. The limiting drift is $Ky^{p+1}$, the same compact-crossing and tail arguments apply with discrete step $\eta/T$, and the limiting escape time is $y^{-p}/(pK)$. The probability coefficient follows by the same squeeze. Finally independence gives vector late mass $1-(1-P_1)^n$ and the stated limit. This proof holds for step sizes varying across problem instances but fixed during each run.
\end{proof}

For the reference, obtaining all $n$ phases to a fixed angular accuracy with failure probability at most $\delta\in(0,1/2)$ requires time $\Theta_{K,\varepsilon}((n/\delta)^{2K-2})$ in the large-$n/\delta$ regime. With unknown Fisher-preserving perturbations, a distortion of order $(\delta/n)^{2K-2}$ is already at the boundary of feasibility regardless of training time. The explicit transition in~\eqref{eq:periodicexacttime} identifies the time scale $1/\alpha$ on which the permanent failure floor emerges. These are guarantees for specified gradient algorithms with fixed angular accuracy, rather than lower bounds for arbitrary inversion. Direct inversion remains linear-time. Classical analyses of bottleneck scaling near degenerate equilibria give the relevant dynamical precedent \citep{kuehn2009scaling}; here the time distribution and its perturbation floor are tied to exactly matched Fisher fields and a fixed measurement construction.

\pdfbookmark[1]{Static measurement noise and the probability of trapping}{suboutline-periodic_noise-1}
\subsection{Static measurement noise and the probability of trapping}\label{app:periodicnoise}
A perturbation of the measurement Gram can create a shallow local minimum near the antipode. Noise in the observed readings can either create such a minimum or eliminate it by tilting the loss. The two effects have different scales.

\begin{theorem}[Joint noise and distortion law]\label{thm:periodicnoise}
Use the periodic reference $G_0$ in Theorem~\ref{thm:periodic}, with $K\ge3$, $p=2K-2$, and $\nu=1/p$. Let $G=G_0+D$ have the same Fisher field, with $\|D\|_{\rm op}\le\alpha$. Observe a single vector $Y=G^{1/2}\Phi(e)+\sigma Z$, where $Z\sim\mathcal N(0,I_{2Kn})$ is independent of the uniform initial phases. Train on $\ell(x)=\|G^{1/2}\Phi(x)-Y\|^2/2$, by flat-torus gradient flow or fixed-step gradient descent with $0<\eta\le\eta_K'$ for a constant depending only on $K$. The noise is fixed throughout training. For fixed $0<\varepsilon<\pi/2$, call a coordinate unsuccessful if the limsup of its angular error exceeds $\varepsilon$. Let $\beta=\alpha+\sigma$ and
\[
 q(\alpha,\sigma)=\beta^\nu\min\{1,\beta^{1+\nu}/\sigma\},
\]
with the minimum interpreted as one at $\sigma=0$ and $q(0,0)=0$. For all sufficiently small nonnegative $\alpha,\sigma$, uniformly in the target, dimension and allowed step sizes,
\[
 \sup_D\Pr\{\text{some coordinate unsuccessful}\}
 =\Theta_{K,\varepsilon}(\min\{1,nq(\alpha,\sigma)\}).
\]
The same order holds if the supremum requires equal trace and all directional energies through order $K-2$ to match. Moreover the supremum of the expected average of the coordinatewise squared limsup errors is $\Theta_{K,\varepsilon}(q(\alpha,\sigma))$. For $\sigma>0$ the experiments have identical Fisher field $\sigma^{-2}J_x^\top G_0J_x$.
\end{theorem}

\begin{proof}
The mixed-block argument in Theorem~\ref{thm:periodicrigidity} makes $G$ block diagonal, so its positive square root is block diagonal as well. It suffices to consider a scalar phase, with feature vector $\gamma(t)=(\cos jt,\sin jt)_{j=1}^K$. The notation below suppresses the block index. Constants may depend on $K,\varepsilon$, but not on the target $e$, the block, or $\alpha,\sigma,\eta$. On the antipodal arc write $x=e+\pi+u$. The velocity (negative gradient) is
\[
 f(u)=f_0(u)+d(u)+\sigma\langle Z,G^{1/2}\gamma'(e+\pi+u)\rangle,
\]
where $f_0(u)=-h_b(\pi+u)$ and $\|d\|_{C^1}\le C\alpha$ by boundedness of the features and their derivatives. The reference satisfies $f_0(u)=Ku^{p+1}+O_K(u^{p+3})$ and $f_0'(u)\ge c|u|^p$ on a sufficiently small fixed arc $|u|\le\rho$. Put $A=\langle Z,G^{1/2}\gamma'(e+\pi)\rangle$. Its variance is $M_K$ by Fisher equality. Decompose $Z$ along the unit vector $G^{1/2}\gamma'(e+\pi)/\sqrt{M_K}$ and its orthogonal complement $Z_\perp$. The scalar $A$ and $Z_\perp$ are independent, and $R=1+|A|+\|Z_\perp\|$ is comparable to $1+\|Z\|$ uniformly. The random velocity term and its first two derivatives are bounded by $C\sigma R$.

\paragraph{Localization of unsuccessful starts.} Work first on $\beta R\le c_0$ with a sufficiently small constant $c_0>0$. On a fixed target arc of radius less than $\varepsilon/2$, the velocity has derivative bounded above by a negative constant and points inward at its endpoints. It therefore has a unique zero there. On the compact complement of the target and antipodal arcs, the reference velocity is bounded away from zero and points toward the target; this sign persists. On the antipodal boundaries the perturbed velocity points outward. Choose $\eta_K'$ so that all discrete lifts $x\mapsto x+\eta f(x-e-\pi)$ on this event are strictly increasing (the global derivative is uniformly bounded). The same arcs are invariant in the appropriate direction under flow and the increasing lift. To see the discrete assertion, the endpoint images have the prescribed signs and cannot cross the fixed point in the target arc or any fixed point in the antipodal arc. The latter arc has at least one fixed point by opposite boundary signs. A trajectory between two consecutive fixed points of the lift is monotone and bounded, so converges to a fixed point; the same is true in flow. The velocity is a nonzero trigonometric polynomial, with finitely many zeros, since its signs are fixed on the connecting arcs. An antipodal zero with positive velocity derivative repels both sides in flow and in the increasing discrete map, so its basin has zero measure. Thus positive conditional failure mass requires an antipodal zero $u_*$ with $f'(u_*)\le0$.

The derivative estimate implies $|u_*|\le C(\beta R)^\nu$. Since $f(u_*)=0$, subtracting the value at zero gives
\begin{equation}\label{eq:noiseband}
 |d(0)+\sigma A|=|f(0)|\le C(\beta R)^{1+\nu}.
\end{equation}
Indeed the reference term at $u_*$ has size $O(|u_*|^{p+1})$ and the remaining terms differ from their values at zero by at most $C\beta R|u_*|$. Whenever~\eqref{eq:noiseband} holds, the estimate
\[
 |f(u)-f_0(u)|\le C(\beta R)^{1+\nu}+C\beta R|u|
\]
shows that $f(u)$ has the outward reference sign for $C_1(\beta R)^\nu\le|u|\le\rho$, for a sufficiently large constant $C_1$. Reduce $c_0$ if necessary so that this threshold lies inside the arc. These starts move out of the antipodal arc toward the target, and monotonicity of the discrete lift ensures they cannot jump across the target fixed point. The conditional unsuccessful mass is therefore bounded by $C(\beta R)^\nu$ times the indicator of~\eqref{eq:noiseband}.

\paragraph{Averaging over the measurement noise.} For $\sigma>0$ and integer $k\ge1$, on $k\le R<k+1$, condition~\eqref{eq:noiseband} restricts $A$ to an interval of length $C(\beta(k+1))^{1+\nu}/\sigma$, centered at $-d(0)/\sigma$. Uniformly over interval centers, the probability of this restriction together with $R\ge k$ is at most
\[
 C e^{-ck^2}\min\{1,(\beta(k+1))^{1+\nu}/\sigma\}.
\]
For large $k$, split $R\ge k$ into $|A|\ge(k-1)/2$ or $\|Z_\perp\|\ge(k-1)/2$. The first event uses the Gaussian density restricted to its tails (and the Gaussian tail probability); the second uses independence and the Gaussian norm tail in fixed dimension $2K-1$. Enlarging $C$ covers bounded $k$. Summing the conditional basin bound over these shells gives $C\beta^\nu\min\{1,\beta^{1+\nu}/\sigma\}$, since all fixed powers of $k+1$ are summable against $e^{-ck^2}$. For $\sigma=0$ discard the band restriction. The exceptional probability $\Pr(\beta R>c_0)\le Ce^{-c/\beta^2}$ is of smaller order than $q$, because $\sigma\le\beta$ and $q\ge\beta^{2\nu}$ when $0<\beta<1$. This proves the upper bound for each coordinate. For $\beta=0$ use the reference result directly.

\paragraph{Matching construction.} Use the repeated diagonal perturbation of Theorem~\ref{thm:periodic}; it obeys all stronger matching constraints. In that design $d(u)=-\alpha Bu+O_K(\alpha u^3)$, where $B=\sum_j j^2|v_j|>0$. Write $A'=\langle Z,G^{1/2}\gamma''(e+\pi)\rangle$. The vectors defining $A$ and $A'$ are orthogonal since $G$ is diagonal with equal weights on each sine-cosine pair. The variance of $A'$ is bounded above and below by positive constants uniformly for small $\alpha$, and the two Gaussian coordinates are independent of the remaining orthogonal components. Put $w=\beta^\nu$. Consider the event
\[
 -b_2\le A'\le-b_1,\qquad
 |A|\le a_0\min\{1,\beta w/\sigma\},\qquad
 \|Z_{\rm rem}\|\le C_2,
\]
with fixed $b_2>b_1>0$, $C_2>0$ and small $a_0>0$. At $\sigma=0$ the same event may be imposed with minimum one. The event has probability at least $c\min\{1,\beta^{1+\nu}/\sigma\}$ by independence and the uniform variance bounds. Its noise norm is bounded. At $u=\pm sw$ with a fixed small $s>0$, the velocity divided by $\beta w$ is
\[
 K(\pm s)^{p+1}+\frac{-\alpha B+\sigma A'}{\beta}(\pm s)
 +\frac{\sigma A}{\beta w}+O_K(w),
\]
where the remainder is uniform on the event (by the reference, deterministic perturbation and noise Taylor expansions). The coefficient of the linear term is at most $-\min(B,b_1)$. Choose $s$ so that $Ks^p<\min(B,b_1)/4$ and then choose $a_0< s\min(B,b_1)/4$. For sufficiently small $\beta$, the velocity is strictly inward at both endpoints of $[-sw,sw]$. Flow preserves this interval, and so does the increasing discrete lift because the endpoint images lie in it: they move inward and preserve their order. The interval is at angular distance greater than $\varepsilon$ from the target. Uniform starts in it therefore fail, with conditional probability $sw/\pi$. Multiplication by the event probability proves the lower bound $cq$ in one coordinate, including the noiseless case. The same event works at every target because harmonic rotations preserve the Gaussian law. Independence for the repeated design gives the vector lower bound from $1-(1-cq)^n\ge(1-e^{-1})\min\{1,ncq\}$; the union bound gives the vector upper bound.

Finally, on the good event a coordinate converging to the target-arc zero has angular error at most $C\sigma\|Z\|$. This follows from the derivative bound there and the fact that the noiseless velocity at the target is zero even after changing the Gram. All remaining errors are bounded by $\pi$. The upper bound on unsuccessful mass and the exceptional-event probability thus give expected squared limsup error at most $C(\sigma^2+q)\le C'q$. The trapping event in the matching construction has error bounded below by a positive constant and probability at least $cq$, which proves the matching mean bound.
\end{proof}

In the unperturbed design the noisy terminal failure scale is $\sigma^{2\nu}$, whereas the noiseless perturbed design has scale $\alpha^\nu$. The crossover for the latter occurs when $\sigma$ reaches order $\alpha^{1+\nu}$: beyond this scale a generic noise-induced tilt eliminates the shallow competing minimum. The result concerns a fixed random objective. Dynamic pitchfork bifurcations with additive temporal noise have a different pathwise theory \citep{berglundgentz2002pitchfork}. Global estimation bounds for periodic loss \citep{basubresler2000periodic} address estimator error; here the probability arises from the basin of a specified optimizer. A direct inversion baseline first forms $G^{-1/2}Y$ and reads the argument of the first harmonic in each coordinate. Its fixed-accuracy failure probability per coordinate is at most $Ce^{-c_\varepsilon/\sigma^2}$, and its mean squared angular error is $O_K(\sigma^2)$: the inverted noise has covariance $\sigma^2G^{-1}$ with bounded operator norm, and on the event that its first-harmonic norm is below $1/2$ the angle error is bounded by twice that norm. The complement has a Gaussian tail. Hence the polynomial error law describes the specified training dynamics, even though efficient statistically accurate inversion is available.

\pdfbookmark[1]{A coupled model with macroscopic error at vanishing distortion}{suboutline-coupled_phases-1}
\subsection{A coupled model with macroscopic error at vanishing distortion}\label{app:coupledphases}
The periodic reference in Theorem~\ref{thm:periodic} has a degenerate repelling point at the antipode. Its vanishing average error bound is not uniform over reference landscapes. An interior bottleneck can instead turn into a trapping boundary, as in Proposition~\ref{prop:conditionalgeometry}. We give a coupled Fourier model where this change affects a positive fraction of coordinates, even with a constant, nonsingular Fisher field and uniformly bounded measurement weights.

\begin{theorem}[Coupled phase separation]\label{thm:coupledphases}
For every $n\ge3$ there is a fixed feature map $\Phi_n:\mathbb T^n\to\R^{42n}$ and, for every $0<a<1/100$, two diagonal Grams $G_+(a),G_-(a)$ independent of the target. They satisfy
\begin{align*}
 \tfrac1{200}I&\preceq G_\pm(a)\preceq5I,&
 \|G_+(a)-G_-(a)\|_{\rm op}&=12a,\\
 I_{G_+}(x)&=I_{G_-}(x)=27I_n,&
 \tr G_+(a)&=\tr G_-(a)=35n/2.
\end{align*}
Both experiments identify every phase vector. The two noiseless least-squares objectives are nonseparable on the cycle graph. For every target $e\in\mathbb T^n$, gradient flow and flat-torus gradient descent with any fixed $0<\eta\le1/54$ converge almost surely from uniform initialization. The reference $G_+$ recovers $e$ almost surely. In $G_-$ the number of incorrectly recovered coordinates is binomial with parameters $n,p(a)$, where $p(a)\to1/3$ as $a\downarrow0$. Every incorrect coordinate has angular error $b(a)\to2\pi/3$. In particular, for any $a_n\downarrow0$ within the stated range, the limiting normalized squared angular error satisfies
\[
 \frac1n\sum_{i=1}^n\operatorname{dist}_{\mathbb T}(x_{\infty,i},e_i)^2
 \ \xrightarrow[n\to\infty]{\mathbb P}\ \frac{4\pi^2}{27}.
\]
The probability and error statements are uniform in the target. The same conclusion holds for natural gradient flow, since the Fisher matrix is a constant multiple of the identity.
\end{theorem}

\begin{proof}
Write $w=(6,3,1)$, $v=(5,-8,3)$ and $w_j(s)=w_j+s v_j$ for $s=\pm a$. All weights are positive for $|s|<1/100$. Their sum is $W=10$ and their second frequency moment is $M=27$, independent of $s$. Define
\[
 A_s(t)=\sum_{j=1}^3w_j(s)(1-\cos jt),\qquad h_s(t)=A_s'(t).
\]
The feature map consists of the real sine-cosine pair for each of the following frequencies: $j \mathbf e_i$ for $1\le j\le3$, and $j \mathbf e_i\pm k \mathbf e_l$ for every undirected edge $\{i,l\}$ of the $n$-cycle (choose one orientation per edge), $1\le j,k\le3$. Here $\mathbf e_i$ denotes the $i$th standard basis vector. There are $3n+18n$ frequencies, hence $42n$ scalar readings. Assign both entries of each pair the same Gram weight. For a unary frequency use $(1-2cW)w_j(s)$; for either mixed frequency use $cw_j(s)w_k(s)/2$, where $c=1/80$. The observation matrix is the positive square root of this diagonal Gram. The first unary harmonic determines each phase exactly in the absence of noise.

For a frequency $k$, the two-entry Jacobian contributes its Gram weight times $kk^\top$ to Fisher information, at every parameter. The two signs on each edge cancel the off-diagonal entries and contribute $cWM$ to each endpoint diagonal after summing harmonics. The unary contribution is $(1-2cW)M$, and each vertex has two incident edges, giving $M I_n$. The trace is twice the sum of frequency weights, namely $2n[(1-2cW)W+cW^2]=35n/2$. The lowest scalar weight is at least $c(0.97)^2/2>1/200$; the largest is less than $5$. For the two unary weight sets the largest difference is $2a(1-2cW)\max_j|v_j|=12a$. Each mixed difference is $ca|v_jw_k+w_jv_k|\le 96ca<12a$. These diagonal bounds also imply vanishing relative distortion, uniformly in $n$.

Let $t_i=x_i-e_i$ denote the angular error relative to the target. Using $\cos(u+z)+\cos(u-z)=2\cos u\cos z$, the exact noiseless half squared residual becomes
\begin{equation}\label{eq:coupledphaseobjective}
 \ell_s(t)=\sum_i A_s(t_i)-c\sum_{\{i,l\}}A_s(t_i)A_s(t_l).
\end{equation}
In particular it is nonseparable: its mixed derivative on each edge is $-c h_s(t_i)h_s(t_l)$ and is not identically zero. The loss gradient is
\[
 \partial_i\ell_s(t)=b_i(t)h_s(t_i),\qquad
 b_i(t)=1-c\sum_{l\sim i}A_s(t_l)\in[1/2,1],
\]
where $0\le A_s\le2W$ gives the uniform bounds. Thus each coordinate moves in the direction of its scalar descent while its speed depends on its neighbors.

The scalar derivative admits the exact factorization $h_s(t)=\sin t\,Q_s(\cos t)$ with
\[
 Q_s(z)=(12+36s)z^2+(12-32s)z+3-4s.
\]
Its discriminant is $-1008s+1600s^2$. For $s=a$ it is negative and the leading coefficient is positive, so $h_a(t)>0$ for $0<t<\pi$. For $s=-a$, $Q_{-a}(-1)=3-64a>0$, $Q_{-a}(-1/2)=-21a<0$, and $Q_{-a}(1)=27>0$. Its two roots $z_-< -1/2<z_+$ are strictly inside $(-1,1)$. Put $u(a)=\arccos z_+$ and $b(a)=\arccos z_-$. The derivative on $(0,\pi)$ is positive below $u(a)$, negative between $u(a)$ and $b(a)$, and positive above $b(a)$. Both roots tend to $-1/2$ as $a\downarrow0$.

For flow, the scalar zero sets are invariant coordinate hyperplanes by uniqueness, because the multipliers $b_i$ are positive. On each complementary interval the coordinate is monotone. Its limit must be an endpoint at which $h_s$ vanishes: otherwise its speed is bounded away from zero by continuity and the lower bound on $b_i$. For discrete descent, at each step freeze $b_i\in[1/2,1]$ at its current value. The scalar lift $u\mapsto u-\eta b_i h_s(u)$ has derivative at least $1-\eta M\ge1/2$, since $|h_s'|\le M$. It fixes every scalar zero. Hence each step stays in the same interval and is monotone in the appropriate direction. The lower bound on $b_i$ again forces convergence to the attracting endpoint. This argument does not require independence of the coordinate trajectories.

Except for the measure-zero initialization at scalar repellers, in the plus design every coordinate reaches zero. In the minus design a coordinate reaches zero if its initial angular distance is less than $u(a)$; otherwise it reaches a phase with angular distance $b(a)$. Independent uniform initial coordinates therefore yield the binomial count with $p(a)=1-u(a)/\pi\to1/3$. The normalized error is $b(a)^2$ times the erroneous fraction. Its variance is at most $\pi^4/(4n)$, which proves the stated convergence for any sequence $a_n$. Translation invariance makes all arguments independent of the target. Natural gradient flow merely rescales time by $1/M$.
\end{proof}

The limiting scalar reference at $s=0$ has an interior double zero of its derivative at $t_0=2\pi/3$. For $s=a>0$ the passage is slow: near $t_0$, $h_a(t)\asymp (t-t_0)^2+a$, uniformly for sufficiently small $a$. This follows by Taylor expansion of $Q_s$ at $-1/2$ and the positivity of $\partial_s Q_s$ there. The passage time across a fixed sufficiently small neighborhood has order $a^{-1/2}$, by integrating the reciprocal velocity and using $1/2\le b_i\le1$. The saddle-node bottleneck scaling is classical \citep{kuehn2009scaling}. Here both sides of the bifurcation are realized by Gaussian experiments with identical Fisher information and trace. The reference varies with $a$ and its bottleneck margin vanishes. The construction does not contradict fixed-reference stability or the fixed periodic reference's vanishing average-error bound. The mixed features couple velocities, but basin selection still factors by coordinates; collective propagation of individual errors is a separate question.

\paragraph{A perturbation that removes the scalar sign factorization.} The macroscopic error persists if the adverse gradient no longer factors into scalar signs. Put $B(t)=\sum_jv_j(1-\cos jt)$ and add $\rho a\sum_{\{i,l\}}B(t_i)B(t_l)$ to $\ell_{-a}$, with $\rho=1/1000$. This is realized by subtracting $\rho a v_jv_k/2$ from each of the two mixed-frequency weights on an edge, since $\sum_jv_j=0$. The total trace and Fisher field are unchanged: both the zeroth and second moments of $v$ vanish. The weight bounds in the theorem remain valid (the extra change is at most $0.032a$ per weight), and the maximal Gram difference from the plus design is still $12a$. At $t_i=t_0$ the gradient component is $aB'(t_0)[-b_i+\rho\sum_{l\sim i}B(t_l)]<0$, since $B'(t_0)=21\sin t_0>0$, $|B|\le16$, and $b_i\ge1/2$. At $t_i=2\pi-t_0$ the sign reverses. Thus each coordinate initialized in $[t_0,2\pi-t_0]$ remains there regardless of its neighbors. For discrete descent the scalar update with neighbors held fixed is increasing, since $|B''|\le64$ and the diagonal second derivative of the new loss is bounded in magnitude by $27+32\rho a\cdot64<28$. The inward endpoint signs then imply the same invariance. The number of such starts is binomial with parameters $n,1/3$, and their squared angular errors remain at least $t_0^2$ at every time. Consequently the infimum of the normalized squared angular error over training time is at least $4\pi^2/27-o_{\mathbb P}(1)$. At the former scalar repeller $u(a)$, the sign of the new gradient depends on its neighbors: $B'(u(a))$ is nonzero for sufficiently small $a$, and $B(0)=0$, $B(t_0)=-9/2$, $B(\pi)=16$. This variant removes the scalar sign factorization, although the proof of macroscopic error still uses an invariant slab rather than propagation from rare initial failures.

\pdfbookmark[1]{Fixed-reference stability on bounded-degree graphs}{suboutline-sparse_fisher-1}
\subsection{Fixed-reference stability on bounded-degree graphs}\label{app:sparsefisher}
The product model forbids new cross-coordinate interactions. Mixed Fourier features allow such interactions, but equality of the Fisher field still limits their range. This restriction gives a sharp recovery law for a fixed coupled reference.

\begin{lemma}[Locality of the Fisher nullspace]\label{lem:fisherlocality}
Let $\Lambda\subset\mathbb Z^n\setminus\{0\}$ be finite and symmetric under sign, and use one real sine--cosine pair per $\{a,-a\}\subset\Lambda$. On the graph $H$ whose vertices are the coordinates, join any two distinct vertices appearing in a common frequency support. If a real symmetric Gram perturbation $D$ satisfies $J_x^\top D J_x=0$ for every $x$, the block between frequency pairs $a,b$ is zero whenever the graph distance between their supports is greater than two (including infinite distance).
\end{lemma}
\begin{proof}
Write $z_a=\exp(\mathrm i a^\top x)$ for every signed frequency. There is an invertible complex blockwise change of basis $z=U\Phi(x)$; set $C=U^{-\top}DU^{-1}$, a complex symmetric matrix. The coefficient of frequency $s$ in the $(i,j)$ entry of $J_x^\top DJ_x$ is
\begin{equation}\label{eq:localfourier}
 -\sum_{u+v=s}u_i v_j C_{uv}=0.
\end{equation}
Choose $i\in\operatorname{supp}a$, $j\in\operatorname{supp}b$ and $s=a+b$. A term with $u_i v_j\ne0$ cannot have $u$ meet the support of $b$ or $v$ meet that of $a$, because each support is a clique. Since the supports of $a,b$ are disjoint, $u=a$ on the first support and $v=b$ on the second. Any additional nonzero coordinate of $u$ must be canceled by $v$ and hence be adjacent to both $i$ and $j$, which is impossible at distance greater than two. The same applies to $v$. Thus the only surviving term is $-a_i b_j C_{ab}$, and $C_{ab}=0$. Applying the argument to both signs and changing basis proves the block assertion.
\end{proof}
The distance bound is exact in general. On a path $i$--$l$--$j$ with frequencies including $a=e_i$, $b=e_j$ and $a+k e_l,b-k e_l$ for $k=\pm1,\pm2$, set $C_{ab}=1$ and $C_{a+k e_l,b-k e_l}=w_k$ with $w_{\pm1}=-2/3$, $w_{\pm2}=1/6$. Include transposes and simultaneous negatives with the same values, and set other entries to zero. The identities $\sum w_k=-1$, $\sum k w_k=\sum k^2 w_k=0$ cancel the whole symmetric derivative tensor at frequencies $\pm(a+b)$. This defines a real symmetric $D=U^\top C U$ with a nonzero block between the two endpoint unary frequencies. Small multiples preserve positive definiteness about any positive definite reference.

\begin{theorem}[Sharp coupled phase stability]\label{thm:sparsefisher}
Fix $K\ge3$ and a maximum graph degree $\Delta\ge1$. For any simple graph $H$ on $n$ vertices of maximum degree at most $\Delta$, use the real sine--cosine pairs for the frequencies $j e_i$ and $j e_i\pm k e_l$ on each edge $\{i,l\}$, $1\le j,k\le K$ (one orientation per edge). Here $e_i$ denotes the coordinate basis vector. Put $b_j=\binom{2K}{K-j}$, $W=\sum_j b_j$, $c=1/(4\Delta W)$. Define the diagonal reference Gram $G_0$ by unary pair weights $(1-c\deg(i)W)b_j$ and mixed pair weights $c b_j b_k/2$. The reference is independent of the perturbation size. All Grams considered are $G_0+D$ with real symmetric $D$, $\|D\|_{\rm op}\le\alpha$ and $J_x^\top DJ_x=0$ everywhere, for $0\le\alpha\le\alpha_0(K,\Delta)$.

At every target $e$ and from independent uniform phases, let $u_i(t)=\operatorname{dist}_{\mathbb T}(x_i(t),e_i)$, $\mathcal E(t)=n^{-1}\sum_i u_i(t)^2$, and $p=2K-2$. For gradient flow and sufficiently small fixed positive gradient steps on the flat torus (time $t=k\eta$ for the discrete algorithm), at every deadline $T\ge0$ in flow or on the discrete time grid,
\begin{align}
 \sup_D\mathbb E\sup_{t\ge T}\mathcal E(t)
 &\asymp_{K,\Delta} \left(\alpha+\frac{1}{1+T}\right)^{1/p},\label{eq:coupledmse}\\
 \sup_D\Pr\{\sup_{t\ge T}\max_i u_i(t)>\varepsilon\}
 &\asymp_{K,\Delta,\varepsilon}\min\left\{1,n\left(\alpha+\frac{1}{1+T}\right)^{1/p}\right\},\label{eq:coupledtime}
\end{align}
where $0<\varepsilon<\pi$ is fixed. The constants are uniform in $H,n,e$ and the admissible step sizes. Both lower bounds hold even with equal trace imposed. The bounds hold also for error at the deadline, without the time supremum. In particular, the worst expected limiting upper mean squared error has order $\alpha^{1/p}$, including the value zero at $\alpha=0$.
\end{theorem}
\begin{proof}
Set $t_i=x_i-e_i$ modulo $2\pi$, and $A(t)=\sum_j b_j(1-\cos jt)$. Summing both signs of the mixed frequencies gives reference loss
\begin{equation*}
 L_0(t)=\sum_i A(t_i)-c\sum_{\{i,l\}\in H}A(t_i)A(t_l).
\end{equation*}
The reference descent velocity is $-m_i(t)A'(t_i)$, where $m_i=1-c\sum_{l\sim i}A(t_l)\in[1/2,1]$ because $0\le A\le2W$. Its Fisher matrix is $M_K I_n$, $M_K=\sum_j j^2b_j$: mixed off-diagonal contributions cancel between signs and their diagonal contributions restore the precision removed from the unary weights. All reference weights have positive lower and finite upper bounds depending only on $K,\Delta$ (if the edge set is empty only unary weights occur). Small perturbations therefore preserve positive definiteness and global identification by the unary first harmonics.

Write the perturbation of the velocity as $d_i(x)=-[J_x^\top D(\Phi(x)-\Phi(e))]_i$. By Lemma~\ref{lem:fisherlocality}, each row of $D$ has at most $C_{K,\Delta}$ nonzero entries: each frequency uses at most two adjacent vertices, and only pairs at support distance at most two can interact. Each entry has absolute value at most $\alpha$. It follows by differentiating this finite local sum that $|d_i|\le C\alpha$, all its first partial derivatives have absolute value at most $C\alpha$, and it depends only on coordinates at graph distance at most four from $i$ (and the fixed target). All diagonal derivatives of the full velocity are bounded by a common constant. Here and below constants may depend on $K,\Delta$ only. Choose a step bound $\eta_0\le1$ such that every scalar frozen-neighbor update $t_i\mapsto t_i+\eta\dot t_i$ is strictly increasing as a lift on the real line for $0<\eta\le\eta_0$.

We prove the upper bounds using a scale $0<\delta\ll1$ with $\alpha\le\delta$. Define
\begin{equation*}
 h_0=H_0\delta^{1/(p+1)},\quad h_1=\delta^{1/p},\quad b=\delta^{1/[p(p+1)]},
\end{equation*}
where $H_0$ is a sufficiently large constant and $\delta$ is small enough that $b>2h_0$. From the binomial identity in Theorem~\ref{thm:periodic}, $A'(t)=K2^{K-1}\sin t(1+\cos t)^{K-1}$. Its magnitude on $0<|t|<\pi$ is comparable to $|t|(\pi-|t|)^{p+1}$. Thus on $B\delta\le u_i\le\pi-h_0$, for sufficiently large constants $B,H_0$, the perturbed velocity still points inward with magnitude at least $c_0 u_i(\pi-u_i)^{p+1}$, for some $c_0>0$. Both the safe interval $u_i\le\pi-h_0$ and the small interval $u_i\le B\delta$ are invariant, uniformly in all neighbors; for discrete steps the frozen-neighbor increasing map and inward endpoints give invariance. For a start $u_i\le\pi-a$ with $a\ge h_0$ and $a\le1$, entry to $u_i\le B\delta$ takes at most $C(a^{-p}+\log(1/\delta))$ physical time. In flow this follows by integrating the reciprocal drift. In descent, until entry the iterate moves toward the small interval without jumping across it (monotonicity of the frozen map). In the antipodal half the distance from the antipode increases by at least $\eta c_1 y^{p+1}$ at distance $y$. On a dyadic interval $[y,2y]$ at most $1+C y^{-p}/\eta$ steps are needed to leave it. Summation gives $C(a^{-p}+\eta\log(1/a))$ physical time. In the target half the distance decreases by at least $\eta c_2 u_i$, giving the logarithmic term. These estimates also cover starts inside the small interval.

Only coordinates initially in $u_i>\pi-h_0$ require further analysis. For each such coordinate $i$, exclude the event that some other vertex within distance four of $i$ starts in $u_l>\pi-b$. Its probability, including the requirement on $i$, is at most $C h_0 b=C\delta^{1/p}$ by independence and the bounded number of neighbors. Otherwise all these other coordinates enter and stay in $u_l\le B\delta$ by a common time $T_0=C(b^{-p}+\log(1/\delta))\le C'\delta^{-1/(p+1)}$, rounded up to a grid time for descent. The coordinate $i$, in signed antipodal coordinates $z=t_i-\pi$ reduced near zero, remains in $|z|\le2h_0$ up to $T_0$: while there its speed (or displacement divided by step) is bounded by $C\delta$, so the total displacement is at most $C\delta T_0=O(\delta^{p/(p+1)})=O(h_1)=o(h_0)$. This also proves the claim at a possible first exit step.

Freeze all other coordinates at their targets and denote the resulting scalar velocity of $i$ in the antipodal chart by $f(z)$. This is a deterministic function of $D,e,i$. After $T_0$, while $|z|\le2h_0$, the actual velocity differs from $f(z)$ by at most $\rho=C\delta^2$: the local perturbation changes by at most $C\alpha\delta$ by its first derivative bounds, and the reference multiplier differs from one by at most $C\delta^2$ since $A(t_l)=O(t_l^2)$ near zero. This argument applies at each discrete step as well. In the frozen reference the velocity $-A'(\pi+z)$ has derivative bounded below by $c_3|z|^p$ on a fixed neighborhood of zero. Since the derivative of the frozen perturbation has magnitude at most $C\alpha$, for $-2h_0\le z_1<z_2\le2h_0$,
\begin{equation}\label{eq:frozencompare}
 f(z_2)-f(z_1)\ge c_4(z_2-z_1)^{p+1}-C\delta(z_2-z_1).
\end{equation}
Indeed the integral of $|z|^p$ over an interval of length $s$ is at least $s^{p+1}/(2^p(p+1))$. At the two ends of the chart the frozen velocity is strictly outward with magnitude exceeding $\rho$, by the choice of $H_0$. The set $S=\{z:|f(z)|\le\rho\}$ in this chart is nonempty and compact. Its interval hull $[z_-,z_+]$ has length at most $C h_1$ by~\eqref{eq:frozencompare}: if its length $s$ exceeded a large multiple of $h_1$, the right-hand side would exceed $2\rho$ since $\delta^{1+1/p}\gg\delta^2$. For $z\ge z_++C h_1$ within the chart, the same inequality with $z_1=z_+$ gives $f(z)-\rho\ge c_5(z-z_+)^{p+1}$; for $z\le z_--C h_1$ the symmetric outward estimate holds. Choose the padding constant sufficiently large. Therefore a coordinate outside the padded hull at time $T_0$ exits the chart in physical time at most $C h_1^{-p}=C\delta^{-1}$, by reciprocal integration or the same dyadic-step estimate. At exit it is safely away from the antipode (the step displacement in the chart is $O(\eta\delta)$); it then enters and stays in the small target interval in an additional $C(h_0^{-p}+\log(1/\delta))$ time. If a padded endpoint lies outside the chart there are simply no starting points on that side to consider.

The initial coordinate could be exceptional only if its local neighbor event occurred or its signed antipodal initial value belonged to the deterministic padded hull enlarged by $C\delta T_0$ on each side. The latter interval has length $O(h_1)$ by the displacement estimate. Each coordinate thus has probability at most $C\delta^{1/p}$ of failing to satisfy $u_i(t)\le B\delta$ for every $t\ge C_*\delta^{-1}$, with all constants independent of the graph and dimension. Summation and the union bound yield respectively $C(\delta^{1/p}+\delta^2)$ for the expected supremum of the normalized squared error and $\min(1,C n\delta^{1/p})$ for the probability of any late coordinate error above $\varepsilon$ when $B\delta<\varepsilon$. For a given sufficiently large deadline take $\delta=\max(\alpha,2C_* /(1+T))$, increasing $C_*$ to absorb time rounding. If this is not sufficiently small, the claimed upper bounds follow from the trivial bounded error and probability. This proves the upper bounds for all deadlines, including the terminal assertion by taking $T\to\infty$ and using bounded convergence of the decreasing time suprema.

For lower bounds first take $D=0$. An initial antipodal distance $|z(0)|\le c_6(1+T)^{-1/p}$ stays within twice this distance up to $T$, because the magnitude of the reference velocity is at most $C|z|^{p+1}$ near the antipode. Integrating, or summing step displacements before a possible first doubling, proves the assertion for $c_6$ small enough. Choose $2c_6<\pi-\varepsilon$. This independent initial-coordinate event has probability comparable to $(1+T)^{-1/p}$, and gives a fixed positive squared error at the deadline. Its union over the $n$ coordinates gives the required time-dependent lower probability.

Next replace every $b_j$ in the design by $b_j+\beta v_j$, with the normalized signed barycentric weights $v_j$ of Theorem~\ref{thm:periodic}. The identities $\sum_j v_j=\sum_j j^2v_j=0$ preserve $W$ and $M_K$, so both the Fisher field and trace $2(nW-c|E(H)|W^2)$ remain equal. The operator-norm change is at most $C\beta$; choose $\beta=\alpha/C$ and take $\alpha_0$ small for positivity. The resulting loss has the same positive multiplier form. The scalar antipodal basin in Theorem~\ref{thm:periodic} has initial mass $\Theta_K(\beta^{1/p})$. Its endpoints and the antipode are fixed in the coordinate even when neighbors move, and the multipliers are bounded below. The increasing frozen-neighbor step map preserves the interval, as does flow. These coordinates stay within $O(\beta^{1/p})$ of their antipodes for all time and converge to them. Their initial membership events are independent. This proves the distortion-dependent lower bounds for sufficiently small $\alpha$. For a fixed $\varepsilon$ arbitrarily close to $\pi$, extend the probability bound to the remaining admissible $\alpha$ by monotonicity of the supremum, using a constant depending on $\varepsilon$. Combining the two choices of $D$ gives~\eqref{eq:coupledmse}--\eqref{eq:coupledtime}. The same construction proves the terminal lower bound. No independence of the evolving coordinates was assumed in the upper bound.
\end{proof}

The mechanism of Lemma~\ref{lem:fisherlocality} is Fourier coefficient uniqueness, not a restriction imposed on the measurement matrix. The full matrix may be supplied without a sparsity assumption. The theorem uses that constraint together with the reference passage profile and independent starts. In particular, under the stated independent uniform initialization law, it excludes a macroscopic average error at vanishing distortion and sufficiently long deadlines in this fixed-reference family. Its result differs from global perturbation stability under gradient dominance \citep{cui2024iss}, since nonoptimal antipodal stationary points violate even a positive-definite gradient bound in terms of the loss. Recent Fourier embeddings of flat tori optimize global metric distortion using translation-invariant kernels \citep{heimendahl2026torus}; the locality statement here concerns the unrestricted real Gram at a fixed frequency dictionary. Neither conclusion addresses arbitrary coupled architectures or computational hardness of other inversion algorithms.

\pdfbookmark[0]{Appendix G. Which Directional Energies Are Fixed by Fisher Information?}{outline-directional_proof-1}
\section{Which Directional Energies Are Fixed by Fisher Information?}\label{app:directional}
\pdfbookmark[1]{Which Directions Does a Fisher Field Determine?}{suboutline-margins-1}
\subsection{Which Directions Does a Fisher Field Determine?}
Let $\phi$ be a differentiable map into a finite-dimensional Euclidean feature space. A sensor $a$ in a nonempty compact set $\mathcal U$ measures $\langle a,\phi(x)\rangle$ with independent Gaussian noise. A finite design $\mu$ assigns positive precisions to sensors, with total $C>0$. For a unit displacement $h$ in feature space, write $E_\mu(h)=\int e_h\,d\mu$, where $e_h(a)=\langle a,h\rangle^2$.

Fix the parameter set at which information is specified. Write $J_x$ for the derivative and $\mathcal F$ for the span on $\mathcal U$ of $1$ and all functions $a\mapsto\langle a,J_xv\rangle^2$ at those parameters and tangent vectors $v$. This space is finite-dimensional.
\begin{principle}[Directional information]\label{thm:directional}
Under the above hypotheses,
\begin{equation}\label{eq:momentgap}
 \max_{\mu\sim\nu}|E_\mu(h)-E_\nu(h)|
 =2C\inf_{f\in\mathcal F}\|e_h-f\|_\infty .
\end{equation}
Here $\mu\sim\nu$ means equal budget $C$ and equal Fisher matrices on the specified parameter set. Finite positive designs attain the maximum. In particular, all matched pairs agree on $E_\mu(h)$ if and only if $e_h\in\mathcal F$.
\end{principle}
Lemma 25 of \citet{han2018moment} gives this duality for polynomial moments on an interval. The same approximation argument applies to the continuous sensor functions measured by Fisher information (Appendix~\ref{app:directional}). The common numerical Fisher values can vary across pairs. A direction with nonzero approximation error need not change the least energy over the decoder's whole search set.

For example, let $\phi(t)=(t,t^2)$ with unit sensors in the plane and match information at $t=0$. Here $\mathcal F=\operatorname{span}\{1,a_1^2\}$. For the normalized secant $h=(1,1)/\sqrt2$ from $t=0$ to $t=1$, we have $e_h=1/2+a_1a_2$. The constant $1/2$ approximates this energy with error $1/2$. No better approximation exists because $a_\pm=(1,\pm1)/\sqrt2$ give the same value for every $f\in\mathcal F$. Spending $C$ on $a_+$ or on $a_-$ gives the same Fisher information $C/2$ and secant energies $C$ and zero.

\pdfbookmark[1]{The Range at Prescribed Information}{suboutline-margins-2}
\subsection{The Range at Prescribed Information}\label{sec:prescribed}
Suppose the cost and the numerical Fisher values are prescribed by a feasible linear functional $m$ on $\mathcal F$, with $m(1)=C$. Let $\mathcal P_m$ consist of the finite positive designs realizing $m$. For a continuous sensor function $g$ define its two envelopes
\begin{align*}
 \ell_m(g)&=\sup_{f\in\mathcal F,\ f\le g}m(f),\\
 u_m(g)&=\inf_{f\in\mathcal F,\ f\ge g}m(f).
\end{align*}
Let $\mathcal S$ be a nonempty compact set of normalized recovery directions (for example, the closure of the normalized feasible displacements of a convex decoder). Write $k_\mu=\min_{h\in\mathcal S}E_\mu(h)$.
\begin{principle}[Prescribed-Fisher recovery interval]\label{thm:prescribed}
For each $h$, the attainable directional energies form the closed interval $[\ell_m(e_h),u_m(e_h)]$. The attainable squared recovery margins $k_\mu$ form the closed interval $[k_-,k_+]$, with
\begin{align}
 k_-&=\min_{h\in\mathcal S}\ell_m(e_h),\label{eq:kminus}\\
 k_+&=\min_{\pi\in\mathcal P(\mathcal S)} u_m(e_\pi),\label{eq:kplus}\\[-2pt]
 e_\pi(a)&=\int_{\mathcal S}e_h(a)\,d\pi(h).\nonumber
\end{align}
Here $\mathcal P(\mathcal S)$ denotes probability measures on $\mathcal S$. Both endpoints admit finite sensor designs and the minimizing $\pi$ can be finitely supported. Envelope extrema need not be attained by $f$ on the whole sensor set.
\end{principle}
The lower endpoint tests the guarantee supplied by the prescribed information alone; the upper endpoint tests the best design compatible with it. The minimization over mixtures of directions in~\eqref{eq:kplus} is essential: separate maximizers of directional energy may not be compatible with one another. The proof uses generalized moment duality and minimax; Appendix~\ref{app:prescribed} gives a finite-dimensional argument, including boundary cases.

The exact invariance criterion at prescribed information uses a smaller sensor set. Choose a basis $(1,f_1,\ldots,f_r)$ of $\mathcal F$ and let $z(a)=(f_i(a))_{i=1}^r$, $b=(m(f_i)/C)_{i=1}^r$. Let $F_b$ be the smallest face of $\operatorname{conv}z(\mathcal U)$ containing $b$. Only sensors in $\mathcal U_b=z^{-1}(F_b)$ can occur. Appendix~\ref{app:prescribed} proves that $E_\mu(h)$ is invariant at $m$ exactly when $e_h|_{\mathcal U_b}\in\mathcal F|_{\mathcal U_b}$. Thus a boundary Fisher value can determine an energy that is not fixed by matching alone. Equations~\eqref{eq:kminus}--\eqref{eq:kplus} also characterize margin invariance by $k_-=k_+$, even when individual energies vary. Corollary~\ref{cor:facekernel} shows that a uniformly stable compatible design exists exactly when the orthogonal complement of the span of accessible sensors misses $\mathcal S$.

\pdfbookmark[1]{Proof of the directional-information theorem}{suboutline-directional_proof-1}
\subsection{Proof of the directional-information theorem}
We prove Theorem~\ref{thm:directional}. Let $E$ be a real finite-dimensional Euclidean feature space and $\mathcal U\subset E$ a nonempty compact sensor set. Each measurement with sensor $a$ has mean $\langle a,\phi(x)\rangle$ and precision $w>0$. Thus a finite design of cost $C$ is a measure $\mu=\sum_iw_i\delta_{a_i}$ of mass $C$. The parameters at which Fisher information is specified form any fixed subset of the domain of the differentiable model. For each such $x$ and tangent vector $v$, include $a\mapsto \langle a,J_x v\rangle^2$ in the spanning family of $\mathcal F$, together with the constant function. All these functions are restrictions of quadratics and constants in the sensor coordinates, so $\mathcal F\subset C(\mathcal U)$ is finite-dimensional and closed. Polarization shows that equality of the integrals of the spanning functions is equivalent to equal costs and equal Fisher matrices.

For any matched pair and any $f\in\mathcal F$, the difference in energies on $h$ is $\int(e_h-f)d(\mu-\nu)$. Its absolute value is at most $2C\|e_h-f\|_\infty$. For the converse let $d=\operatorname{dist}_\infty(e_h,\mathcal F)>0$. By separation in the quotient $C(\mathcal U)/\mathcal F$ and the representation theorem for linear functionals on continuous functions, a signed measure $\lambda$ of total variation one annihilates $\mathcal F$ and satisfies $\int e_h\,d\lambda=d$. The positive and negative parts each have mass $1/2$ because the constant function belongs to $\mathcal F$. Their multiples by $2C$ are a matched pair with difference $2Cd$. Each can be replaced by a finite positive measure with the same integrals on $\mathcal F+\operatorname{span}\{e_h\}$: the normalized moment vector is in the convex hull of the compact evaluation image, so Carath\'eodory's theorem applies. If $d=0$ the upper bound alone suffices and identical finite designs attain zero. This proves~\eqref{eq:momentgap}, including the positive-weight requirement.

\pdfbookmark[0]{Appendix H. Recovery at a prescribed Fisher field}{outline-prescribed_proof-1}
\section{Recovery at a prescribed Fisher field}\label{app:prescribed}
We prove Theorem~\ref{thm:prescribed} and the criterion for directional invariance at a particular field. Throughout, $\mathcal U$ is compact and nonempty, the feature space has finite dimension $p$, $\mathcal F$ is the finite-dimensional span defined above, and $m$ is realizable by a positive finite design of mass $C>0$. We use the basis and normalized moment coordinates $z(a),b$ of Section~\ref{sec:prescribed}. The duality is the classical generalized moment problem \citep{shapiro2001}; the recovery specialization also uses bilinear minimax \citep{sion1958}.

\paragraph{Scalar envelopes, including boundary fields.}
For any $g\in C(\mathcal U)$, the set of normalized $(z,g)$ moments is the compact convex hull
\[
 B_g=\operatorname{conv}\{(z(a),g(a)):a\in\mathcal U\}.
\]
Every point of this hull is realized by a finite probability measure by Carath\'eodory's theorem; zero weights can be discarded. The section at $b$ is nonempty and compact, so its last coordinates form a closed interval $[l,u]$. Integrating a majorant $f\in\mathcal F$ of $g$ gives $Cu\le m(f)$; similarly a minorant gives $Cl\ge m(f)$. For any $\eta>0$, strictly separate $(b,u+\eta)$ from $B_g$. There are a vector $q$, a scalar $\beta$, and a constant $d$ with
\[
 q^\top z+\beta t\le d<q^\top b+\beta(u+\eta),\qquad (z,t)\in B_g.
\]
Since $(b,u)\in B_g$, necessarily $\beta>0$. Thus $f(a)=(d-q^\top z(a))/\beta\in\mathcal F$ majorizes $g$ and $m(f)<C(u+\eta)$. Letting $\eta\downarrow0$ proves $u_m(g)=Cu$. Applying this to $-g$ proves the lower formula. In particular no relative-interior hypothesis is needed for equality of values. Both primal extrema are finite designs (at most $r+2$ atoms each). A dual extremum need not be attained: for $\mathcal U=\{(t^2,1+t):0\le t\le1\}$, $\mathcal F=\operatorname{span}\{1,a_1^2\}$ and $m(1)=1,m(a_1^2)=0$, the only compatible design is at $t=0$. Take $g=e_{(0,1)}=(1+t)^2$. The upper value is one, but no polynomial $1+\lambda t^4$ majorizes $(1+t)^2$ on $[0,1]$.

\paragraph{One design, all directions.}
Let $\mathcal G_b$ be the Gram forms realizable by designs at $m$. It is compact and convex: the set of joint normalized moments $(z,aa^\top)$ is a compact convex hull, take its section at $b$, project to Gram coordinates and multiply by $C$. Every such form has a representation with at most $1+r+p(p+1)/2$ atoms (possibly fewer), by the same finite-dimensional convex-hull theorem. Thus the restriction to finite positive designs does not change the extrema. Let
\[
 \mathcal Q=\operatorname{conv}\{hh^\top:h\in\mathcal S\}.
\]
This is compact and convex because $\mathcal S$ is compact; its elements are the second moments of finite probabilities on $\mathcal S$. At a fixed $G$, $k(G)=\min_{h\in\mathcal S}h^\top Gh=\min_{Q\in\mathcal Q}\operatorname{tr}(GQ)$. It is continuous, indeed $|k(G)-k(G')|\le\|G-G'\|_{\rm op}$ since the directions are unit vectors. The joint minimum can be taken in either order, giving~\eqref{eq:kminus}. For the maximum, the continuous bilinear function on $\mathcal G_b\times\mathcal Q$ satisfies minimax:
\[
 \max_{G\in\mathcal G_b}\min_{Q\in\mathcal Q}\operatorname{tr}(GQ)
 =\min_{Q\in\mathcal Q}\max_{G\in\mathcal G_b}\operatorname{tr}(GQ).
\]
Represent $Q=\int hh^\top d\pi$, so that the inner maximum is the maximum integral of $e_\pi(a)=a^\top Qa$, equal to $u_m(e_\pi)$ by the scalar result. This gives~\eqref{eq:kplus}, including attainment of the minimizing $\pi$ with at most $1+p(p+1)/2$ atoms. The endpoints are attained. Since $\mathcal G_b$ is convex, the segment between an endpoint maximizer and minimizer remains feasible; continuity of $k$ shows that every intermediate margin is attained by a finite design. The same argument gives the scalar intervals. In particular the two margins agree for all compatible designs if and only if $k_-=k_+$.

\paragraph{The accessible sensor set.}
Put $B=\operatorname{conv}z(\mathcal U)$ and let $F_b$ be its minimal face at $b$. The point $b$ is in the relative interior of $F_b$. This face is closed: if $y\in B\cap\operatorname{aff}F_b$, a short extension from $b$ opposite $y$ belongs to $F_b$; the face property gives $y\in F_b$. Thus $F_b=B\cap\operatorname{aff}F_b$. If a finite convex combination of sensor moments is $b$, each moment of positive weight lies in $F_b$, by the face property. Conversely any $z(a)\in F_b$ occurs in some such combination: extend the segment from $z(a)$ through $b$ a short distance within $F_b$, and represent its other endpoint as a finite combination of sensor moments. Those moments must also lie in $F_b$. It follows that $\mathcal U_b=z^{-1}(F_b)$ is precisely the set of sensors accessible to finite positive designs at $m$. It is compact, and $\operatorname{conv}z(\mathcal U_b)=F_b$.

Let $d_b(h)=\operatorname{dist}_\infty(e_h|_{\mathcal U_b},\mathcal F|_{\mathcal U_b})$. The distance is zero precisely for membership because the restricted function space is finite-dimensional. If $d_b(h)=0$, every compatible design has the same energy. Otherwise apply Theorem~\ref{thm:directional} on $\mathcal U_b$: it gives finite designs $\mu,\nu$ of mass $C$ with common normalized moments $b'\in F_b$ and directional gap $2C d_b(h)$. They need not realize $b$. If $b'=b$, they already do. Otherwise choose $0<t<1$ small enough that $b''=b+t(b-b')/(1-t)\in F_b$ (relative interior), and take a finite design $\rho$ of mass $C$ at $b''$. Both $t\mu+(1-t)\rho$ and $t\nu+(1-t)\rho$ realize $b$, and their energy difference is $2tC d_b(h)>0$. This proves the asserted necessary and sufficient condition.

The same construction bounds the size of the remaining ambiguity quantitatively. If $F_b$ has positive dimension, let $R>0$ be any radius for which the closed relative Euclidean ball around $b$ in $\operatorname{aff}F_b$ lies in $F_b$, and put $D_b=\operatorname{diam}F_b>0$ in these moment coordinates. Choosing $t=R/(R+D_b)$ ensures $b''\in F_b$ for every $b'\in F_b$. Consequently
\begin{equation}\label{eq:facemargin}
 \frac{R}{R+D_b}\,2C d_b(h)\ \le\ u_m(e_h)-\ell_m(e_h)\ \le\ 2C d_b(h).
\end{equation}
The upper bound follows by applying Theorem~\ref{thm:directional} on $\mathcal U_b$; for a zero-dimensional face the two upper and lower values of the gap coincide with $2C d_b(h)$. The bound is coordinate dependent through $R,D_b$, but the invariance criterion and exact width are intrinsic. On the reduced set the prescribed moment is in the relative interior of its moment hull. The concave upper value and convex lower value of any continuous $g$ therefore admit supporting affine functions at $b$ in that affine hull (finite-dimensional supporting-supergradient and subgradient theorems for finite concave and convex functions at relative-interior points). These are attained majorants and minorants in the restricted span. Thus passing to the accessible face also restores envelope attainment, even though the original inequalities on $\mathcal U$ can fail to attain the infimum. The separation proof above is valid on either set.

\begin{corollary}[Uniform stability at prescribed information]\label{cor:facekernel}
The worst compatible margin $k_->0$ exactly when $b\notin\operatorname{conv}z(\mathcal U\cap h^\perp)$ for every $h\in\mathcal S$. The best compatible margin $k_+>0$ exactly when $\mathcal S\cap(\operatorname{span}\mathcal U_b)^\perp=\varnothing$. In fact a single compatible finite design has kernel $(\operatorname{span}\mathcal U_b)^\perp$, independent of $\mathcal S$.
\end{corollary}
\begin{proof}
The joint minimum is attained and the integrand $e_h$ is nonnegative, with zero set $\mathcal U\cap h^\perp$. Thus a zero margin occurs exactly when a compatible finite design is supported in that zero set, which proves the first criterion. Every compatible design uses only $\mathcal U_b$, so its Gram kernel contains $(\operatorname{span}\mathcal U_b)^\perp$. Conversely choose finitely many accessible sensors spanning $\operatorname{span}\mathcal U_b$; for each sensor the preceding accessibility argument gives a compatible finite design assigning it positive mass. Averaging those designs gives the claimed kernel. If the span is zero every compatible design has zero Gram. Compactness of $\mathcal S$ then gives the second criterion. In particular the existence of a design uniformly stable on a fixed $\mathcal S$ is constant within the relative interior of each moment face.
\end{proof}

For a quantitative variant, take any reference design $\mu_0$ of mass $C$ supported on $\mathcal U_b$, with normalized moments $b_0$. If a relative ball of radius $R>0$ about $b$ lies in $F_b$, then
\[
 k_+(m)\ \ge\ \frac{R}{R+\|b-b_0\|}\, k_{\mu_0}.
\]
Indeed, for $b\ne b_0$ choose $b_1=b+R(b-b_0)/\|b-b_0\|$ and mix the reference with a compatible design at $b_1$ in fraction $R/(R+\|b-b_0\|)$. The resulting Gram dominates this fraction of $G_{\mu_0}$. If $b=b_0$, use the reference unchanged. This supplies a route from a quantitative relative-interior bound to an angular conditioning law, but neither the required moment depth nor a uniform reference Gram bound is automatic.

\paragraph{A prescribed field with an exact nontrivial margin interval.}
Take the plane example following Theorem~\ref{thm:directional} (the lift $\phi(t)=(t,t^2)$ at $t=0$, with unit sensors). Prescribe $\int a_1^2\,d\mu=p_0 C$ with $p_0\in[0,1]$. By Cauchy--Schwarz, the correlation $q=\int a_1a_2\,d\mu$ satisfies $|q|\le C\sqrt{p_0(1-p_0)}$. Equality at either sign is attained by one sensor $(\sqrt{p_0},\pm\sqrt{1-p_0})$ of mass $C$; mixing gives every intermediate correlation. The two directions $h_\pm=(1,\pm1)/\sqrt2$ have energies $C/2\pm q$. Therefore the exact interval for their common stability requirement is
\[
 [k_-,k_+]=[C(1/2-\sqrt{p_0(1-p_0)}),\ C/2].
\]
For $0<p_0<1$ the best design for each direction separately attains $C(1/2+\sqrt{p_0(1-p_0)})$; no single design attains both. The dual mixture assigning equal mass to the two directions has constant energy function $1/2$ and certifies $k_+=C/2$. Here the two directions are a declared set to be stabilized; no claim that they exhaust the feasible displacements of a particular convex hull is needed. For $p_0=0$ or $1$, only the coordinate axis with the prescribed second moment is accessible, and all compatible designs have the same Gram and the same margin. In the full sensor set neither individual directional energy lies in $\mathcal F$. This illustrates why the restriction to the accessible face, and the mixture of directions in the best-margin problem, are both needed. The theorem characterizes a geometric stability resource, not minimax statistical risk or the complexity of evaluating its dual.

\pdfbookmark[0]{Appendix I. A quadratic comparison at one nominal signal}{outline-quadratic-1}
\section{A quadratic comparison at one nominal signal}\label{app:quad}
Write $\R^5=\R e\oplus U\oplus W$ for mutually orthogonal subspaces with $\dim U=\dim W=2$. Let $p=21/100$, $r=9/10$, $q=(1-p)r$ and $b=(1-p)(1-r)$. Design B uses a finite distribution of unit sensors
\[
 a=\sqrt p\,e+\sqrt q\,u+\sqrt b\,w,
 \qquad (u,w)\in\mathbb S(U)\times\mathbb S(W).
\]
It suffices to select finitely many lifted matrices $aa^\top$ spanning those of the product surface. Average the selected points over independent signed coordinate permutations in each plane, retaining every original point with positive weight. The first angular moments and the odd transverse moments through order three vanish, and the sensor covariance is
$H=p ee^\top+(q/2)P_U+(b/2)P_W$. Take the probabilities as precisions. Every intensity at $e$ equals $p$. Thus the Fisher matrix is $4pH$. In any competing design with precision $C'$ and the same Fisher matrix, its intensities $z_i=(a_i^\top e)^2$ obey $\sum_i w_i z_i=p$ and $\sum_i w_i z_i^2=p^2$. Cauchy--Schwarz gives $C'\ge1$.

Construct design A by mixing B equally with the following distribution. Choose each coordinate in $U$ with probability $r/2$ and each coordinate in $W$ with probability $(1-r)/2$. For the selected coordinate vector $v$, use $\sqrt p\,e\pm\sqrt{1-p}\,v$ with equiprobable signs. It has the same $H$, nominal intensity and first Fisher derivative: expand $I(x)=4\sum_i w_i(a_i^\top x)^2 a_i a_i^\top$ at $e$. The axial coefficient is constant, second angular moments agree, and odd angular moments vanish.

Write $\mathcal A(X)_i=a_i^\top Xa_i$. By independent sign reversal of $u,w$, a kernel matrix in B has no cross blocks; constancy of each diagonal quadratic form on the corresponding circle makes each plane block a scalar. Thus its kernel consists of $\operatorname{diag}(h,tI_2,zI_2)$ with $ph+qt+bz=0$. Every nonzero such matrix has at least two strictly positive or two strictly negative eigenvalues. It cannot be a difference of rank-one positive semidefinite matrices, so B identifies every real vector up to sign. A retains every B sensor and also identifies all vectors. Its axial pairs force $t=z$, leaving the kernel line spanned by $I-ee^\top/p$. That generator has positive trace and is positive on $e^\perp$. At a target $yy^\top$, a feasible perturbation of nonincreasing trace is a nonpositive multiple of the generator. A negative multiple is negative on a nonzero vector orthogonal to $e$ and $y$, hence infeasible. A therefore uniquely minimizes trace at every target. In B, $X'=(p/q)P_U$ is feasible at $ee^\top$. Every feasible $X\succeq0$ satisfies $\langle H,X\rangle=p$ and has trace at least $p/\lambda_{\max}(H)=2p/q$. The candidate attains this bound, which is $140/237$. The kernel calculation explains how this competitor coexists with global signal identification.

\pdfbookmark[0]{Appendix J. A degree obstruction for polynomial decoders}{outline-polynomial_decoder-1}
\section{A degree obstruction for polynomial decoders}\label{app:polynomialdecoder}
Equal Fisher fields need not determine even whether an exact inverse can be expressed as a polynomial of the measurements. The following separation uses arbitrary unit tensor queries and does not rely on any loss of real secant stability. Real uniqueness and continuity are central criteria in algebraic compressed sensing \citep{breiding2023}. Polynomial inversion also requires separation of complex points when the decoder identity extends to them.

\begin{theorem}[Polynomial inversion at equal Fisher information]\label{thm:polynomialdecoder}
Let $V=\operatorname{Sym}^4(\R^3)$ and $T_x=x^{\otimes4}$. There are fixed finite unit-tensor designs $L_A,L_B$ of equal precision $14$, with identical entire Fisher fields and positive definite information away from zero, for which
\[
 \|L_B(T_x-T_y)\|^2\ge\tfrac1{10}\|T_x-T_y\|_F^2,
 \qquad \|L_A(T_x-T_y)\|^2\ge\tfrac3{80}\|T_x-T_y\|_F^2
 \quad(x,y\in\R^3).
\]
A linear decoder exactly recovers all $T_x$ from $L_AT_x$. No polynomial decoder of any finite degree recovers all $T_x$ for unit real $x$ from $L_BT_x$. More precisely, for integer $d\ge1$, define
\[
 E_d=\inf_{\deg P\le d}\ \sup_{x\in\Sph^2}\|P(L_BT_x)-T_x\|_F,
\]
where $P$ ranges over vector-valued real polynomials in the measurement coordinates. Then
\[
 \sqrt{40}(1+\sqrt2)^{-4d}\le E_d,\qquad
 E_d\le 3^{-(d-1)}\quad(d\ge2).
\]
Hence polynomial degree growing as $\Theta(\log(1/\epsilon))$ is necessary and sufficient in B for arbitrarily small uniform error $\epsilon$. B nevertheless has a rational decoder, with a denominator between one and two on its noiseless unit-target measurements.
\end{theorem}

\begin{proof}
\par\noindent\textbf{Matched designs.} Define $H\in V$ by the entries $H_{1112}=2$ and $H_{1222}=-1$ and their permutations, all others zero. Thus $\|H\|_F^2=20$. Write $h=H/\sqrt{20}$. Let $D$ be the self-adjoint form specified by
\[
 \ip{T_x}{DT_y}=(x_1y_2-x_2y_1)^4-(x_1y_3-x_3y_1)^4.
\]
Each binary wedge term reverses the five orthonormal binary quartic monomials with alternating signs. Its operator norm is one and its trace is one. Consequently $\tr D=0$, $\|D\|_{\rm op}\le2$, and direct pairing with the two nonzero binary coordinates of $H$ gives $\ip H{DH}=16$. Define
\[
 G_B=I-hh^\top,\qquad G_A=G_B+D/32.
\]
For $w=sh+q$, $q\perp h$, the quadratic form of A is at least
\[
 s^2/40+(15/16)\|q\|^2-|s|\|q\|/8
 \ge s^2/80+(5/8)\|q\|^2.
\]
Here the cross term is bounded above by $s^2/80+(5/16)\|q\|^2$. Thus A is positive definite and B has exactly the kernel $\R H$. Spectral decompositions realize the two forms with positive precisions and unit sensors, and both traces are 14. The mixed derivatives of the wedge biform vanish at $x=y$, giving $J_x^\top D J_x=0$ for the quartic lift. Hence the entire Fisher fields agree (for any common Gaussian noise scale); A is positive definite and $J_x$ is injective for $x\ne0$. Linear inversion in A is immediate.

\par\noindent\textbf{Real secant stability.} Use the Frobenius-isometric $(2,2)$ flattening $M$ on symmetric matrices. In the basis $e_1e_1^\top,e_2e_2^\top,(e_1e_2^\top+e_2e_1^\top)/\sqrt2$ its nonzero block for $H$ is
\[
 \begin{pmatrix}0&0&2\sqrt2\\0&0&-\sqrt2\\2\sqrt2&-\sqrt2&0\end{pmatrix}.
\]
Its range $U$ is spanned by the two orthonormal matrices $\operatorname{diag}(2,-1,0)/\sqrt5$ and $(e_1e_2^\top+e_2e_1^\top)/\sqrt2$, and $M(h)^2=P_U/2$. For any unit real $x$, putting $a=x_1^2$, $b=x_2^2$, the squared projection of $xx^\top$ onto $U$ is $(2a-b)^2/5+2ab$. If $a+b>0$, divide by $(a+b)^2$ and write $t=a/(a+b)\in[0,1]$. The resulting polynomial $(-t^2+4t+1)/5$ is at most $4/5$; the same upper bound holds when $a+b=0$.

For a nonzero real secant $S=T_x-T_y$, let $W$ be the range of $M(S)$. Its rank is at most two. If its rank is two, $x,y$ are noncollinear and $W$ contains the normalized real rank-one matrix $xx^\top/\|x\|^2$. Hence $\tr(P_UP_W)\le4/5+1$. If its rank is one, the trace is at most one. For all scalars $t$,
\[
 \|h-tS\|_F^2\ge\|(I-P_W)M(h)\|_F^2
 =\tfrac12(2-\tr(P_WP_U))\ge\tfrac1{10}.
\]
Minimizing over $t$ yields $1-\ip{h}{S}^2/\|S\|_F^2\ge1/10$, the squared B secant bound. The perturbation $D/32$ has operator norm at most $1/16$, so A has squared secant bound at least $1/10-1/16=3/80$. Neither experiment depends on knowing the target.

\par\noindent\textbf{Complex collisions and approximation degree.} Let $r=\log(1+\sqrt2)$, $x(\theta)=(\cos\theta,\sin\theta,0)$, and continue this parameterization to complex $\theta$. At $\theta=\pm\mathrm{i}r$ the parameters are $(\sqrt2,\pm\mathrm{i},0)$. Their quartic tensors differ by $2\mathrm{i}\sqrt2 H$, and B has identical measurements on this pair under complex-linear extension. For a degree-$d$ real polynomial decoder $P$, define
\[
 g(\theta)=\ip h{P(L_BT_{x(\theta)})-T_{x(\theta)}}.
\]
This scalar trigonometric polynomial has frequency at most $k=4d$ for $d\ge1$. If the real uniform tensor error is $\epsilon$, then $|g(\theta)|\le\epsilon$ for real $\theta$. With $z=e^{\mathrm{i}\theta}$, write $g$ as a Laurent polynomial with exponents from $-k$ to $k$. The maximum modulus principle applied to $z^k g(z)$ on the unit disk gives $|g(\mathrm{i}r)|\le e^{kr}\epsilon$; applying it to the reversed Laurent polynomial gives $|g(-\mathrm{i}r)|\le e^{kr}\epsilon$. On the complex collision pair, the polynomial output agrees, whereas the target scalar values differ by $2\mathrm{i}\sqrt{40}$. The triangle inequality therefore yields $\epsilon\ge\sqrt{40}e^{-4dr}$. This rules out every finite-degree polynomial, including constants (which are covered by $d=1$).

\par\noindent\textbf{A rational repair and a matching order upper bound.} The observable tensor $W_0=L_B^\top L_BT_x=G_BT_x$ is linear in noiseless data $L_BT_x$. It preserves all entries of $T_x$ except the two permutation classes in $H$, and also preserves their linear combination $T_{1112}+2T_{1222}$. The quantities
\[
 a=\sum_j(W_0)_{11jj}=x_1^2,\quad b=\sum_j(W_0)_{22jj}=x_2^2,\quad
 z=(W_0)_{1112}+2(W_0)_{1222}+(W_0)_{1233}=x_1x_2(1+b)
\]
are linear in the data (the last equality uses unit $x$). The missing scalar is
\[
 \beta=\ip h{T_x}=\frac{(8a-4b)z}{\sqrt{20}(1+b)},\qquad T_x=W_0+\beta h.
\]
This is a rational decoder with denominator $1+b\in[1,2]$. In particular it is smooth on a neighborhood of the compact noiseless measurement set, so bounded measurement perturbations in a sufficiently small neighborhood yield an error bounded linearly in their norm. For a polynomial decoder of degree $d\ge2$, replace $(1+b)^{-1}$ by $(2/3)\sum_{j=0}^{d-2}((1-2b)/3)^j$. The resulting scalar is a polynomial of degree at most $d$, and its error is $|\beta|\,|(1-2b)/3|^{d-1}\le3^{-(d-1)}$. This proves the upper bound and the stated degree order. The degree bound concerns division-free polynomial representations; it gives no lower bound on general arithmetic or semidefinite algorithms.
\end{proof}

The complex collision is not a collision in the real Gaussian experiment, nor does matching the entire Fisher field assert equality of pairwise KL divergences. It shows that an inverse can be uniformly stable on real data yet have an algebraic obstruction invisible to that field. The real rational formula also explains why this example cannot establish an unrestricted computation gap.

\paragraph{How stability limits the distance to a complex collision.}
The preceding lower bound uses a collision on the complex unit quadric. Its distance from the real model is not arbitrary when the real measurements have a uniform secant margin. The next result gives a dimension-independent bound for conjugate collisions and a matched family attaining its order. Let $\kappa(L)$ denote the infimum of $\norm{L(T_x-T_y)}/\norm{T_x-T_y}_F$ over distinct unit real quartics, and $M=\norm L_{\rm op}$ on the lifted space.

\begin{theorem}[Complex collision distance and exact approximation rate]\label{thm:collisionrate}
Suppose $L$ is a real linear map on $\operatorname{Sym}^4(\R^n)$, $M>0$, and for orthonormal real $u,v$ and $r>0$,
\[
 L T_{u\cosh r+\mathrm{i}v\sinh r}=L T_{u\cosh r-\mathrm{i}v\sinh r}.
\]
Writing $\lambda=\tanh^2r\in(0,1)$, we necessarily have
\begin{equation}\label{eq:collisionmargin}
 \frac{\kappa(L)}{M}\le\frac{\lambda}{\sqrt{1+\lambda^2}}.
\end{equation}
For every $n\ge3$ and $0<\lambda<1$, there are finite unit-tensor designs A and B with identical entire Fisher fields and common precision $\binom{n+3}{4}-1$, such that A has a linear inverse, $\norm{L_B}_{\rm op}=1$, and
\begin{equation}\label{eq:familymargin}
 \frac{\lambda^2}{2(1+\lambda^2)}\le\kappa(L_B)^2\le\frac{\lambda^2}{1+\lambda^2}.
\end{equation}
Both experiments have positive uniform real secant margins; B has a conjugate collision with $r=\operatorname{arctanh}\sqrt\lambda$. Let $E_d(\lambda)$ be the optimal uniform polynomial tensor error of degree at most $d$ on the real unit model in B, as in Theorem~\ref{thm:polynomialdecoder}. Then
\begin{align}
 C_\lambda e^{-4dr}&\le E_d(\lambda) &&(d\ge1),\label{eq:collisionlower}\\
 E_d(\lambda)&\le \frac{1}{\cosh(2(2d-3)r)} &&(d\ge2),\label{eq:collisionupper}\\
 C_\lambda&=\frac{2\sqrt{\lambda(1+\lambda^2)}}{(1-\lambda)^2}.\notag
\end{align}
In particular,
\begin{equation}\label{eq:collisionexactrate}
 \lim_{d\to\infty} E_d(\lambda)^{1/d}=e^{-4r}
 =\left(\frac{1-\sqrt\lambda}{1+\sqrt\lambda}\right)^2.
\end{equation}
B has a rational inverse whose denominator is in $[\lambda,1]$ on the real unit model. Equation~\eqref{eq:collisionexactrate} also holds for the B of Theorem~\ref{thm:polynomialdecoder}, with $\lambda=1/2$.
\end{theorem}

\begin{proof}
\par\noindent\textbf{A bound for any conjugate collision.} Define the orthonormal symmetric tensors $U=2\operatorname{sym}(u^{\otimes3}\otimes v)$ and $V=2\operatorname{sym}(u\otimes v^{\otimes3})$. The collision implies $L(U-\lambda V)=0$ by expanding the odd terms in the quartic powers. The unit vector $U$ is a limit of normalized real unit secants, as seen by differentiating $T_{u\cos t+v\sin t}$ at $t=0$. Thus $\kappa(L)\le\norm{LU}$. The distance from $U$ to the line spanned by $U-\lambda V$ is $\lambda/\sqrt{1+\lambda^2}$. Subtracting the orthogonal projection onto that line before applying $L$ proves~\eqref{eq:collisionmargin}.

\par\noindent\textbf{A matched family.} Let $H$ have entries $H_{1112}=1$, $H_{1222}=-\lambda$ and their permutations, with all others zero. Set $h=H/(2\sqrt{1+\lambda^2})$ and $G_B=I-hh^\top$. Use the same binary wedge difference $D$ as in the preceding proof, extended by zero off the first three coordinates. Its trace is zero, its norm is at most two, and $\ip h{Dh}=\eta=2\lambda/(1+\lambda^2)\in(0,1)$. Let $\alpha=\eta/32$ and $G_A=G_B+\alpha D$. For $w=sh+q$, $q\perp h$,
\begin{align*}
 \ip w{G_Aw}&\ge \alpha\eta s^2+(1-2\alpha)\norm q^2-4\alpha|s|\norm q\\
 &\ge \frac{\eta^2}{64}s^2+\frac{11}{16}\norm q^2.
\end{align*}
The second inequality uses $4\alpha|s|\norm q\le(\alpha\eta/2)s^2+(8\alpha/\eta)\norm q^2$ and $2\alpha\le1/16$. Hence $G_A$ is positive definite and $G_A\succeq(11/16)G_B$. As before, spectral decompositions give finite unit-tensor designs; their common trace is $\dim\operatorname{Sym}^4(\R^n)-1$, and the wedge biform gives $J_x^\top D J_x=0$ everywhere. The nonzero quartic flattening block of $H$ is the same as before with off-diagonal entries $\sqrt2,-\lambda\sqrt2$. Its range $\mathcal U$ has orthonormal basis $\operatorname{diag}(1,-\lambda,0,\ldots)/\sqrt{1+\lambda^2}$ and the normalized symmetric $(1,2)$ matrix; $\operatorname{Flat}(h)^2=P_{\mathcal U}/2$, where $\operatorname{Flat}$ denotes the tensor flattening. For unit real $x$, write $a=x_1^2,b=x_2^2$. The projection of $xx^\top$ onto this range has squared norm $(a-\lambda b)^2/(1+\lambda^2)+2ab$. If $a+b>0$, with $t=a/(a+b)$, the difference between $1/(1+\lambda^2)$ and this expression divided by $(a+b)^2$ equals
\[
 \frac{(1-t)(1-\lambda)[1+\lambda-(1-\lambda)t]}{1+\lambda^2}\ge0.
\]
The same projection bound holds for $a+b=0$. Repeating the rank-two range argument in Theorem~\ref{thm:polynomialdecoder} gives the lower bound in~\eqref{eq:familymargin}, even for all real secants. The upper bound follows from~\eqref{eq:collisionmargin}, since the complex parameters $(1,\pm\mathrm{i}\sqrt\lambda,0,\ldots)/\sqrt{1-\lambda}$ have quartic difference $2\mathrm{i}\sqrt\lambda H/(1-\lambda)^2$. A has squared secant margin at least $11/16$ times that of B. Both have the same tangent information, which gives the same upper bound by the tangent at $e_1$.

\par\noindent\textbf{Lower bound and a sharp upper construction.} The complex collision and the Laurent polynomial argument in Theorem~\ref{thm:polynomialdecoder}, now at $\theta=\pm\mathrm{i}r$, give~\eqref{eq:collisionlower}: the difference of the two scalar target values along $h$ has modulus $2C_\lambda$. For the converse, let $W_0=G_BT_x$, and on the unit model recover $a=x_1^2,b=x_2^2$ by diagonal contractions as before. The linear measurement quantities
\[
 z=\lambda(W_0)_{1112}+(W_0)_{1222}+\lambda\sum_{j\ge3}(W_0)_{12jj},\qquad (W_0)_{2222}=b^2
\]
 give $z=x_1x_2[\lambda+(1-\lambda)b]$. Consequently $T_x=W_0+\beta h$ with
\[
 \beta=\frac{4(a-\lambda b)z}{\norm H_F[\lambda+(1-\lambda)b]}.
\]
This proves the rational claim. For polynomial approximation let $N=2d-3$, $b_0=-\lambda/(1-\lambda)$ and let $\mathcal T_N$ denote the Chebyshev polynomial of degree $N$. Use the residual
\[
 R_N(b)=\frac{\mathcal T_N(2b-1)}{\mathcal T_N(2b_0-1)}.
\]
Since $R_N(b_0)=1$, the quotient $(1-R_N(b))/[\lambda+(1-\lambda)b]$ is a polynomial of degree at most $N-1$. This is the classical relative-error approximation to a reciprocal on a positive interval \citep[Theorem 3.1]{plonka2026}. The special feature of the measurement model is that \emph{both} $b$ and $b^2$ are linear observables. Each power $b^j$ in the quotient can thus be represented with total data degree $\lceil j/2\rceil\le d-2$. Multiplying by $(a-\lambda b)z$ yields a decoder of data degree at most $d$. Its error is $|\beta R_N(b)|\le|R_N(b)|$, since $|\beta|\le1$. For $b\in[0,1]$, the numerator has modulus at most one, while $2b_0-1=-\cosh(2r)$, so the denominator has modulus $\cosh(2Nr)$. This proves~\eqref{eq:collisionupper}. Taking $d$th roots in~\eqref{eq:collisionlower}--\eqref{eq:collisionupper} proves the limit. The projector $G_B$ is exactly the one in the preceding theorem when $\lambda=1/2$, independent of the choice of A.
\end{proof}

This theorem separates the uniform real stability of a measurement design from the exact rate of polynomial inversion. As $\lambda\downarrow0$, the collision distance $r$ is of order $\sqrt\lambda$, and the squared real secant margin is of order $\lambda^2$. Thus the fourth-root dependence of the distance on the squared margin in~\eqref{eq:collisionmargin} is sharp in order. In the constructed family the asymptotic coefficient of $\log(1/\epsilon)$ in the required polynomial degree is $1/(4r)$ (for each fixed $\lambda$). The same Fisher field permits a linear inverse in A. This dependence concerns conjugate collisions and polynomial representations; it does not bound all complex collisions or the complexity of a decoder with division.

\pdfbookmark[0]{Appendix K. Identifying the geometry of a sparse Fourier dictionary}{outline-fourier_hierarchy-1}
\section{Identifying the geometry of a sparse Fourier dictionary}\label{app:fourierhierarchy}
We extend the derivative count in Theorem~\ref{thm:periodicrigidity} from product models to arbitrary mixed Fourier dictionaries.

Let $\Lambda\subset\mathbb Z^n\setminus\{0\}$ be finite, nonempty and symmetric under sign. Use one real sine--cosine pair for each $\{u,-u\}\subset\Lambda$. For $s\in\Lambda+\Lambda$, let $N_s$ be the number of unordered pairs $\{u,v\}$ from $\Lambda$ with $u+v=s$, allowing repetition. Define the difference set
\[
 W_s=\{[u-v]:u,v\in\Lambda,\ u+v=s\},
 \qquad W_s^+=W_s\cup\{[s]\},
\]
where $[w]=\{w,-w\}$. The map from unordered pairs to $W_s$ is one-to-one, and $[s]\notin W_s$ because neither frequency is zero. Write $\mathcal P_{2L}^{\rm ev}$ for the real polynomials of total degree at most $2L$ satisfying $P(w)=P(-w)$. For a finite set of sign classes $W$, denote the rank of their evaluation map on this polynomial space by $R_L(W)$. These ranks can be computed by evaluating even-total-degree monomials.

\begin{theorem}[Fourier derivative hierarchy]\label{thm:fourierhierarchy}
For the above dictionary, the dimension of the real symmetric Gram differences matching directional derivative energies at every parameter and direction, for all orders $1,\ldots,L$, is
\begin{equation}\label{eq:fourier_rank}
 \sum_{s\in\Lambda+\Lambda}\bigl(N_s+1-R_L(W_s^+)\bigr).
\end{equation}
If value energy is matched as well, the dimension is instead $\sum_s(N_s-R_L(W_s))$. Matching total precision alone in addition to the derivatives replaces the summand at $s=0$ by $N_0-R_L(W_0)$, without changing any other summand.

Suppose that $\|u\|_\infty\le K$ and $|\operatorname{supp}u|\le m$ for every $u\in\Lambda$, where $K,m\ge1$ are integers and $m\le n$. Then orders $1,\ldots,mK$ identify $G$, even without value energy or trace. This bound is sharp for every dictionary containing the nonzero integer grids $[-K,K]^S$ and $[-K,K]^{S'}$ on two distinct coordinate sets $S,S'$ of size $m$. In this case there are distinct positive definite equal-trace Grams matching every order $0,\ldots,mK-1$. The differing Grams change at least one squared chord length. The Grams in the lower construction can be chosen arbitrarily close to the identity in operator norm.
\end{theorem}

\begin{proof}
\par\noindent\textbf{Exact rank.} As in Lemma~\ref{lem:fisherlocality}, change from the real sine--cosine basis to the signed complex basis $z_u(x)=\exp(\mathrm i u^\top x)$. Write the Gram difference as a complex symmetric bilinear form $C$ in these coordinates. For each unordered pair $\{u,v\}$ absorb its multiplicity (one if $u=v$, two otherwise) into a coefficient $c_{uv}$. Reality in the original basis is equivalent to $c_{-u,-v}=\overline{c_{uv}}$. The Fourier coefficient at $s$ of the difference of $j$th derivative energies in direction $h$ is
\begin{equation}\label{eq:fourier_qmoment}
 (-1)^j\sum_{\{u,v\}:\,u+v=s} c_{uv}\bigl((u^\top h)(v^\top h)\bigr)^j.
\end{equation}
When $w=u-v$, the quadratic expression in parentheses is $q_s(w,h)=((s^\top h)^2-(w^\top h)^2)/4$. Thus, if order zero is included, the vanishing of~\eqref{eq:fourier_qmoment} for every $h$ and $0\le j\le L$ is equivalent, by triangular binomial expansion, to
\[
 \sum_{\{u,v\}:\,u+v=s}c_{uv}(w^\top h)^{2j}=0,\qquad 0\le j\le L,\quad h\in\mathbb R^n.
\]
The coefficient of each monomial in $h$ yields the corresponding moment of $w$. These equations say precisely that the coefficients annihilate all evaluations of $\mathcal P_{2L}^{\rm ev}$ on $W_s$.

If order zero is not included, augment the coefficient vector by a single entry $-\sum c_{uv}$ at $[s]$. This gives total mass zero and leaves all the positive-order $q_s$ moments unchanged because $q_s(s,h)=0$. The previous argument now applies on $W_s^+$. Conversely every vector in this augmented nullspace has that prescribed final entry, since the constant polynomial belongs to $\mathcal P_{2L}^{\rm ev}$. Hence the kernel dimensions are $N_s-R_L(W_s)$ and $N_s+1-R_L(W_s^+)$, respectively. The real linear dimension is the sum over $s$: at $s=0$ the coefficients are real; each pair of nonzero opposite sums contributes twice its complex dimension. Finally, the constant Fourier coefficient of value energy equals $\operatorname{tr}D/2$ in the real basis (each cosine and sine has mean square $1/2$, and different features are orthogonal). Matching trace therefore gives exactly the additional order-zero equation at $s=0$.

\par\noindent\textbf{A dimension-independent order.} Let
\[
 \mathcal Q=\{x\in\{-K,\ldots,K\}^n:|\operatorname{supp}x|\le m\}.
\]
Every function on $\mathcal Q$ is interpolable by polynomials of total degree at most $2mK$. To see this, let $\ell_j$ be the univariate cardinal polynomial on $\{-K,\ldots,K\}$ for the node $j$. For a nonzero node $x$ of support $A$, the product $\prod_{i\in A}\ell_{x_i}(y_i)$ equals one at $x$, and can be nonzero at another node only if its support contains $A$ and the coordinates on $A$ agree. Its degree is at most $2K|A|$. Process support sizes in decreasing order, subtracting polynomials already constructed for strictly larger supports to obtain a cardinal polynomial at each $x$. The constant polynomial and the nonzero cardinal polynomials give the cardinal polynomial at zero. This is a special case of interpolation on lower subsets of Cartesian grids \citep{sauer2004grid}.

For a fixed sum $s$, choose the values of an interpolant $P$ on $\mathcal Q$ so that $P(0)=0$ and $P(u)+P(v)$ realizes any desired values on the unordered pairs with sum $s$. Distinct such pairs are disjoint as sets of endpoints; for a repeated endpoint prescribe half the desired value there. If $s\in\mathcal Q$ we may additionally set $P(s)=0$, since no actual pair contains $0$ or $s$. If $s\notin\mathcal Q$ and $|\operatorname{supp}s|>m$, there is a monomial of degree $m+1\le2mK$ that vanishes on $\mathcal Q$ and is nonzero at $s$, namely a product of $m+1$ coordinates in its support. If instead some $|s_i|>K$ and $m\ge2$, the polynomial $\prod_{j=-K}^K(y_i-j)$ has the same two properties and degree $2K+1\le2mK$. In either case we can adjust $P(s)$ to zero without changing its prescribed values. Then
\[
 P((s+w)/2)+P((s-w)/2)
\]
is an even polynomial of degree at most $2mK$, attaining the desired values on $W_s$ and zero at $[s]$. Together with the constant polynomial these interpolants give full rank on $W_s^+$.

The only remaining case is $m=1$, $s$ supported on one coordinate with magnitude larger than $K$. Every pair with this sum lies on that coordinate, and there are at most $\lfloor(2K-|s_i|)/2\rfloor+1\le K$ unordered pairs. Their nonzero products $u_i v_i$ are distinct because the sum is fixed. The equations of orders $1,\ldots,K$ in that coordinate have full column rank by a Vandermonde determinant after factoring out each nonzero product. This proves identification in every case, including $s=0$.

\par\noindent\textbf{Sharpness with matched precision.} Set $a_j=(-1)^{K+j}\binom{2K}{K+j}$ for $-K\le j\le K$. The $2K$th forward difference gives
\[
 \sum_{j=-K}^K a_j j^h=0\quad(0\le h<2K),\qquad
 \sum_{j=-K}^K a_j j^{2K}=(2K)!.
\]
Here and below a monomial of exponent zero equals one, including at zero. On the grid supported on $S$ define the signed measure $\mu_S$ with weights $\prod_{i\in S}a_{u_i}$. Define $\mu=\mu_S-\mu_{S'}$. Both measures annihilate every monomial of degree less than $2mK$: a monomial using a coordinate outside the grid vanishes there, and otherwise some exponent in the grid is less than $2K$. Their origin weights are identical and cancel, so $\mu$ is supported in $\Lambda$. The measure is symmetric under sign and nonzero, as seen by testing the monomial $\prod_{i\in S}u_i^{2K}$, whose integral equals $((2K)!)^m$.

Use diagonal real Gram blocks $2\mu(u)I_2$ on the sine--cosine pairs as a difference $D$. The order-$j$ energy difference equals $\sum_{u\in\Lambda}\mu(u)(u^\top h)^{2j}$, since the squared cosine and sine derivatives sum to $(u^\top h)^{2j}$. It is independent of $x$ and vanishes for $0\le j<mK$. The trace is $2\sum_u\mu(u)=0$. Taking $G_A=I$, $G_B=I+\epsilon D$ for any sufficiently small nonzero $\epsilon$ gives positive definite Grams. If all squared chord lengths agreed, polarization of differences from one fixed parameter would imply that $D$ vanishes on the span of feature differences. This span is the entire real feature space: a linear form constant on the feature image has zero coefficients at every nonzero Fourier frequency. Consequently $D\ne0$ changes some chord length.
\end{proof}

\par\noindent\textbf{Consequences for coupled learning.} The graph dictionary in Theorem~\ref{thm:sparsefisher} has $m=2$. Its derivative identification order is exactly $2K$ when the graph contains at least two distinct edges, even if total precision and value energy are known. The product dictionary has $m=1$ and gives the order $K$ for at least two coordinates. These statements concern the entire class of real symmetric Grams, rather than only diagonal Fourier weights. The result differs from the translation-invariant reduction used to optimize torus embeddings by \citet{heimendahl2026torus}: here no averaging or invariance of the measurement Gram is assumed.

For the bounded-degree graph dictionary, given the entire Fisher field, $O_{K,\Delta}(n)$ additional scalar derivative-energy evaluations of orders at most $2K$ identify the Gram. Lemma~\ref{lem:fisherlocality} bounds the dimension of the remaining space by $C_{K,\Delta}n$, and Theorem~\ref{thm:fourierhierarchy} allows a basis of its dual to be chosen from the evaluation functionals. For $K\ge2$, this count is optimal in order: unary diagonal perturbations with zero second moment span $n(K-1)$ dimensions, or $n(K-1)-1$ with fixed trace. Fewer scalar linear evaluations cannot separate them, even near the identity. The count excludes acquisition of the Fisher field and does not address numerical conditioning.

\pdfbookmark[1]{Stable identification with bounded frequency incidence}{suboutline-fourier_hierarchy-1}
\subsection{Stable identification with bounded frequency incidence}\label{app:fourierstability}
The identification order controls noise sensitivity as well as uniqueness when the feature dictionary has bounded incidence. Let $\mathcal A$ contain one representative of each opposite frequency pair in $\Lambda$, and assume that each coordinate belongs to the support of at most $B$ representatives. This holds for the bounded-degree graph dictionaries above, with $B$ depending only on the harmonic count and maximum degree. For a real symmetric difference $D$, write
\[
 \epsilon_j(D)=\sup_{x\in\mathbb T^n,\ \|h\|_2=1}
 \left|D^j\Phi(x)[h^j]^\top D\,D^j\Phi(x)[h^j]\right|.
\]
Here the superscript $D^j\Phi$ denotes differentiation, not a power of the Gram difference.
\begin{theorem}[Stable Fourier identification]\label{thm:stablefourier}
Under the support and bandwidth hypotheses of Theorem~\ref{thm:fourierhierarchy} and the incidence bound $B$, put $L=mK$. There are positive constants depending only on $(m,K,B)$ such that, for every real symmetric $D$,
\begin{equation}\label{eq:stablefourier}
 c\|D\|_{\rm op}\le \max_{1\le j\le L}\epsilon_j(D)\le C\|D\|_{\rm op}.
\end{equation}
More precisely, there is a fixed set $\mathcal Q$ of $O_{m,K,B}(n)$ unit-direction energy evaluations of orders $1,\ldots,L$, such that
\begin{equation}\label{eq:stablefourierlocal}
 \|D\|_{\rm op}\le C_{m,K,B}\left(\epsilon_1(D)+\max_{q\in\mathcal Q}|q(D)|\right).
\end{equation}
The set $\mathcal Q$ depends on the frequency dictionary alone. In particular, with the Fisher field known, these additional measurements identify the Gram stably in operator norm, even under bounded adversarial errors in their scalar values. The number of additional measurements is optimal in order for the graph dictionaries of Theorem~\ref{thm:sparsefisher} when $K\ge2$. No sparsity of $D$ is assumed.
\end{theorem}
\begin{proof}
For each $a\in\mathcal A$, let $U_a=\operatorname{supp}a$ and $N_a$ be the union of the supports of all representatives meeting $U_a$. Call a pair of representatives near if $N_a\cap N_b\ne\varnothing$. If $\Delta=B(m-1)$, the graph in Lemma~\ref{lem:fisherlocality} has maximum degree at most $\Delta$. Each representative has at most $b_0=mB(1+\Delta+\Delta^2)$ near representatives, including itself: a near representative has a support vertex within distance two of a support vertex of the first. We first recover the near Gram blocks from uniformly local probes, then use the Fisher field to control the whole matrix.

\par\noindent\textbf{Local coefficient recovery.} Fix a near pair $a,b$. Put $U=U_a\cup U_b$, $S=N_a\cup N_b$, and let $T$ be the union of the supports of all representatives meeting $S$. Thus $|S|\le 2m^2B$ and $|T|\le mB|S|$. Take $h$ supported on $S$, and vary $x$ only on $T$. Frequencies missing $S$ have zero derivative at every positive order; all remaining frequencies are supported on $T$. At a fixed signed frequency sum $s$, the Fourier coefficient of the energy difference has the moment representation~\eqref{eq:fourier_qmoment}. Group its active unordered pairs by their restrictions to $S$; the projected frequencies are nonzero and lie in the same support--bandwidth class. Their projected sums equal $s|_S$. Theorem~\ref{thm:fourierhierarchy}, applied to this projected dictionary, makes the positive-order moment map injective at each projected sum. This recovers the grouped coefficients. For a signed pair from $\{a,-a\}$ and $\{b,-b\}$ the group is a singleton: any frequency with the same restriction to $S$ meets $U$, hence has its entire support in $S$ and equals that restriction. This argument also covers repeated frequencies.

The coefficient recovery uses finitely many measurements with uniformly bounded constants. In the coordinates of $T$, take the product equispaced phase grid of size $4K+1$ per coordinate, with other coordinates zero. Discrete Fourier averaging is exact for all sums, whose entries are between $-2K$ and $2K$. For $h$, take the nonzero integer vectors on $S$ with entries in $\{0,\ldots,2L\}$ and normalize each to unit length. Multiplying the order-$j$ values by the original vector norm to power $2j$ yields polynomial evaluations. These grids determine every polynomial of degree at most $2L$ in each direction coordinate; the missing zero evaluation is known to vanish. The projected moment map consequently has full column rank on the finite samples. To see that its inverse is uniformly bounded, write its entries before direction normalization as integer powers of products of frequency-direction inner products. There are at most $r_0=2B|S|$ signed active frequencies and at most $r_0$ distinct unordered projected pairs at a fixed sum. Each moment matrix entry has magnitude at most $Q=(2LmK)^{2L}$. A full-rank square minor has nonzero integer determinant and inverse entries bounded by $(r-1)!Q^{r-1}$ for a minor of size $r\le r_0$. The unnormalized Fourier measurements are bounded by $(2L\sqrt{|S|})^{2L}$ times the maximum scalar probe error. This yields a uniform linear bound for each grouped coefficient, including the target coefficient. The real Gram block is a fixed linear combination of the four corresponding signed complex entries (with multiplicities undone), so its norm is at most $C_0$ times that maximum. Take $\mathcal Q$ to be the union of these grids over the near pairs and all positive orders up to $L$. There are $O_{m,B}(n)$ such pairs since $|\mathcal A|\le Bn$; each grid has bounded size. Let $D_{\rm near}$ keep the near blocks and set all other blocks to zero. The block row-sum bound gives
\[
 \|D_{\rm near}\|_{\rm op}\le b_0 C_0\max_{q\in\mathcal Q}|q(D)|.
\]

\par\noindent\textbf{Recovering the dense part.} Write $t_a(x)=(-\sin(a^\top x),\cos(a^\top x))^\top$ for the tangent of the feature pair $(\cos(a^\top x),\sin(a^\top x))$. Reversing the order of the feature pair only conjugates all matrices by a permutation. For each representative choose a coordinate $i(a)\in U_a$. Given any real feature vector $v=(v_a)_{a\in\mathcal A}$, $v_a\in\mathbb R^2$, and uniform $x\in\mathbb T^n$, define a direction depending on $x$ by
\[
 h_i(x)=2\sum_{a:i(a)=i}\frac{v_a^\top t_a(x)}{a_i},\qquad R(x)=J_xh(x).
\]
Orthogonality of the distinct signed Fourier pairs gives $\mathbb E R=v$ and
\[
 \mathbb E\|h\|^2=2\sum_a\frac{\|v_a\|^2}{a_{i(a)}^2}\le2\|v\|^2.
\]
Indeed, the $b$th block of $R$ is $t_b(x)\sum_i b_i h_i(x)$; only the term $a=b$ survives its expectation and $\mathbb E[t_b t_b^\top]=I_2/2$. The incidence bound gives $\|J_x\|_{\rm op}^2\le mK^2B$ by Cauchy--Schwarz on each frequency support. In particular, $\mathbb E\|R-v\|^2\le 2mK^2B\|v\|^2$. The block $R_a$ depends only on $x|_{N_a}$. For non-near pairs these coordinate sets are disjoint, so the centered blocks have zero cross covariance. It follows exactly that
\[
 v^\top Dv=\mathbb E[R^\top DR]-\mathbb E[(R-v)^\top D_{\rm near}(R-v)].
\]
The first term is bounded in absolute value by $\epsilon_1(D)\mathbb E\|h\|^2$, since the Fisher bound holds at every parameter and direction, including this parameter-dependent direction. The second is bounded by $\|D_{\rm near}\|_{\rm op}\mathbb E\|R-v\|^2$. Taking the supremum over unit $v$ proves~\eqref{eq:stablefourierlocal}. This step is why entrywise stability alone is unnecessary for the dense part and does not incur a factor of dimension.

Finally $\|D^j\Phi(x)[h^j]\|^2=\sum_a|a^\top h|^{2j}\le B(mK^2)^j$ for unit $h$, using the bound on $J_x$ and $|a^\top h|^2\le mK^2$. This proves the other direction of~\eqref{eq:stablefourier}. The lower bound on the number of probes follows from the unary moment-null space in the preceding paragraph. The sharpness example for the derivative order in Theorem~\ref{thm:fourierhierarchy} itself has bounded incidence if the dictionary consists of just the two fixed grids; thus a lower derivative order cannot in general yield this norm equivalence.
\end{proof}

The conclusion also controls relative chord distortion: for $D=G_A-G_B$, any nonzero chord $z=\Phi(x)-\Phi(y)$ satisfies $|z^\top Dz|/\|z\|^2\le\|D\|_{\rm op}$. If $G_B\succeq\gamma I$ with $\gamma>0$, the relative squared-distance change with respect to $G_B$ is at most $\|D\|_{\rm op}/\gamma$. Equation~\eqref{eq:stablefourierlocal} allows an approximate Fisher field as long as its error is bounded uniformly in spectral norm. It does not count the cost of acquiring that field. The local probe count and conditioning constants are independent of dimension, but the explicit bounds can be large in support, bandwidth and incidence; no optimal dependence on those three parameters is claimed.

\pdfbookmark[1]{The cost of sampling a Fisher field}{suboutline-finite_fisher-1}
\subsection{The cost of sampling a Fisher field}\label{app:finitefisher}
Theorem~\ref{thm:stablefourier} assumes the entire Fisher field. To study finite sampling, consider $n\ge2$ circles with first-harmonic features $\Phi(x)=(\cos x_i,\sin x_i)_{i=1}^n$. Put $F_D(x)=J_x^\top D J_x$ for an arbitrary real symmetric Gram difference $D$. For a list $X$ of $q$ parameter values define
\[
 \delta_X(D)=\max_{x\in X}\|F_D(x)\|_{\rm op},\qquad
 C(X)=\sup_{D\ne0}\frac{\|D\|_{\rm op}}{\delta_X(D)},
\]
with the ratio infinite for a nonzero kernel element. The optimal inverse constant $C_q(n)$ is the infimum of $C(X)$ over lists of $q$ sites. Each sample is the full $n\times n$ Fisher matrix; noise is measured in its spectral norm.

\begin{theorem}[Fisher sampling and conditioning]\label{thm:finitefisher}
For every positive integer $r$ with $\binom{2q+r-1}{r-1}\le n/2$,
\begin{equation}\label{eq:fisher_sampling_lower}
 C_q(n)\ge \frac{r}{8\sqrt2}.
\end{equation}
The witness can be chosen with $\|D\|_{\rm op}=1$ and all within-coordinate blocks zero. The Grams $I\pm D/2$ have equal trace and lie between $I/2$ and $3I/2$. At the sampled sites the same bound $8\sqrt2/r$ holds for the absolute discrepancy of every positive-order directional derivative energy in unit directions. In particular, the obstruction persists when unary higher harmonics are included and extra probes are confined to individual coordinates.

Conversely, for any positive integer $k$ there is a fixed list of at most $25k\lceil n^{1/k}\rceil$ sites for the first-harmonic dictionary with
\begin{equation}\label{eq:fisher_sampling_upper}
 \|D\|_{\rm op}\le(4k+3)\delta_X(D)\quad\text{for every }D.
\end{equation}
Four generic sites suffice for exact identification, but no sequence of lists of size $n^{o(1)}$ has bounded inverse constants. More precisely, with universal implicit constants, for $q\ge1000\log n$,
\begin{equation}\label{eq:fisher_sampling_tradeoff}
 C_q(n)\asymp\max\left\{1,\frac{\log n}{\log(1+q/\log n)}\right\}.
\end{equation}

\end{theorem}

\begin{proof}
\par\noindent\textbf{A lower bound for arbitrary sites.} Order features with the first component of each pair first, then the second. At each sampled site the Jacobian is $J_x=(C_x^\top,S_x^\top)^\top$, where $C_x=\operatorname{diag}(-\sin x_i)$ and $S_x=\operatorname{diag}(\cos x_i)$ are commuting real diagonal contractions. Denote the $2q$ diagonal matrices by $M_1,\ldots,M_{2q}$. Let $u=n^{-1/2}(1,\ldots,1)^\top$. For $j\ge0$, let $V_j$ be the span of vectors $P(M_1,\ldots,M_{2q})u$ for real polynomials of total degree at most $j$. Then $V_0=\operatorname{span}(u)$, $M_aV_j\subset V_{j+1}$ and $\dim V_j\le\binom{2q+j}{j}$. Write $P_j$ for the orthogonal projection onto $V_j$ and set
\[
 H=\sum_{j=0}^{r-1}(I-P_j).
\]
The layers $V_0$, $V_j\ominus V_{j-1}$ ($1\le j<r$), and $V_{r-1}^{\perp}$ have $H$-eigenvalues $0,1,\ldots,r$. Each $M_a$ connects only equal or consecutive layers, by the degree bound and self-adjointness. The upper and lower parts of $[H,M_a]$ are shifts between orthogonal layers, each of norm at most $\|M_a\|_{\rm op}$, so $\|[H,M_a]\|_{\rm op}\le2$.

For a diagonal matrix $Z$ of independent uniform signs, $\mathbb E\|P_{r-1}Zu\|^2=\dim(V_{r-1})/n\le1/2$. Choose one sign pattern for which $\|(I-P_{r-1})Zu\|\ge1/\sqrt2$. The real skew-symmetric matrix $A=[H,Z]$ satisfies $\|A\|_{\rm op}\ge\|Au\|=\|HZu\|\ge r/\sqrt2$. Since $Z$ commutes with every $M_a$, $[A,M_a]=[[H,M_a],Z]$ has norm at most four. Define the symmetric matrix
\[
 D_0=\begin{pmatrix}0&A\\-A&0\end{pmatrix}.
\]
It has norm $\|A\|_{\rm op}$ and all within-coordinate blocks vanish, because $A$ has zero diagonal. At any sampled site
\[
 J_x^\top D_0 J_x=C_x A S_x-S_x A C_x
 =C_x[A,S_x]-S_x[A,C_x].
\]
Its norm is at most eight. Dividing $D_0$ by its norm proves~\eqref{eq:fisher_sampling_lower} and the asserted conditioning and precision of $I\pm D/2$. Higher derivatives of a circle are common quarter-turn rotations of the tangent, multiplied in coordinate $i$ by $h_i^j$. The matrix $D_0$ is invariant under a common rotation of all feature pairs. Also $\|(h_i^j)_i\|_2\le1$ for unit $h$ and $j\ge1$. Thus all such directional discrepancies obey the same bound. For a higher-harmonic product dictionary, extend $D$ by zero on every other feature. Single-coordinate probes vanish because the within-coordinate blocks vanish. In the first-harmonic case the full field sees the discrepancy: $\sup_x\|F_D(x)\|_{\rm op}\ge1/2$, by the covariance argument below with independent phases for all coordinates and zero diagonal blocks.

\par\noindent\textbf{A constructive upper bound.} Write $b=\lceil n^{1/k}\rceil$ and assign the coordinates distinct words of length $k$ in an alphabet of size $b$. For each digit separately partition the coordinates by that digit. Let $\mathcal E_d$ denote the orthogonal block compression which retains all Gram blocks within each part of digit $d$ and sets the other blocks to zero. It is contractive in operator norm: it is the direct sum of principal compressions. The analogous map on parameter matrices is denoted $\mathcal E_d^{\rm par}$. The two maps commute with compression by $J_x$ in the sense $F_{\mathcal E_dD}(x)=\mathcal E_d^{\rm par}F_D(x)$.

For a partition into at most $b$ groups choose five-valued phases uniform and pairwise independent across groups, constant within each group. One can enumerate all vectors in $\mathbb F_5^s$ with $s$ minimal such that $(5^s-1)/4\ge b$, and use distinct projective directions as linear forms to generate group phase indices. Nonproportional forms are jointly uniform. Mapping the five values to equally spaced angles gives the desired phases with at most $25b$ samples. This is the classical finite-field construction of pairwise independence \citep{hedayat1999orthogonal}. The second and fourth moments of a circle tangent on this five-point grid equal the continuous uniform moments.

Let $D^{\rm off}=D-\mathcal E_dD$. Its compressed matrices have norm at most $2\delta_X(D)$ at these sites. For a feature vector $v=(v_i)_i$ define $h_i=2t_i^\top v_i$, where $t_i=(-\sin x_i,\cos x_i)^\top$, and put $R_i=t_i h_i$. On the sample grid $\mathbb ER_i=v_i$ and $\mathbb E\|h\|^2=2\|v\|^2$. Centered $R_i,R_j$ have zero cross covariance whenever their groups differ. All remaining blocks of $D^{\rm off}$ are zero, so
\[
 v^\top D^{\rm off}v=\mathbb E[R^\top D^{\rm off}R]
 =\mathbb E[h^\top F_{D^{\rm off}}(x)h].
\]
The right side is at most $4\delta_X(D)\|v\|^2$ in absolute value. The union of the lists for all $k$ digits therefore yields $\|D-\mathcal E_dD\|_{\rm op}\le4\delta_X(D)$ for every $d$. The product of the commuting maps $\mathcal E_d$ retains just the individual coordinate blocks, since the words are distinct. Telescoping and contractivity bound the discarded part by $4k\delta_X(D)$. For the diagonal part, every coordinate has a uniform five-point tangent marginal in each list. The circle fourth-moment identity gives
\[
 D_{ii}=4\mathbb E[t_i t_i^\top (t_i^\top D_{ii}t_i)]
       -I_2\mathbb E[t_i^\top D_{ii}t_i].
\]
For any unit vector in this pair its quadratic form has modulus at most $3\delta_X(D)$, using $\mathbb E[t_it_i^\top]=I_2/2$. The diagonal block matrix has that same norm bound. Adding both estimates proves~\eqref{eq:fisher_sampling_upper}.

\par\noindent\textbf{Consequences.} For a fixed coordinate pair, the four generic linear forms $D_{ij}\mapsto t_i^\top D_{ij}t_j$ on $2\times2$ matrices have rank four almost surely: the determinant is analytic and nonzero at the four Cartesian choices of basis tangents. Three generic forms identify each symmetric diagonal block by the same argument. A finite union of exceptional zero sets has measure zero, so four sites suffice in exact arithmetic. Fewer than four cannot determine an arbitrary off-diagonal block when $n\ge2$. If $q=n^{o(1)}$, every fixed $r$ eventually satisfies the binomial condition in~\eqref{eq:fisher_sampling_lower}. To obtain~\eqref{eq:fisher_sampling_tradeoff} uniformly, write $L=\log n$, $t=q/L$ and $z=L/\log(1+t)$. If $s=\lfloor z/100\rfloor\ge1$, use $r=s+1$. The binomial bound, monotonicity of $v\log(e(2q+v)/v)$ for $v>0$, and $t\log(1+t)\le(1+t)^2$ give
\[
 \log\binom{2q+s}{s}\le \frac{L}{100}\left(2+\frac{1+\log 201}{\log(1+t)}\right)\le L/2.
\]
For $n\ge4$ this implies the required binomial condition. Since $C_q(n)\ge1$ by $\|J_x\|_{\rm op}=1$, this proves the lower bound, including $s=0$ and $n<4$. For the upper bound use $k=1$ if $q\ge25n$. Otherwise $q\ge1000L$ and $q<25n$ imply $n>40L$, hence $\log(1+t)\le2L$ for $n\ge2$. Choose $k=\lceil2z\rceil\le4z$, so $b\le2\sqrt{1+t}$. The list in~\eqref{eq:fisher_sampling_upper} has size at most $200L\sqrt{1+t}/\log(1+t)\le q$, since $t\log(1+t)/\sqrt{1+t}$ is increasing and exceeds 200 at $t=1000$. Its inverse constant is $O(\max\{1,z\})$.
\end{proof}

These are full Fisher snapshot counts under worst-case spectral-norm errors, rather than counts of scalar sensor readings or stochastic noise rates. The normalized squared-chord discrepancy equals $\|D\|_{\rm op}$: any vector, after scaling to make each two-dimensional component of length at most two, is a chord of the product of circles.

For deterministic adaptive acquisition, answer with the identity Gram and construct $G_\pm=I\pm D/2$ for the resulting list (padded to $q$ sites). Errors of size $4\sqrt2/r$ per snapshot give identical transcripts, forcing error at least $1/2$ on one Gram. Randomized acquisition with oblivious noise is not covered.

\pdfbookmark[1]{Randomized acquisition for a fixed unknown design}{suboutline-random_fisher-1}
\subsection{Randomized acquisition for a fixed unknown design}\label{app:randomfisher}
The preceding inverse constant requires a single list to control every Gram difference. In an experiment with an unknown Gram fixed before sampling, a different quantifier is natural: for each fixed Gram, the random list and decoder should succeed with high probability. These two requirements have different acquisition costs.

\begin{theorem}[Randomized Fisher acquisition]\label{thm:randomfisher}
In the first-harmonic model, fix a real symmetric Gram $G$ with $\|G\|_{\rm op}\le M$, $M>0$, and observe $Y_l=J_{x_l}^\top GJ_{x_l}+E_l$, where the $x_l$ are independent uniform phases and $\|E_l\|_{\rm op}\le\eta$. There is an explicit linear decoder such that, for $0<\epsilon,\delta<1$ and
\[
 q\ge 103\epsilon^{-2}\log(4n/\delta),
\]
with probability at least $1-\delta$ over the sites,
\begin{equation}\label{eq:randomfisherupper}
 \|\widehat G-G\|_{\rm op}\le\epsilon M+6\eta.
\end{equation}
The event works for all admissible errors on that list, but is asserted separately for each fixed $G$.

Conversely, fix $a\in(0,1)$ and $0<\eta<a$, put $b=\lceil2\pi a/\eta\rceil$, and take even $n\ge4$. For every randomized nonadaptive scheme using $q$ full snapshots, if $b^q<n$, there is a fixed Gram $G$ with $\|G-I\|_{\rm op}=a$, $\tr G=2n$ and a fixed error function of the queried site with spectral norm at most $\eta$ such that, for every $\tau<a$,
\begin{equation}\label{eq:randomfisherlower}
 \Pr\{\|\widehat G-G\|_{\rm op}>\tau\}
 \ge \tfrac12\left(1-\frac{2(n-1)}{n^2/b^q-n}-\frac{2}{n-3}\right).
\end{equation}
Here the probability includes all algorithmic randomness; the Gram and error function are fixed before that randomness is drawn. Thus for fixed $a$, accuracy $\tau\in(0,a)$, sufficiently small fixed $\eta>0$ and fixed failure tolerance in $(0,1/2)$, the randomized nonadaptive worst-input snapshot count is $\Theta(\log n)$ on the class $\|G-I\|_{\rm op}\le a$. This contrasts with polynomially many snapshots for a dimension-uniform inverse constant in Theorem~\ref{thm:finitefisher}.
\end{theorem}
\begin{proof}
Symmetrize the noisy snapshots if necessary. Use the coordinate-pair ordering. Write $t_i=(-\sin x_i,\cos x_i)^\top$, $Q_i=t_it_i^\top$, and $Q=J_xJ_x^\top=\operatorname{diag}(Q_i)$. For a symmetric feature matrix $Z$, let $\mathcal B(Z)=\operatorname{diag}_i(\tr(Z_{ii})I_2)$ and define $\mathcal L(Z)=4Z-\mathcal B(Z)$. We have $\|\mathcal B(Z)\|_{\rm op}\le2\|Z\|_{\rm op}$ and $\|\mathcal L(Z)\|_{\rm op}\le6\|Z\|_{\rm op}$. Independence and the uniform circle moments give
\[
 \mathbb E (QGQ)_{ij}=G_{ij}/4\quad(i\ne j),\qquad
 \mathbb E (QGQ)_{ii}=(2G_{ii}+\tr(G_{ii})I_2)/8.
\]
Consequently $\mathbb E\mathcal L(QGQ)=G$. Define
\[
 \widehat G=q^{-1}\sum_{l=1}^q\mathcal L(J_{x_l}Y_lJ_{x_l}^\top).
\]
The error terms contribute at most $6\eta$, since $\|J_x\|_{\rm op}=1$. The independent centered symmetric matrices $X_l=\mathcal L(Q_lGQ_l)-G$ have norms at most $7M$ and $\|\sum_l\mathbb EX_l^2\|_{\rm op}\le49qM^2$. The two-sided self-adjoint matrix Bernstein inequality \citep[Theorem 6.1]{tropp2012user} gives
\[
 \Pr\{\|q^{-1}\textstyle\sum_l X_l\|_{\rm op}>\epsilon M\}
 \le4n\exp\left(-\frac{q\epsilon^2}{98+14\epsilon/3}\right).
\]
Since $\epsilon<1$, this proves the upper bound. It also proves the claimed upper count on the smaller class by applying the decoder to $Y_l-I_n$ and adding $I_{2n}$, with $M=a$.

For the converse, draw a uniform perfect matching of the coordinates and independently assign a uniform sign to each edge. In the ordering of the previous theorem, use $G=I+a\left(\begin{smallmatrix}0&A\\-A&0\end{smallmatrix}\right)$, where $A_{ij}$ on a matched edge $i<j$ is its sign, $A_{ji}=-A_{ij}$, and all other entries vanish. Thus $A$ is skew-orthogonal and the Gram has the stated trace, norm and positivity. Each matched edge contributes just one symmetric off-diagonal pair to the Fisher matrix, of magnitude $a|\sin(x_i-x_j)|$. Define the error function by canceling each such entry whenever its magnitude is at most $\eta$, leaving all other entries unchanged. The error has operator norm at most $\eta$ because the edges are disjoint. This function is fixed by the matching and signs, independent of the sampler's randomness, and depends only on the queried site.

Condition on the sampler's nonadaptive list, with any internal random seed fixed. Partition the circle into $b$ equal half-open arcs, and group coordinates according to their $q$ arc indices. There are at most $b^q$ groups. Two coordinates in the same group have their edge entry erased at every queried site. If $s_j$ are group sizes and $N=\sum_j\binom{s_j}{2}$, let $X$ count the matched edges within groups. Its mean is $\mu=N/(n-1)\ge (n^2/b^q-n)/(2(n-1))$. Each possible within-group edge is included with probability $1/(n-1)$; two disjoint edges are included with probability $1/((n-1)(n-3))$, and overlapping edges cannot both occur. Therefore
\[
 \mathbb E[X(X-1)]\le \frac{N^2}{(n-1)(n-3)},\qquad
 \operatorname{Var}X\le\mu+\frac{2\mu^2}{n-3}.
\]
Chebyshev's inequality bounds $\Pr(X=0)$ by $1/\mu+2/(n-3)$. Conditional on the list and matching with $X\ge1$, pick one such edge deterministically. Even if the decoder is given the matching and every other sign, the chosen sign remains uniform after observing the transcript. The two compatible Grams have distance $2a$, so at least one has estimation error at least $a$. Conditional probability of this event is at least $1/2$. Averaging first over the matching and signs, then over the algorithm's randomness, yields the bound for this event for at least one fixed input and its error function; the same input works for every $\tau<a$. If $q\le(\log n)/(2\log b)$, the lower bound tends to $1/2$, proving the order lower bound (odd $n$ follows by using $n-1$ active coordinates and one fixed identity block). The upper bound gives the other direction by choosing $6\eta<\tau$ and $\epsilon a\le\tau-6\eta$.
\end{proof}

\paragraph{Adaptive acquisition.} The same input class gives a logarithmic lower bound even when each site is selected from the preceding observations. Keep $a,\eta,b$ as in Theorem~\ref{thm:randomfisher}, and take even $n$. For every randomized adaptive scheme with at most $q\ge1$ snapshots, if $n\ge4b(2b^2)^{q-1}$, there is a fixed Gram and a fixed site-dependent error function of the same form as above such that, for every $\tau<a$,
\begin{equation}\label{eq:adaptivefisherlower}
 \Pr\{\|\widehat G-G\|_{\rm op}>\tau\}
 \ge\frac12\left(1-\frac{160b^2}{n}\frac{(2b)^q-1}{2b-1}\right).
\end{equation}
In particular, with $a,\eta$ fixed, $q\le(\log n)/(2\log(2b))$ forces failure probability at least $1/2-o(1)$. The upper bound of Theorem~\ref{thm:randomfisher} therefore has optimal logarithmic order even against fully adaptive randomized acquisition, at fixed accuracy and confidence and sufficiently small fixed positive error tolerance.

\emph{Proof.} Use the signed matching distribution and the fixed error function in the preceding proof. Fix the algorithm's random seed. Give the learner a more informative response: at each site reveal all previously unknown edges whose endpoints belong to different arcs of the fixed $b$-arc partition, together with their signs. These responses can simulate the noisy Fisher snapshots exactly. A known edge can be evaluated and thresholded at any site; an unknown edge in the same arc has magnitude at most $\eta$ and is erased. The extra response need not be a Fisher matrix.

After $t$ queries, remove the endpoints of all revealed edges. Group the remaining vertices by their histories of arc indices. Conditional on the stronger transcript, the hidden matching is an independent uniform perfect matching in each remaining group, with independent uniform edge signs. Initially this holds by construction. Given the transcript, the next partition is fixed; revealing all edges crossing its parts specifies disjoint edges and rules out any other cross-part edge. All remaining matchings within the parts have equal prior weight and are feasible, so the conditional law factors into uniform matchings. Signs on unrevealed edges are independent of the transcript. This argument does not condition on an independently chosen list of sites. Empty groups are discarded; every nonempty remaining group has even size.

Write $m_t$ for the number of remaining vertices and $g_t\le b^t$ for the number of remaining groups. Given the transcript at time $t-1$, let $s$ be the size of one group and $s_1,\ldots,s_b$ its part sizes under the next query. For the number $X$ of edges retained within its parts,
\[
 2\mathbb EX=\frac{\sum_j s_j(s_j-1)}{s-1}\ge s/b-1.
\]
The inequality uses $\sum_j s_j^2\ge s^2/b$ and holds also if $s<b$. For $s\ge4$ the second-moment calculation in the preceding proof gives $\operatorname{Var}X\le\mathbb EX+2(\mathbb EX)^2/(s-3)\le5\mathbb EX$, since $\mathbb EX\le s/2$. For $s=2$ the retained edge count is deterministic. Conditional independence across groups now gives
\[
 \mathbb E[m_t\mid\mathcal H_{t-1}]\ge m_{t-1}/b-g_{t-1},\qquad
 \operatorname{Var}(m_t\mid\mathcal H_{t-1})\le10m_{t-1},
\]
where $\mathcal H_{t-1}$ denotes the stronger transcript. On the event $m_{t-1}\ge n/(2b)^{t-1}$, the assumed bound on $n$ implies $g_{t-1}\le m_{t-1}/(4b)$. Chebyshev's inequality bounds the conditional probability of $m_t<m_{t-1}/(2b)$ by $160b^2/m_{t-1}$. Sum these bounds over the first failed step to obtain
\[
 \Pr\{m_q<n/(2b)^q\}\le\frac{160b^2}{n}\sum_{t=0}^{q-1}(2b)^t.
\]
If any edge remains, even revealing its identity and all other hidden information leaves its sign uniform. Flipping that sign changes the Gram by operator norm $2a$, so at least one of the two possibilities incurs error at least $a$. Averaging the conditional failure probability over the transcript, the input and the independent random seed gives~\eqref{eq:adaptivefisherlower} for some fixed input, simultaneously for every $\tau<a$. A scheme stopping early can be padded to $q$ queries. Odd dimensions follow by adding a fixed identity coordinate pair to the even-dimensional construction. For $q\le(\log n)/(2\log(2b))$, the size condition holds eventually and the geometric sum divided by $n$ tends to zero. \hfill$\square$

Hidden-matching reconstruction from scalar edge-detection queries has different query costs even with adaptive sampling \citep{alon2004hidden}. Here a query returns a full matrix, and hidden signs remain unobserved under bounded errors. Both lower bounds use bounded site-dependent errors, not independent Gaussian noise. They count full matrix-valued queries. The positive result estimates a fixed unknown Gram; choosing a Gram after seeing the random list would violate its quantifier.

\paragraph{Mixed Fourier features.} The same pointwise sampling principle extends to Theorem~\ref{thm:stablefourier}. Let $d_f=2|\mathcal A|>0$ denote the feature dimension. For fixed $G$ of norm at most $M$ and bounded incidence $(m,K,B)$, use the local scalar probes of that theorem with absolute errors at most $\zeta$, plus $q$ independent uniform full Fisher snapshots with norm errors at most $\eta$. There is a linear estimator satisfying, for $q\ge C_{m,K,B}\epsilon^{-2}\log(2d_f/\delta)$,
\begin{equation}\label{eq:randommixed}
 \Pr\{\|\widehat G-G\|_{\rm op}\le\epsilon M+C_{m,K,B}(\eta+\zeta)\}\ge1-\delta.
\end{equation}
To see this, recover the near blocks by the explicit linear coefficient inversion in the proof of Theorem~\ref{thm:stablefourier}. Its block row-sum estimate gives $\|\widehat G_{\rm near}-G_{\rm near}\|_{\rm op}\le C\zeta$. Symmetrize the estimate if necessary. Let $H_x$ be the linear map $v\mapsto h(x)$ defined there, and $S_x=J_x H_x$. Its bounds give $\mathbb ES_x=I$, $\|H_x\|_{\rm op}^2\le4B$ (by Cauchy--Schwarz on each assigned coordinate), $\|S_x\|_{\rm op}^2\le4mK^2 B^2$, and $\mathbb E\|(S_x-I)v\|^2\le2mK^2B\|v\|^2$. Centered blocks with disjoint neighborhoods have zero cross covariance, so
\[
 \mathbb E[S_x^\top G S_x]=G+\mathcal C(G_{\rm near}),\qquad
 \mathcal C(Z)=\mathbb E[(S_x-I)^\top Z(S_x-I)].
\]
The decoder is $q^{-1}\sum_l H_{x_l}^\top Y_lH_{x_l}-\mathcal C(\widehat G_{\rm near})$. The correction is a known linear map, computable by finite Fourier moment integration, with operator-norm bound $2mK^2B\|Z\|_{\rm op}$. The errors contribute at most $4B\eta+C\zeta$. The centered exact snapshot terms have norms at most $8mK^2B^2M$, so the same matrix Bernstein argument proves~\eqref{eq:randommixed}. No sparsity of $G$ is needed. The number of additional local scalar probes is $O_{m,K,B}(n)$; neither this nor the snapshot count includes the cost of estimating a Fisher matrix from raw observations.

\pdfbookmark[0]{Appendix L. A sharp tensor recovery deadline}{outline-tensor_time-1}
\section{A sharp tensor recovery deadline}\label{app:tensortime}
We strengthen Theorem~\ref{thm:sharp} to a time-dependent statement. Let $p=d-2$, $0<\varepsilon<\sqrt2$, and $n\ge4$. In the setting of that theorem, allow $0\le\alpha<1$. For physical time $T\ge0$, define
\[
 R_T(D)=\Pr\{\|T_{x(T)}-T_e\|_F>\varepsilon\},\qquad
 R_T^+(D)=\Pr\{\sup_{t\ge T}\|T_{x(t)}-T_e\|_F>\varepsilon\}.
\]
In discrete time $T=k\eta$ and the supremum is over the corresponding time grid. Both worst-case risks, with the supremum over fixed Fisher-matched $D$ of norm at most $\alpha$, have order
\begin{equation}\label{eq:tensortime}
 \min\left\{1,\left(\alpha+\frac1{1+T/n^{p/2}}\right)^{1/p}\right\}.
\end{equation}
The comparison constants depend only on $d,\varepsilon$; they are uniform in $n,T,\alpha$ and, for normalized descent, $0<\eta\le1/(4d)$. The lower bound holds with equal trace imposed. In particular, the noiseless isometric reference alone needs physical time of order $n^{p/2}\delta^{-p}$ for failure tolerance $\delta$ tending to zero, uniformly in $n\ge4$.

\begin{proof}
Write $s_*=\sqrt n\,x^\top e$ for the scaled signed overlap at initialization, $S=T/n^{p/2}$, and $t_\varepsilon=(1-\varepsilon^2/2)^{1/d}\in(0,1)$. The tensor error exceeds $\varepsilon$ exactly when $|x^\top e|<t_\varepsilon$. Use the local derivative bound $B=B(v_0)$ of~\eqref{eq:flagjet}, which has second moment at most $K_d\alpha^2$, independently of $s_*$ in the sense that $s_*$ is independent of $(e,v_0)$. We may assume $\alpha$ is smaller than the degree-dependent thresholds in the previous escape estimates: for larger $\alpha$ the desired upper bound follows from one. Similarly it suffices to consider $S$ above a fixed sufficiently large constant depending on $d,\varepsilon$.

\emph{Uniform time after escape.} We first quantify the escape argument above. Whenever the restart satisfies $|\sqrt n\,t_0|\ge1$ and its local derivative bound is sufficiently small, the overlap increases in absolute value to one. In flow, up to $|t|=1/\sqrt2$, the bound $\dot{|t|}\ge(d/4)|t|^{p+1}$ shows that the time needed is at most $4n^{p/2}/(dp)$. In descent,~\eqref{eq:discretetinc} gives $|t|^+-|t|\ge \eta d|t|^{p+1}/8$ and $|t|^+\le2|t|$ before the crossing of $1/\sqrt2$. Integrating $pu^{-p-1}$ between consecutive overlaps shows that $|t|^{-p}$ decreases by at least $p2^{-p-1}\eta d/8$ per such step. Thus the physical time through this part is at most $C_d n^{p/2}+\eta$. From $1/\sqrt2$ to $t_\varepsilon$, when the latter is larger, the flow or step increment is bounded below by a positive constant (times $\eta$ in descent) depending only on $d,\varepsilon$, by the near-pole estimates. Consequently the entire restart reaches and remains within accuracy $\varepsilon$ after time at most $C_{d,\varepsilon}n^{p/2}$, including discrete overshoot. Starts already beyond the required accuracy and in the escape region stay there. Negative overlaps follow by antipodal symmetry.

\emph{Upper bound.} Restrict to good slices $(e,v_0)$ with $B\le b_d/3$, reducing $b_d$ as needed to meet both previous escape thresholds. Starts outside the central strip recover to the required accuracy in the restart time just proved. For any two central starts with separation $\Delta_0$, use the continuous or discrete comparison above, with reference drift constant $a_d>0$, Lipschitz disturbance $b\le K_d' B$ and scaled time (step $h=\eta n^{-p/2}$ in descent). If
\[
 \Delta_0^p>C_{d,\varepsilon}\max\{B,(1+S)^{-1}\},
\]
then the comparison ensures that one trajectory exits through an overlap face with transverse displacement less than $1/(2\sqrt n)$ by scaled time at most $C_d\Delta_0^{-p}+h$ (omit $h$ in flow). Indeed the condition makes the cone and displacement inequalities hold, and the reciprocal-separation estimates bound the exit time. Choose the displayed constant large enough and $S$ large enough so that this exit occurs before $S/2$ and leaves time for the restart. Taylor's bound~\eqref{eq:flagtaylor} gives the required derivative bound at the new direction, including on the final discrete step; a pole needs no restart. At least one of the two starts then has error at most $\varepsilon$ at all times after $T$. This reasoning includes $B=0$, when any positive separation satisfies the disturbance requirements. Hence on each good slice the late-start set has diameter at most $C_{d,\varepsilon}(B+(1+S)^{-1})^{1/p}$ and lies inside $[-1,1]$. Its conditional probability is at most a numerical constant times this diameter, by the bounded density of $s_*$. Markov's inequality bounds the bad slices by $C_d\alpha^2$, and concavity and the second moment estimate give
\[
 R_T^+(D)\le C_{d,\varepsilon}\big[\alpha^2+ (\alpha+(1+S)^{-1})^{1/p}\big].
\]
The trivial bound one and the earlier reductions yield the upper bound in~\eqref{eq:tensortime}. The late event is measurable by continuity in flow and countably many rational-time tests, or a countable union in descent.

\emph{Lower bound from finite time.} Take $D=0$. For the nonnegative scaled absolute overlap $s$, the reference flow in scaled time has $s'\le d s^{p+1}$, and the normalized map satisfies $s^+\le s+hd s^{p+1}$. The scalar solution $y(\tau)=s_0(1-dp\tau s_0^p)^{-1/p}$ dominates either trajectory up to the deadline wherever its denominator is positive. For descent this follows by induction, since the increasing solution of $y'=dy^{p+1}$ exceeds its forward Euler increment. Choose $c=c_{d,\varepsilon}>0$ so that $c\le\min(1/2,t_\varepsilon/2)$ and $dp c^p<1-2^{-p}$. Every start with $|s_*|\le c(1+S)^{-1/p}$ has $s(S)\le2|s_*|$, hence $|t(T)|<t_\varepsilon$ (apart from the harmless zero-overlap case which also fails). The density of $s_*$ has a uniform positive lower bound on $[-1/2,1/2]$ for $n\ge4$: it is even and decreases away from zero, has variance one, and $\Pr(|s_*|\le2)\ge3/4$ gives $\rho_n(0)\ge3/16$; its factor $(1-s^2/n)^{(n-3)/2}$ is bounded below there by a numerical positive constant. This yields $R_T(0)\ge c'_{d,\varepsilon}(1+S)^{-1/p}$.

\emph{Lower bound from permanent trapping.} Use the supported quaternion design of Corollary~\ref{cor:quatsupport} with $k=4\lfloor n/4\rfloor$. With probability at least $1/2$ over the target, $\|P_Ue\|^2\ge1/7$, so its competing coefficient $\beta=(\alpha/2)\|P_Ue\|^d$ is bounded below by a degree-dependent multiple of $\alpha$. In the notation of that proof take initial squared target and competitor masses $q,v$ with $q/v<c_0\beta^{1/(r-1)}$, where $r=d/2$ and $0<c_0<\min(1,t_\varepsilon^2)$. The ratio decreases under either algorithm and $v\le1$, so $q<t_\varepsilon^2$ throughout training. Conditional on the target, $q/v$ is a ratio of independent $\chi^2_1$ variables, so its square root has the absolute standard Cauchy law. The probability of this event is $\frac2\pi\arctan(\sqrt{c_0}\beta^{1/p})\ge c_{d,\varepsilon}''\alpha^{1/p}$. This design has equal trace. Taking the maximum of the two lower bounds, both for the error at the deadline, proves~\eqref{eq:tensortime} for both risks. The reference time claim follows by applying the upper bound at $\alpha=0$ and the reference lower bound, solving the two inequalities for small $\delta$.
\end{proof}

The time scale $n^{p/2}$ reflects the initial overlap $n^{-1/2}$ and the reference drift of order $|t|^{p+1}$. The information exponent in online stochastic learning likewise describes the initial search phase \citep{online2021}, but that theory counts independent training samples with stochastic gradients. Equation~\eqref{eq:tensortime} is a worst-case deterministic-objective deadline law within an entire Fisher-equivalent class. It also quantifies an irreducible error floor: to guarantee a small failure tolerance $\delta$ uniformly in this class, distortion of order at most $\delta^p$ is necessary and sufficiently small distortion of that order, together with time of order $n^{p/2}\delta^{-p}$, suffices. Neither statement bounds the cost of arbitrary reconstruction algorithms.

\pdfbookmark[0]{Appendix M. A passage bound with nonuniform initialization}{outline-general_passage-1}
\section{A passage bound with nonuniform initialization}\label{app:generalpassage}
\paragraph{Proof of Theorem~\ref{thm:passage}.}
The flow assertion follows from Lemma~\ref{lem:flagcone}. For completeness, the discrete comparison is given here for an arbitrary reference map, so that normalization of a particular training rule can be checked separately.

Let two starts have scalar separation $\delta>0$ and the same transverse coordinate zero. At a grid time write $\Delta=s_2-s_1$ and $z=\|w_2-w_1\|$. While both points remain in the strip times ball, suppose $\Delta\ge\delta$, $z\le\Delta$, and $a\delta^p\ge8b$. The hypotheses and triangle inequality imply
\begin{align*}
 \Delta^+&\ge\Delta+ha\Delta^{p+1}-hb(\Delta+z)
 \ge\Delta+\tfrac12 ha\Delta^{p+1},\\
 z^+&\le z+hb(\Delta+z)\le\Delta+2hb\Delta\le\Delta^+.
\end{align*}
These inequalities prove preservation of the cone by induction, including on the exit step. Since $0\le ha\Delta^p/2\le1/2$ before exit, the elementary inequality $1-(1+y)^{-p}\ge p(3/2)^{-p-1}y$ for $0\le y\le1/2$ gives
\[
 \Delta^{-p}-(\Delta^+)^{-p}\ge c_p ha,
 \qquad c_p=\tfrac p2(3/2)^{-p-1}.
\]
Thus the first exit occurs by grid time $c_p^{-1}/(a\delta^p)+h$; otherwise the inverse power would become nonpositive. The step assumption implies $h\le1/(a2^p)\le1/(a\delta^p)$. Each transverse coordinate has norm at most $b(c_p^{-1}+1)/(a\delta^p)$ at that first exit, since each increment has norm at most $hb$ up to and including the exit. For flow use the corresponding bounds $2/(ap\delta^p)$ and $2b/(ap\delta^p)$ from Lemma~\ref{lem:flagcone}. Choose $A_p$ larger than $8$, $4(c_p^{-1}+1)$ and $8/p$. If
\[
 a\delta^p>A_p(b+S^{-1}),
\]
then the exit occurs before time $S$, with transverse norm strictly below $1/2$. It cannot be solely a transverse exit, so at least one trajectory exits through a scalar face (or crosses it in discrete time). Two starts in the nonexit set therefore cannot be further apart than $(A_p(b+S^{-1})/a)^{1/p}$. Its diameter is also at most two. The same argument covers $b=0$. The definition of an admissible exit uses the first departure from the strip times ball; points at the scalar endpoints at initialization are counted as already exited. The nonexit event is measurable for continuous flows and discrete updates with continuous maps: in flow one can characterize survival in the compact strip and the first boundary hitting time by the continuous sample path, and in discrete time by countably many tests.

Every subset of the real line of finite diameter is contained in an interval of that length (or intervals with lengths arbitrarily close to it). The conditional interval small-ball bound gives the claimed probability, whether or not the set is connected. The restart hypothesis converts a passage guarantee to a recovery guarantee. For a random slice with constants $a,b,K,T_0$ depending on that slice, the bound may be integrated conditionally, adding the mass of slices on which the hypotheses do not hold. There is no independence assumption on the subsequent trajectories. In the tensor proof the local bound is independent of signed initial overlap after conditioning on the target and perpendicular direction. In the graph proof, estimates on neighboring trajectories are required before using a scalar comparison.

\paragraph{Sharpness of the general local rate.}
For $p>0$, $0<\beta\le1$, take the scalar flow $s'=c a s|s|^p-bs$ on $[-1,1]$, with $c=2^p$. The reference drift satisfies the passage inequality: for $u,v$ of the same sign it follows from superadditivity of $t^{p+1}$ on the positive half-line, and for opposite signs it follows from convexity. The perturbation has Lipschitz constant $b$ and no transverse component. Give $s_0$ the distribution with density $(\beta/2)|s|^{\beta-1}$ on $[-1,1]$. Its interval masses are at most $t^\beta$, and $\Pr(|s_0|\le r)=r^\beta$ for $0\le r\le1$. If $b>0$, all starts with $|s_0|<\min(1,(b/(ca))^{1/p})$ never reach a scalar face. For any $b\ge0$ the absolute value is bounded, up to its first exit, by the solution of $y'=ca y^{p+1}$ from $y(0)=|s_0|$. The latter has $y(S)\le1/2$ whenever $|s_0|\le (2^p+capS)^{-1/p}$, by direct integration. Therefore the nonexit probability is bounded below by a constant times
\[
 \min\{1,((b+S^{-1})/a)^{\beta/p}\}.
\]
Here the constant depends only on $p,\beta$; use the larger of the two lower bounds and $\max(b,S^{-1})\ge(b+S^{-1})/2$. This is sharp for the abstract flow class. It does not prove that every statistical experiment admits a perturbation realizing the scalar example. The model-specific constructions supply attainability within the respective Fisher constraints.

\begin{samepage}
\pdfbookmark[0]{Appendix N. Stable identification and recovery from approximate terminal information}{outline-terminal_stability-1}
\section{Stable identification and recovery from approximate terminal information}\label{app:terminalstability}
For the homogeneous feature map $T_x=x^{\otimes d}$, write $r=\lfloor d/2\rfloor$ and let $D$ be a self-adjoint form on the symmetric lift. Define
\[
 \zeta(D)=\max_{\|x\|=\|v\|=1}|E_{D,r}(x,v)|,
 \qquad M(D)=\max_{\|x\|=\|y\|=1}|\langle T_x,DT_y\rangle|,
\]
where $E_{D,r}$ is the directional energy of Theorem~\ref{thm:jethierarchy} with the possibly indefinite form $D$. Exact terminal information identifies the Gram. The following theorem distinguishes the conditioning of that identification from the conditioning of distances on the model.

\begin{theorem}[Sharp conditioning at the identifying order]\label{thm:terminalconditioning}
Fix $d\ge2$. For all $n\ge2$, there are positive constants depending only on $d$ such that
\begin{align}
 c_d M(D)&\le \zeta(D)\le C_d M(D),\label{eq:terminalbiform}\\
 \|D\|_{\rm op}&\le C_d n^{d-1}\zeta(D),\label{eq:terminalop}\\
 \sup_{\substack{\|x\|=\|y\|=1\\T_x\ne T_y}}
 \frac{|\langle T_x-T_y,D(T_x-T_y)\rangle|}{\|T_x-T_y\|_F^2}
 &\le C_d\zeta(D).\label{eq:terminalchord}
\end{align}
The power $n^{d-1}$ in~\eqref{eq:terminalop} is sharp as $n\to\infty$ for fixed $d$, even when $D=G_A-G_B$, $\tfrac12 I\preceq G_A,G_B\preceq\tfrac32 I$, $\tr G_A=\tr G_B=\dim\operatorname{Sym}^d(\R^n)$, and the fields through order $r-1$ agree exactly (including order zero). In particular for $d\ge4$ these examples have identical ambient Fisher fields. They can be chosen with $\|D\|_{\rm op}=1$ and $\zeta(D)\le C_dn^{-(d-1)}$.
\end{theorem}
\end{samepage}

\begin{proof}
\par\medskip\noindent\textit{Restriction to two-dimensional planes.}\par
Let $P(x,y)=\langle T_x,DT_y\rangle$. On a two-dimensional Euclidean plane, the terminal energy and the supremum of $|P|$ on pairs of unit vectors are norms on the finite-dimensional space of symmetric biforms of bidegree $(d,d)$. For the first norm, positive definiteness follows from Theorem~\ref{thm:jethierarchy}(i); for the second it follows by homogeneity. Equivalence of these norms on $\R^2$ gives constants depending only on $d$. Every pair $x,y$ or $x,v$ in the ambient space is contained in such a plane, including collinear pairs. Taking the maxima proves~\eqref{eq:terminalbiform}.

Polarize $P$ separately in its two arguments. The resulting multilinear form evaluates $D$ on two symmetric tensor products of $d$ vectors. Its value on products of unit vectors is bounded by $C_d M(D)$: for a symmetric $d$-linear form $F$ the polarization identity
\[
 F(u_1,\ldots,u_d)=\frac{1}{2^d d!}\sum_{\epsilon\in\{-1,1\}^d}
 \left(\prod_i\epsilon_i\right) F\left(\sum_i\epsilon_i u_i,\ldots,\sum_i\epsilon_i u_i\right)
\]
gives a factor at most $d^d/d!$ in each argument. For a unit tensor $X$ in the symmetric lift, expand its first $d-1$ indices in a fixed orthonormal basis. Then
\[
 X=\sum_{i_1,\ldots,i_{d-1}}\operatorname{sym}(e_{i_1}\otimes\cdots\otimes e_{i_{d-1}}\otimes u_{i_1,\ldots,i_{d-1}}),
 \qquad \sum_{i_1,\ldots,i_{d-1}}\|u_{i_1,\ldots,i_{d-1}}\|^2=1.
\]
The sum of the norms of these last vectors is at most $n^{(d-1)/2}$. Expanding $\langle X,DX\rangle$ and using the polarized bound proves~\eqref{eq:terminalop}.

For a chord $T_x-T_y$, telescope the difference of the $d$ tensor factors. The sum of the products of the norms in the resulting symmetric product expansion is at most $d\|x-y\|$. For even $d$ choose the sign of $y$ so that $x^\top y\ge0$ without changing $T_y$; then $\|x-y\|\le\|T_x-T_y\|_F$. For odd $d$ the inequality $1-t\le2(1-t^d)$ on $[-1,1]$ gives the same estimate with factor $\sqrt2$. Polarizing as above now proves~\eqref{eq:terminalchord}. When the order-zero fields agree exactly, $P(x,x)=0$ and the left side of~\eqref{eq:terminalchord} also bounds $M(D)/2$ from below. Thus, in that case, normalized chord discrepancy and terminal discrepancy are equivalent with dimension-independent constants.

\par\medskip\noindent\textit{Sharpness with exact lower-order information.}\par
Put $q=2r$, and first work in dimension $m$. Take a unit symmetric $d$-tensor $A$ and write $A(u_1,\ldots,u_d)$ for its multilinear evaluation. Define the symmetric biform
\begin{equation}\label{eq:antiswap}
 P_A(x,y)=\sum_{k=0}^{q}(-1)^k\binom{q}{k}A(x^{d-k},y^k)A(y^{d-k},x^k).
\end{equation}
Here powers in a multilinear evaluation denote repeated arguments. Let $S_i$ exchange the $i$th slots of two $d$-tensors, regarded as a self-adjoint permutation on their tensor product. Formula~\eqref{eq:antiswap} is the evaluation of $\prod_{i=1}^{q}(I-S_i)(A\otimes A)$ against $T_x\otimes T_y$. Each antisymmetrized pair contributes a factor $s-t$ upon substituting $x=u+tv$, $y=u+sv$. Thus $P_A(u+tv,u+sv)$ is divisible by $(s-t)^q$. Since $q$ is even, $P_A$ is symmetric; the separately symmetrized coefficient tensor represents a self-adjoint operator $D_A$ on the lift. Its Frobenius norm, and hence its operator norm, are at most $2^q$, because the symmetrization is an orthogonal projection and each permutation preserves norm. All derivative energies through order $r-1$ vanish identically for this form.

For $1\le k\le d-1$, let $A_{[k]}$ be the matrix flattening with $k$ indices on one side and $d-k$ on the other, and set $\rho_k=A_{[k]}A_{[k]}^\top$. Swapping $k$ slots in $A\otimes A$ and taking its inner product with the original product gives $\tr(\rho_k^2)$ by expansion of the indices. The cases $k=0,d$ give one. Consequently
\[
 \langle A,D_A A\rangle=\sum_{k=0}^q(-1)^k\binom qk\tr(\rho_k^2),
\]
with these endpoint conventions. Because $\tr\rho_k=1$, the interior terms are bounded by $\|A_{[k]}\|_{\rm op}^2$.

There exist unit symmetric tensors $A=A_m$ for which
\begin{equation}\label{eq:randomAsmall}
 \sup_{\|x\|=1}|A(x^d)|\le C_d m^{-(d-1)/2},\qquad
 \max_{1\le k<d}\|A_{[k]}\|_{\rm op}=o(1).
\end{equation}
For completeness, choose $A$ uniformly on the unit sphere of $\operatorname{Sym}^d(\R^m)$ of dimension $N_d=\binom{m+d-1}{d}$. For a fixed test vector of norm at most one, the spherical coordinate tail is at most $2\exp(-cN_d u^2)$ for $0<u\le1$, with a numerical $c>0$ (from the coordinate density, or the normalized Gaussian representation). For pure powers, a fixed sufficiently fine net of the unit sphere has at most $C_d^m$ elements. Polarization bounds the Lipschitz constant of $x\mapsto A(x^d)$ by a degree-dependent constant times its supremum on the sphere, so the net maximum controls the supremum up to a factor two. The tail bound and union bound give the first assertion with probability tending to one. For a flattening, its nonzero part acts between symmetric $k$- and $(d-k)$-tensors. Testing against two unit tensors in these spaces evaluates $A$ against their symmetrized product of norm at most one. Fixed $1/4$-nets in the two spheres have total number of pairs at most $9^{N_k+N_{d-k}}$; their maxima control the matrix operator norm up to factor two. The tail and union bound give $\|A_{[k]}\|_{\rm op}\le C\sqrt{(N_k+N_{d-k})/N_d}=o(1)$ with probability tending to one. There are only $d-1$ flattenings. The two requirements therefore hold simultaneously. The first order in~\eqref{eq:randomAsmall} is the known optimal spectral-to-Frobenius norm ratio for fixed degree \citep{kozhasov2024rankone}; the additional flattening requirements follow from the same net argument.

For such tensors $\langle A,D_A A\rangle$ tends to two for even $d$ and one for odd $d$, because the $k=0$ term is one and the $k=d$ term, when present, is also one. Hence $\|D_A\|_{\rm op}\ge1/2$ for all sufficiently large $m$. Polarization of $A$ and~\eqref{eq:randomAsmall} imply $M(D_A)\le C_d m^{-(d-1)}$ by~\eqref{eq:antiswap}.

Finally take $m=\lfloor n/2\rfloor$, embed $D_A$ on the symmetric lift of an $m$-dimensional coordinate subspace, and subtract its identical copy on a disjoint $m$-dimensional coordinate subspace. Both operators are extended by zero on their orthogonal complements in the ambient lift. The difference has zero trace, operator norm at least $1/2$, and $M$ at most $2C_d m^{-(d-1)}$ since projection onto either subspace is a contraction. All lower-order energies still vanish, because the divisibility argument holds after projecting both arguments. Normalize this difference to operator norm one and put $G_A=I+D/2$, $G_B=I-D/2$. The trace and spectral bounds follow, and~\eqref{eq:terminalbiform} gives the asserted upper bound on $\zeta(D)$. These positive definite Grams identify every lifted signal. This proves sharpness under all the stated constraints.
\end{proof}

The classical comparison between tensor nuclear and spectral norms \citep{friedland2018nuclear} underlies the polarization upper bound. The constrained sharpness construction is needed because a generic small-spectral-norm rank-one form does not belong to the fiber of exactly matched lower-order information. Equation~\eqref{eq:terminalchord} also shows why recovery of the full lifted operator and recovery of distances on the model require different accuracies. The estimates concern a uniform error on the entire terminal directional field; they give no finite-query or raw-sample acquisition guarantee.

\begin{theorem}[Sharp recovery law for approximate terminal information]\label{thm:terminaldeadline}
Fix even $d\ge4$, $p=d-2$, $n\ge4$ and $0<\varepsilon<\sqrt2$. On the unit sphere take the identity reference and any fixed positive semidefinite Gram $G=I+D$ with $\zeta(D)\le\zeta$. The target and start are independent uniform unit vectors. Let $R_T(D),R_T^+(D)$ be the risks of Appendix~\ref{app:tensortime}. For flow and sufficiently small fixed positive normalized gradient steps, with deadlines on the corresponding grid in descent,
\begin{equation}\label{eq:terminaldeadline}
 \sup_D R_T(D)\asymp_{d,\varepsilon}\sup_D R_T^+(D)
 \asymp_{d,\varepsilon}
 \min\left\{1,\left(n^{p/2}\zeta+\frac{1}{1+T/n^{p/2}}\right)^{1/p}\right\}.
\end{equation}
The constants are uniform in $n,T,\zeta\ge0$ and the admissible step. The lower bound holds with $\tr G=\dim\operatorname{Sym}^d(\R^n)$ and $\|G-I\|_{\rm op}\le1/2$. No equality of the lower-order derivative fields is assumed.
\end{theorem}

\begin{proof}
\par\medskip\noindent\textit{From terminal accuracy to a passage bound.}\par
The polarized estimate in Theorem~\ref{thm:terminalconditioning} bounds the values and first two derivatives (in Euclidean operator norm) of
\[
 Q_e(x)=P(x,e)-\tfrac12 P(x,x)
\]
by $C_d\zeta$ on any fixed bounded ball, uniformly over unit $e$. Indeed differentiating replaces at most two of the multilinear arguments by unit direction vectors, with a bounded number of terms. The negative loss on the sphere is, up to a target-dependent constant, $H(x)=(x^\top e)^d+Q_e(x)$. The gradient of $Q_e$ vanishes at $x=e$, by cancellation of the first derivatives; it also vanishes at $-e$ since $d$ is even. The intrinsic Hessian on the unit sphere is bounded by $C_d\zeta$ from the Euclidean gradient and Hessian bounds. For $t=x^\top e\ge1/2$, integration of that Hessian along the shortest great circle from $e$ bounds $\|\operatorname{grad} Q_e(x)\|$ by $C_d\zeta\arccos t$. Since $\arccos t\le C\sqrt{1-t^2}$ here, the perturbation of the overlap velocity is bounded by $C_d\zeta(1-t^2)$. For sufficiently small $\zeta$ the full flow thus satisfies $\dot t\ge c_d(1-t^2)$ on this hemisphere region, and $t$ increases to one. It enters and remains in the required accuracy region in time $T_0=O_{d,\varepsilon}(1)$. Negative overlaps follow by antipodal symmetry. Larger $\zeta$ can be handled by the trivial risk bound.

In the central strip $|t|\le1/2$, use $x=te+\sqrt{1-t^2}v$, $v\perp e$, $\|v\|=1$. Put $s=2t$, $w=v-v_0$, where $v_0$ is the initial perpendicular direction. The vector field in these coordinates has reference scalar drift $f(s)=2d(1-s^2/4)(s/2)^{d-1}$ and transverse drift zero. Its derivative is bounded below by $c_d|s|^p$ for $|s|\le1$, since $(d-1)-(d+1)t^2\ge(3d-5)/4>0$. Integrating this derivative gives the passage bound of Theorem~\ref{thm:passage} with $a>0$ depending only on $d$. Extend the perturbation to the convex set $|s|\le1$, $\|w\|\le1$ using $v=v_0+w$ and the formulas~\eqref{eq:flagcoordinates} with $P_v=I-vv^\top$ for the tangential derivative. Here $1-t^2\ge3/4$, $\|v\|\le2$, and all derivatives of the chart through order two have dimension-independent bounds. The values and first derivatives of the perturbation velocities are therefore bounded by $C_d\zeta$. This includes the transverse speed. In contrast to the local moment argument for exact Fisher equality, this proof uses unscaled perpendicular displacement and the wider strip $|t|\le1/2$ in physical time.

The conditional law of $s_0$ given $(e,v_0)$ has density bounded by $C\sqrt n$ on its whole support: $t_0$ has the spherical coordinate density and is independent of the perpendicular direction. Applying the passage theorem and the restart above, for $T>T_0$ the probability of late failure is at most $\min(1,C_{d,\varepsilon}\sqrt n(\zeta+(T-T_0)^{-1})^{1/p})$. Starts outside the strip are covered by the same restart. For $T\ge2T_0+ n^{p/2}$ this is the claimed upper order; the remaining deadlines have a right side of~\eqref{eq:terminaldeadline} bounded below by a positive constant depending only on $d,\varepsilon$.

\par\medskip\noindent\textit{Normalized descent.}\par
Let $h>0$ denote the fixed step and $V=\operatorname{grad}H$. Near the positive pole the normalized step is $x^+=(x+hV)/\sqrt{1+h^2\|V\|^2}$. The above estimates give $e^\top V\ge c_d(1-t^2)$ and $\|V\|\le C_d\sqrt{1-t^2}$. Since $\sqrt{1+z}-1\le z/2$ for $z\ge0$, sufficiently small $h$ gives $t^+-t\ge c_d' h(1-t^2)$. The update stays on the unit sphere, and enters the accuracy region in bounded physical time (allowing one step of overshoot). The negative pole follows by symmetry.

On $|t|\le1/2$, the reference scalar map in $t$ is
\[
 F_h(t)=\frac{t+h d(1-t^2)t^{d-1}}{\sqrt{1+h^2d^2(1-t^2)t^{2d-2}}}.
\]
Its derivative satisfies $F_h'(t)-1\ge c_d h|t|^p$ for small $h$: differentiate the numerator and denominator, use the positive derivative bound on $d(1-t^2)t^{d-1}$, and bound the difference from the derivative of the numerator by $C_d h^2|t|^{2d-2}$. Integration gives the discrete reference passage inequality after the fixed scaling $s=2t$.

To bound the map perturbations after dividing by $h$, set $A_0=1-t^2$, $L=\partial_t H$, $L_0=d t^{d-1}$ and $Z=P_v\nabla_v Q_e$. Use
\[
 N=\sqrt{1+h^2(A_0 L^2+A_0^{-1}\|Z\|^2)},\quad
 N_0=\sqrt{1+h^2 A_0 L_0^2},\quad
 R=\frac{Z}{A_0(1-htL)},\quad N_v=\sqrt{1+h^2\|R\|^2}.
\]
On the actual sphere the exact update has $t^+=(t+h A_0 L)/N$ and $v^+=(v+hR)/N_v$. These formulas define the following extensions of the differences divided by the step:
\begin{align*}
 \frac{t^+-F_h(t)}h
 &=\frac{A_0(L-L_0)}{N}-\frac{(t+hA_0 L_0)h\big[A_0(L^2-L_0^2)+A_0^{-1}\|Z\|^2\big]}{NN_0(N+N_0)},\\
 \frac{v^+-v}h&=\frac R{N_v}-\frac{h\|R\|^2v}{N_v(N_v+1)}.
\end{align*}
As in the flow comparison, on the convex strip times ball $L-L_0,Z$ and their first derivatives are $O_d(\zeta)$, all other numerators and their first derivatives are bounded, and all denominators are bounded away from zero for small $h$ and $\zeta$. The displayed differences and their first derivatives are consequently $O_d(\zeta)$ uniformly in $h$. In particular the second difference bounds the transverse increment per step. The discrete part of Theorem~\ref{thm:passage} applies after scaling $s=2t$ and reducing the fixed step bound if necessary. Its exit can overshoot a strip face; the near-pole argument covers every such exit, with no need for a restart bound on the perpendicular direction. Rounding the restart time up to a grid time changes the time constant by at most $h$. This proves the same upper bound in discrete time.

\par\medskip\noindent\textit{Matching lower bound.}\par
The reference alone gives the time term by the lower bound of Appendix~\ref{app:tensortime}. For the distortion term let $C_2:\operatorname{Sym}^d(\R^n)\to\operatorname{Sym}^2(\R^n)$ contract $(d-2)/2$ pairs of indices, so that $C_2 T_x=\|x\|^{d-2}x^{\otimes2}$. Each contraction has operator norm at most $\sqrt n$ by Cauchy--Schwarz; thus $\|C_2\|_{\rm op}^2\le n^{p/2}$. Let $N_d=\dim\operatorname{Sym}^d(\R^n)$ and put $\tau=\tr(C_2^*C_2)/N_d$. Since $C_2$ has rank at most $n(n+1)/2$, $\tau\le C_d n^{-p/2}$ by the dimension formula. For a scalar $\lambda\ge0$ define
\[
 G=I+\lambda(\tau I-C_2^*C_2).
\]
It has the same trace as identity and $\|G-I\|_{\rm op}\le\lambda n^{p/2}$. The terminal directional discrepancy is at most $C_d\lambda$, since $C_2\mathrm d^r T_x[v^r]=\mathrm d^r(\|x\|^{d-2}x^{\otimes2})[v^r]$ has norm bounded by a degree-dependent constant for unit $x,v$, and the same is true of $\mathrm d^rT_x[v^r]$. Choose $\lambda=c_{d,\varepsilon}\min\{\zeta,n^{-p/2}\}$ with a sufficiently small positive constant. Then the Gram is positive definite, its distortion is at most $1/2$, and $\zeta(D)\le\zeta$.

On the unit sphere the self-energy is constant, and the negative loss is $(1+\lambda\tau)t^d-\lambda t^2$ up to constants. For $\lambda>0$ the overlap has inward velocity when
\[
 0<|t|<t_* =\left(\frac{2\lambda}{d(1+\lambda\tau)}\right)^{1/p}.
\]
For flow $|t|$ decreases to zero from such a start. For the normalized step the scalar update multiplies $t$ by
\[
 \frac{1+h(1-t^2)(d(1+\lambda\tau)t^p-2\lambda)}{\sqrt{1+h^2\|V\|^2}}.
\]
On this interval the factor is in $(0,1]$ for the same sufficiently small step bound. Thus the interval is invariant, with $|t|$ nonincreasing. Take $c_{d,\varepsilon}$ small so that $t_*\le\min\{1/(2\sqrt n),(1-\varepsilon^2/2)^{1/d}/2\}$ uniformly in $n$. All starts inside this interval fail the required accuracy at every time. The density of $\sqrt n t_0$ is bounded below on $[-1/2,1/2]$ for $n\ge4$, so their probability is at least $c_{d,\varepsilon}\sqrt n\lambda^{1/p}$. This is a constant multiple of $\min\{1,(n^{p/2}\zeta)^{1/p}\}$. Combining with the reference time lower bound proves~\eqref{eq:terminaldeadline}, including $\zeta=0$.
\end{proof}

At fixed accuracy and sufficiently small failure tolerance $\delta$, sufficiently small $\zeta$ of order $\delta^p n^{-p/2}$ and time of order $n^{p/2}\delta^{-p}$ suffice, and both orders are necessary. At fixed failure tolerance the field-error scale for recovery is therefore $n^{-(d-2)/2}$, whereas Theorem~\ref{thm:terminalconditioning} requires order $n^{-(d-1)}$ for a uniform fixed-accuracy operator-norm guarantee. In particular one can guarantee small recovery risk at terminal discrepancies for which lifted Gram reconstruction is poorly conditioned. The sharp lower bound for recovery uses a visible change of the Fisher field; the upper bound controls the full terminal field, rather than first-order information alone. It leaves open the sharp joint tolerance in the operator norm and first-order Fisher discrepancy when $d\ge4$.

\pdfbookmark[0]{Appendix O. Recovery by measurement-normalized correlation}{outline-correlation_flow-1}
\section{Recovery by measurement-normalized correlation}\label{app:correlationflow}
The loss $\frac12\|LT_x-y\|^2$ includes a self-energy term that can dominate the weak alignment signal near a random initialization. Here $y=LT_e$ is noiseless. Instead, consider the signed normalized correlation
\begin{equation}\label{eq:correlationscore}
 H_G(x;e)=\frac{\langle LT_x,y\rangle}{\|LT_x\|\|y\|}
 =\frac{\langle T_x,GT_e\rangle}{\sqrt{\langle T_x,GT_x\rangle\langle T_e,GT_e\rangle}},
 \qquad G=L^\top L.
\end{equation}
The score is computable from the design and observations, without knowing the target direction. Euler's identity $J_x x=dT_x$ also gives $\|LT_x\|^2=d^{-2}x^\top I_G(x)x$ for the ambient Fisher field, so the normalization uses precisely its radial self-energy information. Eliminating a free scalar amplitude in least squares gives the squared correlation through variable projection \citep{golub1973variable}; we use the signed correlation directly. The gradient is the ordinary round-metric sphere gradient of this score. The following result allows arbitrary Gram perturbations of the identity, without requiring any derivative-energy agreement.

\paragraph{Proof of Theorem~\ref{thm:correlationflow}.}

\begin{proof}
Write $P(x,e)=\langle T_x,DT_e\rangle$, $Q(x)=1+P(x,x)$ on the unit sphere and $W(x,e)=(Q(x)Q(e))^{-1/2}$. Thus $H_G=W[(x^\top e)^d+P(x,e)]$. Since $G$ is positive definite, $Q\ge1-\alpha>0$ and the sphere flow exists globally. In the upper bound we may assume $\alpha$ is smaller than any fixed positive degree-dependent threshold, since otherwise the right side of~\eqref{eq:correlationlaw} is bounded away from zero. In particular let $\alpha\le1/2$. The values and first two sphere derivatives of $W-1$ are bounded by $C_d\alpha$, in operator norms, uniformly over $e,x$. Indeed $P(x,x)$ is a homogeneous polynomial of degree $2d$ restricted to the sphere. Differentiating the tensor products bounds its ambient derivatives up to order two by $C_d\alpha$ on the unit sphere; passing to sphere derivatives adds bounded curvature terms. Differentiation of the reciprocal square root uses denominators bounded away from zero. The same argument bounds the sphere $C^2$ norm of $H_G-(x^\top e)^d$ by $C_d\alpha$.

\paragraph{Random directional derivatives.}
Use $t=x^\top e$, $A=1-t^2$, and $x=te+\sqrt A\,v$ with $v\perp e$ unit. Without exact Fisher matching, all meridional degrees may occur:
\[
 P(x,e)=\sum_{j=0}^d t^{d-j}A^{j/2}h_j(v),\qquad
 h_j(v)=\binom dj\langle \operatorname{sym}(e^{\otimes(d-j)}\otimes v^{\otimes j}),DT_e\rangle.
\]
Let $v_0$ be the initial perpendicular direction and set
\[
 B=\max_{0\le j\le d,\ 0\le l\le j}
 n^{(j-l)/2}\|\nabla^l h_j(v_0)\|_F .
\]
Here derivatives act in $e^\perp$ and the norm at order zero is absolute value. The moment proof of~\eqref{eq:flagjet} applies to all $j=0,\ldots,d$: the covariance estimate there uses only self-adjointness and the operator norm bound, and the coefficient extraction uses the full positive definite Gaussian moment matrix of degrees zero through $d$. For clarity, with $M=\mathbb E_x T_xT_x^\top$ one has $\mathbb E_{x,e}P(x,e)^2\le\alpha^2\operatorname{tr}(M^2)$. Multiplying by the independent Gaussian radius moment yields $\mathbb E_{X,e}P(X,e)^2\le(2d-1)!!\alpha^2$ for $X\sim\mathcal N(0,I_n)$. Writing $X=Ze+g$ with $Z\sim\mathcal N(0,1)$ independent of $g\sim\mathcal N(0,I_{e^\perp})$, the Gaussian moment matrix bounds $\sum_j\mathbb E h_j(g)^2$ by $C_d\alpha^2$. The Hermite derivative estimate in Appendix~\ref{app:flagupper}, followed by the Gaussian radius moments in $e^\perp$, therefore gives
\begin{equation}\label{eq:correlationmoment}
 \mathbb E_{e,v_0}B^2\le C_d\alpha^2.
\end{equation}
The estimate includes the constant and linear coefficients. Taylor's finite formula gives, for $s\ge1$ and $\|v-v_0\|\le s/\sqrt n$,
\begin{equation}\label{eq:expandingtube}
 \|\nabla^l h_j(v)\|_F\le C_d B(s/\sqrt n)^{j-l},\qquad 0\le l\le j.
\end{equation}
To see this, bound each order-$m$ Taylor term by $Bn^{-(j-l-m)/2}(s/\sqrt n)^m/m!$, and use $s^m\le s^{j-l}$. For $\|v-v_0\|\le n^{-1/2}$ the corresponding bound holds with $s=1$. We use an expanding neighborhood rather than a fixed angular ball because the linear and quadratic meridional terms need not vanish.

\paragraph{Passage through the central strip.}
Let $s=\sqrt n\,t$, $w=\sqrt n(v-v_0)$ and use physical time $n^{p/2}\tau$. On $|s|\le1$, $\|w\|\le1$ define
\[
 U(s,w)=\sum_{j=0}^d s^{d-j}(1-s^2/n)^{j/2} n^{j/2}h_j(v_0+w/\sqrt n).
\]
The scaled score is $n^{d/2}H_G=W(s,w)(s^d+U(s,w))$. To extend the expression to the convex strip times ball, set $x=(s/\sqrt n)e+\sqrt{1-s^2/n}(v_0+w/\sqrt n)$ and use $W(s,w)=[(1+P(x,x))Q(e)]^{-1/2}$. This agrees with $W(x,e)$ on the actual sphere. Here $\|x\|\le2$, so for sufficiently small $\alpha$ the extended denominator stays bounded below. The derivatives of $x(s,w)$ through order two are bounded by numerical constants; those of the extended $W-1$ through order two are $O_d(\alpha)$. By~\eqref{eq:expandingtube}, the values and first two derivatives of $U$ on this set are $O_d(B)$. It follows from the product rule that
\[
 E(s,w)=n^{d/2}H_G-s^d=(W-1)s^d+WU
\]
has values and derivatives through order two bounded by $C_d(B+\alpha)$. The scaled sphere equations are exactly
\[
 s'=d(1-s^2/n)s^{d-1}+(1-s^2/n)E_s,
 \qquad w'=(1-s^2/n)^{-1}(I-vv^\top)\nabla_w E.
\]
These formulas define Lipschitz extensions on the convex strip times ball. In Theorem~\ref{thm:passage} the reference constant $a_d>0$ follows from
$[d(1-s^2/n)s^{d-1}]'\ge d(d-3)|s|^{d-2}/2$ and integration over an interval; the disturbance bound is $b=C_d(B+\alpha)$. Thus two central starts with the same $v_0$ and sufficiently separated signed overlaps cannot both fail to exit a scalar face by the prescribed time with $\|w\|<1/2$ at exit.

\paragraph{An expanding angular neighborhood after passage.}
Take $1/\sqrt n\le t\le1/\sqrt2$ and assume $\|v-v_0\|\le t$. On this set apply~\eqref{eq:expandingtube} with $s=\sqrt n\,t$. The meridional sum and its derivatives satisfy
\[
 |P(x,e)|\le C_d B t^d,\qquad
 |\partial_t P(x,e)|+\|\nabla_v^{\mathbb S}P(x,e)\|\le C_d B t^{d-1}.
\]
For the scalar derivative, differentiating $t^{d-j}$ gives the power $t^{d-1}$ (zero when $j=d$); differentiating $A^{j/2}$ instead gives at most $C_dBt^{d+1}$ since $A\ge1/2$. For the angular derivative, $j=0$ contributes zero and $\|\nabla h_j(v)\|\le C_d B t^{j-1}$. Multiplication by $W$ gives the same bounds for $H_G-t^d$, with $B+\alpha$ in place of $B$, since $W-1$ and its first derivatives in these coordinates are $O_d(\alpha)$. The sphere equations in physical time are $\dot t=A\partial_t H_G$ and $\dot v=A^{-1}\nabla_v^{\mathbb S}H_G$. Consequently for $B+\alpha$ sufficiently small,
\[
 \dot t\ge c_d t^{d-1},\qquad
 \left\|\frac{\mathrm dv}{\mathrm dt}\right\|\le C_d(B+\alpha)\le1/4.
\]
At a positive central exit $t_0=1/\sqrt n$ we have $\|v-v_0\|<t_0/2$. The same initial inequality holds at any positive start outside the central strip with perpendicular direction $v_0$. Up to a first exit, integration gives $\|v-v_0\|\le t_0/2+(t-t_0)/4<t$. Hence the first exit cannot be through the expanding angular boundary. The scalar coordinate reaches $1/\sqrt2$ within $C_dn^{p/2}$ physical time. For negative overlap use antipodal symmetry, replacing $v_0$ by $-v_0$ and retaining $B$ (homogeneity gives equality of the derivative norms). These arguments also include starts exactly on a strip face.

\paragraph{Recovery in a polar cap.}
For $t\ge1/\sqrt2$, write $x=\cos\theta\,e+\sin\theta\,v$, $0\le\theta\le\pi/4$. Along each fixed meridian, the derivative of $H_G$ at $\theta=0$ is zero: the normalized vectors in~\eqref{eq:correlationscore} agree there, so the score attains its maximum one. The reference score $\cos^d\theta$ also has zero derivative at zero. Their second derivatives differ by at most $C_d\alpha$ by the uniform sphere $C^2$ estimate at the start of the proof. Therefore
\[
 \partial_\theta H_G\le-d\cos^{d-1}\theta\sin\theta+C_d\alpha\theta\le-c_d\theta
 \quad(0\le\theta\le\pi/4)
\]
for sufficiently small $\alpha$. In the spherical metric the radial equation is $\dot\theta=\partial_\theta H_G$. Thus the cap is positively invariant, $\theta$ decreases exponentially to zero, and any fixed tensor accuracy $\varepsilon$ is reached permanently in at most $C_{d,\varepsilon}$ additional time. The same holds at the negative pole. The poles themselves are stationary.

\paragraph{Failure probability and sharpness.}
Let $S=T/n^{p/2}$. For bounded $S$ the claimed upper bound follows from one after enlarging its constant. For sufficiently large $S$, reserve at most $S/2$ for the restart just proved. On good slices $B+\alpha\le c_d$ all starts outside the central strip attain lasting recovery by the deadline. By the passage comparison with time budget $S/2$, the remaining failing signed starts have diameter at most $C_{d,\varepsilon}(B+\alpha+(1+S)^{-1})^{1/p}$. Their conditional probability is bounded by a numerical constant times the diameter because the signed scaled overlap has bounded density, independent of $(e,v_0)$. By~\eqref{eq:correlationmoment}, bad slices have probability $O_d(\alpha^2)$ for $\alpha$ sufficiently small; Jensen's inequality bounds the expected good-slice width by $C_{d,\varepsilon}(\alpha+(1+S)^{-1})^{1/p}$. The event is measurable by continuity and rational-time tests. This proves the upper bound on $R_T^+$ and thus also on $R_T$.

For the lower bound, use the reference $D=0$ and the supported quaternion designs of Corollary~\ref{cor:quatsupport}. The reference and every exact-Fisher-matched design have $Q(x)=1$ on the sphere, so their normalized-correlation flows agree exactly with the ordinary least-squares flows. The two lower-bound arguments in Appendix~\ref{app:tensortime}, including the dimension-uniform supported quaternion construction, apply without alteration to $R_T$ for all $n\ge4$. The maximum of those bounds gives the lower order in~\eqref{eq:correlationlaw} and preserves equal trace. This completes the proof.
\end{proof}

The near-isometry obstruction of Proposition~\ref{prop:commongeometry} comes from a self-energy perturbation that contributes an additive quadratic drift to least squares. With~\eqref{eq:correlationscore}, the corresponding denominator correction multiplies the cross-energy instead. The expanding angular neighborhood controls the new low meridional degrees that were absent under exact matching, and the normalized score keeps the target poles stationary. The remaining failure floor is sharp because Fisher-invisible cross-energy perturbations already attain it. The theorem assumes a known measurement map and an operator-norm bound relative to identity; it does not require recovery of that operator from Fisher data. The fixed-step extension below treats the same noiseless model. No claim about noisy observations or a weaker restricted-isometry hypothesis is made here.

\pdfbookmark[1]{Fixed-step normalized-correlation ascent}{suboutline-correlation_flow-1}
\subsection{Fixed-step normalized-correlation ascent}\label{app:correlationdiscrete}
We prove the discrete assertion of Theorem~\ref{thm:correlationflow}. Write $t=x^\top e$, $A=1-t^2$, $s=\sqrt n\,t$, $w=\sqrt n(v-v_0)$, $h=\eta n^{-p/2}$, and $\beta=B+\alpha$. The bounds just established for $B$, $E$ and the expanding neighborhood are properties of the score, independent of the choice of update. In the upper proof restrict to sufficiently small $\alpha$ and good slices $\beta\le b_d$; the same bad-slice probability bound applies. All constants below depend only on $d$ unless indicated. We choose a single positive $\eta_d\le1/(4d)$ sufficiently small for the inequalities below.

\paragraph{The exact central map.} In the coordinates $(t,v)$ the round metric is $dt^2/A+A g_v$. Denote $H=H_G$ and $V=\nabla_v^{\mathbb S}H$. Its sphere gradient is $(e-tx)H_t+A^{-1/2}V$, with squared norm $AH_t^2+A^{-1}\|V\|^2$. The normalized ascent step has the exact form
\begin{align*}
 t^+&=(t+\eta A H_t)/N, & N^2&=1+\eta^2(AH_t^2+A^{-1}\|V\|^2),\\
 v^+&=(v+u)/\sqrt{1+\|u\|^2}, &u&=\eta V/[A(1-\eta t H_t)].
\end{align*}
The formula for $v^+$ holds away from the poles when $1-\eta t H_t>0$: take the perpendicular component of the unnormalized step and use $u\perp v$. Set $f(s,w)=s^d+E(s,w)$ and $P_v=I-vv^\top$. The central formulas become
\begin{align*}
 s^+&=\frac{s+h A f_s}{\sqrt{1+Z}}, &Z&=\frac{h^2}{n}(A f_s^2+A^{-1}\|P_v\nabla_w E\|^2),\\
 u&=\frac{h P_v\nabla_w E}{\sqrt n\,A(1-hs f_s/n)}, &w^+&=w+\sqrt n\left[(1+\|u\|^2)^{-1/2}(v+u)-v\right].
\end{align*}
These algebraic expressions, with $v=v_0+w/\sqrt n$, also define a $C^1$ extension to the convex strip times ball $|s|\le1$, $\|w\|\le1$, including nonunit $v$. Indeed $A\ge3/4$, $\|v\|\le3/2$, all first derivatives of $A,P_v,v$ are bounded in operator norm, and $1-hs f_s/n\ge1/2$ for $\eta_d$ small. The previous $C^2$ bound on $E$ gives $\|E\|_{C^2}\le C_d\beta$ there. The extension uses the displayed formula rather than a geometric retraction at a nonunit $v$; on the actual sphere it agrees exactly with the update, including a step that exits the strip.

For $E=0$, the scalar map is $F_0=(s+ha)/\sqrt{1+Z_0}$, where
\[
 a(s)=d(1-s^2/n)s^{d-1},\qquad Z_0=(h^2/n)d^2(1-s^2/n)s^{2d-2}.
\]
The transverse map is then the identity. Expanding $f_s^2-d^2s^{2d-2}$ gives $\|Z-Z_0\|_{C^1}\le C_d h^2\beta/n$. Subtracting $F_0$ from the expression for $s^+$, and using the first two bounded derivatives of $z\mapsto(1+z)^{-1/2}$ for $z\ge0$, gives $\|s^+-F_0\|_{C^1}\le C_d h\beta$. The denominator bounds also give $\|u\|_{C^1}\le C_d h\beta/\sqrt n$, so $\|(1+\|u\|^2)^{-1/2}-1\|_{C^1}\le C_d h^2\beta^2/n$. Hence $\|w^+-w\|_{C^1}\le C_d h\beta$. After division by $h$, the scalar and transverse disturbances meet the Lipschitz and transverse norm hypotheses of Theorem~\ref{thm:passage} with $b=C_d\beta$. No positive lower bound on $\eta$ is used.

\paragraph{Reference separation.} On $|s|\le1$, $n\ge4$, we have
\[
 a'(s)=d|s|^p[(d-1)-(d+1)s^2/n]\ge\tfrac12 d(d-1)|s|^p.
\]
Also $0\le Z_0\le C_d h^2|s|^{2d-2}$, $|Z_0'|\le C_d h^2|s|^{2d-3}$, and $|s+ha(s)|\le(1+hd)|s|$. Differentiating $F_0$ gives
\[
 F_0'-1=\frac{ha'}{\sqrt{1+Z_0}}+\frac{1}{\sqrt{1+Z_0}}-1-\frac{(s+ha)Z_0'}{2(1+Z_0)^{3/2}}.
\]
The last two corrections and the loss from replacing the first denominator by one have total absolute value at most $C_d h^2|s|^{2d-2}$ for $h\le1$. As $2d-2\ge p$, a smaller $\eta_d$ ensures $F_0'-1\ge hd(d-1)|s|^p/4$. Integration over $[u,v]$ uses $\int_u^v|s|^p ds\ge(v-u)^{p+1}/[(p+1)2^p]$. Thus
\[
 F_0(v)-F_0(u)\ge v-u+ha_d(v-u)^{p+1},\qquad a_d=\frac{d(d-1)}{4(p+1)2^p}.
\]
Choose $\eta_d$ with $h a_d2^p\le1$. The discrete passage bound implies a nonexit diameter at most $C_d(\beta+S_1^{-1})^{1/p}$ by any positive grid time $S_1$, capped at two. An admissible scalar exit includes overshoot with $\|w\|<1/2$.

\paragraph{Restart after the central passage.} Suppose $1/\sqrt n\le t\le1/\sqrt2$ and $\|v-v_0\|\le t$. The expanding-neighborhood estimates imply $H_t\ge(d/2)t^{d-1}$, $|H_t|\le C_dt^{d-1}$ and $\|V\|\le C_d\beta t^{d-1}$ on good slices. Since $A\ge1/2$ and $N^2-1\le C_d\eta^2t^{2d-2}$, the exact update gives
\[
 c_d\eta t^{d-1}\le t^+-t\le C_d\eta t^{d-1},\qquad t^+\le2t,
\]
for sufficiently small $\eta_d$. For the lower bound use $t^+-t=\eta A H_t/N+t(1/N-1)$, where the second summand has magnitude at most $C_d\eta^2t^{2d-1}$. The angular denominator is at least $1/2$ in its factor $1-\eta t H_t$. Consequently $\|v^+-v\|\le2\|u\|\le C_d\eta\beta t^{d-1}\le C_d'\beta(t^+-t)$. Reduce $b_d$ so $C_d'\beta\le1/4$. At a positive central exit with overlap $t_0$, the transverse displacement is less than $1/(2\sqrt n)\le t_0/2$; at a start outside the strip it is zero. Inductively $\|v-v_0\|\le t_0/2+(t-t_0)/4<t$ until entry into the cap, including the step that crosses into it. If that step reaches a pole, recovery is immediate; if the central overshoot already enters the cap, no intermediate step is needed. Integrating $p u^{-p-1}$ between consecutive overlaps gives $t^{-p}-(t^+)^{-p}\ge c_d'\eta$ before cap entry. Hence the intermediate stage takes at most $C_dn^{p/2}+\eta$ physical time. The negative-overlap case uses antipodal symmetry, which preserves the derivative norms defining $B$.

\paragraph{Permanence and risk.} On the positive cap, $\theta=\arccos t\le\pi/4$, the earlier $C^2$ estimate and stationarity at the pole give $\partial_\theta H\le-c_d\theta$ and $\|\operatorname{grad}H\|\le C_d\theta$ (integrate the intrinsic Hessian along the geodesic from $e$). Thus $A H_t=-\sin\theta\,\partial_\theta H\ge c_d'\theta^2$ and $N^2-1\le C_d\eta^2\theta^2$. The exact retraction, with a smaller $\eta_d$, gives $t^+-t\ge c_d''\eta\theta^2$. This proves cap invariance and $1-t^+\le(1-c_d^*\eta)(1-t)$ using $\theta^2\ge2(1-t)$. The cap reaches fixed tensor accuracy permanently within $C_{d,\varepsilon}+\eta$ physical time since $\|T_x-T_e\|^2=2(1-t^d)\le2d(1-t)$. The opposite cap and the poles obey the corresponding statements.

At deadline $T=j\eta$, put $S=T/n^{p/2}$. For bounded $S$ the upper bound follows from one. For sufficiently large $S$, use the grid passage deadline $S_1=h\lfloor j/2\rfloor\ge S/3$; the remaining time covers restart and permanence. All starts outside the strip recover by $T$ on good slices. The remaining conditional failure sets are contained in the nonexit set and have probability bounded by its diameter times the uniform density bound of the signed scaled overlap. Integrating the good-slice bound using~\eqref{eq:correlationmoment} and adding the bad-slice probability yields $C_{d,\varepsilon}[\alpha^2+(\alpha+(1+S)^{-1})^{1/p}]$. This is the desired order after capping at one. The event at any later grid time is measurable as a countable union. For the lower bound, identity and the exact Fisher-matched quaternion designs have constant $Q=1$ on the sphere; normalized-correlation and least-squares ascent scores differ only by an additive constant, so their retractions coincide. The discrete deadline lower bounds of Appendix~\ref{app:tensortime} apply unchanged for $\eta_d\le1/(4d)$. They give the two terms of the order law even for error at the deadline itself, with equal trace. This completes the fixed-step proof.

\paragraph{The number-operator example.} In Proposition~\ref{prop:commongeometry} write $A_0=1+\rho/n$, $u=a^\top x$, $b_0=a^\top e$, $t=x^\top e$. The two objectives, up to constants for the least-squares score, are
\[
 H_{\rm LS}=A_0t^d-\rho b_0ut^{d-1}+\rho u^2/2,
 \qquad H_G=\frac{A_0t^d-\rho b_0ut^{d-1}}{\sqrt{(A_0-\rho u^2)(A_0-\rho b_0^2)}}.
\]
Their partial derivatives with respect to $u$ at fixed $t$ are
\[
 \partial_u H_{\rm LS}=\rho(u-b_0t^{d-1}),\qquad
 \partial_u H_G=\frac{\rho A_0t^{d-1}(ut-b_0)}{(A_0-\rho u^2)^{3/2}\sqrt{A_0-\rho b_0^2}}.
\]
The normalized objective removes the linear adverse drift at weak target alignment. Table~\ref{tab:correlationexample} illustrates the change by integrating the exact two-coordinate sphere flow. These deterministic examples use $\rho=3\log(n)/n$, rather than the fixed-$\kappa$ power sequence in Proposition~\ref{prop:commongeometry}. They complement the probability theorem; their starts are selected explicitly and do not estimate a basin probability.

\begin{anchoredtable}
\centering
\caption{For degree four, a single direction of visible anisotropy can capture least-squares flow before the target overlap grows. The normalized score removes this mechanism. For each $n$ we use $\rho=3\log(n)/n$, $b_0=0.5/\sqrt n$, $u(0)=1/\sqrt n$, and $t(0)=0.5/\sqrt n$. Integrate both flows until $|t|=0.9$ or scaled time $T/n=2$. The least-squares column reports $|t(2n)|$; the normalized column reports the first scaled time reaching $|t|=0.9$. All five least-squares trajectories remain below the threshold at the deadline. These are synthetic reduced-coordinate calculations, with absolute and relative ODE tolerances $10^{-11}$ and $10^{-9}$, respectively.}\label{tab:correlationexample}
\begin{tabular}{rcc}
\toprule
$n$ & Least squares: final $|t|$ & Normalized correlation: first $T/n$ \\
\midrule
256 & 0.033446 & 0.504441 \\
1,024 & 0.016496 & 0.501195 \\
4,096 & 0.008169 & 0.500326 \\
16,384 & 0.004056 & 0.500090 \\
65,536 & 0.002018 & 0.500025 \\
\bottomrule
\end{tabular}
\end{anchoredtable}

\pdfbookmark[1]{Paired recovery across random targets, starts and designs}{suboutline-correlation_flow-2}
\subsection{Paired recovery across random targets, starts and designs}\label{app:population}
The selected trajectories in Figure~\ref{fig:normalization} isolate the norm-driven drift. To measure optimizer outcomes across random targets and starts, we use $d=4$ and randomized structured Gram perturbations from two near-identity families. For orthonormal directions $a_i$ and signed coefficients $\lambda_i$, write
\[
 G=A_0 I+\sum_{i=1}^k\lambda_i N_{a_i},\qquad
 A_0=1-\frac{\sum_i\lambda_i}{n},
\]
where $N_{a_i}$ is the number operator defined in the proof of Proposition~\ref{prop:commongeometry}. These Grams have the trace of identity. Draw $\rho$ uniformly on $[0.15,0.35]$ and take $\lambda_1=-\rho$. In the three-direction family, independently draw $\lambda_2,\lambda_3$ uniformly on $[-\rho,\rho]$. The directions are coordinate axes; invariance of the uniform target and start distributions makes the choice of their orientation immaterial. The maximum absolute deviation of the eigenvalues of $G$ from one is $\max\{|A_0-1|,\max_i|A_0+\lambda_i-1|\}$, since the eigenvalues of the number-operator sum are convex combinations of the coefficients and zero. In the experiment this deviation ranges from $0.146$ to $0.334$. All designs are positive definite.

For each $n\in\{16,32,64\}$ and each family, generate four independent coefficient sets, then $256$ independent uniform target/start pairs per fixed design. Run both methods on each pair with the same data, the same starting point and the normalized update with step $\eta=1/16$. Evaluate at $T/n\in\{1/4,1,2,4\}$; success at a deadline means $|x^\top e|\ge0.9$. This corresponds to tensor error at most $\sqrt{2(1-0.9^4)}$. We do not stop at a first hit. Computation uses the exact invariant span of the active coordinate axes, target and start, with the actual sphere retraction at every step. Indeed, with $t=x^\top e$ and $v=\sum_i\lambda_i(a_i^\top x)(a_i^\top e)$, the cross-energy is $C=A_0t^4+vt^3$ and the self-energy is $Q(x)=A_0+\sum_i\lambda_i(a_i^\top x)^2$. Differentiating these polynomials on the sphere gives the least-squares ascent score $C-Q(x)/2$ and correlation score $C/\sqrt{Q(x)Q(e)}$. Their gradients remain in the stated span; hence the reduced calculation introduces no approximation other than floating-point arithmetic and the prescribed discrete update.

\begin{anchoredtable}
\centering
\caption{Paired synthetic deadline recovery counts, least squares / normalized correlation. Each row contains $1024$ independent target/start pairs, split evenly among four independently sampled designs. Entries count all successes at the indicated deadline. No failure is discarded. These are finite-time outcomes in two explicit design families, not estimates of a worst-case bound over Grams.}\label{tab:population}
\begin{tabular}{@{}rrcccc@{}}
\toprule
$n$ & $k$ & $T/n=1/4$ & $T/n=1$ & $T/n=2$ & $T/n=4$ \\
\midrule
16 & 1 & 490 / 493 & 818 / 758 & 888 / 841 & 903 / 903 \\
16 & 3 & 447 / 463 & 801 / 736 & 886 / 825 & 907 / 881 \\
32 & 1 & 452 / 447 & 772 / 724 & 822 / 813 & 837 / 888 \\
32 & 3 & 468 / 479 & 775 / 751 & 799 / 852 & 802 / 896 \\
64 & 1 & 455 / 469 & 664 / 724 & 678 / 818 & 681 / 876 \\
64 & 3 & 449 / 470 & 653 / 731 & 668 / 796 & 672 / 865 \\
\bottomrule
\end{tabular}
\end{anchoredtable}
At $n=64$, normalization improves the terminal success fraction for every sampled design. In the one-direction family at $T/n=4$, $257$ pairs succeed only under correlation and $62$ only under least squares; in the three-direction family the counts are $259$ and $66$. At $n=16$, correlation can be slower, and the three-direction family has fewer successes at the terminal deadline. The experiment illustrates the dimension-dependent competition between initial alignment and norm-driven drift, without implying a pointwise comparison of the objectives. A missed deadline is not evidence of permanent trapping. The supplementary script records each design's coefficient set, paired counts at every deadline, first-hit counts and median hitting time among runs that attain the threshold. These last medians are conditional on hitting and should not be used alone to compare recovery reliability. The numerical experiment does not establish the worst-case law, which is proved separately.

\FloatBarrier
\pdfbookmark[0]{Appendix P. A practitioner's guide: designing for reliable recovery}{outline-practitioner_guide-1}
\section{A practitioner's guide: designing for reliable recovery}\label{app:practitioner}
A sensor can help estimate a parameter near a solution and help an algorithm find that solution from far away. Fisher information describes local sensitivity, which relates to estimation accuracy under appropriate regularity conditions. Finding the solution also depends on measured distances and the growth of weak alignment. The following tests apply directly to the models and algorithms in the theorems; in other systems they are diagnostic proposals requiring validation.

\pdfbookmark[1]{Evaluate the experiment for the algorithm that will use it}{suboutline-practitioner_guide-1}
\subsection{Evaluate the experiment for the algorithm that will use it}
Start with the measurement model and the intended notion of recovery. Let $\mu(x)=L\phi(x)$ be the predicted reading in noise-normalized units. If a known positive definite noise covariance is $\Sigma$, whiten the readings and the predicted readings by $\Sigma^{-1/2}$ before computing the Gram or a measurement distance. Define the accuracy criterion in the quantity of interest, such as the predictor tensor rather than the sign of its weight vector, and specify a training deadline and a population of targets and starts. A good local covariance estimate around an optimum cannot by itself establish the probability of reaching that optimum.

\paragraph{Check the admissible sensor family.} The negative construction uses general linear combinations of polynomial coefficients. When each noise-normalized sensor is a pure-power evaluation, Appendix~\ref{app:linearreadings} shows that the full ambient Fisher field determines the Gram; for $n\ge3$, tangent matching also suffices. Thus a polynomial sensing or compressed-feature pipeline that mixes measurements is a more direct setting for the separation than one restricted to pure-power rows. For known, well-conditioned, invertible lifted measurements, compare the proposed parameter-space optimizer with direct inversion on the lift. If the lift is too large or inversion is ill conditioned, compare with an appropriate model-constrained estimator as well. Failure of one training rule does not establish failure of all recovery methods.

\paragraph{Measure separation between plausible predictors.} Alongside the local Fisher matrix, test the normalized secant gain
\[
 g(x,z)=\frac{\|L(\phi(x)-\phi(z))\|^2}{\|\phi(x)-\phi(z)\|^2},\qquad \phi(x)\ne\phi(z).
\]
A small gain flags a loss of separation relative to predictor distance; compare the absolute whitened distance with the noise scale. Large variations in gain reveal distortions in the distances that enter least squares. Test distant and nearby pairs, including alternatives visited during training. Sampling can find violations but cannot certify a uniform secant bound. Even uniformly good gains need not eliminate competing attraction basins, as Theorem~\ref{thm:designshort} demonstrates. When the homogeneous polynomial assumptions hold, Theorem~\ref{thm:mainjet} supplies a way to control these distances from derivative measurements. For quartics with matching first-order fields, the maximum discrepancy in normalized squared distances is exactly $1/24$ of the maximum second-directional-energy discrepancy over orthonormal pairs.

\pdfbookmark[1]{Choose an objective and budget jointly}{suboutline-practitioner_guide-2}
\subsection{Choose an objective and budget jointly}
\paragraph{Diagnose the pull of measured feature norms.} With a known $L$ and target reading $y$, record $a(x)=\|L\phi(x)\|$ and, whenever both norms are nonzero, the signed correlation $H(x)=\langle L\phi(x),y\rangle/(a(x)\|y\|)$. The exact identity
\[
 \tfrac12\|L\phi(x)-y\|^2=\tfrac12(a(x)-\|y\|)^2+a(x)\|y\|(1-H(x))
\]
shows how least squares mixes amplitude mismatch and directional mismatch. Write $b=\|y\|$. Wherever $a,b>0$, differentiating gives
\[
 \operatorname{grad}\ell=(a-bH)\operatorname{grad}a-ab\operatorname{grad}H.
\]
Here $\operatorname{grad}$ is the projected gradient for a constrained model. Log the norms of these two vectors and their inner product along the trajectory; a large amplitude term opposing the alignment update is a concrete reason to test normalization. Neither a large norm ratio nor a small one alone certifies recovery. A useful controlled test is to maximize $H$ instead, using the same measurements, parameter constraint, initializations, and comparable gradient evaluation budgets. For noiseless unit tensors with $\|G-I\|_{\rm op}\le\alpha<1$, Theorem~\ref{thm:correlationflow} gives the failure law for flow and small fixed normalized steps without Fisher matching. Positive definiteness ensures nonzero denominators; at large distortion the probability bound may be trivial. In other settings, small norms and noise require separate handling. If amplitude itself encodes the desired parameter, discarding it can lose information; check the original prediction error after fitting. Correlation is not a universal cure: the equal-norm counterexample in Theorem~\ref{thm:designshort} retains its wrong basin under this objective.

\paragraph{Allocate distortion tolerance and optimization time together.} For the tensor reference in Theorems~\ref{thm:deadline} and~\ref{thm:correlationflow}, use the specified independent uniform target and start distributions, fix the degree $d$, an error threshold $\varepsilon\in(0,\sqrt2)$, and a small desired worst-case failure probability $\delta$. With $p=d-2$, the order-optimal requirements are
\[
 \alpha\lesssim_{d,\varepsilon}\delta^p,\qquad
 T\gtrsim_{d,\varepsilon} n^{p/2}\delta^{-p}.
\]
Here the symbols denote inequalities up to constants depending only on $d,\varepsilon$; sufficiently small and large constants, respectively, give the sufficient bounds. Time for the fixed-step rules is $T=k\eta$ with $k$ updates and an admissible fixed step size $\eta$. These are not sample counts or wall-clock predictions. The constants must be accounted for in any numerical guarantee. For instance, holding degree, dimension and tensor accuracy fixed, reducing the desired failure tolerance by a factor of two calls for a factor of four tighter distortion and a factor of four larger time scale for quartics. For sextics the factors are sixteen. These factors describe changes in scaling requirements, not exact finite-dimensional constants. The exact basin example makes the first effect concrete: at $\alpha=0.01$ its eventual failure probability is approximately $4.5\%$ for $d=4$ and $16.5\%$ for $d=6$. Adding training time alone cannot overcome those basins. If the measurement family and objective allow a lower-order contribution to early alignment, the radial-mixture results (Appendices~\ref{app:commongeometry} and~\ref{app:jointcrossover}) show how this can change the failure order for the prescribed references. Such a modification should be treated as a new design and tested for preservation of the desired solution.

\paragraph{Certify the task rather than every coefficient.} When terminal directional energies of an even-degree polynomial model can be measured, use the accuracy requirements of Appendix~\ref{app:terminalstability} to decide whether full Gram reconstruction is necessary. In the identity-reference comparison, the worst-case scale required for a fixed small gradient failure tolerance is $\zeta=O_d(n^{-(d-2)/2})$ with a sufficiently small constant (also depending on the accuracy and failure tolerances), whereas a fixed operator-norm reconstruction tolerance can require $\zeta=O_d(n^{-(d-1)})$. This can guide which derivative estimates to refine. Translating the required field accuracy into a number of physical measurements requires an observation and error model for those estimates.

\pdfbookmark[1]{Validate across targets, starts, and time}{suboutline-practitioner_guide-3}
\subsection{Validate across targets, starts, and time}
For a fixed candidate design and recovery rule, specify targets, initializations, acceptable error, step size and deadline before evaluation. Use independent held-out draws from the declared distribution and compare least squares, normalized correlation, and an appropriate direct or constrained inverse on the same cases. Record the fraction that meets the accuracy criterion by the deadline, the fraction that later leaves the accuracy region over the tested horizon, and the distribution of time to recovery. Record runs that have not reached the criterion by the deadline rather than discarding them; finite trajectories cannot establish permanent trapping without an additional certificate. If $M$ independent validation cases yield no deadline failures, the one-sided $95\%$ binomial upper confidence bound on the failure probability is $1-0.05^{1/M}$, approximately $3/M$ for large $M$. This bound assumes a fixed protocol and independent cases, and does not apply to a design selected using those same cases. Repeat across relevant measurement perturbations. Average performance for a random design cannot certify the worst case over admissible designs.

Periodic calibration provides another direct test bed: preserve the frequency-weighted Fisher sum $\sum_j j^2 b_j$, vary the harmonic weights within the allowed measurement family, and compare angular error near and far from the antipode. For coupled phase variables, the bounded-degree graph result in Appendix~\ref{app:sparsefisher} suggests testing neighborhoods as well as individual channels. The static-noise law concerns one noisy observation held fixed throughout optimization. Changing noise between updates or using stochastic gradients requires a different analysis.

\paragraph{A decision rule.} If inversion works but gradient training repeatedly misses its deadline, inspect initialization and objective geometry before increasing measurement precision. If distinct admissible predictions have very similar readings, first address the measurement design or statistical ambiguity. If measured norms dominate early updates, evaluate normalization against the original loss and a direct-inversion baseline. Report the reliability of the chosen recovery procedure together with local uncertainty, rather than using either as a surrogate for the other. Budget acquisition and computation for the recovery task.

\end{document}